%% file: main.tex
\pdfoutput=1

\documentclass[10pt,twocolumn,letterpaper]{article}
\PassOptionsToPackage{table}{xcolor}
\usepackage[pagenumbers]{metafiles/cvpr} 
\input{metafiles/preamble}

\definecolor{cvprblue}{rgb}{0.21,0.49,0.74}
\usepackage[pagebackref,breaklinks,colorlinks,allcolors=cvprblue]{hyperref}

\def\confName{CVPR}
\def\confYear{2027}

\title{UDH: Uncertainty-driven Depth Hypotheses for Sparse-View Gaussian Splatting}

\author{Harish N Sathishchandra~~~~~~~~~Liyan Chen~~~~~~~~~Philippos Mordohai\\
Stevens Institute of Technology, New Jersey, USA\\
{\tt\small hsathish@stevens.edu~~lchen39@stevens.edu~~pmordoha@stevens.edu}
}

\begin{document}

\twocolumn[{%
    \renewcommand{\twocolumn}[1][]{#1}%
    \maketitle
    \input{figs_tex/mesh_compare}
    \vspace{0.80em}
}]
\input{sec/abstract}    
\input{sec/introduction}
\input{sec/related}
\input{sec/method}
\input{sec/Results}
\input{sec/conclusion}

\clearpage
{\centering\Large\textbf{Supplementary Material}\\}
\appendix
\setcounter{figure}{0}
\setcounter{table}{0}
\setcounter{equation}{0}
\renewcommand\thefigure{S.\arabic{figure}}  
\renewcommand\thetable{S.\arabic{table}}
\renewcommand\thesection{S.\arabic{section}}
\renewcommand\theequation{S.\arabic{equation}}

In this supplementary material, we present additional implementation details not included in the main paper in Section~\ref{sec_supp:impl_details}. Next, we provide additional quantitative and qualitative results, including the per-scene DTU Chamfer distances evaluated on the extracted mesh, Novel View Synthesis metrics for TnT, evaluating UDH with uniform sampling instead of uncertainty-weighted sampling and more qualitative results for DTU and TnT datasets in Sections \ref{sec:quant_results} and \ref{sec:qual_results}.

\input{supplement_files/sec_supplement/impl_details}
\input{supplement_files/sec_supplement/quant_results}
\input{supplement_files/sec_supplement/qual_results}

\clearpage

{
    \small
    \bibliographystyle{metafiles/ieeenat_fullname}
    \bibliography{bib/main, bib/all_nvs, bib/tv,bib/ActiveMapping,bib/other,bib/nerf}
}

\end{document}

%% file: metafiles/preamble.tex
\usepackage{array}
\usepackage{makecell}
\usepackage[table]{xcolor}
\usepackage{multirow}
\usepackage{booktabs}
\usepackage{arydshln}



%% file: figs_tex/mesh_compare.tex
\begin{minipage}{\textwidth}
    \makeatletter
    \def\@captype{figure}
    \makeatother
    \centering
    \setlength{\tabcolsep}{0.5pt}
    \newsavebox{\tntcomparisonbox}
    \sbox{\tntcomparisonbox}{%
        \begin{minipage}[c]{0.66\linewidth}
            \centering
            \begin{tabular}{@{}cc@{}}
                GT Mesh & DP-GS \\
                \includegraphics[width=0.49\linewidth]{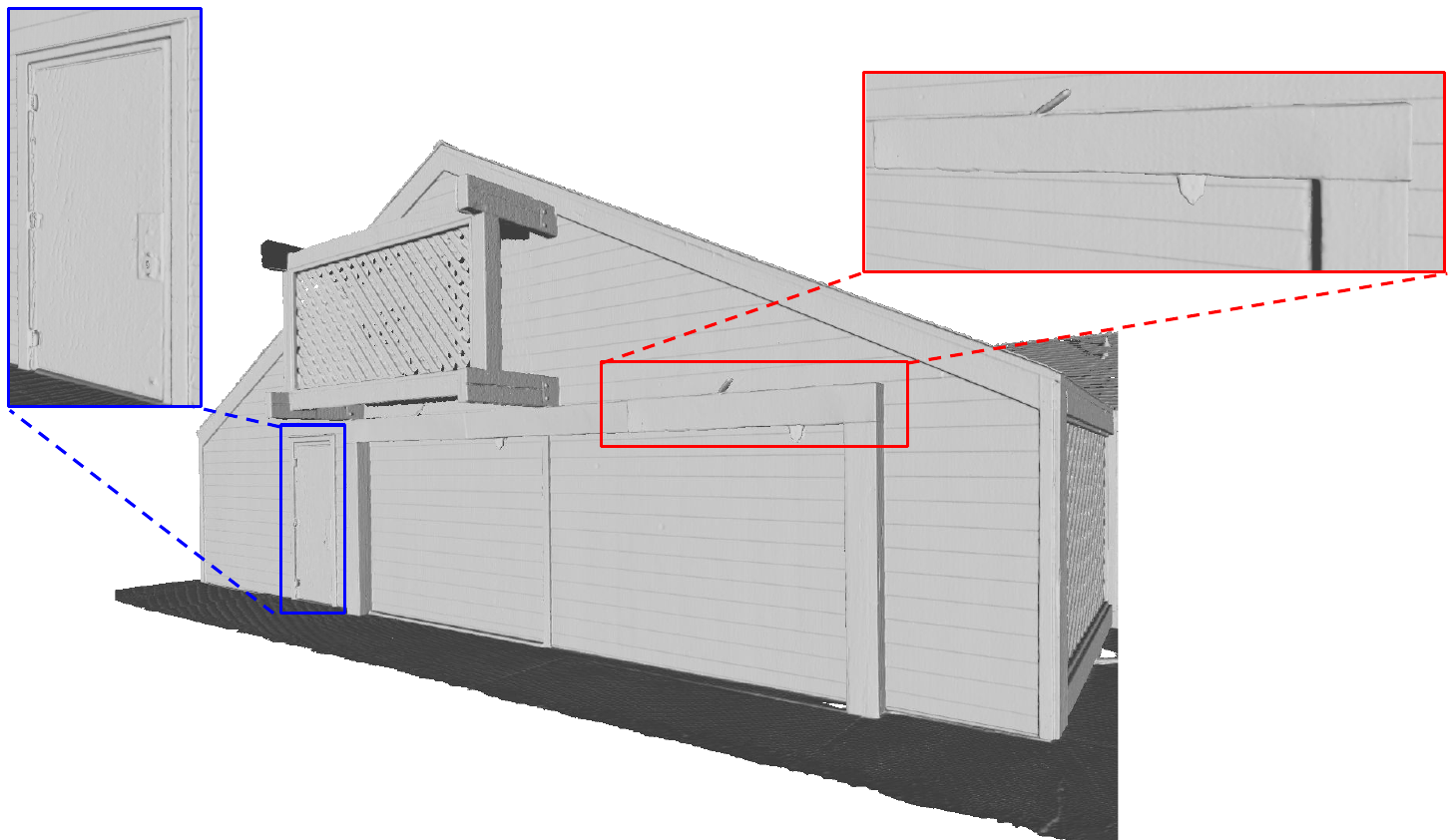} &
                \includegraphics[width=0.49\linewidth]{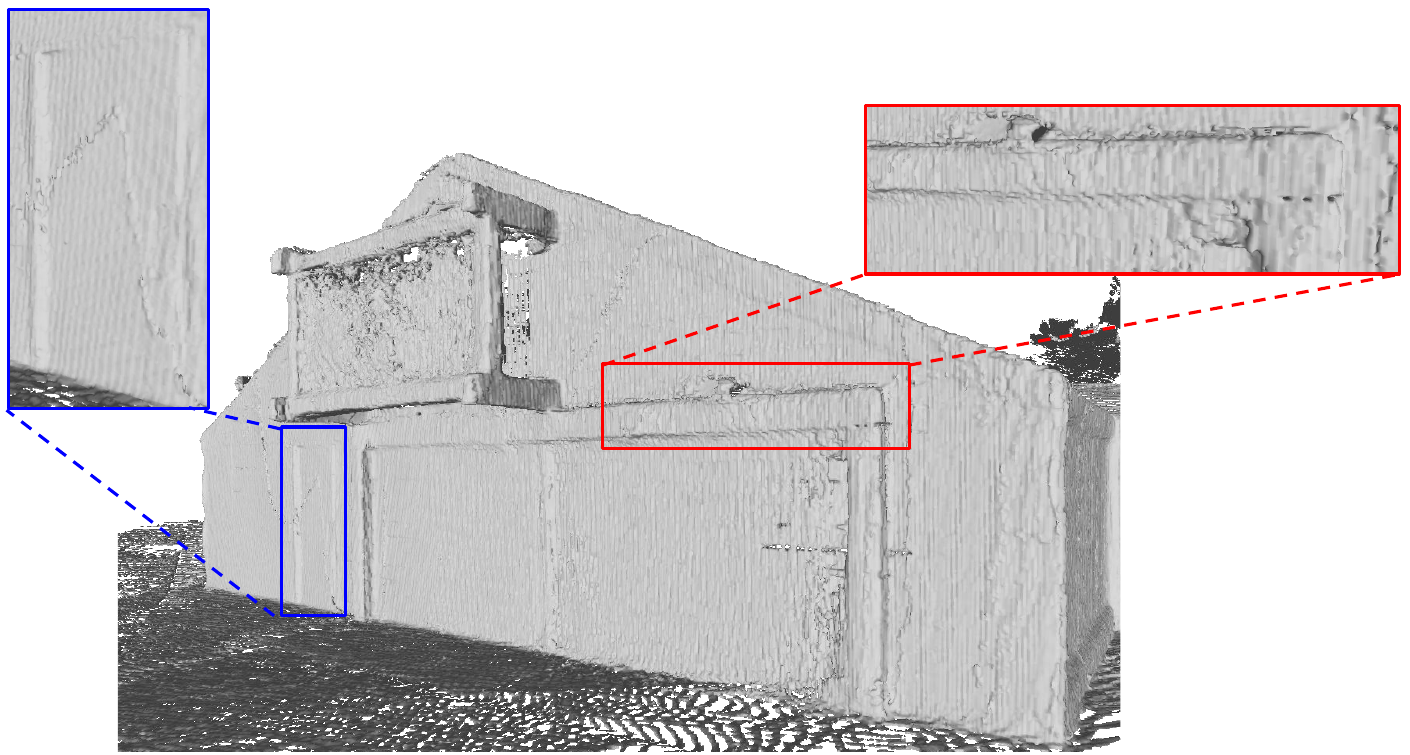} \\
                MAtCha & \textbf{UDH} \\
                \includegraphics[width=0.49\linewidth]{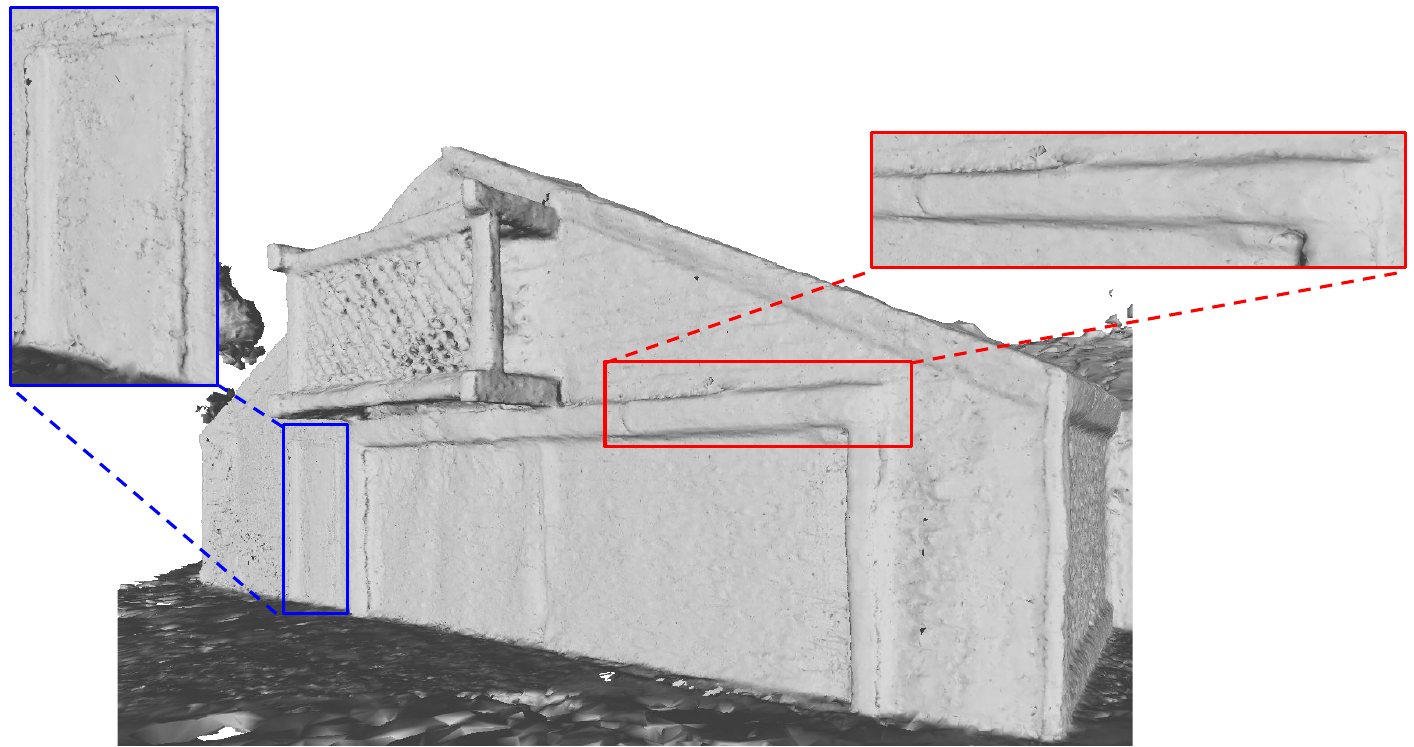} &
                \includegraphics[width=0.49\linewidth]{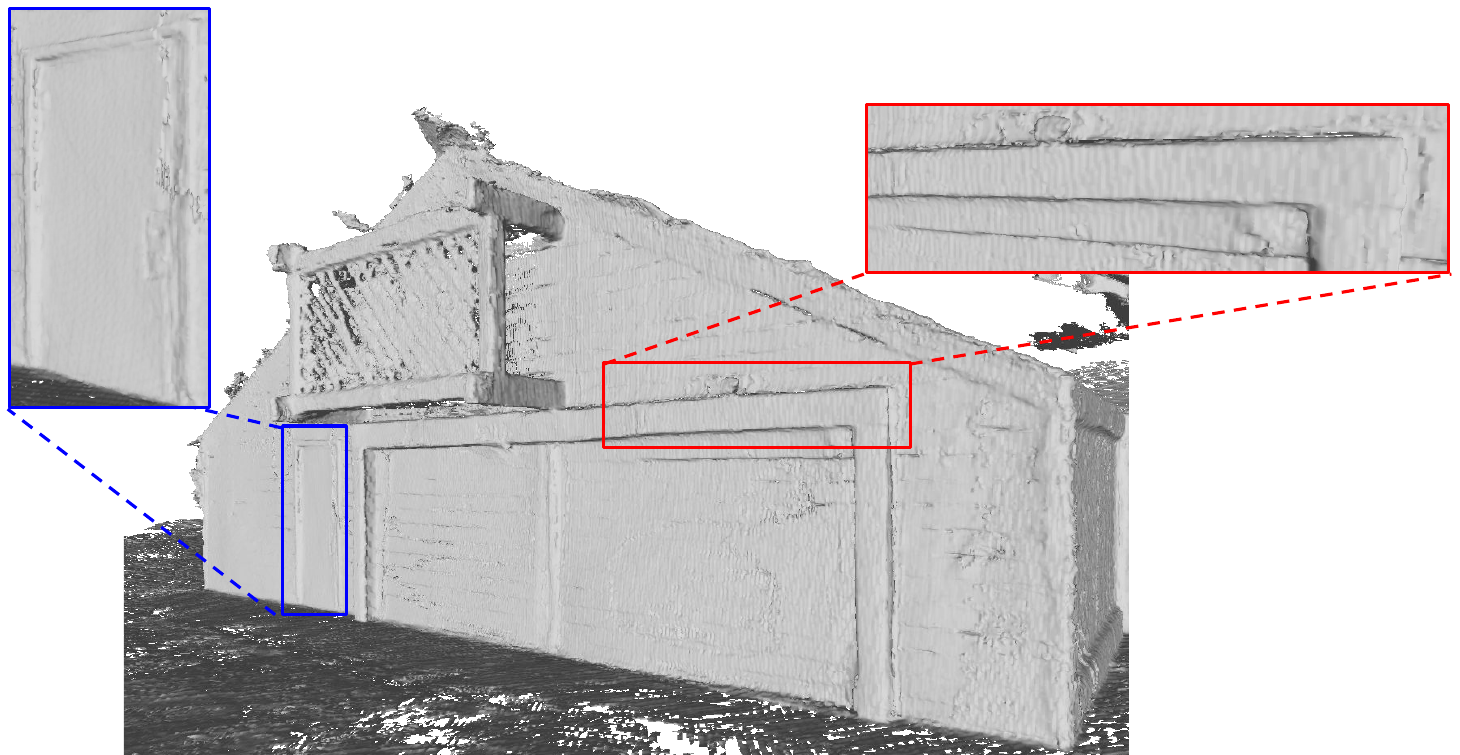}
            \end{tabular}
        \end{minipage}%
    }
    \resizebox{\linewidth}{!}{%
        \includegraphics[
            height=\dimexpr\ht\tntcomparisonbox+\dp\tntcomparisonbox\relax
        ]{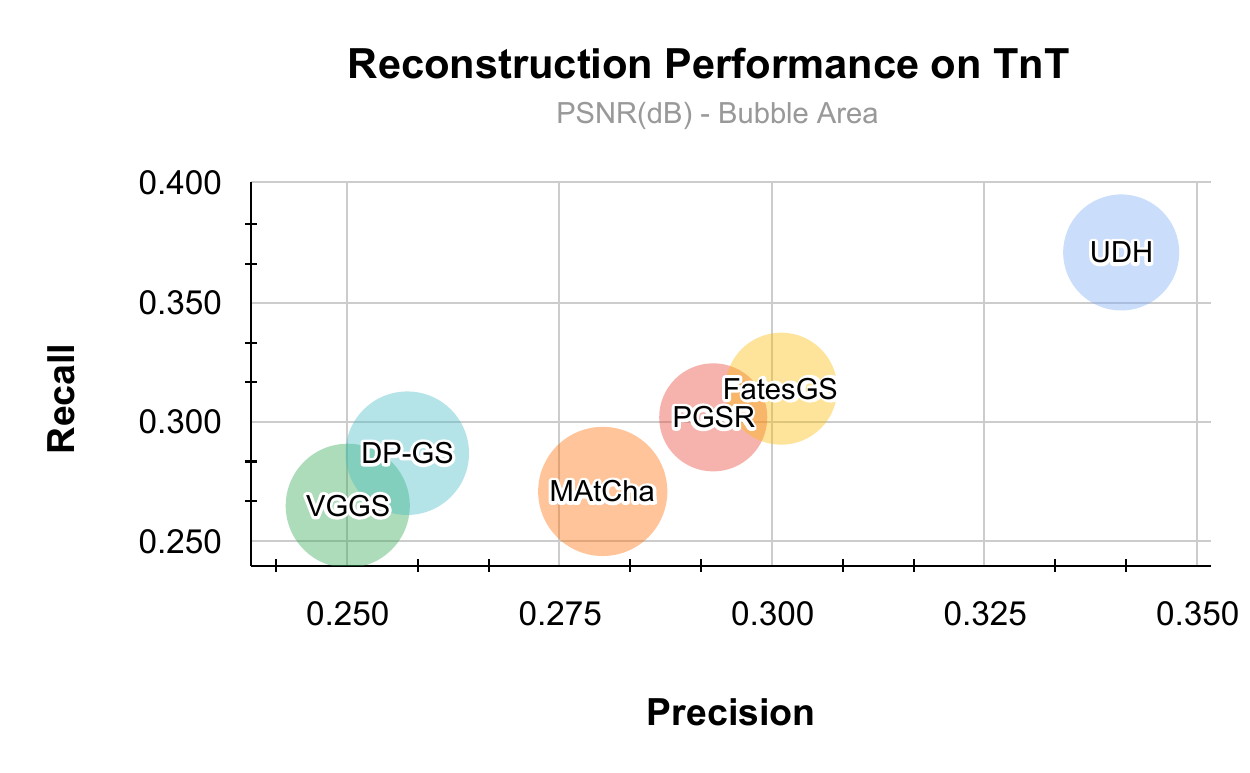}%
        \hspace{4pt}%
        \raisebox{\depth}{\usebox{\tntcomparisonbox}}%
    }

    \caption{Results on the Tanks \& Temples (TnT) dataset \cite{knapitsch2017tanks}. Left: precision-recall plot of UDH and the five baselines PGSR \cite{Chen_2024_PGSR}, VGGS \cite{xiang2026vggs}, FatesGS \cite{huang2025fatesgs}, MAtCha \cite{guedon2025matcha} and DP-GS \cite{han2026dpgs}. The area of each bubble is proportional to the method's PSNR. Right: surface reconstruction for the \textit{Barn} by DP-GS, MAtCha and UDH with details highlighted. UDH reconstructs fine structures more precisely.}
    \label{fig:tnt_compare_barn}
\end{minipage}

%% file: sec/abstract.tex
\begin{abstract}
Reconstructing accurate geometry with Gaussian Splatting from sparse views remains challenging: limited multi-view supervision allows floaters and misplaced Gaussians to explain the training images, trapping photometric loss in local minima. We introduce \textbf{UDH}, \textbf{U}ncertainty-driven \textbf{D}epth \textbf{H}ypotheses for Sparse-View Gaussian Splatting, which periodically generates and selects reliable target depths to guide geometric optimization. UDH learns per-Gaussian uncertainty from inconsistencies measured over nearby virtual-camera renderings, aggregating supervision across all training views. Central to escaping local minima are two uncertainty-guided randomized selection processes: sampling target pixels for depth update and selecting reliable splats to propose depth and normal hypotheses along their viewing rays. Experiments on Tanks and Temples and DTU datasets demonstrate improved surface reconstruction. Our project page can be found \href{https://harish-428.github.io/udh_project_page/}{here}.
\end{abstract}

%% file: sec/introduction.tex
\section{Introduction}\label{sec:intro}

3D reconstruction from multiple views is a fundamental computer vision problem. In the past few years, there has been a paradigm shift from Multi-View Stereo (MVS) \cite{wang2026learning_MVS_survey} towards Radiance Fields (RF), initially implicit (NeRF) \cite{mildenhall2020nerf} and subsequently explicit (3DGS) \cite{kerbl20233dgs}, due to the superior Novel View Synthesis (NVS) capabilities of the latter. In this paper, we address a variant of explicit RF reconstruction, the inference of a Gaussian splatting model for a particular scene when only a small number of views are available. Solutions to this problem are useful because they enable 3D reconstruction even when the input data are limited. 

More precisely, the challenges arising from the sparsity of the input views are due to small overlaps across images causing each Gaussian to be visible in a small number of images. This provides limited supervision during Gaussian splat optimization, and combined with \textit{gradient descent's inability to escape local minima,} prevents the reconstruction from reaching attainable levels of quality. Our proposed solution is to perturb the current state of the reconstruction during optimization to move away from local minima. Our approach can be thought of as loosely inspired by patch-match stereo \cite{bleyer2011patchmatch,schonberger16dense}, but our setting is more complex due to the alpha-blending process needed for rendering. Instead of perturbing Gaussians directly, we augment the loss with terms that favor rendering \textit{target depths} for sampled \textit{target pixels.}

We named our method \textit{Uncertainty-driven Depth Hypotheses for Sparse-View Gaussian Splatting}, abbreviated as \textit{UDH}. An important aspect of UDH that distinguishes it from depth propagation approaches for sparse-view Gaussian Splatting \cite{han2026dpgs,xiang2026vggs} is that it does not rely on heuristics to identify pixels with reliable depth, but instead it samples \textit{target pixels,} whose depth will be updated, and \textit{active Gaussians,} that will generate depth hypotheses for the target pixels, randomly. The two random sampling processes, one for pixels and one for Gaussians, are driven by uncertainty estimates for the pixels and Gaussians. In addition to removing heuristics and hard-to-set thresholds, choosing target pixels via importance sampling does not suffer from being locked onto depths that appear correct, but are not. The depths of such over-confident pixels would have not been updated, if sampling was not randomized. UDH includes multiple rounds of depth hypotheses generation and selection during which most pixels are likely to receive updates.

To enable the above sampling schemes for pixels and Gaussians, we present a novel unified uncertainty formulation for Gaussian Splatting. We endow the Gaussians with an uncertainty attribute that can be rendered by alpha-blending to produce pixel uncertainties. We supervise the uncertainty attribute of the Gaussians by estimating pixelwise uncertainty using VCURF \cite{chen2026vcurf}, which is a black-box RF uncertainty estimator, and introducing a loss that forces the Gaussian uncertainty to render the VCURF estimates. Our experiments show that the learned uncertainty attribute benefits from the combination of information from multiple pixels in multiple views and ranks pixels according to depth error accurately.

Our experiments on sparse configurations of the Tanks \& Temples \cite{knapitsch2017tanks} and the DTU \cite{Aanaes_2016_Large} datasets show that UDH outperforms recent sparse-view GS methods \cite{guedon2025matcha,wu2025sparse2dgs,huang2025fatesgs,xiang2026vggs,han2026dpgs} that focus on geometric accuracy.

Our technical contributions are:
\begin{itemize}
    \item The Uncertainty-driven Depth Hypotheses for Sparse-View Gaussian Splatting (UDH) method whose randomized depth updating mechanism enables Gaussian Splatting representations to converge at more favorable local optima than gradient descent.
    \item A novel uncertainty formulation for GS that joins pixelwise and Gaussian uncertainty and is used to guide importance sampling for both pixels and Gaussians in UDH.
\end{itemize}

%% file: sec/related.tex
\section{Related Work} \label{sec:related}

We review two aspects of GS research that are most relevant to ours:  geometric accuracy given sparse inputs and uncertainty estimation. Due to lack of space, we refer readers to surveys for a broader perspective on GS 
\cite{bao_2025_3d,he2026survey,xiao2026neural_survey}.

\noindent \textbf{Sparse-View Gaussian Splatting.}
One option for overcoming the scarcity of input views is via generalizable, feedforward methods. This comes at the cost of long training times on large amounts of data.
Some of these methods, including PixelSplat \cite{Charatan_2024_pixelSplat}, MVSplat \cite{chen_2024_mvsplat} and MVSGaussian \cite{liu2024mvsgaussian} are trained similarly to unsupervised binocular or multi-view stereo and produce a splat per pixel. Leveraging 3D reconstruction transformers, recent methods \cite{jiang2025anysplat,ye2025nopose} jointly estimate the poses of the cameras. A drawback of many feedforward approaches, that they produce one splat per pixel, has also been addressed by allocating primitives adaptively \cite{singhal2026adaptivesplat,zhang2026sparsesplat}.

Test-time optimization is the alternative approach, which does not require training on massive datasets. This is attractive to us due to our interest in geometric accuracy. Related work includes SparseRecon \cite{han2025sparserecon}, which is implicit employing NeuS, SparseCraft \cite{younes2024sparsecraft} that combines a NeRF and the Signed Distance Function (SDF), and SurfaceSplat \cite{gao2025surfacesplat}, which is hybrid and combines 3DGS and SDF.
Although there has been significant interest in sparse-view GS methods, most of them focus on novel view synthesis ignoring geometry \cite{ kumar2024few, li2026dngaussian++, park2025dropgaussian, xu2025dropoutgs, zhu2024fsgs, han2024binocular, zhang2024cor}. 
Formulations based on dropout \cite{park2025dropgaussian, seo2026improving, xu2025dropoutgs} are relevant to UDH due to their stochastic nature, even though UDH does not remove and re-activate Gaussians.
FSGS \cite{zhu2024fsgs} and StereoGS \cite{yuan2026stereogs} bear some similarity to UDH because they use virtual cameras, but not for uncertainty estimation.
ConeGS \cite{baranowski2026conegs} introduces an approach that guides Gaussian densification based on pixel properties, while UDH guides pixel depth estimation based on properties of the Gaussians.

The following are sparse-view GS methods that focus on the geometric accuracy of the reconstruction, and as a result serve as our baselines.
MAtCha \cite{guedon2025matcha} models scene geometry as an atlas of charts that allows monocular depth maps to be aligned with each other without compromising fine details.
FatesGS \cite{huang2025fatesgs} uses monocular depth maps to enforce consistent depth ranking within images and multi-view feature consistency to estimate absolute depth. VGGS \cite{xiang2026vggs} uses multi-view consistent anchor pixels to align depth map priors from VGGT \cite{wang2025vggt} to the underlying surfaces and then propagates the depths of the anchors to unreliable areas. Sparse2DGS \cite{wu2025sparse2dgs} relies on MVS-derived geometric features and on directly optimizing points sampled from the 2D Gaussian disks.
GaussianPro \cite{cheng2024gaussianpro} introduces a progressive propagation strategy to guide the densification of the  Gaussians via patch matching. 
DP-GS \cite{han2026dpgs} is also based on depth propagation, but in the 2.5D depth map. Depth, guided by the normals, is propagated from high-confidence anchors to unreliable pixels and constrains the depth rendered by the Gaussians.

\input{figs_tex/overview}

\noindent 
\textbf{Uncertainty Estimation for Gaussian Splatting.} An early taxonomy of sources of uncertainty and uncertainty quantification methods for RF was published by Klasson et al.  \cite{klasson2024sources}.
More recent, representative works include WildGaussians \cite{kulhanek2024wildgaussians} with predicts the uncertainty of transient noise via the negative log-likelihood (NLL) loss. Radl et al. \cite{radl2026confidence} also learn per-Gaussian confidence using the NLL loss to guide surface reconstruction. ActiveGS \cite{jin2025activegs} measures per-Gaussian uncertainty from observing-camera density and angular diversity, while Gauss-MI \cite{xie2025GauSS-MI} uses primitive reliability to estimate information gain; both guide active view selection. Highlighting the role of observation coverage, PRIMU \cite{gottwald2026primu} reports that a training-view-coverage criterion outperforms uncertainty and approximate information-gain baselines in the same task.
Other approaches use Gaussian-parameter updates \cite{tao2024rt}, regress uncertainty from visibility and training-error features \cite{gottwald2026primu}, or derive it from an anisotropic volumetric visibility field \cite{xue2026uncertainty}.

Probabilistic approaches include variational formulations with an AUSE-based objective \cite{savant2025modeling}, multi-scale analysis \cite{li2024variational}, and differentiable manifold sampling \cite{lyu2024manifold}. FisherRF \cite{jiang2024fisherrf} estimates information using a diagonal Laplace approximation to the rendering-objective Hessian. Both FisherRF and manifold sampling use information or uncertainty estimates to guide image acquisition. PUP 3D-GS \cite{hanson2024pup} instead uses a block-wise Fisher approximation and evaluates uncertainty indirectly through pruning.

Several general uncertainty estimators also apply to 3DGS. Ewen et al. \cite{ewen2026magic} use moments of rendered color, depth, and semantic labels, whereas PH-Dropout \cite{sun2024ph} estimates uncertainty from rendering variance under dropout. WarpRF \cite{safadoust2026warprf} measures cross-view inconsistency by warping training-view renderings to a reference view using predicted depth. VCURF \cite{chen2026vcurf} samples virtual cameras locally around each reference viewpoint, providing controlled, comparable camera configurations without requiring nearby training views.

%% file: figs_tex/overview.tex
\begin{figure*}[t!]
  \centering
    \includegraphics[width=0.8\linewidth]{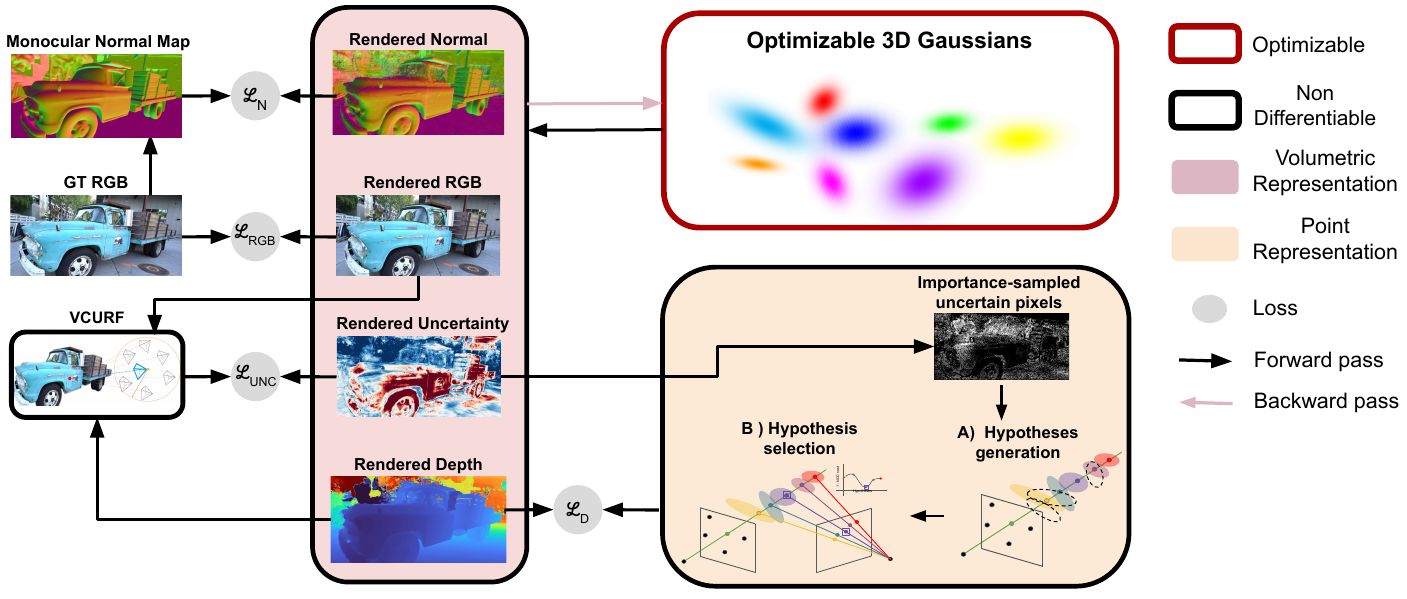}
    \caption{Overview of the proposed method. We initialize the 3D splats from MASt3R-SfM \cite{duisterhof2025mast3r} and randomly draw pixels from training views weighted by the rendered uncertainty maps. We then sample hypotheses points along the rays of the chosen pixels by randomly selecting a subset of the most confident splats from those that contributed to a drawn pixel, weighted by their per splat confidences. This is followed by multiview hypotheses testing and selection, which is used as targets to supervise the rendered depthmaps.}
  \label{fig:overview}
\end{figure*}

%% file: sec/method.tex
\section{Method}\label{sec:method}

We represent the scene using Gaussian splats that encode appearance and geometry, augmented by an attribute encoding uncertainty.
Following Kerbl et al. \cite{kerbl20233dgs}, each Gaussian is parameterized by
$\mathcal{G}_i =
\{\boldsymbol{\mu}_i,\boldsymbol{S}_i,
\boldsymbol{q}_i,\boldsymbol{c}_i,o_i, \beta_i\}$,
where $\boldsymbol{\mu}_i$ denotes the center, $\boldsymbol{S}_i$ the scaling matrix, 
$\boldsymbol{q}_i$ the quaternion representing the Gaussian's orientation,  $\boldsymbol{c}_i$ the appearance represented by spherical harmonics,  $o_i$ the opacity, and $\beta_i$ an uncertainty attribute introduced here.

We are interested in scenarios with a small number of input images where photometric losses alone struggle to eliminate floaters or imprecise geometry caused by multiple layers of Gaussians that fail to align with the true surface. 
Gradient descent on the standard losses is unable to move the Gaussians away from suboptimal configurations. We propose to leverage the Gaussians that contribute to the rendering of each pixel to provide a set of alternative depths for the pixel.
Each of these Gaussians comes with its own proposed depth and normal, which specify the slanted support windows \cite{bleyer2011patchmatch} that can be used to evaluate the hypotheses' photo-consistency against the neighboring source views.
The task of proposing and selecting new depths for uncertain pixels can be seen in Fig.~\ref{fig:overview} and is decomposed as follows:
\begin{enumerate}
    \item Estimate the uncertainty of rendered pixels and use it to randomly select \textit{target pixels} whose depths will be updated.
    \item Estimate the uncertainty of Gaussians and use it to randomly select \textit{active Gaussians} that will propose depth hypotheses.
    \item Generate depth and normal hypotheses for the target pixels from contributing active Gaussians.
    \item Select the best hypothesis for each target pixel and apply a target-depth loss.
\end{enumerate}
Our experiments have shown that the two random choices above are important for not always selecting similar sets of target pixels and active Gaussians. (Some regions of the input images are always going to have low uncertainty due to distinctive texture, high visibility etc. while some other regions will always be uncertain.)

Below, we begin by presenting our approach for uncertainty estimation for pixels and Gaussians (Section~\ref{sec:uncertainty}) and then describe our additions to the standard GS pipeline (Section~\ref{sec:hypothesis}). 

\subsection{Uncertainty Estimation}\label{sec:uncertainty}

We use an existing approach, VCURF, for pixel-wise uncertainty estimation as supervision for the Gaussian uncertainty attribute. Then, Gaussians render uncertainty to the pixels, informed by VCURF from all views. We begin by summarizing VCURF, which stands for Virtual Camera-based Uncertainty of Radiance Fields \cite{chen2026vcurf}. We then present our learned uncertainty estimator.

\noindent 
\textbf{Pixel Uncertainty.} VCURF estimates the uncertainty of pixels rendered by an implicit or explicit RF using virtual cameras. VCURF  requires only renderings by the RF and camera calibration parameters, but no access to the representation itself or the ground truth images. 

\begin{figure}[t]
    \centering
       \includegraphics[width=\linewidth]{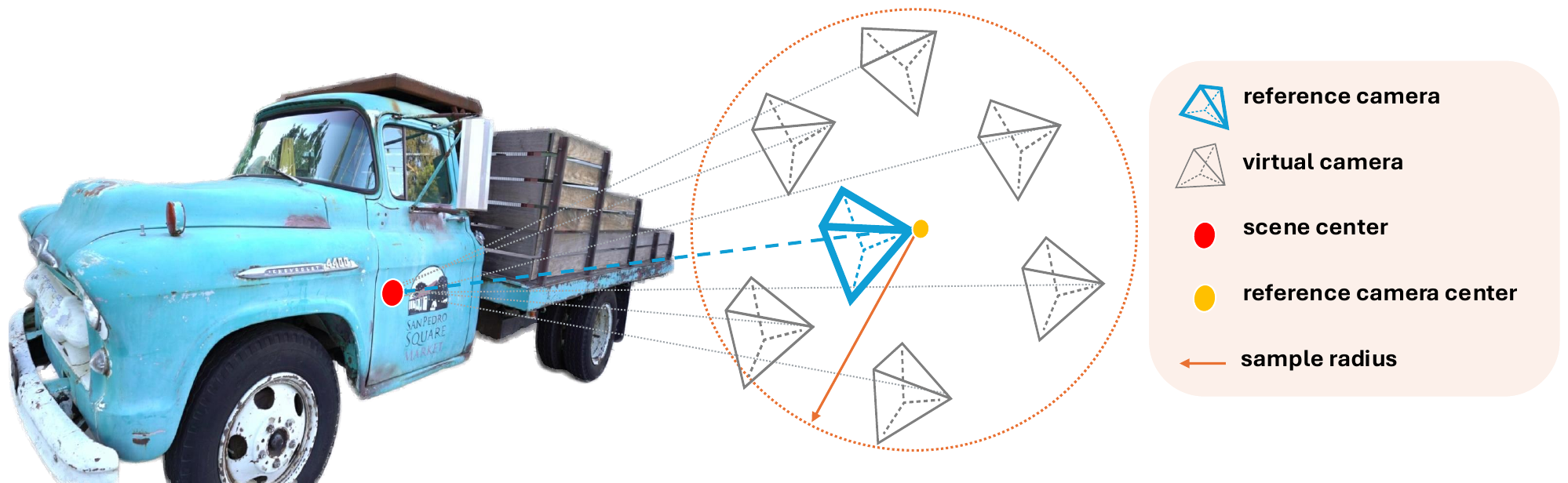}
   \caption{Overview of VCURF, with virtual cameras sampled around the reference camera. }
    \label{fig:vcurf_overview}
    \vspace{-15pt}
\end{figure}

VCURF begins by sampling a set of $V$ virtual cameras within a sphere centered at the \textit{reference camera} as shown in Fig.~\ref{fig:vcurf_overview}, for which uncertainty will be estimated. Their placement should ensure that 3D points reconstructed from the depth maps are visible in multiple views and that triangulation angles are not too small. These objectives are balanced by sampling camera centers in a large enough sphere and by orienting them towards an approximate center of the scene. Six randomly sampled cameras perform well \cite{chen2026vcurf}.

The approximate center of the scene $O$ is obtained by backprojecting the depth map of the reference camera rendered by the RF. Virtual cameras are oriented so that their principal axes also go through this point.
The median of the reference depth map $d_{med}$ is used to scale the parameters of virtual camera placement so that sensitivity to the unit of length and the extent of the scene is low. The radius of the sphere where camera centers are sampled, $r_s$, is defined as a fraction $p_1$ of the median depth $d_{med}$ in $D^r$. The distances between camera centers must be greater or equal to $p_{2}r_s$, where $p_2$ is a constant less than 1, to prevent the generation of redundant cameras. The intrinsics of the reference camera are copied to the virtual ones.

Then an image $C^v$ and a depth map $D^v$ are rendered to each virtual camera $v$ using the RF model $\mathbf{\phi}$ to measure consistency with the reference view, for which $C^r$ and $D^r$ have been obtained. 
For a pixel $\mathbf{p}$ in the reference view with rendered color $c^{r}(\mathbf{p})$ and depth $d^{r}(\mathbf{p})$, VCURF performs the following steps: (i) it backprojects each pixel to 3D, (ii) projects the resulting 3D point to each virtual camera, (iii) obtains the depth $d^{(r,v)}(\mathbf{p})$ and color $c^{(r,v)}(\mathbf{p})$ for projections that fall in bounds, (iv) backprojects from the depth maps of the virtual cameras to 3D, and (v) measures the depth of these backprojected points with respect to the reference camera, denoted by $d^{(v,r)}(\mathbf{p})$.

VCURF proceeds by taking the sum of $L_2$ differences between warped color and the color at the pixel of the reference view to obtain $u^{color,r}$, and applying the same operation to the depths ($d^{(v,r)}$) to obtain $u^{depth,r}$. (These differences are more effective than computing the variances.) The uncertainty $u^r$ of a reference pixel $\mathbf{p}$ is computed as:
\begin{equation}
u^r(\mathbf{p}) = \sigma(u^{color,r}(\mathbf{p})) + \sigma(u^{depth,r}(\mathbf{p}))\\
\label{eq:colordepth}
\end{equation}
where $\sigma(.)$ is the softmax function, used to normalize color and depth separately across all reference pixels. Following the VCURF paper, we require at least two valid observations from virtual views to compute the uncertainty of a pixel. Otherwise, uncertainty is set to its maximum value.

\noindent 
\textbf{Gaussian Splat Uncertainty.} VCURF provides uncertainty estimates for the pixels of a single view. We use those as a supervisory signal to optimize \textit{uncertainty for each Gaussian}. These 3D uncertainty estimates bring about two advantages: (i) due to considering multiple views, they are better at detecting inconsistencies than VCURF, and (ii) they can be rendered to arbitrary viewpoints along with appearance, depth and surface normals.

Each Gaussian carries an uncertainty scalar $\beta_i$, initialized to 1. In practice, $\beta_i$ is kept positive through an exponential activation, similar to the scale parameters in 3DGS.
Splats created by densification inherit $\beta_i$ from their parent.

\noindent 
\textit{Rendering pixel uncertainty.} 
We define the pixel confidence as the reciprocal of the pixel uncertainty, $\gamma(\mathbf{p}) = \hat{u}(\mathbf{p})^{-1}$, and render it by alpha-blending the reciprocal splat uncertainties $\beta_i^{-1}$, weighted by transmittance,

\begin{align}
\gamma(\mathbf{p})&=
\frac{\sum_{i \in \mathcal{N}(\mathbf{p})} \alpha_i(\mathbf{p})\, T_i(\mathbf{p})\, \beta_i^{-1}}
     {\sum_{i \in \mathcal{N}(\mathbf{p})} \alpha_i(\mathbf{p})\, T_i(\mathbf{p})}, \\
T_i(\mathbf{p}) &= \prod_{j<i}\left(1-\alpha_j(\mathbf{p})\right), \nonumber
\label{eq:render_unc} 
\end{align}
where $\mathcal{N}(\mathbf{p})$ is the set of splats contributing to $\mathbf{p}$,
That is, the pixel confidence $\gamma(\mathbf{p})$ is the blending-weighted average of the splat confidences $\beta_i^{-1}$, and the pixel uncertainty $\hat{u}(\mathbf{p})$ is the corresponding weighted harmonic mean of the splat uncertainties $\beta_i$. 
Each pixel pulls the rendered uncertainty $\hat{u}(\mathbf{p})$ towards the VCURF value $u^r(\mathbf{p})$ of that view. However, every $\beta_i$ contributes to all pixels the splat covers in all training views, so it does not fit any single VCURF map. Instead, the splat uncertainties aggregate the inconsistencies detected across views, and the rendered $\hat{u}$ reflects multi-view evidence.
In this pass, we stop the gradient to $\boldsymbol{\mu}_i$, $\boldsymbol{S}_i$, $\boldsymbol{q}_i$, $o_i$, so the uncertainty supervision updates only $\beta_i$ and does not alter the reconstructed geometry or appearance.

\noindent 
\textit{Uncertainty loss.} For a training view $r$ with VCURF map $U^r$, we minimize the negative log-likelihood loss \cite{kendall2017uncertainties,radl2026confidence}

\begin{equation}
\mathcal{L}_u = \frac{1}{|M^r|} \sum_{\mathbf{p} \in M^r} \left[ \gamma(\mathbf{p})\, u^r(\mathbf{p}) - \log \gamma(\mathbf{p}) \right],
\label{eq:unc_loss}
\end{equation}
with $\gamma(\mathbf{p})$ clamped to $[\gamma_{\min}, \gamma_{\max}]$ for numerical stability. Our empirical results show that the uncertainty learned using the NLL loss behaves better in the downstream task then the L1 loss. We leave the theoretical analysis of this to future work.

\noindent 
\textit{Masks.} We supervise only  pixels where the VCURF estimate is reliable and the splats are well defined: $M^r = \{ \mathbf{p} : D^r(\mathbf{p}) > 0, k^r(\mathbf{p}) \ge 2, \sum_{i \in \mathcal{N}(\mathbf{p})} \alpha_i(\mathbf{p}) T_i(\mathbf{p}) > \tau_A \}$, where $k^r(\mathbf{p})$ is the number of virtual cameras with a valid observation of $\mathbf{p}$. 
Consequently, some splats never receive supervision. We call splat $i$ \textit{observed} if $\sum_{\mathbf{p} \in M^r} \alpha_i(\mathbf{p}) T_i(\mathbf{p}) > \tau_w$ in any training view, and we set $\beta_i = \beta_{\max}$ for splats that are never observed. 

\subsection{Hypothesis Generation and Selection}\label{sec:hypothesis}

The uncertainty estimates from Section~\ref{sec:uncertainty} indicate where  rendering errors are likely to occur, but not how to correct them. With sparse views, photometric loss often cannot provide sufficient guidance, since splats at a wrong depth may still render the limited number of training views accurately. As a result, they receive small gradients and the optimization stalls at local minima. UDH is designed to escape such minima by periodically perturbing the reconstruction. In each \textit{round}, we sample target pixels according to their rendered uncertainty, let randomly activated splats propose depth hypotheses for them, and keep for every target pixel the hypothesis that is most photo-consistent across the training views. Between rounds, we perform optimization iterations with an additional loss term that pulls the rendered depth of each target pixel towards its selected hypothesis. 

\noindent 
\textit{Target depth update rounds.} We define a round as an update process involving four steps, namely sampling target pixels, sampling active splats, hypotheses generation and hypothesis selection. After a warmup of $t_0$ iterations, a round is executed for all training views every $t_n$ optimization steps. A round uses the current state of the model to produce the target depths for all training views, which are kept fixed until the next round replaces them. These target depths are used to supervise the rendered depth maps during the $t_n$ optimization steps.

\noindent 
\textit{Sampling target pixels.} Let $\hat{u}_{10}$ and $\hat{u}_{90}$ denote the $10^{th}$ and $90^{th}$ percentiles of $\hat{u}$ over the pixels of the current training view. Each of these pixels $\mathbf{p}$ becomes a target pixel independently of all others with probability:

\begin{equation}
    \pi(\mathbf{p}) = \text{min}(\text{max}(\frac{\hat{u}(\mathbf{p}) - \hat{u}_{10}}{\hat{u}_{90} - \hat{u}_{10}}+a, 0), 1)
    \label{eq:tgt_px_prob}
\end{equation}
where $a \in [0, 1]$ is a constant offset. Normalization makes $\pi$ independent of the scale of $\hat{u}$, which varies between scenes and views, and excluding extreme values makes normalization robust to outliers. The offset controls how many of the pixels are updated: with $a=0$, pixels are sampled according to truncated and normalized uncertainty, while $a > 0$ raises the probability of all pixels.
Note that target pixels are sampled and not simply obtained by thresholding $\hat{u}$. A pixel whose depth is wrong although its uncertainty is low would never be updated under a threshold based system.

\input{figs_tex/dtu_compare}

\noindent 
\textit{Sampling active splats.} Depth hypotheses for a target pixel are proposed by splats that already contribute to its rendering. The subset of these splats that propose hypotheses is again chosen randomly, but weighted by the one minus their uncertainties. Let $\beta_{10}$ and $\beta_{90}$ be the $10^{th}$ and $90^{th}$ percentiles of splat uncertainty $\beta_i$ over all splats of the model. A splat $i$ becomes \textit{active} for a target pixel with probability:

\begin{equation}
    \rho_i = 1 - \text{min}(\text{max}(\frac{\beta_i - \beta_{10}}{\beta_{90} - \beta_{10}}, 0), 1)
    \label{eq:active_splat_prob}
\end{equation}
so that uncertain splats propose less often, and splats that were never observed ($\beta_i = \beta_{max}$) never. Each candidate splat is activated independently according to Eq.~ \ref{eq:active_splat_prob} and if more than $N_h$ candidate splats are active, we keep the $N_h$ candidates with the largest $\rho$ values. Since the draws are independent across pixels and rounds, a target pixel has a different set of hypotheses every time it is selected.

\noindent 
\textit{Hypotheses generation.} As in PGSR \cite{Chen_2024_PGSR}, we regard each splat as a local plane that passes through its center $\mu_i$ and whose normal is $\mathbf{n}_i$, the direction of its shortest axis. An active splat $i$ proposes the depth at which the viewing ray of $\mathbf{p}$ intersects this plane:

\begin{equation}
    z_i(\mathbf{p}) = \frac{\mathbf{n}_i^\top \mathbf{\mu}_i}{\mathbf{n}_i^\top \mathbf{K}_r^{-1}\mathbf{\tilde{\mathbf{p}}}}
    \label{eq:ray_plane_intersect}
\end{equation}
where $\mathbf{\tilde{\mathbf{p}}}$ denotes the homogeneous coordinates of $\mathbf{p}$. The proposal is valid if the intersection lies in front of the camera and within the $95\%$ confidence interval of the splat, as in the standard rendering pipeline. A hypothesis $h_i = (z_i(\mathbf{p}), \mathbf{n}_i)$ thus consists of a depth and a normal. We add $h_0 = (D(\mathbf{p}), N(\mathbf{p}))$, which are the rendered depth and normal of the target pixel to this hypotheses set $\mathcal{H}(\mathbf{p})$.

Drawing the hypotheses from the splats along the ray, instead of from the depths of neighboring pixels as in \cite{xiang2026vggs, han2026dpgs} 
differentiates UDH from depth map refinement, where the depths of reliable pixels are used as anchors to guide the refinement of unreliable ones. In UDH, we can update the depth of very large numbers of pixels simultaneously since hypotheses are generated by the splats that connect all images and depth maps. See Box A in Fig.~\ref{fig:overview} for an illustration.

\noindent 
\textit{Hypothesis selection.} 
We score every hypothesis by its photo-consistency with neighboring input views. A hypothesis $h_i(\mathbf{p}) = (z_i(\mathbf{p}),\mathbf{n}_i)$ for pixel $\mathbf{p}$ defines a plane with normal $\mathbf{n}_i$ through the 3D point $\mathbf{x}_i = z_i(\mathbf{p}) \mathbf{K}_r^{-1}\tilde{\mathbf{p}}$. This plane induces the following homography between reference view $r$ and a source input view $s$:

\begin{equation}
    \mathbf{H}_s^i = \mathbf{K}_s(\mathbf{R}_{rs} + \frac{\mathbf{t}_{rs}\mathbf{n}_i^\top}{\mathbf{n}_i^\top\mathbf{x}_i})\mathbf{K}_r^{-1}
    \label{eq:homography}
\end{equation}
where $[\mathbf{R}_{rs}|\mathbf{t}_{rs}]$ maps the coordinate frame of camera $r$ to that of camera $s$. We warp the $\text{k}\times\text{k}$ patch $\mathcal{P}(\mathbf{p})$ centered at $\mathbf{p}$ to view $s$ and compare it to the original patch by the normalized cross-correlation (NCC) of their grayscale intensities

\begin{equation}
    c_s(h) = 1 - \text{NCC}(I_r[\mathcal{P}(\mathbf{p})], I_s[\mathbf{H}^i_s\mathcal{P}(\mathbf{p})])
    \label{eq:ncc_hyp_cost}
\end{equation}
where $I_r[\cdot], I_s[\cdot]$ denote the image patches in view $r$ and view $s$, respectively. The cost of a hypothesis is the average over all the source views $\mathcal{S}(\mathbf{p})$ that observe it
\begin{equation}
    c(h) = \frac{1}{|\mathcal{S}(\mathbf{p})|}\sum_{s \in \mathcal{S}(\mathbf{p})}c_s(h_i)
    \label{eq:ncc_total_cost}
\end{equation}

The source views are chosen per pixel, and $\mathcal{S}(\mathbf{p})$ contains up to four training views in which the 3D point currently rendered at $\mathbf{p}$ is visible. Finally, the selected hypothesis, $ h^*(\mathbf{p})$ is the minimizer of Eq.~\ref{eq:ncc_total_cost}. 

Note that selection involves no threshold on the cost. A proposal only has to be more photo-consistent than the current depth of the same pixel, evaluated on the same patch and in the same views. See Box B in Fig.~\ref{fig:overview} for an illustration.

\noindent 
\textit{Target depth loss.} We use the depths of the selected hypotheses  at the sampled target pixels as targets in the following depth loss

\begin{equation}
    \mathcal{L}_{d} = \frac{1}{|\mathcal{M}^d|} \sum_{\mathbf{p} \in \mathcal{M}^d} \bigl|\, D(\mathbf{p}) - \hat{D}(\mathbf{p}) \,\bigr|
\label{eq:depth_loss}
\end{equation}
where $\mathcal{M}^d$ is the mask that selects only the target pixels that are visible in at least one source view using the current depth for visibility testing, $D(\mathbf{p})$ is the set of rendered depths for these pixels and $\hat{D}(\mathbf{p})$ contains the target depths.

\subsection{Optimization}\label{sec:losses}

In addition to the losses in Eq.~\ref{eq:unc_loss} and Eq.~\ref{eq:depth_loss}, we also use a loss  $\mathcal{L}_{\text{n}}$ with respect to a monocular normal prior from Metric3Dv2 \cite{hu2024metric3d} shown in Eq.~\ref{eq:mono_normal_loss}. We also use RGB loss $\mathcal{L}_{rgb}$, the photometric consistency loss $\mathcal{L}_{mv}$ and the scale loss $\mathcal{L}_s$ from PGSR \cite{Chen_2024_PGSR}.

\begin{equation}
    \mathcal{L}_{\text{n}} =   \frac{1}{|\mathcal{W}|} \sum_{\mathbf{p} \in \mathcal{W}} 1 - |\mathbf{N}(\mathbf{p})^{\top}\, \hat{\mathbf{N}}(\mathbf{p})|
      \label{eq:mono_normal_loss}
\end{equation}
Where $\mathbf{N}$ and $\hat{\mathbf{N}}$ are the rendered normal and monocular normal prior maps respectively for a given reference view, and $\mathcal{W}$ is the set of all pixels in the reference view. The total loss is given in Eq.~\ref{eq:total_loss}

\begin{equation}
    \mathcal{L} = \lambda_1 \mathcal{L}_{rgb} + \lambda_2\mathcal{L}_s + \lambda_3\mathcal{L}_{mv} + \lambda_4\mathcal{L}_n + \lambda_5\mathcal{L}_u + \lambda_6\mathcal{L}_d 
    \label{eq:total_loss}
\end{equation}

%% file: figs_tex/dtu_compare.tex
\newcommand\cellwt{0.135\linewidth} 
\newcommand\hgapt{1.0pt}             
\newcommand\vgapt{0.5pt}             
\newcommand\rotvert{0.85cm}
\begin{figure*}[t!]
\centering
\setlength{\tabcolsep}{\hgapt}

\begin{tabular}{lccccccc}
{} & GT Image & PGSR & FatesGS & VGGS & MAtCha & DP-GS & UDH \\
\rotatebox{90}{\hspace{0.38cm} Scan24} &
\includegraphics[width=\cellwt]{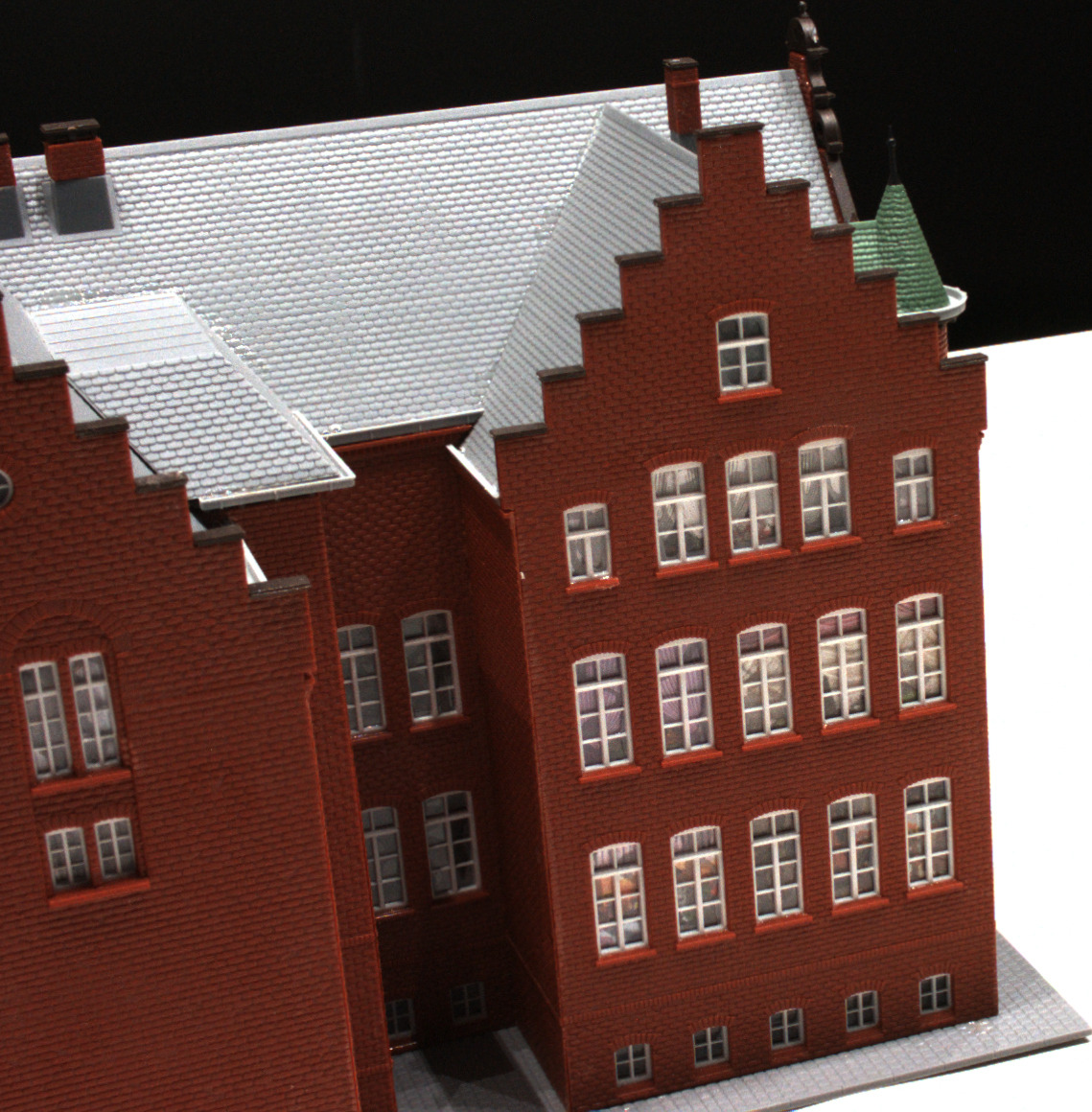} &
\includegraphics[width=\cellwt]{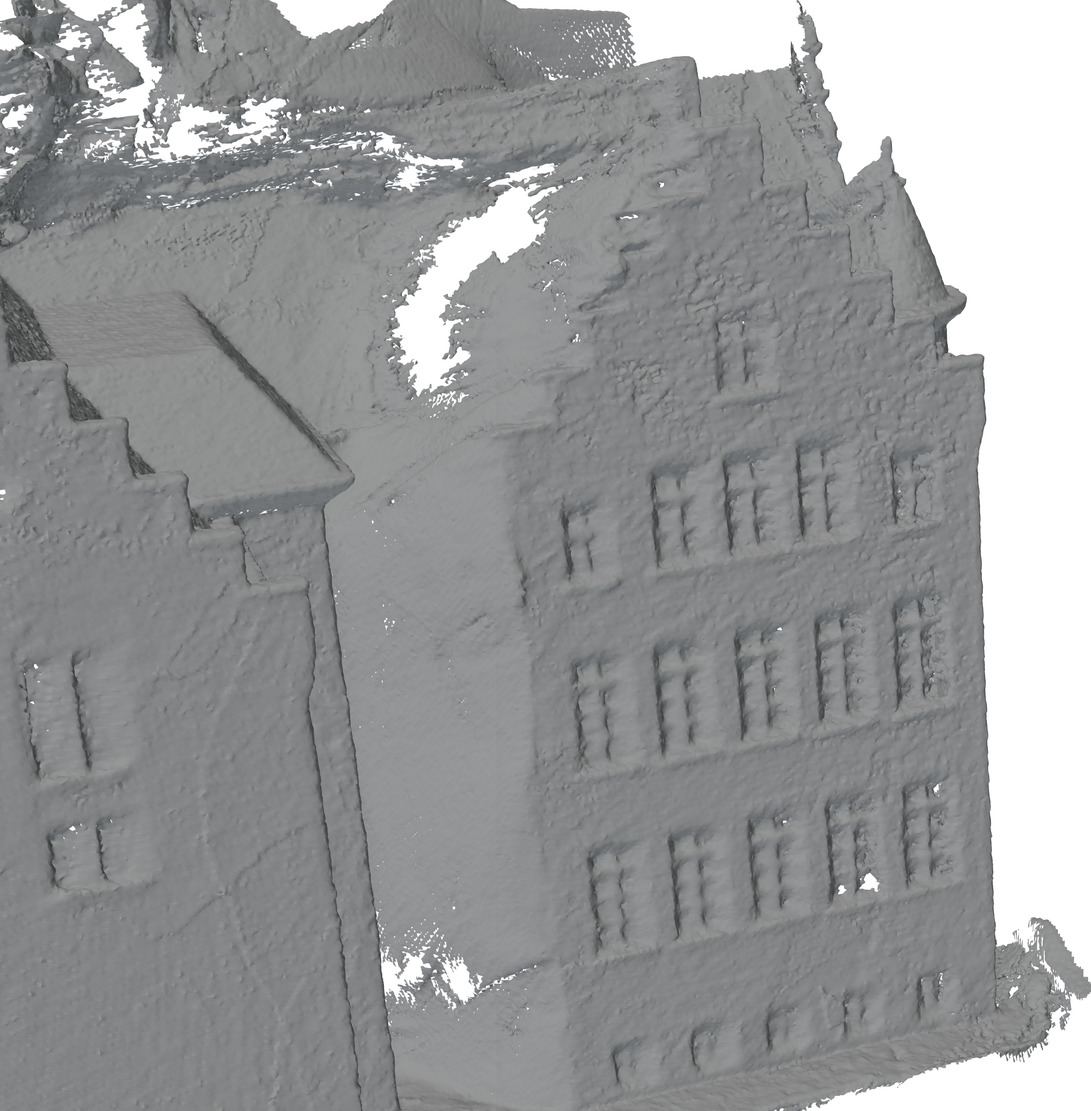} &
\includegraphics[width=\cellwt]{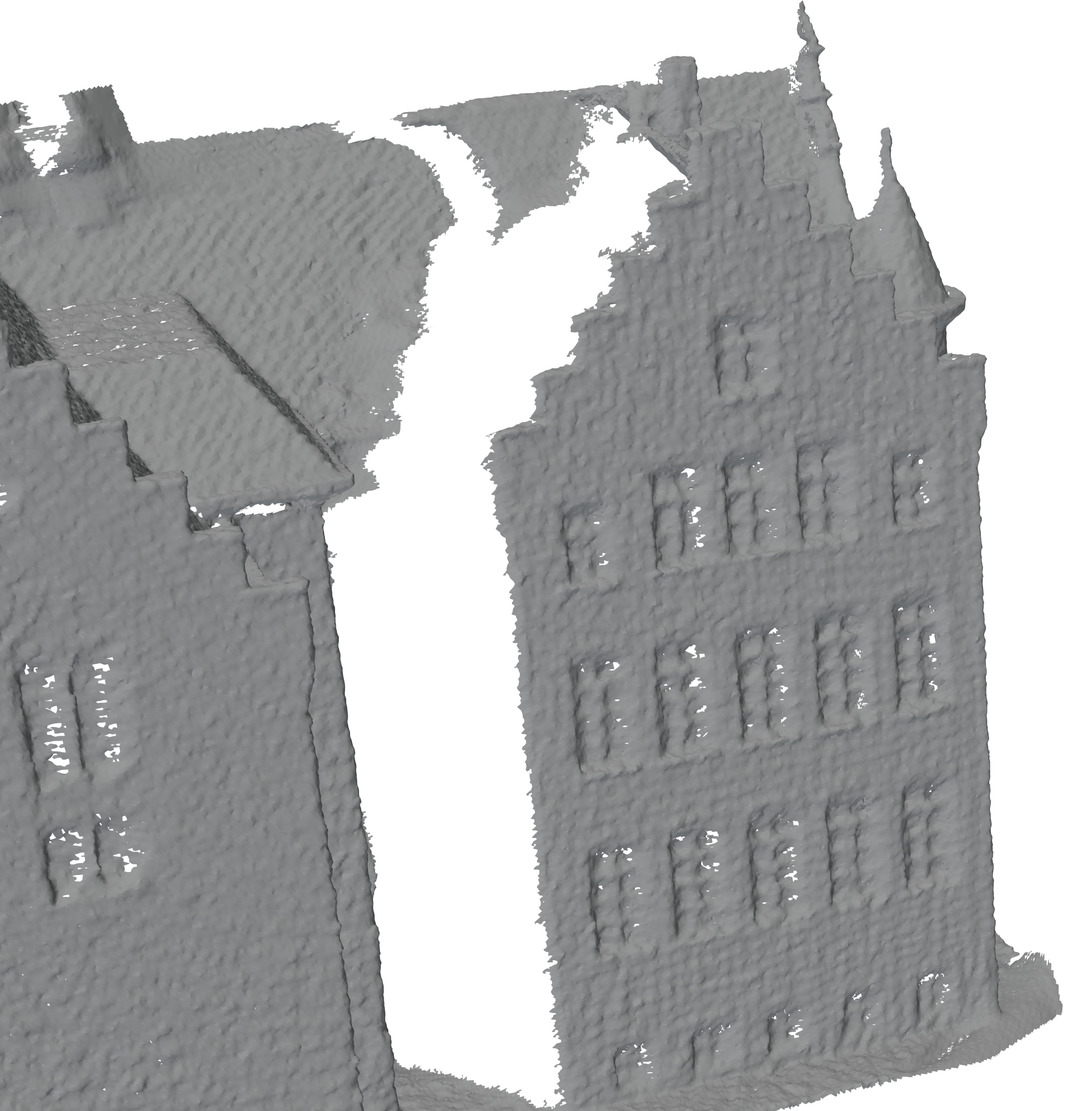} &
\includegraphics[width=\cellwt]{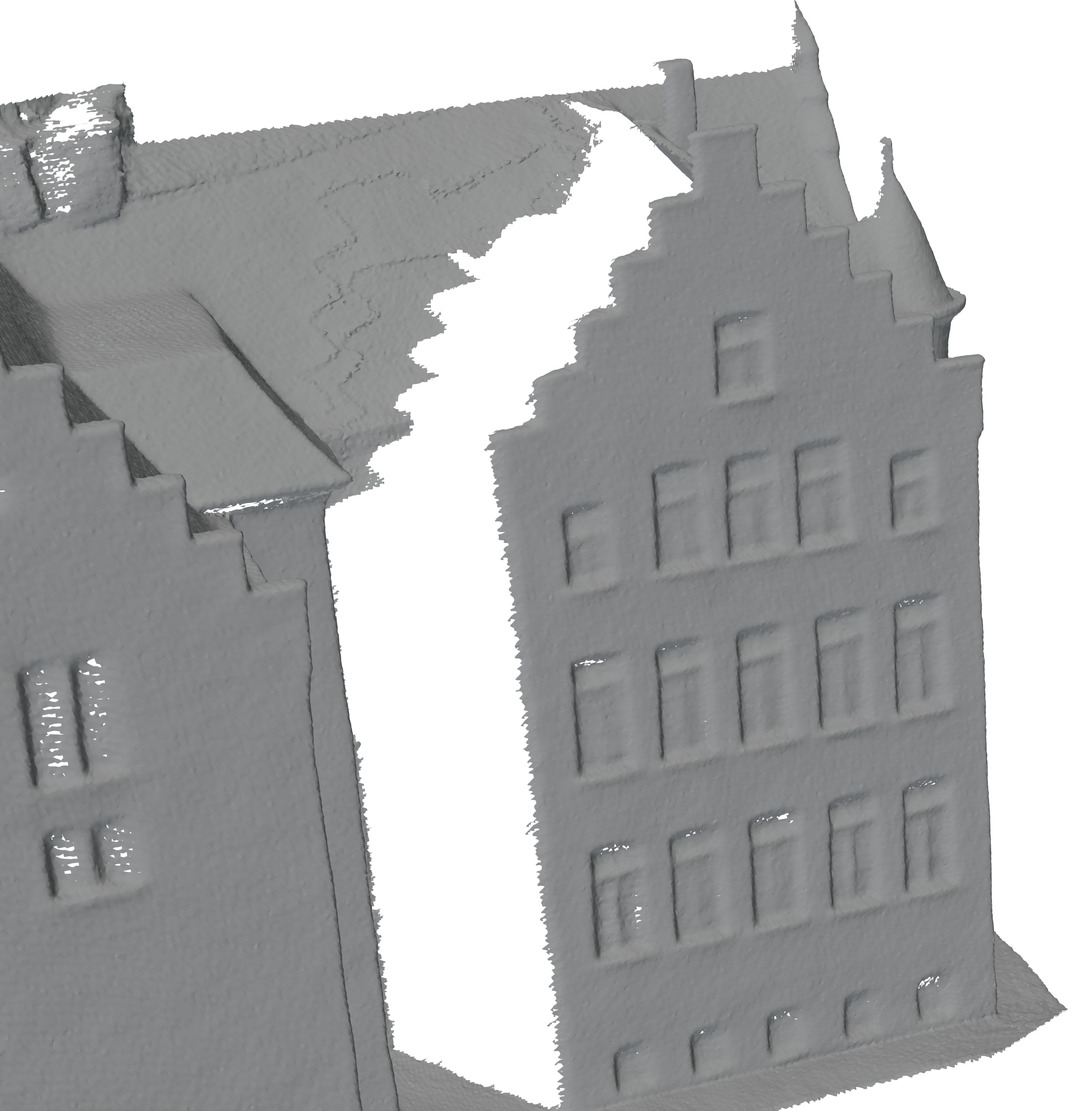} &
\includegraphics[width=\cellwt]{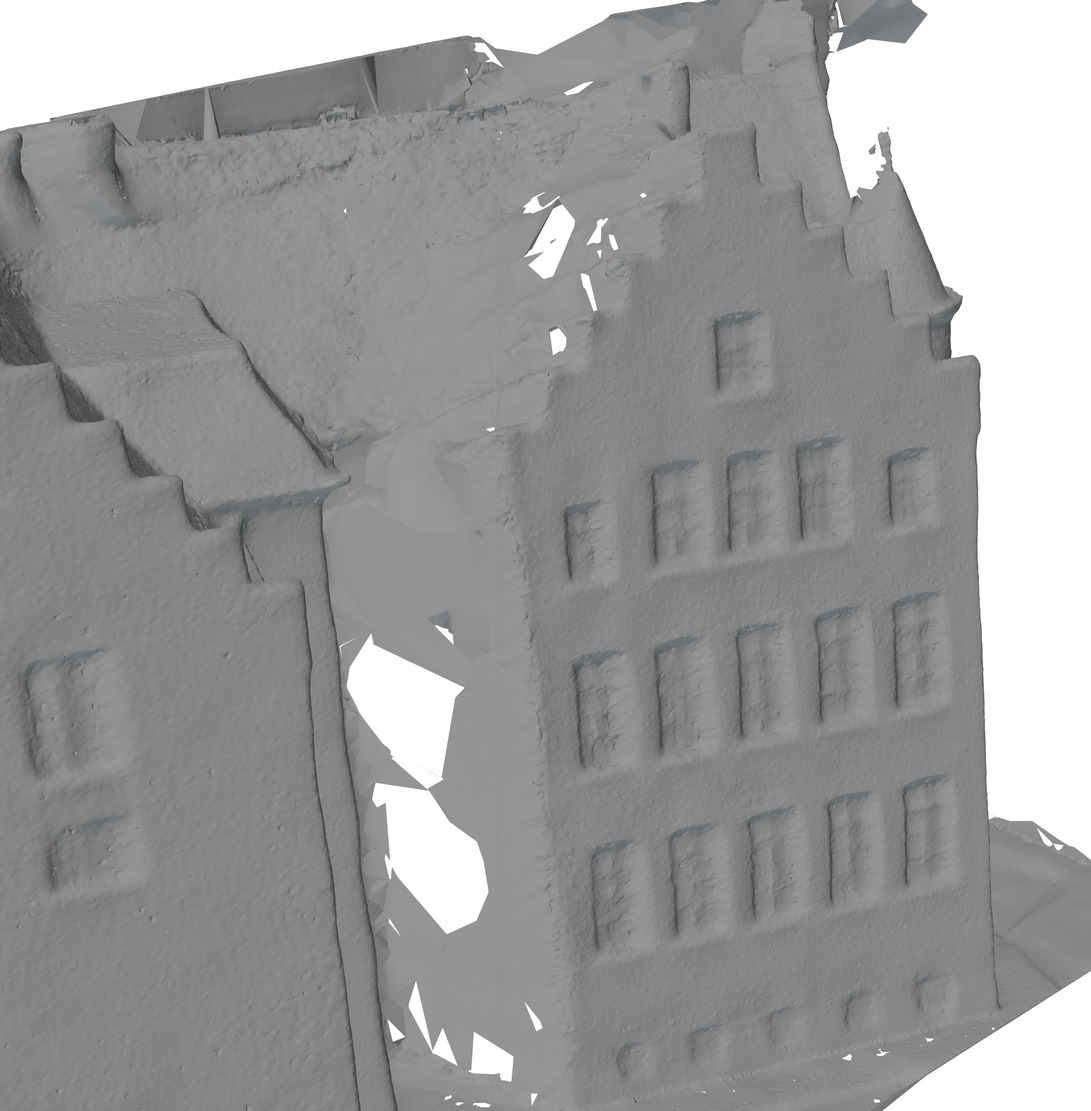} &
\includegraphics[width=\cellwt]{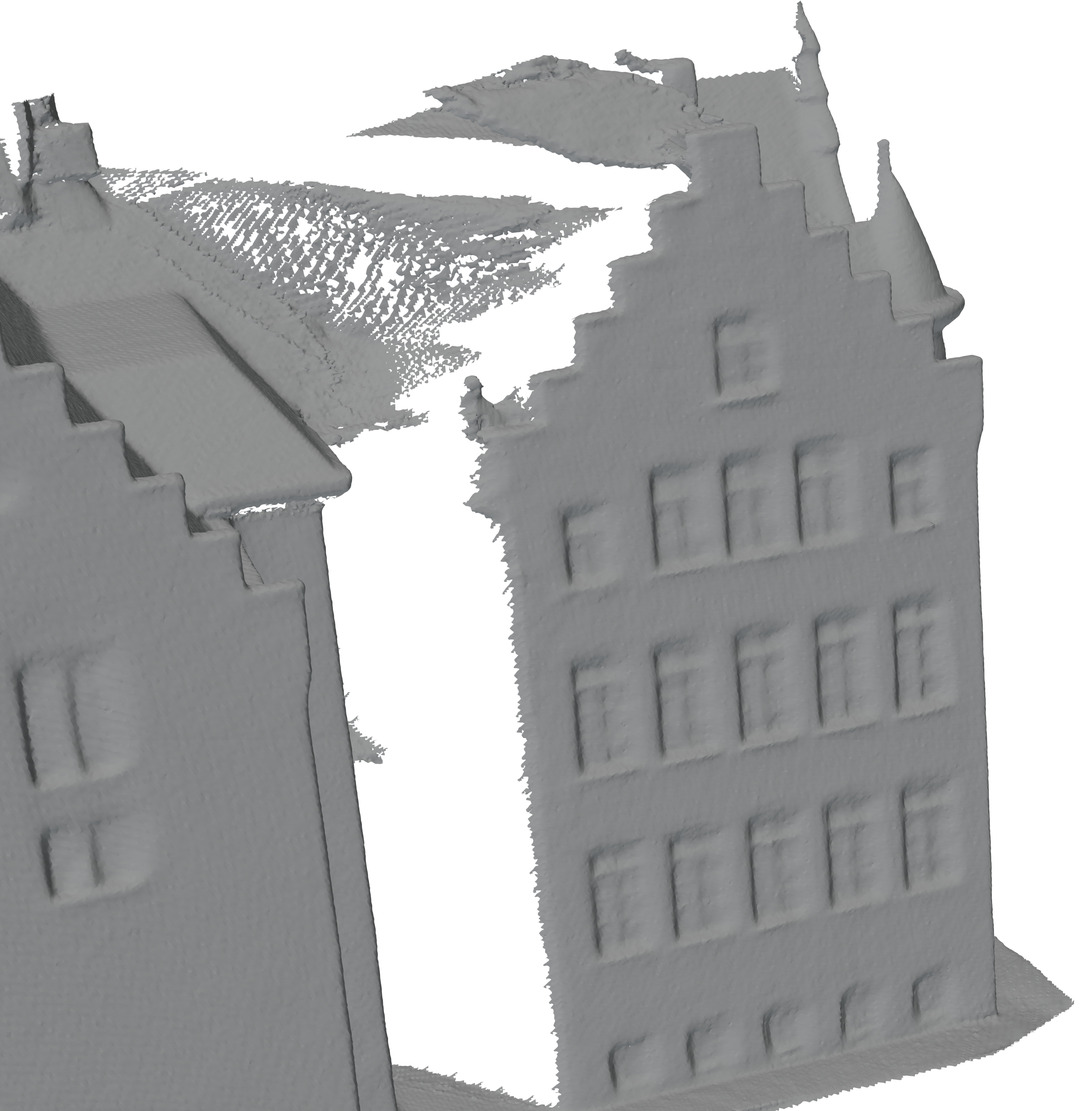} &
\includegraphics[width=\cellwt]{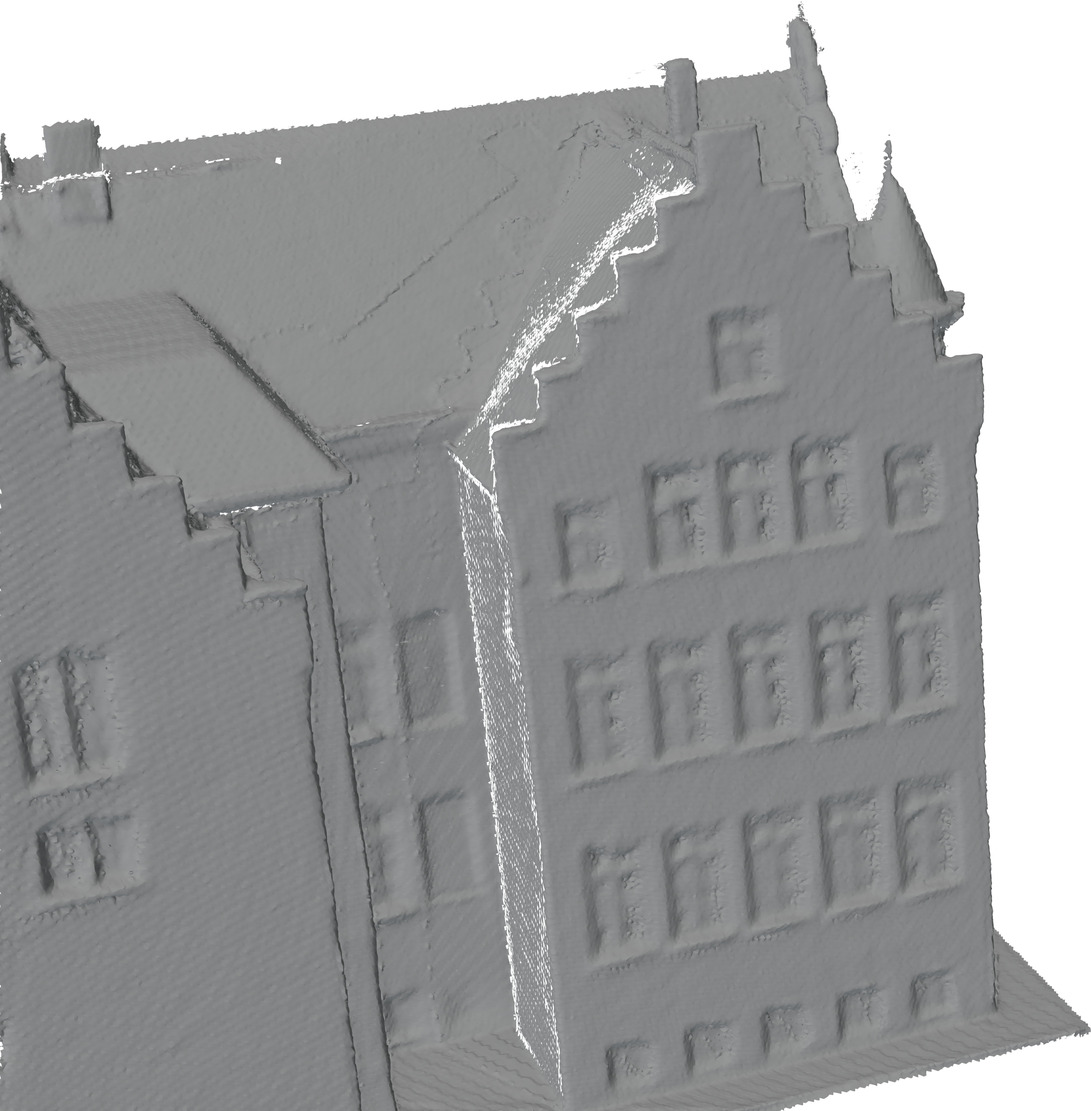} \\

\rotatebox{90}{\hspace{0.38cm} Scan40} &
\includegraphics[width=\cellwt]{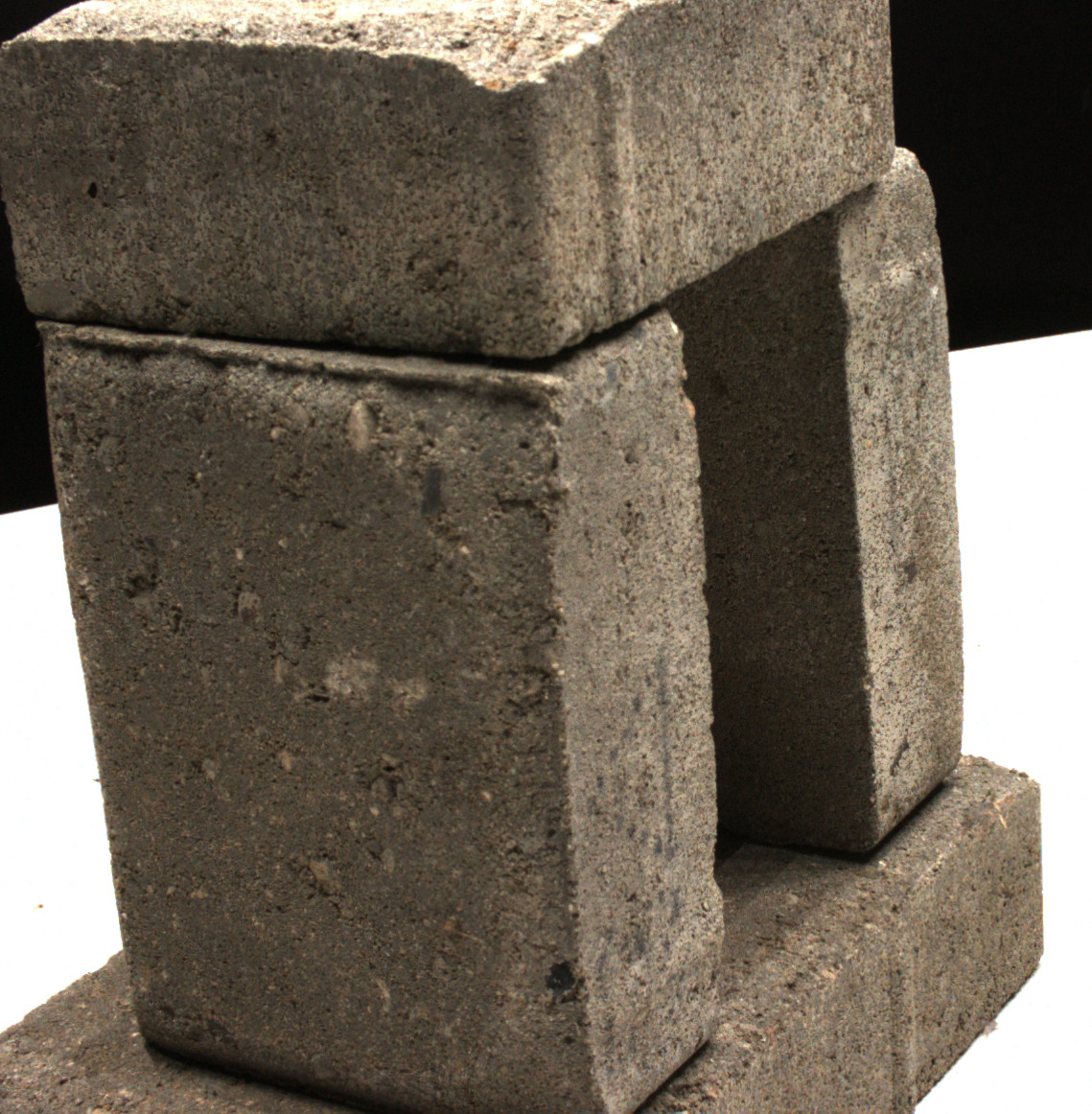} &
\includegraphics[width=\cellwt]{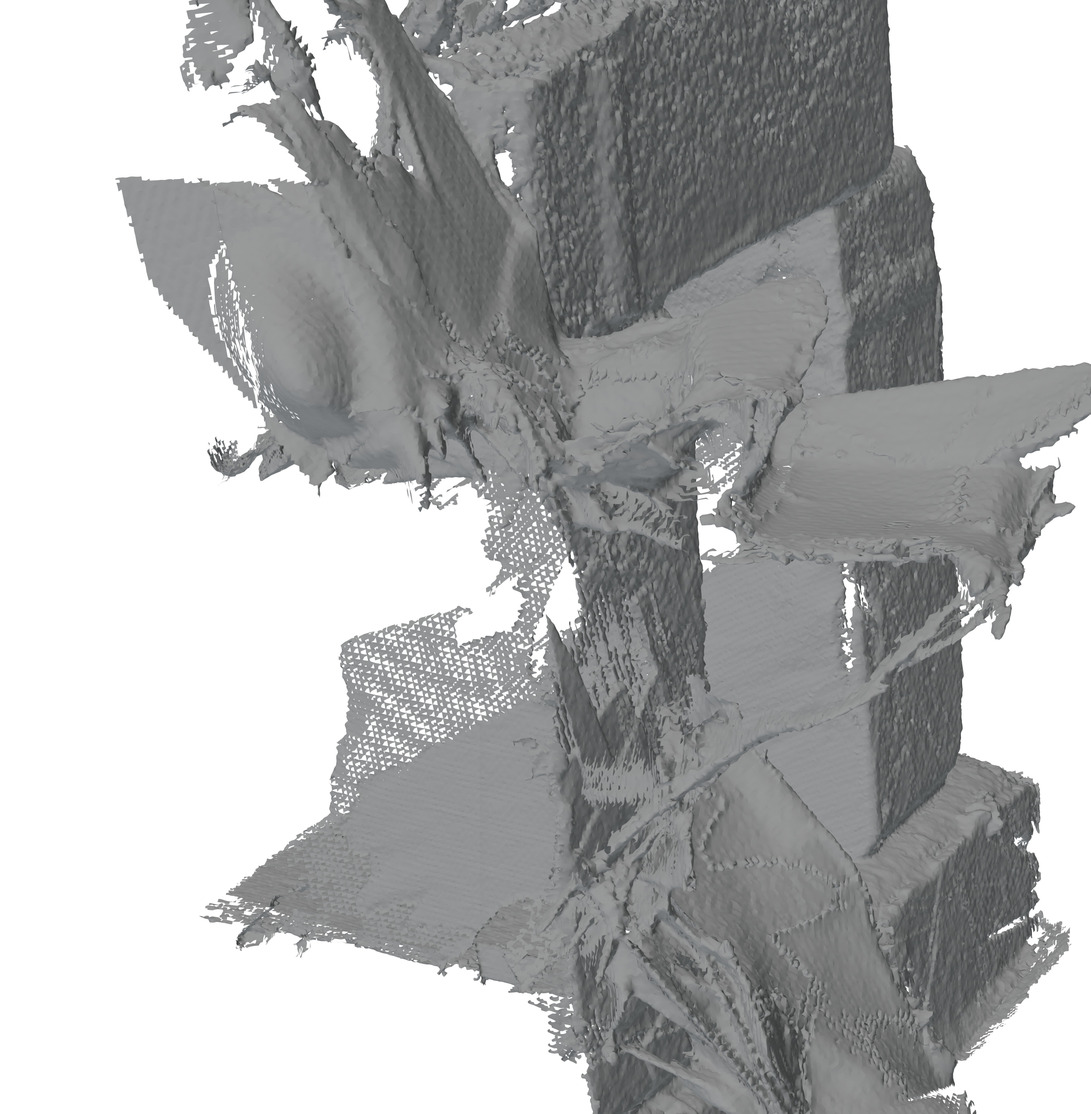} &
\includegraphics[width=\cellwt]{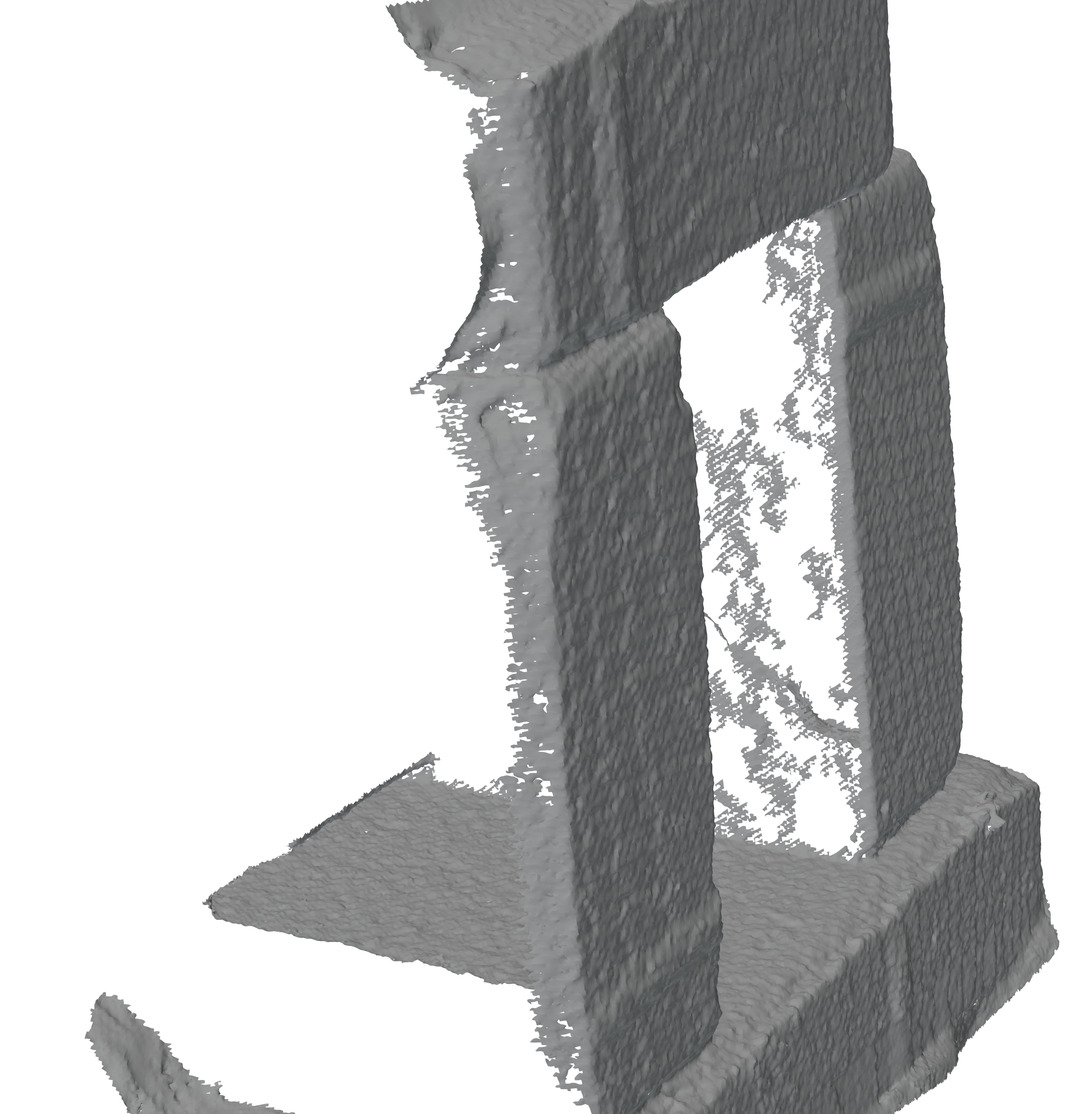} &
\includegraphics[width=\cellwt]{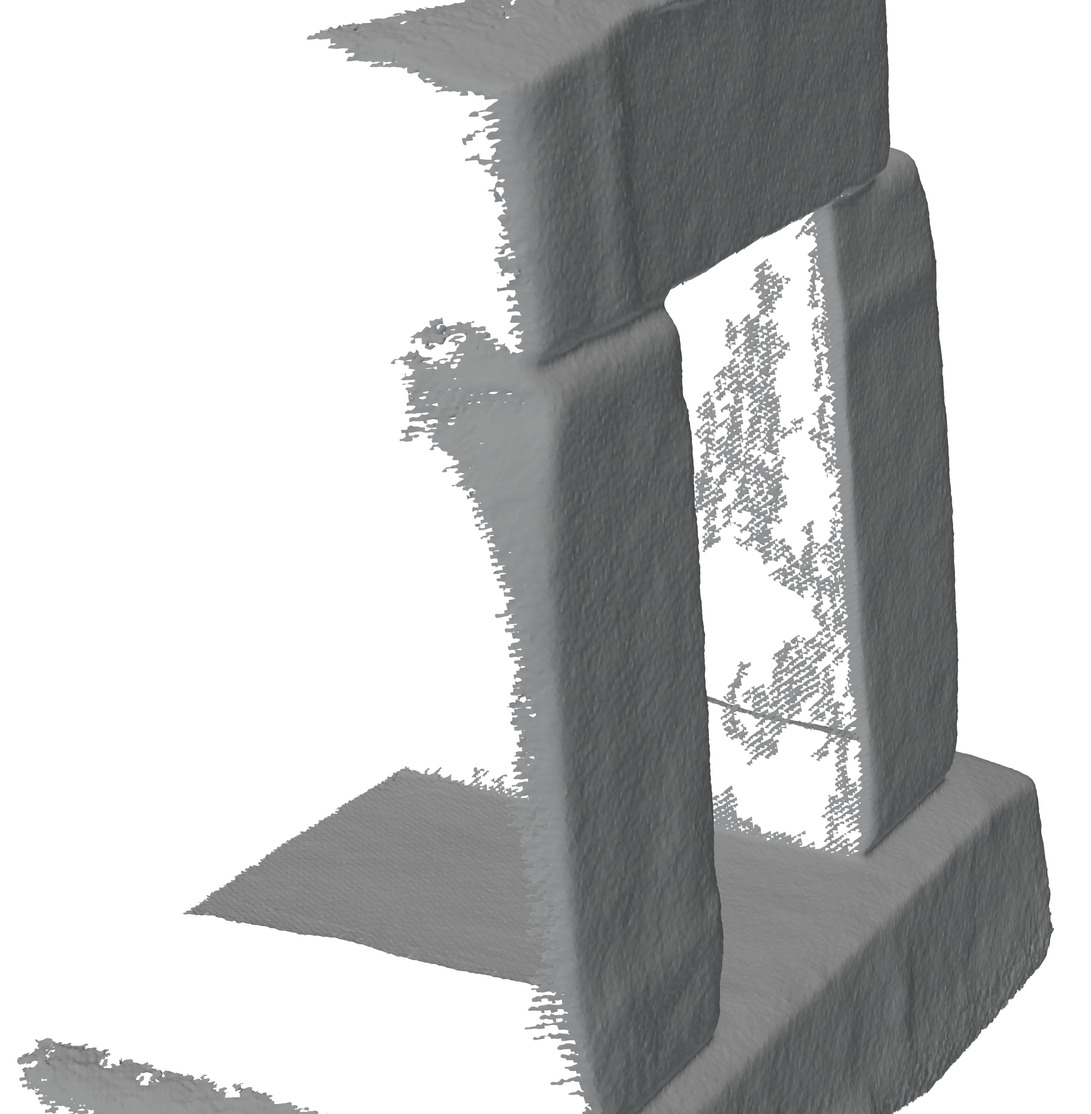} &
\includegraphics[width=\cellwt]{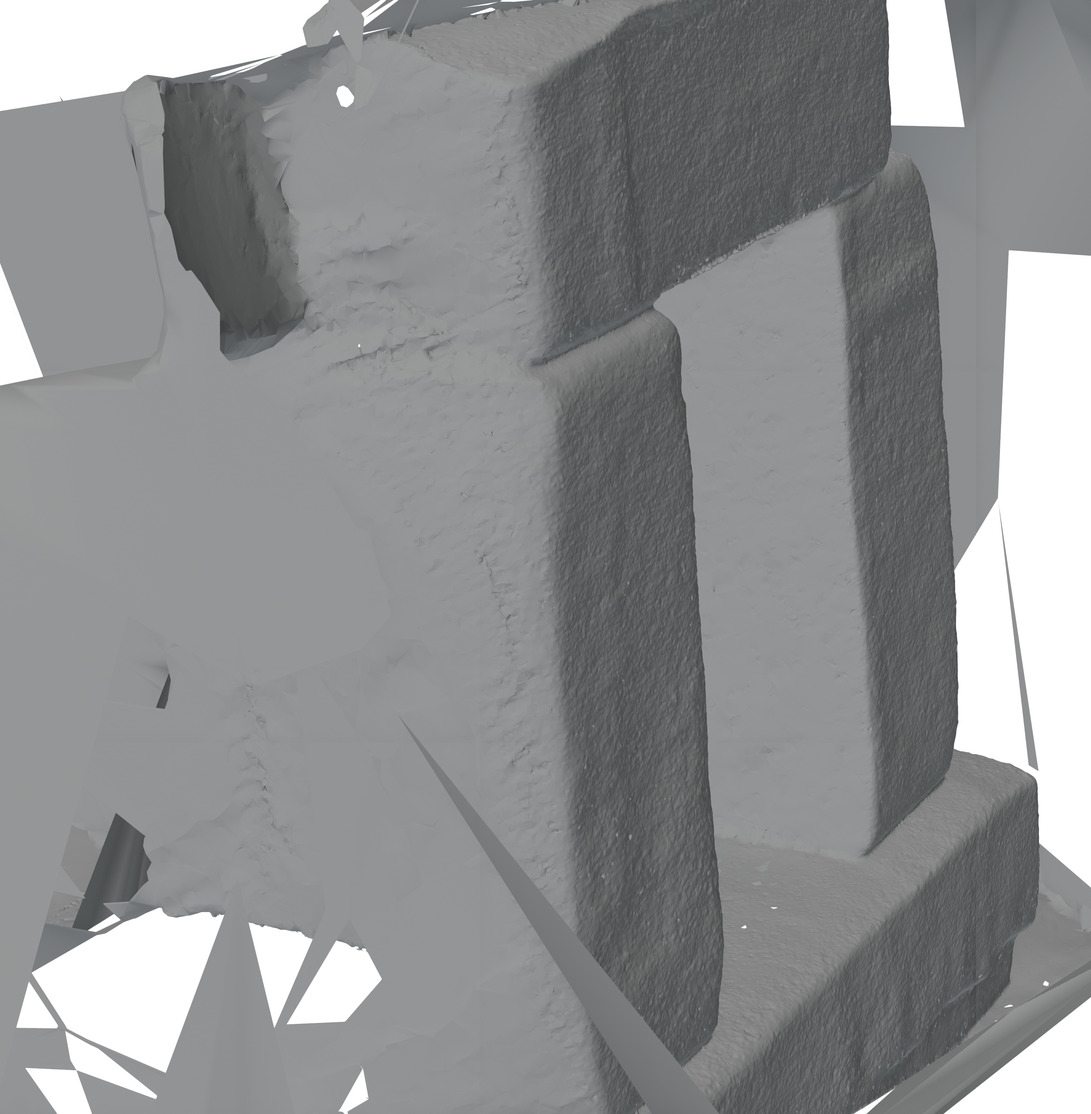} &
\includegraphics[width=\cellwt]{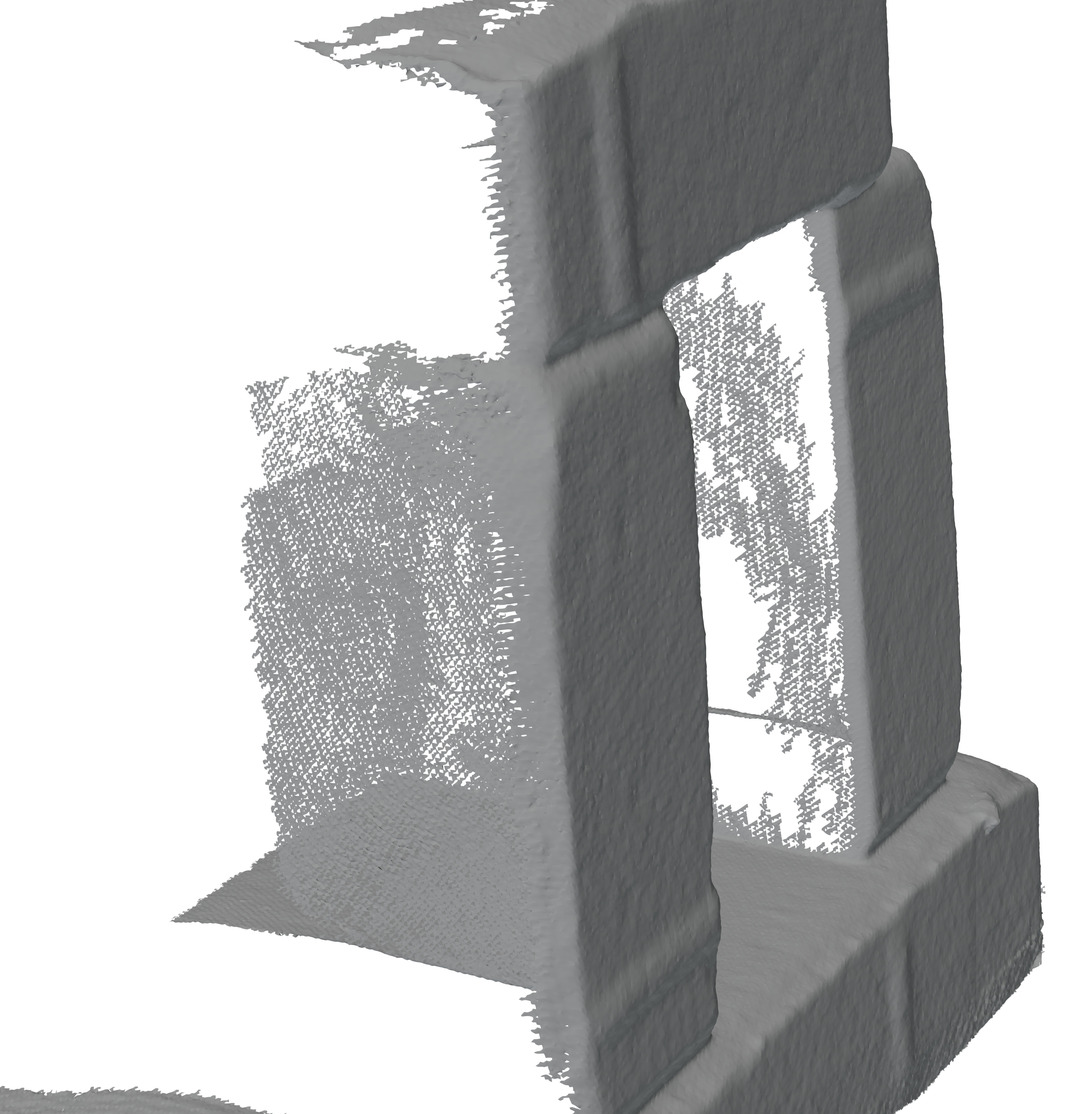} &
\includegraphics[width=\cellwt]{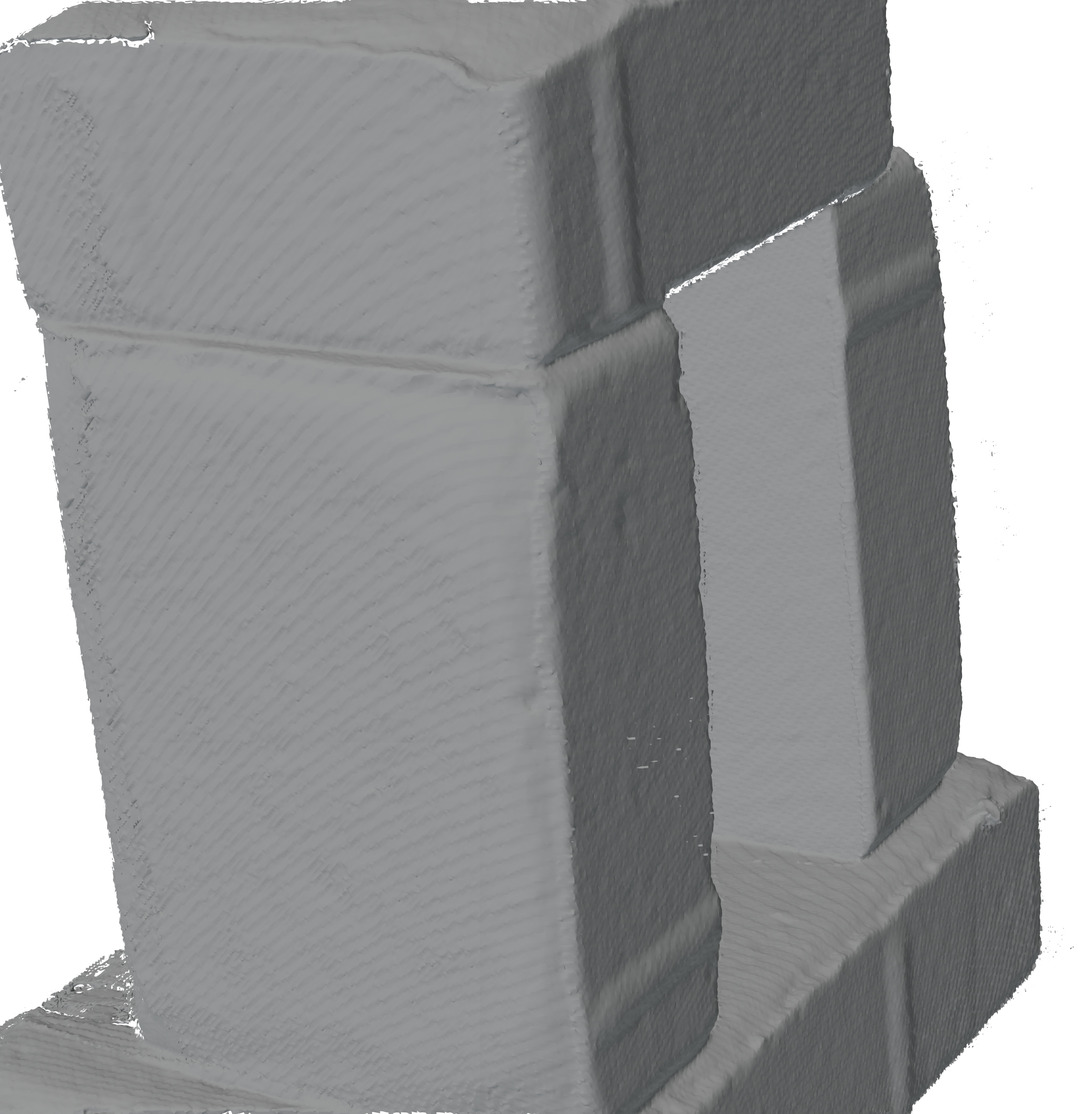} \\

\rotatebox{90}{\hspace{0.38cm} Scan63} &
\includegraphics[width=\cellwt]{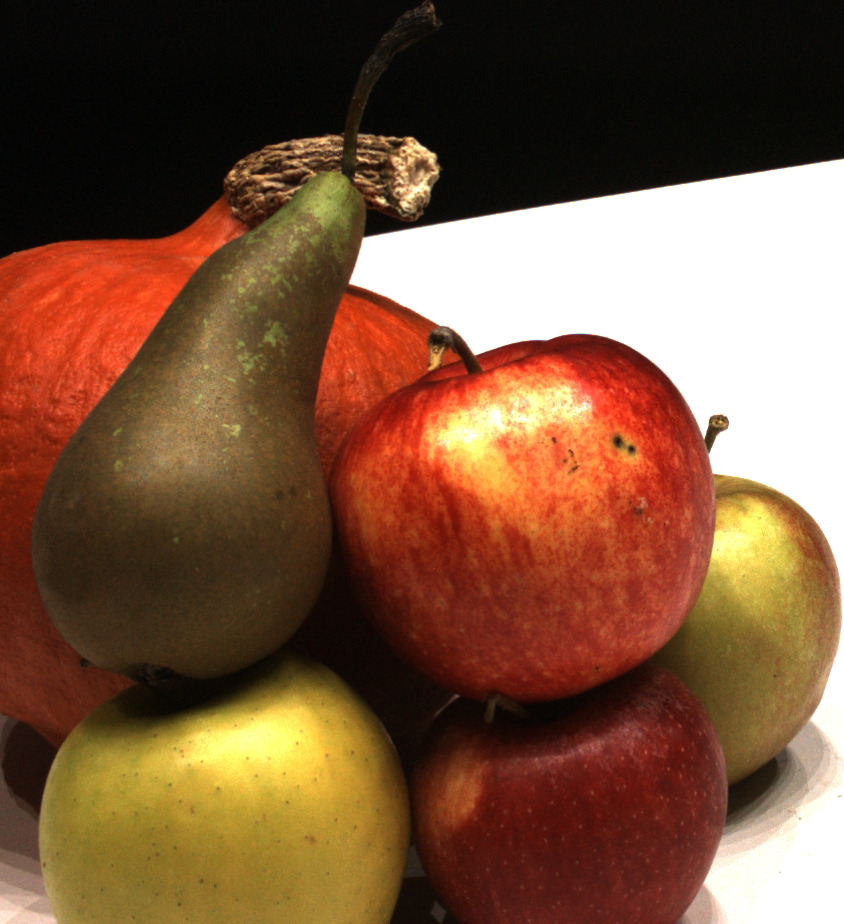} &
\includegraphics[width=\cellwt]{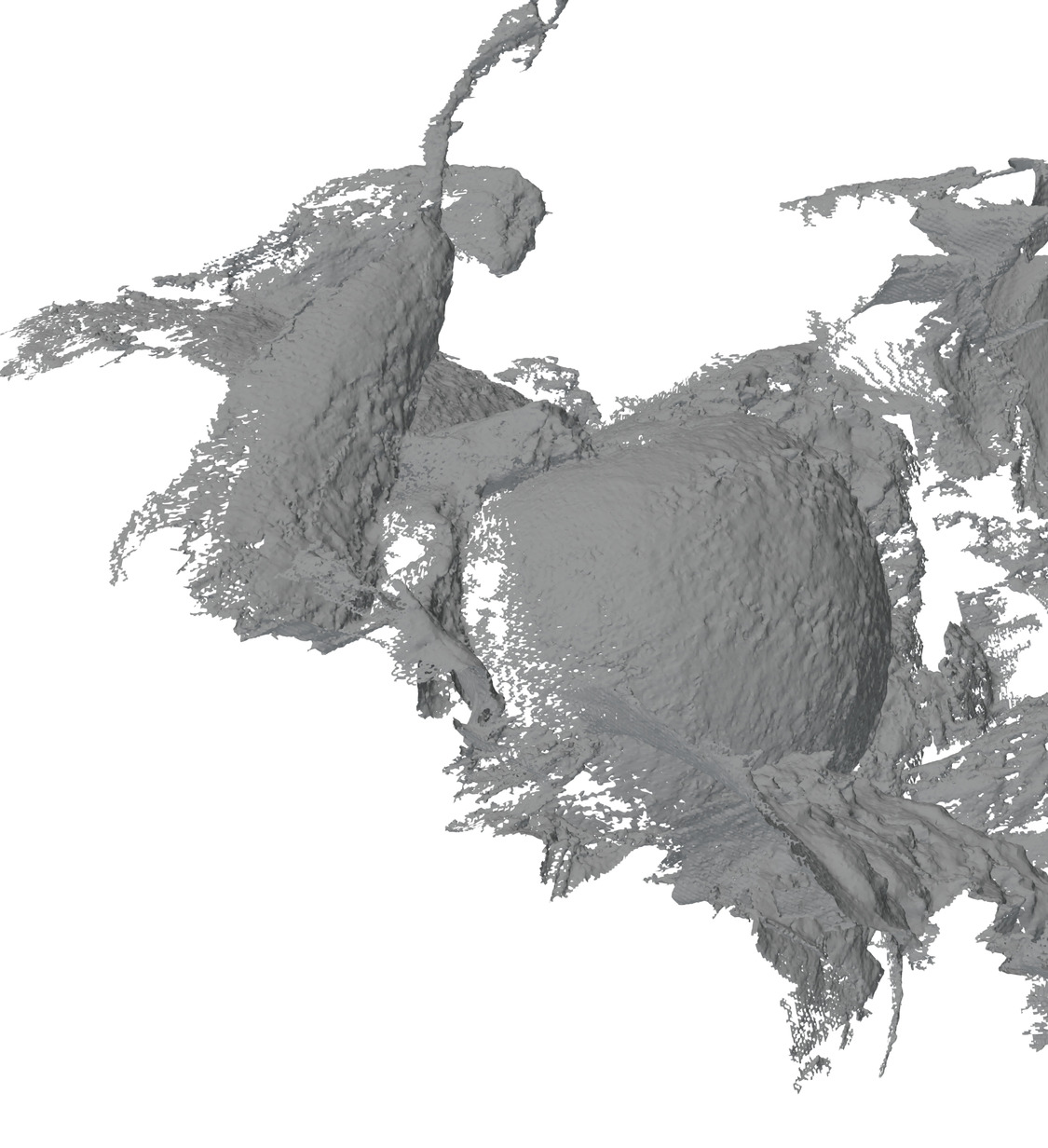} &
\includegraphics[width=\cellwt]{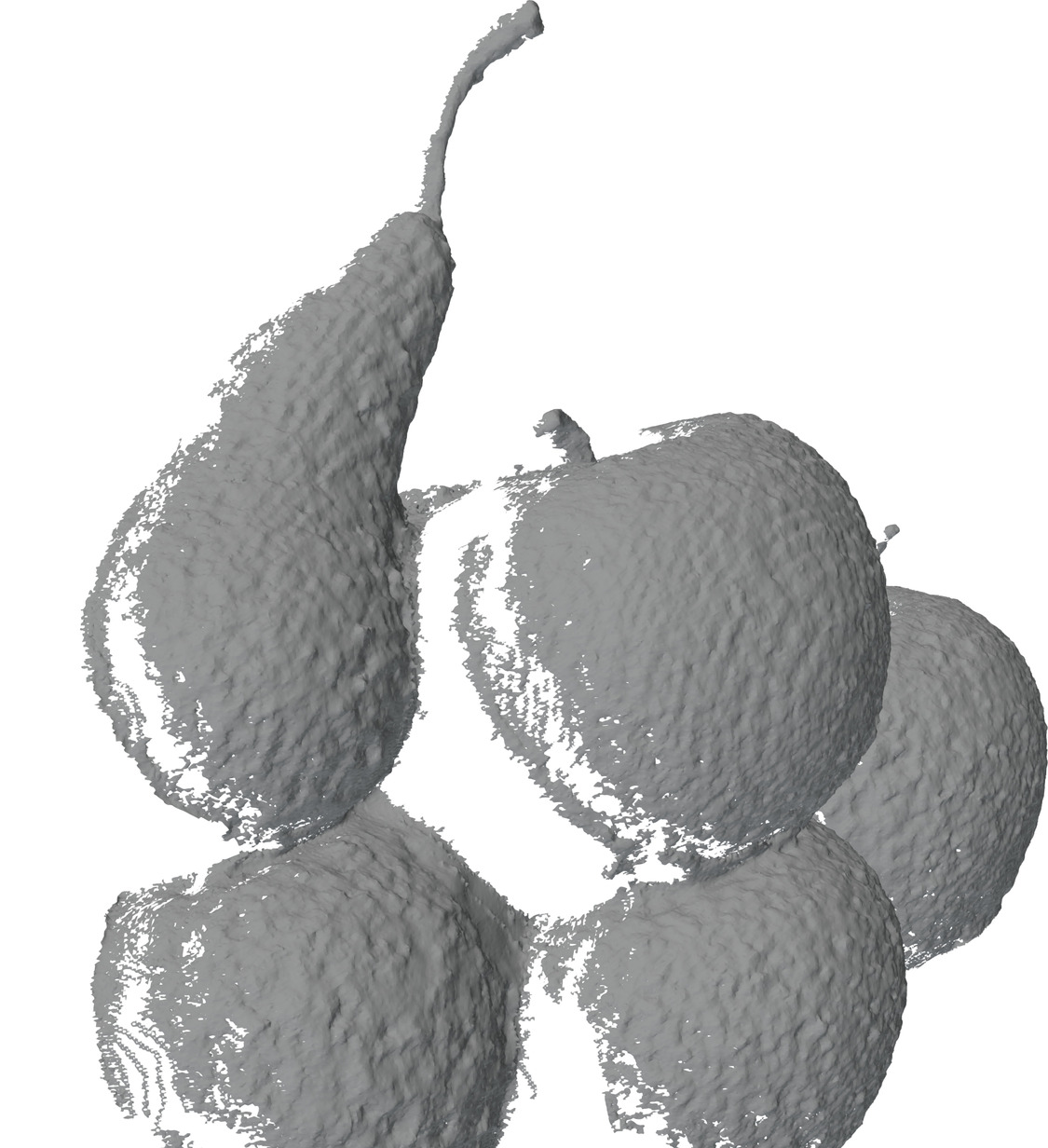} &
\includegraphics[width=\cellwt]{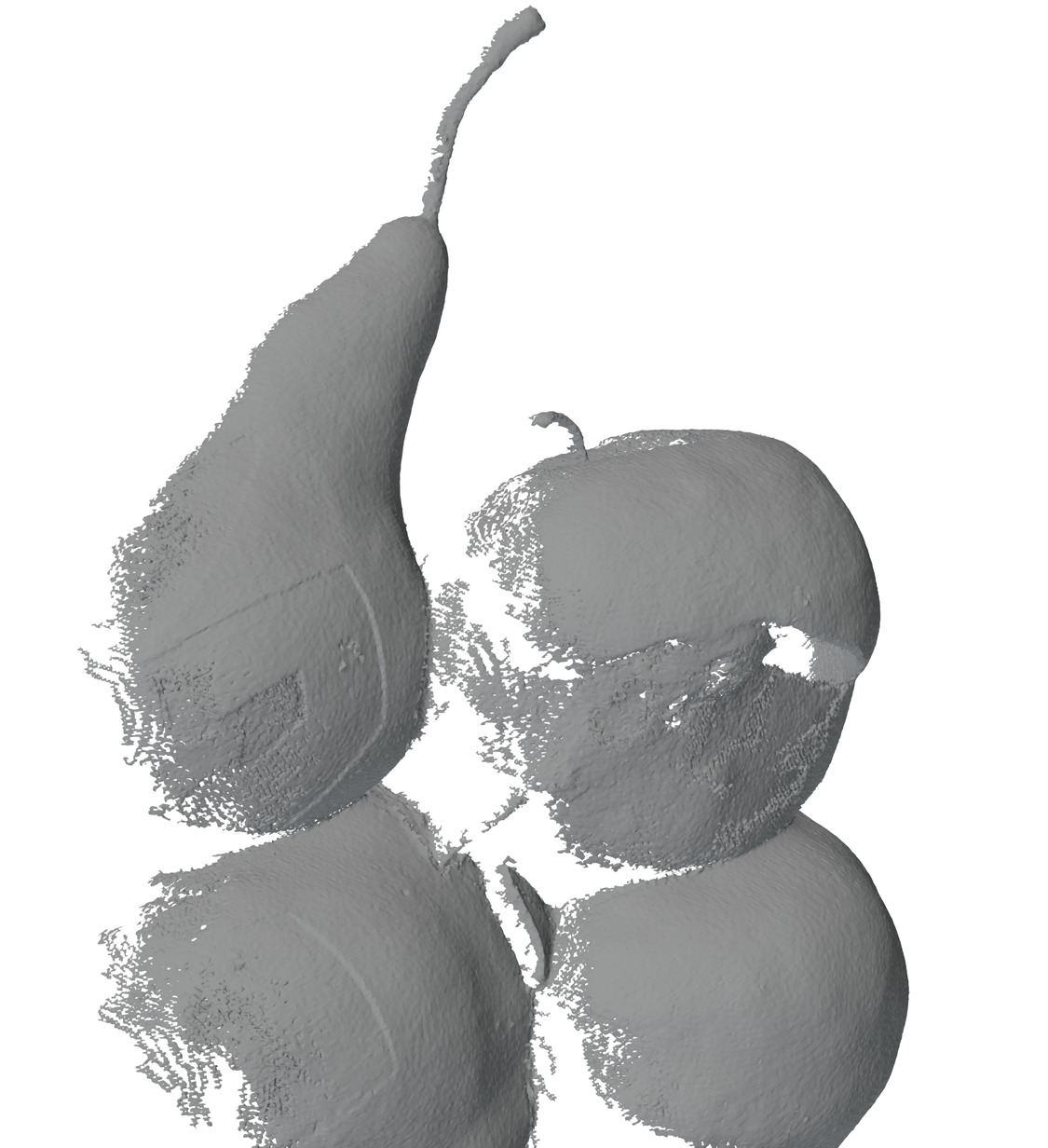} &
\includegraphics[width=\cellwt]{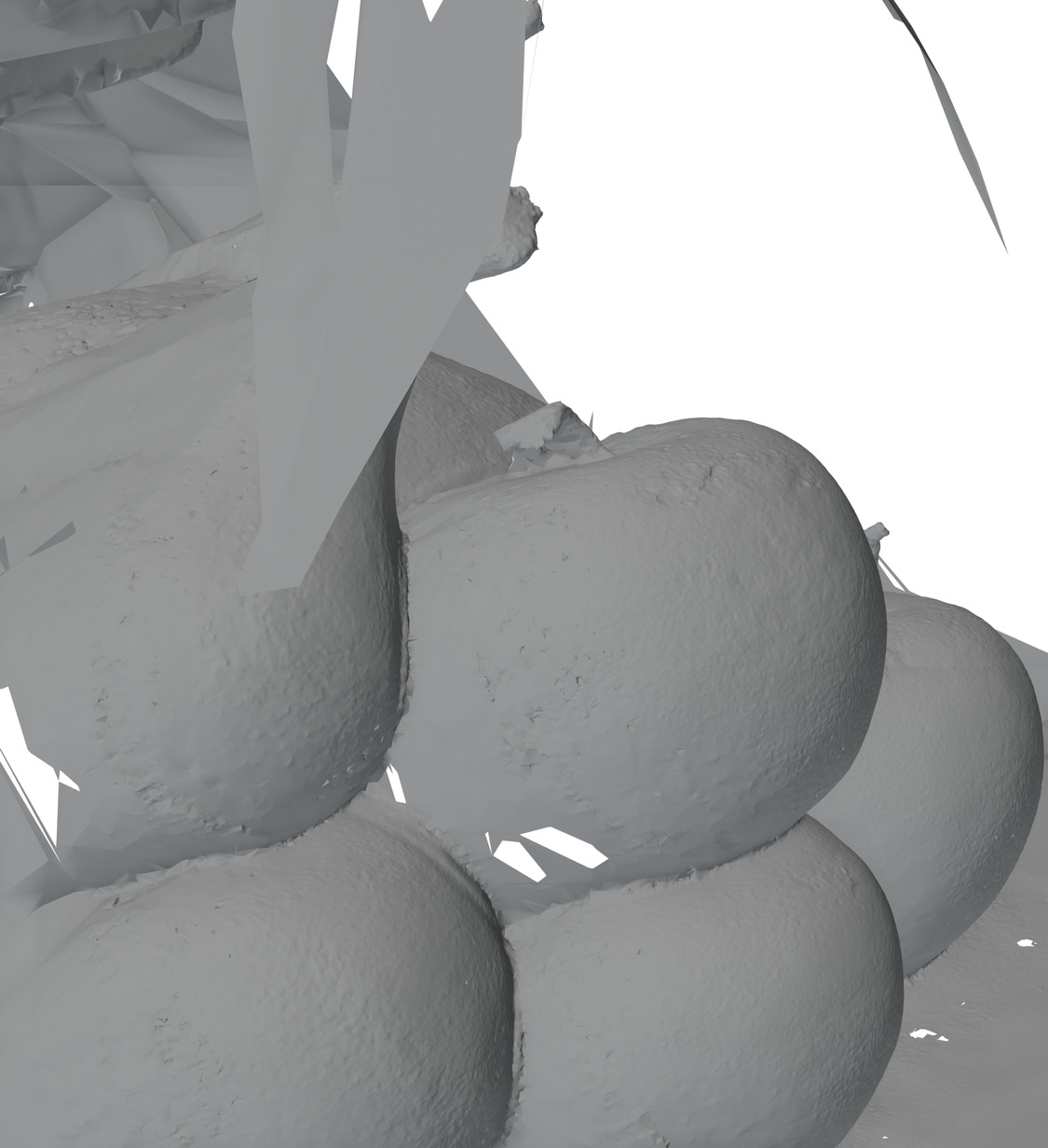} &
\includegraphics[width=\cellwt]{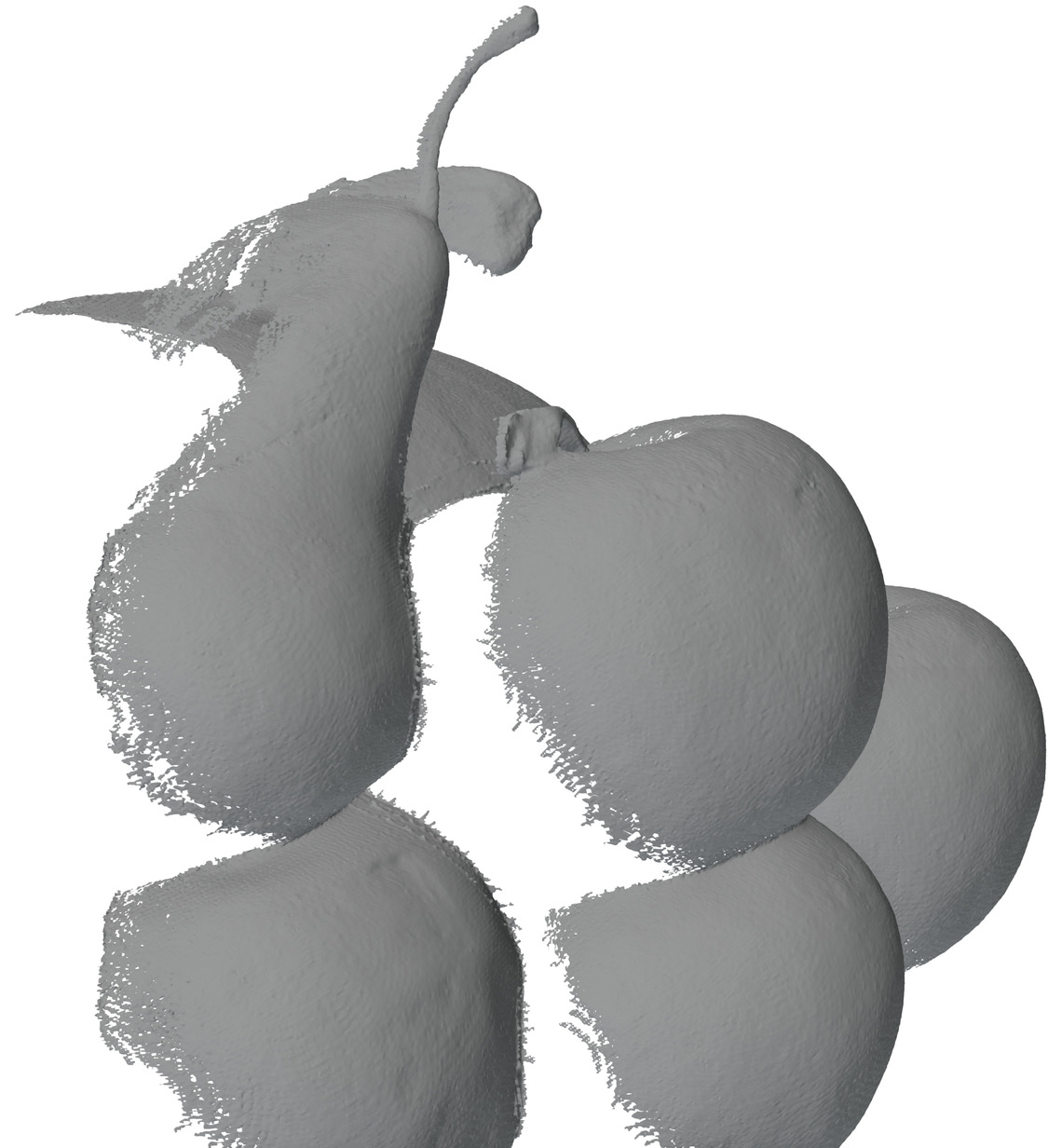} &
\includegraphics[width=\cellwt]{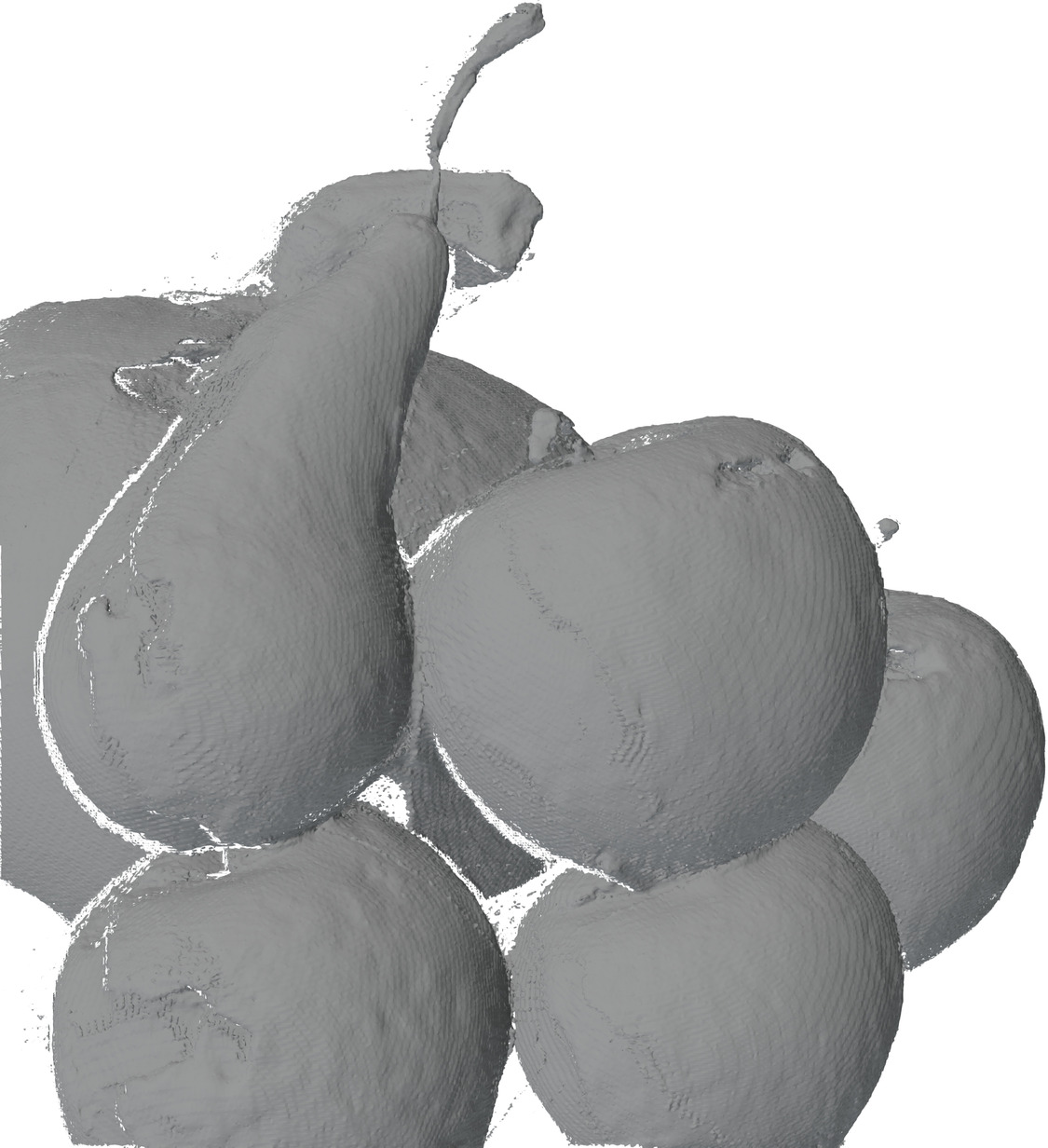} \\

\rotatebox{90}{\hspace{0.38cm} Scan106} &
\includegraphics[width=\cellwt]{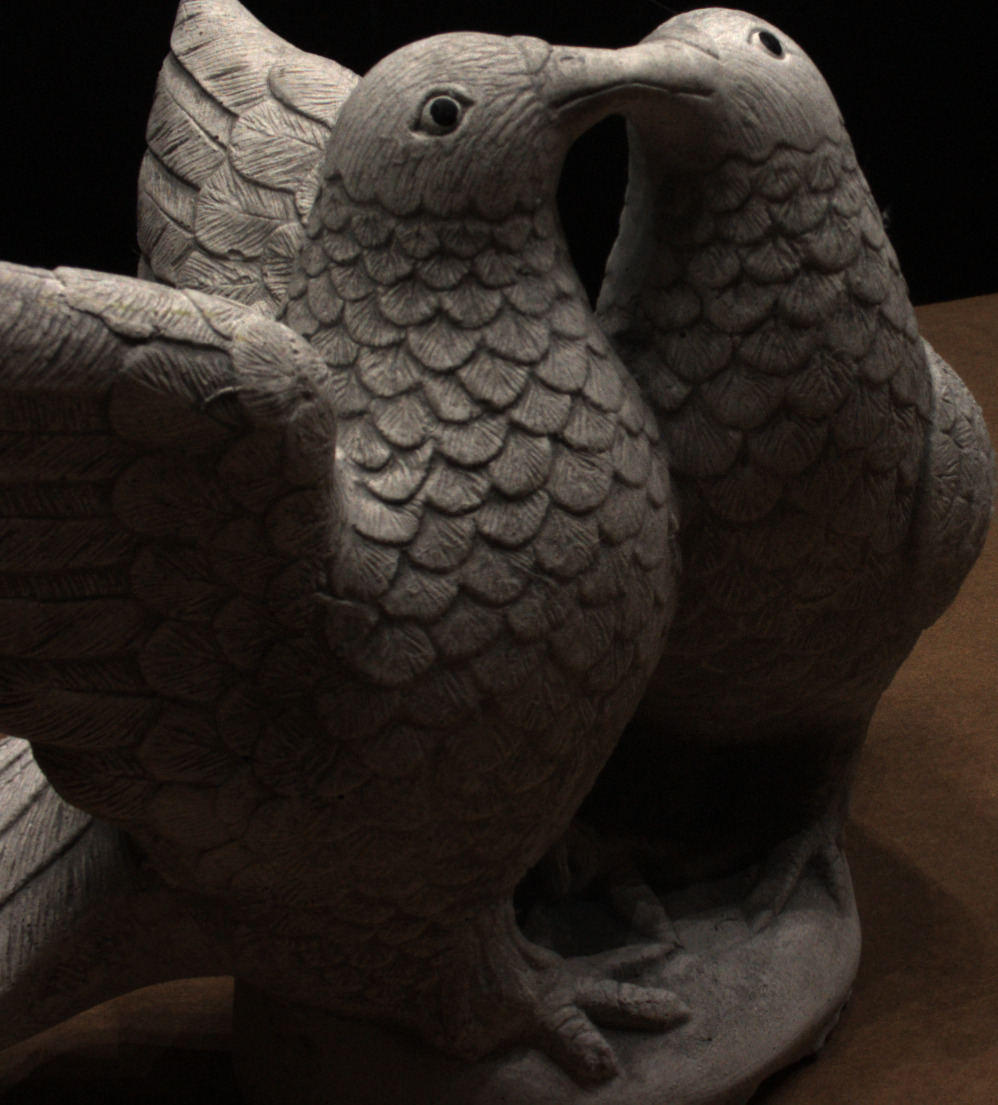} &
\includegraphics[width=\cellwt]{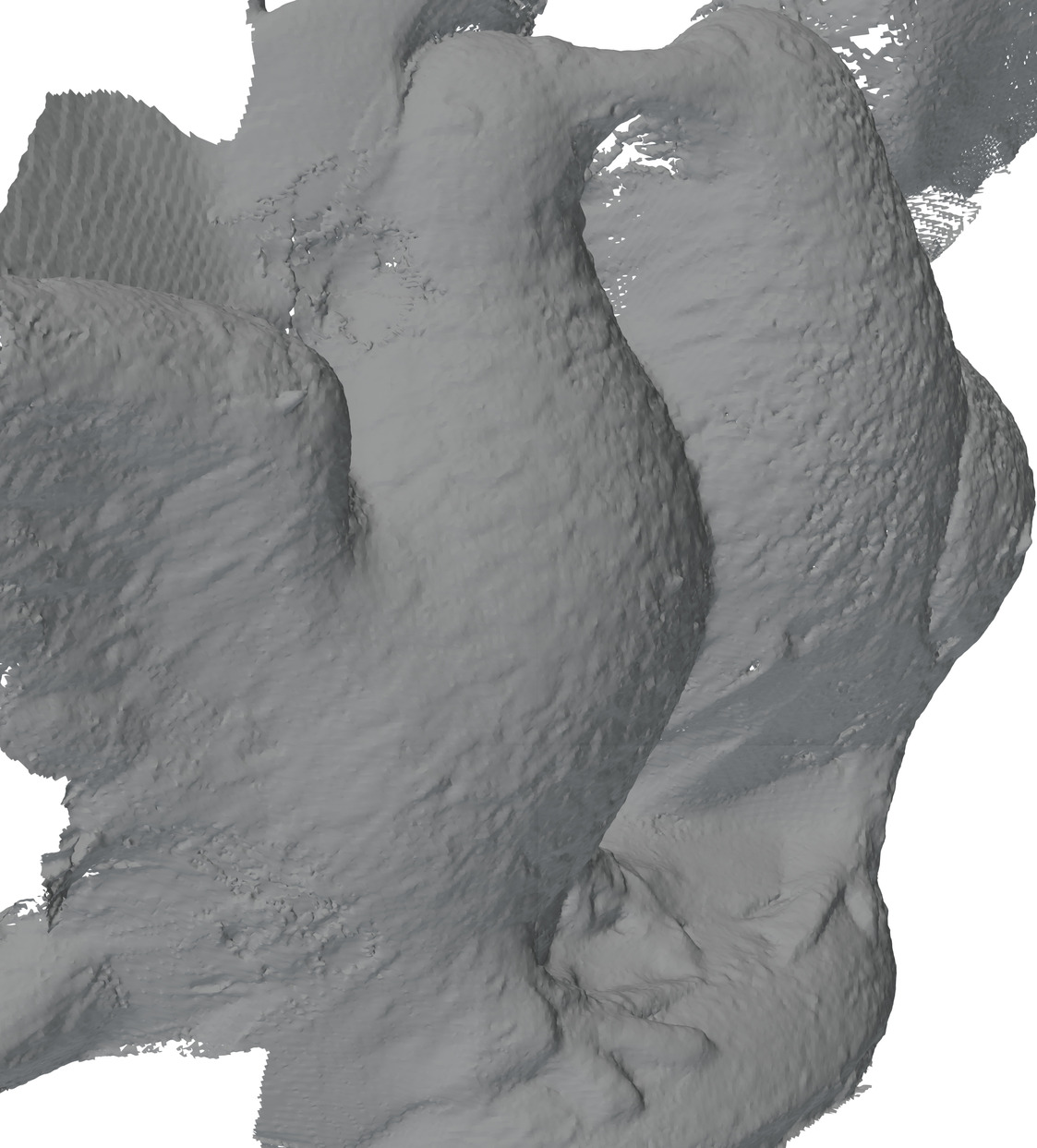} &
\includegraphics[width=\cellwt]{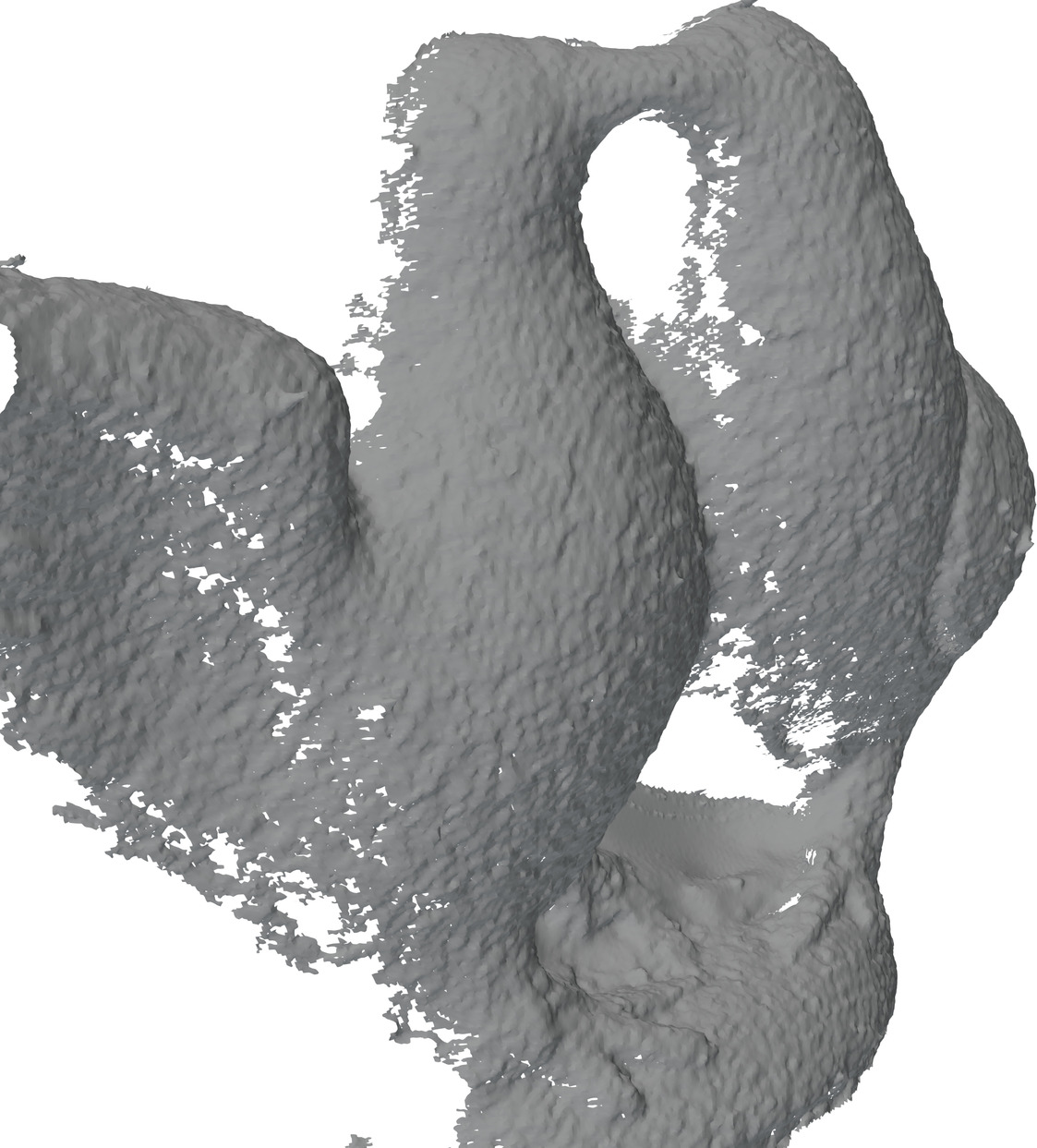} &
\includegraphics[width=\cellwt]{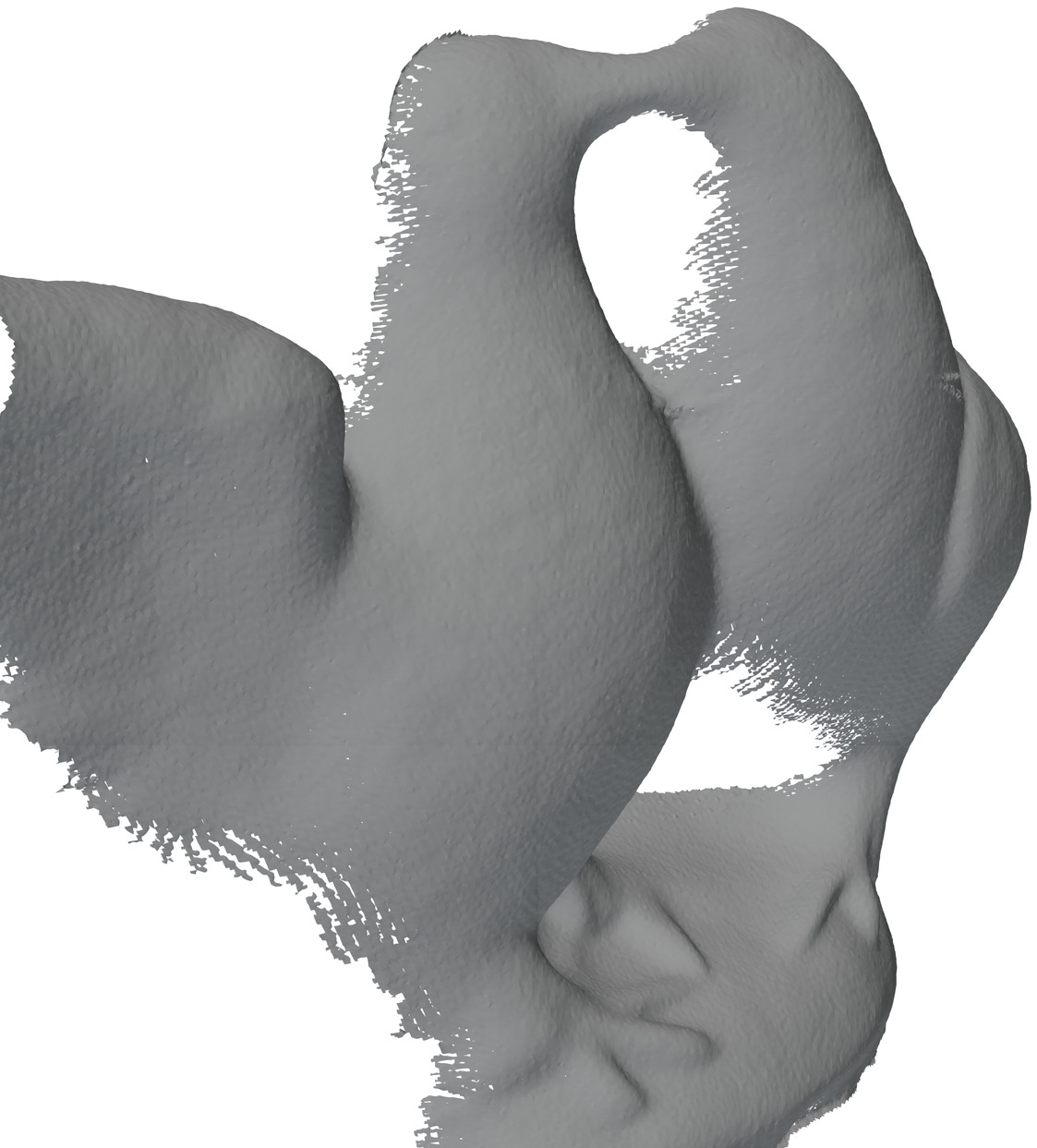} &
\includegraphics[width=\cellwt]{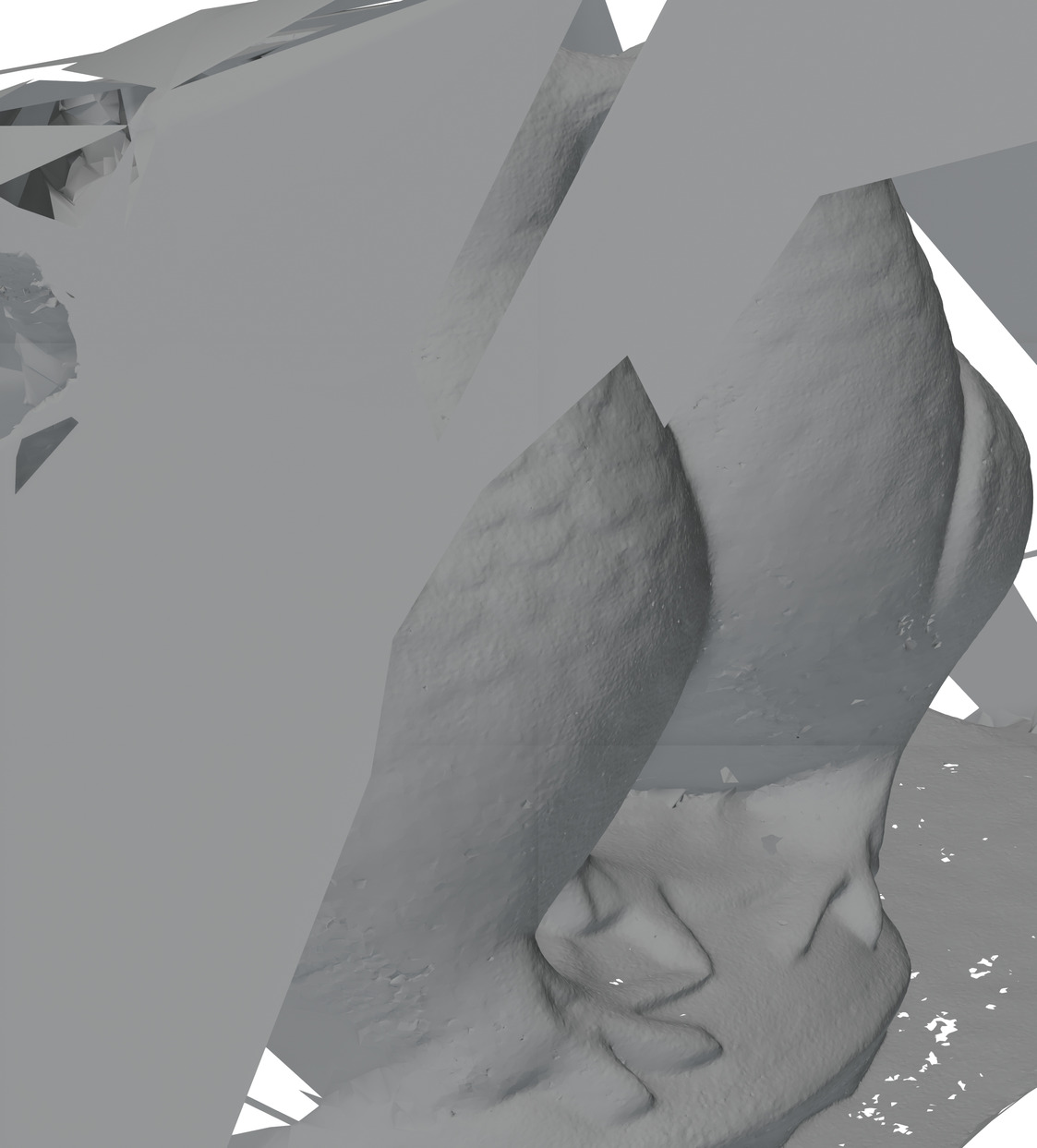} &
\includegraphics[width=\cellwt]{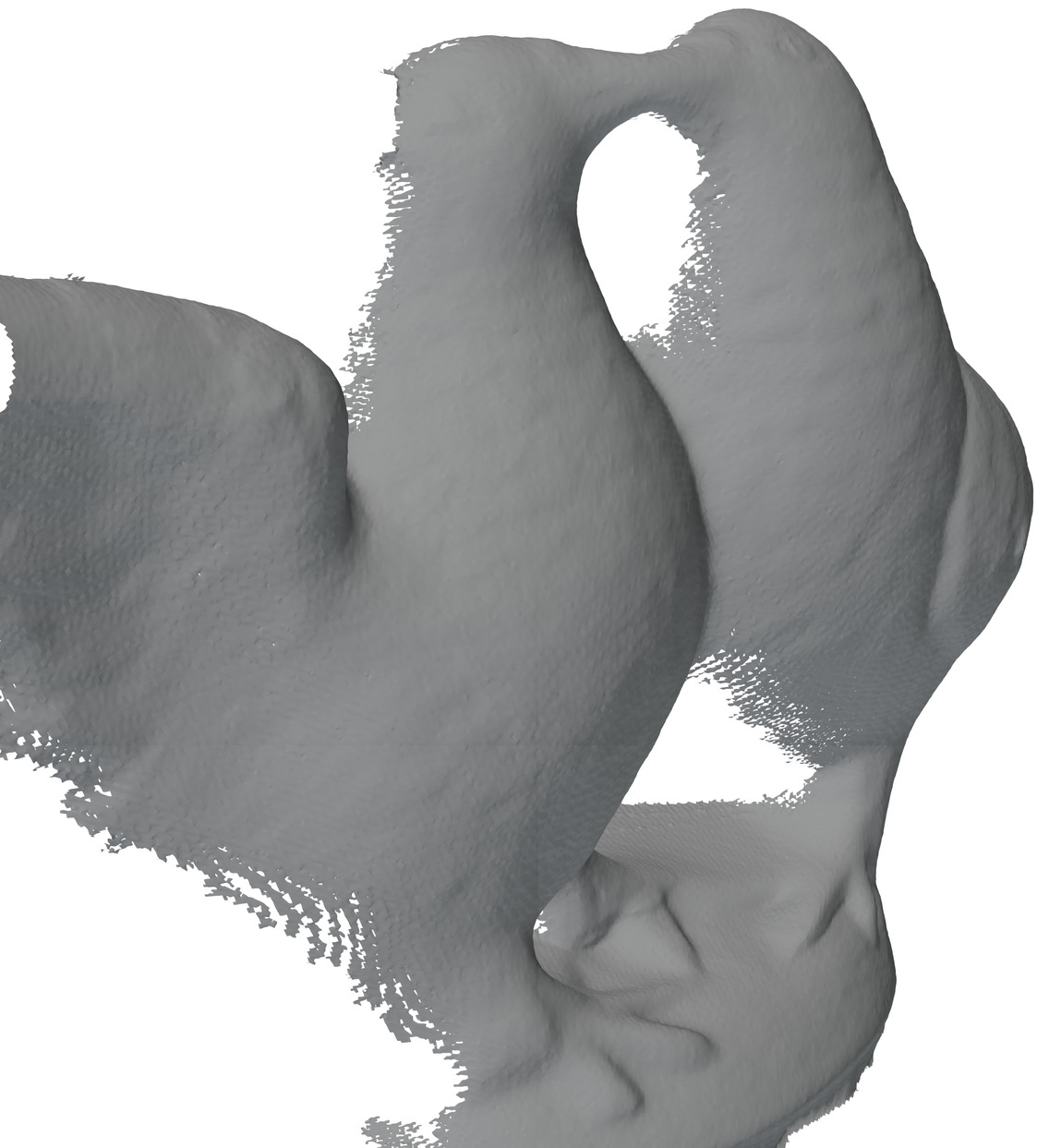} &
\includegraphics[width=\cellwt]{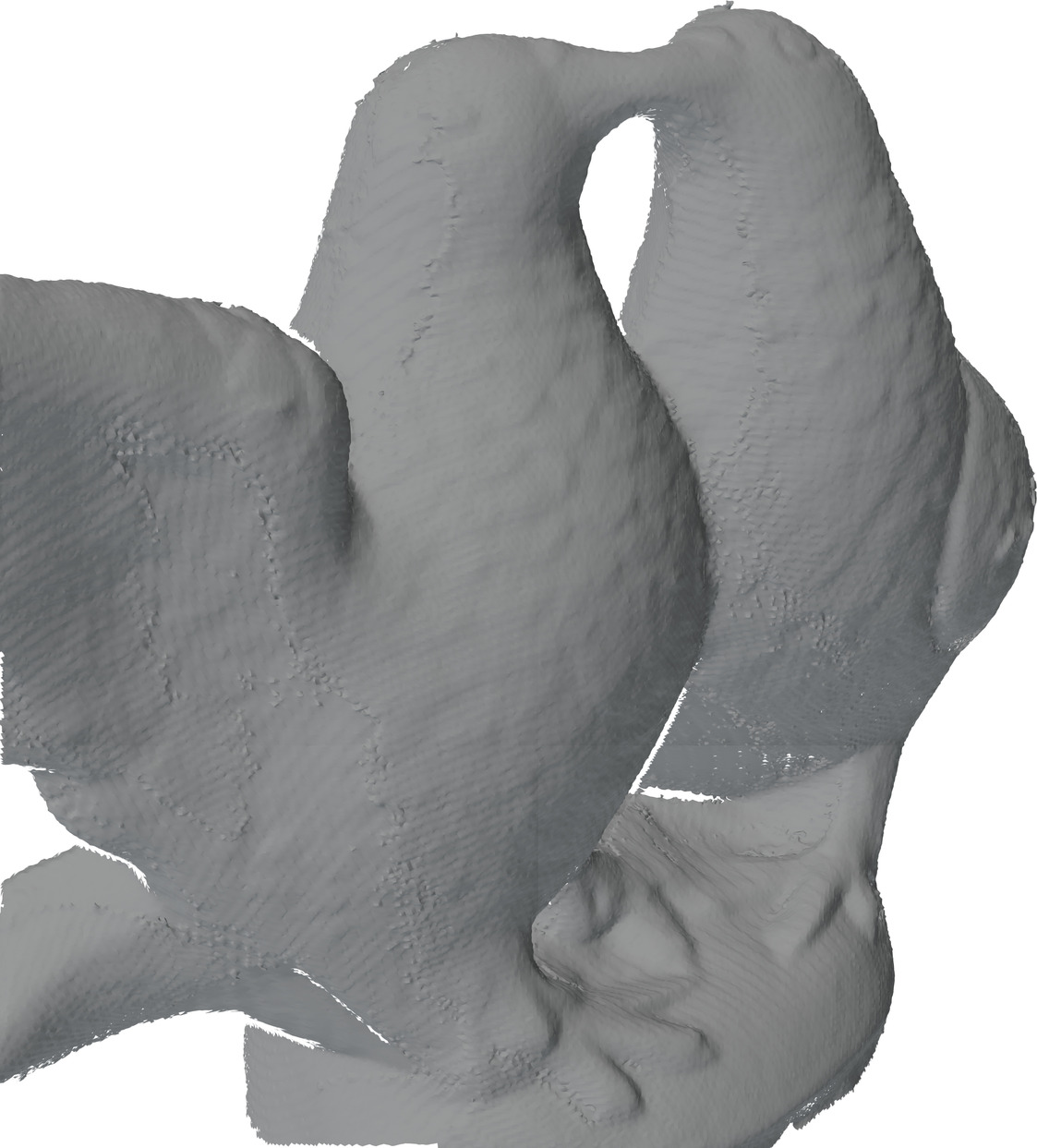} \\

\end{tabular}

\caption{Qualitative comparison of surface reconstruction on the three views \textit{large overlap} setting of the DTU dataset \cite{Aanaes_2016_Large}. UDH is able to reconstruct more complete and accurate surfaces.}
\label{fig:dtu_compare}
\end{figure*}

%% file: sec/Results.tex
\section{Experimental Results} \label{sec:results}

\input{tables_tex/tnt_geo}
\input{tables_tex/dtu_geo}
\input{tables_tex/offset_ablation}

In this section, we present implementation details, quantitative and qualitative results on two datasets, and ablation studies on three key components of our methods.

\subsection{Implementation Details and Datasets} \label{sec: impl_data}

\noindent 
\textbf{Implementation Details.} 
We implement UDH based on the PGSR codebase~\cite{Chen_2024_PGSR}, using Metric3Dv2~\cite{hu2024metric3d} for normal priors and Gaussian opacity decay~\cite{han2024binocular} to reduce redundancy. All experiments were run on an NVIDIA RTX A6000 GPU. For fairness, all methods use point clouds initialized by MASt3R-SfM~\cite{duisterhof2025mast3r}. We downloaded the official implementations of the baselines~\cite{Chen_2024_PGSR,huang2025fatesgs,xiang2026vggs,guedon2025matcha,han2026dpgs} and retained the training schedules and configurations. We include all hyperparameters of UDH in the Supplement.

\noindent 
\textbf{Datasets and Metrics.} We evaluate all methods on the Tanks and Temples (TnT) \cite{knapitsch2017tanks} and DTU \cite{Aanaes_2016_Large} datasets using the same scenes as in previous works \cite{Huang_2024_2DGS, Yu_2024_Gaussian, Zhang_2026_RaDe}. For TnT, we use the official evaluation scripts and compute Precision, Recall and F1 scores, and also compute PSNR for NVS. For DTU, we compute the average of the accuracy and completeness Chamfer Distance (CD), using points sampled from the extracted mesh via TSDF depth map fusion as in previous works \cite{Huang_2024_2DGS, Chen_2024_PGSR}. 

\subsection{Quantitative and Qualitative Evaluation}
\label{sec:quant_qual}

\input{figs_tex/caterpillar_compare}

\noindent 
\textbf{Results on the TnT Dataset.} We uniformly select 20 views for each scene following \cite{han2026dpgs}, leading to very low overlaps, especially in large scenes such as Courthouse and Meetingroom. We were able to run UDH and the baselines on Meetingroom and include the results here.

Table~\ref{tab:sparse_tnt_geo_20_views} shows the quantitative results using the F1 metric evaluated on the extracted mesh. UDH surpasses all methods by at-least $20\%$ in geometry, while preserving the PSNR of the novel view renderings (see Fig. \ref{fig:tnt_compare_barn} \textit{left}). Qualitative comparisons of the extracted mesh are presented in Figs~\ref{fig:tnt_compare_barn} (\textit{right}) and \ref{fig:tnt_compare_caterpillar}. UDH is able to reconstruct the surface accurately, as can be seen in door and the ridges of the Barn scene and the concavity of the bucket of the Caterpillar. 

\noindent 
\textbf{Results on the DTU Dataset.} We select the standard 15 scenes and use views 23, 24 and 33 for three-view \textit{large-overlap} reconstruction, as in SparseNeuS \cite{long2022sparseneus}, and views 22, 25 and 28 for three-view \textit{small-overlap} reconstruction, as in PixelNeRF \cite{yu2021pixelnerf}, following previous work \cite{huang2025fatesgs, xiang2026vggs, han2026dpgs}. 

Table~\ref{tab:sparse_dtu_geo} shows quantitative results on the extracted mesh using the Chamfer Distance (CD), while Fig.~\ref{fig:dtu_compare} includes qualitative comparisons. Considering both settings, UDH achieves the lowest CD and is able to reconstruct more complete and accurate surfaces.

\noindent 
\textbf{Ablation Studies.} Here we take a closer look at the three key parameters introduced by our depth update module as shown in Table~\ref{tab:parameter_ablation}. Increasing the sampling offset $a$ from 0 to 1 shifts pixel selection from uncertainty-based sampling to selecting all pixels for depth updates. As shown in Table~\ref{tab:parameter_ablation} (\textit{left}), the mean F1 over the five TnT scenes plateaus at $a=0.5$. This is because raising $a$ beyond $0.5$ increases the number of reliable pixels being selected for depth updates, which does not affect accuracy since these pixels are likely to already have the correct depth. On the other hand, increasing $a$ increases the computational cost due to the larger number of hypothesis evaluations. 

Increasing the number of optimization steps between rounds beyond $t_n=1000$, shown in Table~\ref{tab:parameter_ablation} (\textit{middle}) decreases the mean F1 scores as the fixed target depth becoming stale over long update intervals. More frequent updates are beneficial to accuracy but do not justify the computational cost.

Table~\ref{tab:parameter_ablation} (\textit{right}) shows a comparison between VCURF and UDH pixel uncertainty by evaluating the Area under the ROC Curve (AUC) for the depth and RGB errors, see \cite{chen2026vcurf}. 
The lower depth-error AUC of our rendered uncertainty demonstrates the advantages from fusing multi-view evidence. RGB errors, however, are viewpoint-specific, so aggregation does not yield the same benefit for RGB-error prediction.

%% file: tables_tex/tnt_geo.tex
\begin{table}[b]
  \centering
  \setlength{\tabcolsep}{3pt}
  \caption{Quantitative results on geometry on the \textbf{TnT} dataset using 20 training views and MASt3R-SfM for initialization. We report the F1 scores for the extracted mesh. The meshes are extracted via TSDF depth map fusion.  UDH improves significantly upon all SoTA methods.}
  \resizebox{\columnwidth}{!}{%
  \begin{tabular}{l|*{5}{>{\centering\arraybackslash}m{1.2cm}}|>{\centering\arraybackslash}m{1.2cm}}
  \hline
  \textbf{Method} & \textbf{Barn} & \textbf{Caterp.} & \textbf{Ignatius} & \textbf{Meeting.} & \textbf{Truck} & \textbf{Avg.F1}$\uparrow$ \\
  \hline
  PGSR~\cite{Chen_2024_PGSR}   & 0.18 & 0.23 & \textbf{0.58} & 0.08 & 0.39 & 0.29 \\
  FatesGS~\cite{huang2025fatesgs} & 0.31 & 0.18 & 0.56 & 0.06 & 0.40 & 0.30 \\
  VGGS~\cite{xiang2026vggs}    & 0.25 & 0.18 & 0.34 & 0.14 & 0.35 & 0.25 \\
  MAtCha~\cite{guedon2025matcha}  & 0.27 & 0.21 & 0.38 & 0.15 & 0.35 & 0.27 \\
  DP-GS~\cite{han2026dpgs}   & 0.30 & 0.18 & 0.40 & 0.13 & 0.32 & 0.27 \\
  UDH (w/o $\mathcal{L}_d$)             & 0.26 & 0.20 & 0.43 & 0.14 & 0.37 & 0.28 \\
  \rowcolor{gray!25}
  UDH    & \textbf{0.34} & \textbf{0.25} & 0.50 & \textbf{0.17} & \textbf{0.48} & \textbf{0.35} \\
  \hline
\end{tabular}
  }
  \label{tab:sparse_tnt_geo_20_views}
\end{table}

%% file: tables_tex/dtu_geo.tex
\begin{table}[tb]
  \centering
  \setlength{\tabcolsep}{3pt}
  \caption{Geometric evaluation on \textbf{DTU} using three views with \textbf{small} and \textbf{large} overlap,  and MASt3R-SfM initialization. The methods are divided into four categories, from top to bottom: (1) explicit dense-view inference time optimization methods trained on three views, (2)  generalizable sparse-view reconstruction methods, where $*$ means fine-tuning in the target scenes, (3) implicit sparse-view inference time optimization methods, and (4) explicit sparse-view inference time optimization methods. We ran all explicit methods in the last category  with the same initialization, and copied the metrics for all other methods from DP-GS \cite{han2026dpgs}.}
  \begin{tabular}{l|c|c}
  \hline
\multirow{2}{*}{\textbf{Methods}} & \textbf{Small overlap} & \textbf{Large overlap} \\
  & Mean CD $\downarrow$ & Mean CD $\downarrow$ \\
    \hline
    2DGS~\cite{Huang_2024_2DGS} & 1.34 & 1.30 \\
    PGSR~\cite{han2026dpgs} & 2.18 & 1.74 \\
    \hline
    SparseNeus\textsuperscript{*}~\cite{long2022sparseneus} & 3.34 & 1.27 \\
    VolRecon~\cite{Ren_2023_VolRecon} & 3.02 & 1.38 \\
    Gens\textsuperscript{*}~\cite{peng2023gens} & 5.69 & 1.03 \\
    ReTR~\cite{liang2023retr} & 2.63 & 1.17 \\
    UFORecon~\cite{na2024uforecon} & 1.40 & 0.99 \\
    \hline
    MonoSDF~\cite{yu2022monosdf} & 1.86 & 2.93 \\
    Neusurf~\cite{huang2024neusurf} & 1.35 & 0.99 \\
    SparseRecon~\cite{han2025sparserecon} & 1.06 & \textbf{0.91} \\
    SparseCraft~\cite{younes2024sparsecraft} & 1.83 & 1.04 \\
    \hline
    Sparse2DGS~\cite{wu2025sparse2dgs} & 1.07 & 1.13 \\
    VGGS~\cite{xiang2026vggs} & 1.06 & 1.29 \\
    FatesGS~\cite{huang2025fatesgs} & 1.07 & 0.95 \\
    MAtCha~\cite{guedon2025matcha} & 1.16 & 1.29 \\
    DP-GS~\cite{han2026dpgs} & \textbf{0.86} & 1.01 \\
    \rowcolor{gray!25}
    UDH & \textbf{0.86} & 0.94 \\
    \hline
  \end{tabular}
  \label{tab:sparse_dtu_geo}
\end{table}

%% file: tables_tex/offset_ablation.tex
\begin{table*}[!t]
  \centering
  \vspace{-5pt}
  \caption{Ablation Studies. \textbf{Left:} the target pixel sampling probability offset $a$. \textbf{Middle:} number of optimization steps between depth update rounds $t_n$. \textbf{Right:} AUC of VCURF and our rendered uncertainty for both depth and RGB errors (lower is better). Default settings are shaded.}
  \vspace{-5pt}
\resizebox{\linewidth}{!}{
\begin{tabular}{l*{7}{c}|*{5}{c}|lcc}
\hline
& \multicolumn{7}{c|}{\textbf{Offset} $a$ ($t_n=1000$)}
& \multicolumn{5}{c|}{\textbf{Refresh interval} $t_n$ ($a=0.5$)}
& & \multicolumn{2}{c}{\textbf{AUC}$\downarrow$} \\
\cmidrule(lr){2-8}\cmidrule(lr){9-13}\cmidrule(lr){15-16}
\textbf{Setting}
& 0 & 0.1 & 0.3 & \cellcolor{gray!15}0.5 & 0.6 & 0.8 & 1
& 500 & \cellcolor{gray!15}1000 & 2000 & 3000 & 4000
& \textbf{Estimator} & Depth & RGB \\
\hline
\textbf{Mean F1}$\uparrow$
& 0.321 & 0.331 & 0.338 & \cellcolor{gray!15}0.342
& 0.341 & 0.343 & 0.345
& 0.347 & \cellcolor{gray!15}0.342 & 0.335 & 0.339 & 0.331
& \textbf{VCURF} & 0.42 & 0.30 \\
\textbf{Time (min/scene)}$\downarrow$
& 24.0 & 25.2 & 27.4 & \cellcolor{gray!15}28.1
& 29.6 & 30.3 & 30.8
& 39.5 & \cellcolor{gray!15}28.1 & 22.7 & 22.7 & 19.9
& \textbf{UDH} & 0.38 & 0.47 \\
\hline
\end{tabular}
  }
\label{tab:parameter_ablation}
\end{table*}

%% file: figs_tex/caterpillar_compare.tex
\begin{figure}[t!]
\centering
\setlength{\tabcolsep}{\hgapt}
\begin{tabular}{cc}
GT Mesh & DP-GS \\
\includegraphics[width=0.45\columnwidth]{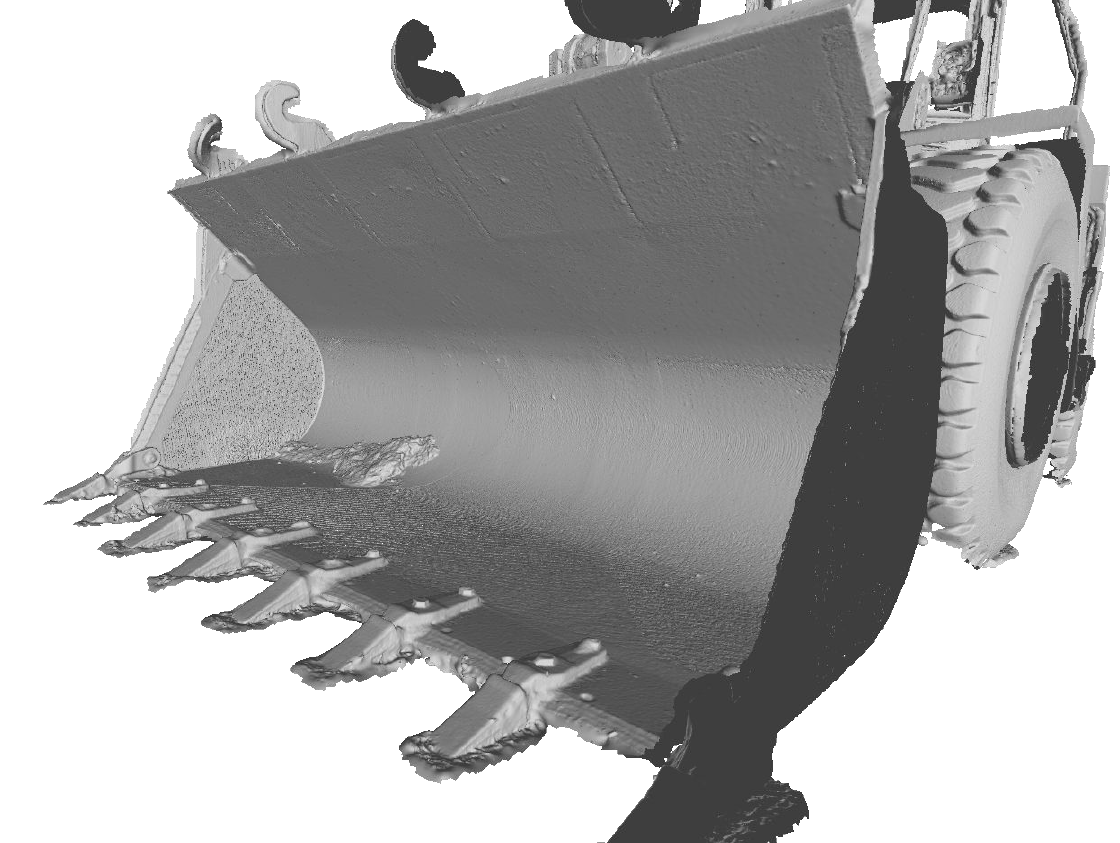} &
\includegraphics[width=0.45\columnwidth]{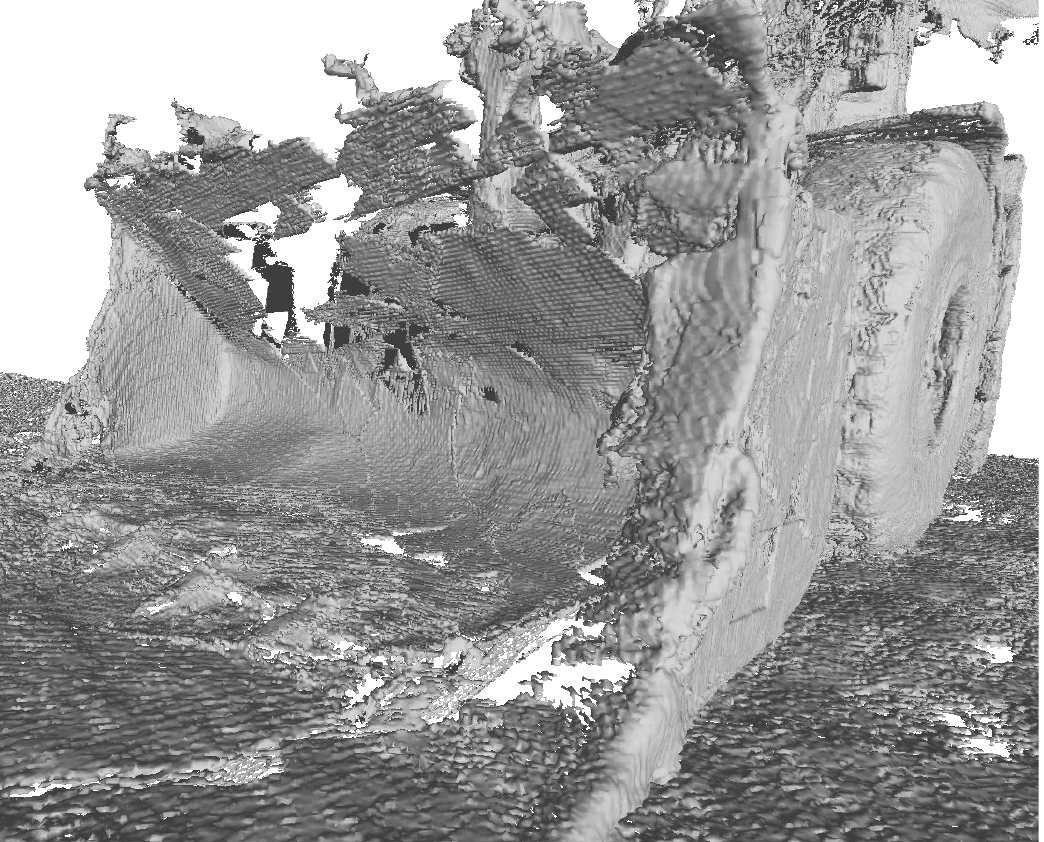} \\
MAtCha & \textbf{UDH} \\
\includegraphics[width=0.45\columnwidth]{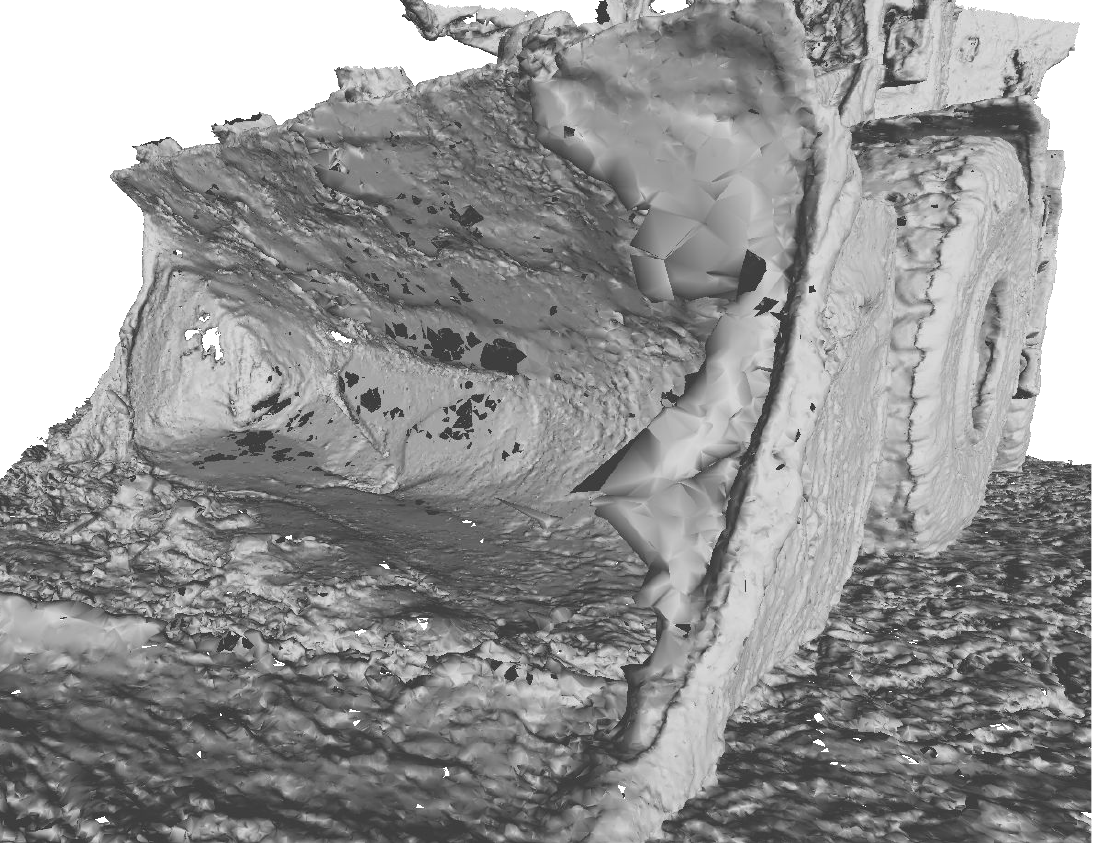} &
\includegraphics[width=0.45\columnwidth]{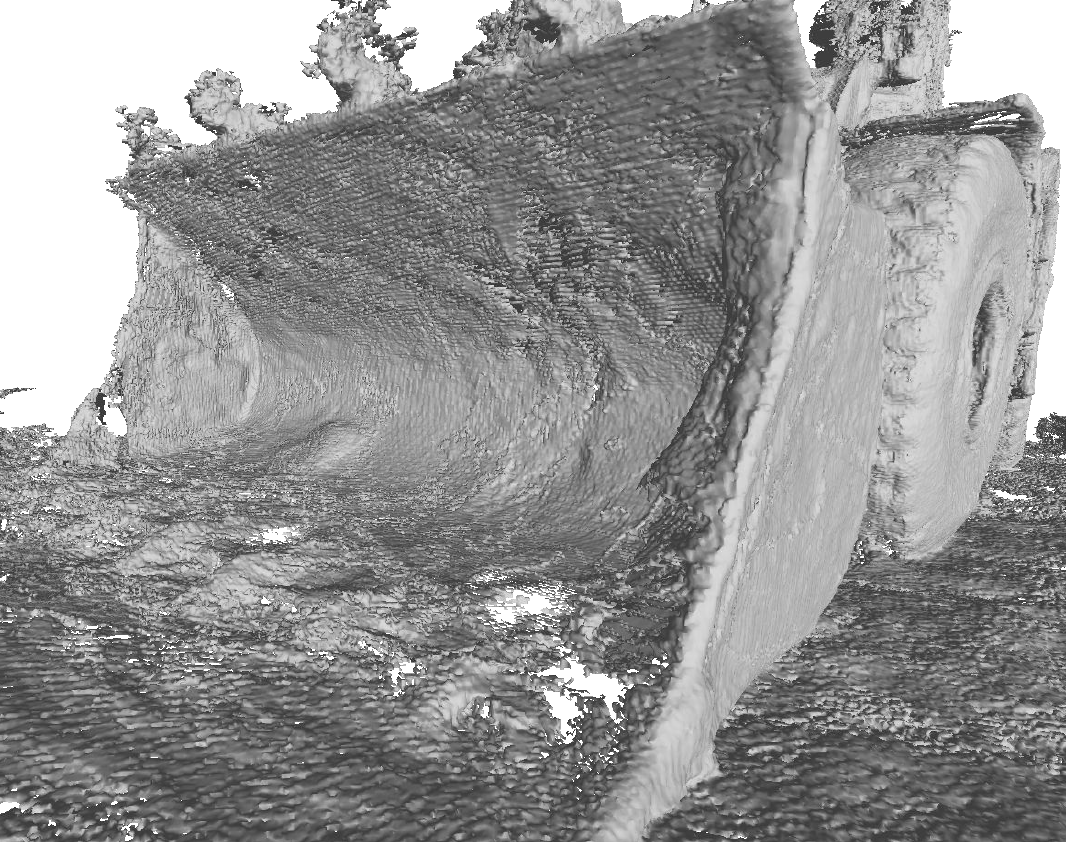}
\end{tabular}

\caption{Qualitative comparison of surface reconstruction on the Tanks \& Temples dataset \cite{knapitsch2017tanks}. Notice the concavity of the bucket which is accurately captured by UDH.}
\label{fig:tnt_compare_caterpillar}
\end{figure}

%% file: sec/conclusion.tex
\section{Conclusion}
\label{sec:conclusion}

We have presented UDH, a novel approach for sparse-view Gaussian Splatting that helps the optimization escape from local minima by periodically perturbing the reconstruction. UDH uses uncertainty to randomly sample \textit{target pixels} and \textit{active splats}, which propose depth hypotheses along the target pixels' rays. The most photo-consistent hypotheses are selected as target depths in a new loss. Both sampling steps are driven by a per-splat uncertainty attribute that is learned from VCURF in multiple views. We consider the uncertainty estimator as a standalone additional contribution. Experimental results on three sparse configurations of two popular datasets show that UDH outperforms all test-time optimization GS methods.

\noindent 
\textit{Limitations.}  
Our hypothesis selection for target depth updates is based on multi-view photo-consistency, which fails when source views for computing NCC for a hypothesized patch cannot be found. In addition, NCC cannot handle viewpoint-dependent appearance and may fail for non-Lambertian or textureless patches.

\noindent 
\textit{Future work.} Integrating monocular depth cues, using learned featuremetric consistency and using view-dependent appearance information might further improve our method. In addition, the learned per splat uncertainties can be used in tasks such as uncertainty weighted mesh extraction to further improve geometry and  novel view synthesis.

%% file: supplement_files/sec_supplement/impl_details.tex
\section{Implementation Details}
\label{sec_supp:impl_details}
\input{supplement_files/tables_supp/hyperparams}
As mentioned in the main paper, we implement our method based on the PGSR \cite{Chen_2024_PGSR} framework. We set the weights $\lambda_1$ to 0.8 for RGB L1 and 0.2 for RGB D-SSIM, $\lambda_2$ and $\lambda_3$ to 100 and 0.15 respectively, as in PGSR, and set $\lambda_4, \lambda_5, \lambda_6$ to 0.1, 1.0, 0.5, respectively, in Eq. 12. We train our model for a total of 10$,$000 iterations. The number of initial warmup iterations $t_0$ is set to 4$,$000. Losses  $\mathcal{L}_{mv}$ and $\mathcal{L}_{n}$ are started at iteration 3$,$000, while $\mathcal{L}_u$ and $\mathcal{L}_d$ are started at 3$,$200 and 4$,$000 respectively. Losses $\mathcal{L}_{rgb}$ and $\mathcal{L}_{s}$ are active throughout optimization. Densification is performed every 100 iterations from 500 to 7$,$000 iterations, and opacity resets are done every 3$,$000 iterations up to iteration 6$,$000. Please refer to Table \ref{tab:udh_params} for the UDH-specific hyperparameters.

%% file: supplement_files/tables_supp/hyperparams.tex
\begin{table}[b!]
\centering
\caption{Hyperparameters used in all experiments.}
\small
\setlength{\tabcolsep}{5pt}
\resizebox{0.85\columnwidth}{!}{
\begin{tabular}{ll}
\toprule
\textbf{Parameter} & \textbf{Value} \\
\midrule
\multicolumn{2}{l}{\textit{Depth Update}} \\
Refresh interval $t_n$ & 1,000 \\
Sampling offset $a$ & 0.5 \\
Maximum hypotheses $N_h$ & 20 \\
Maximum source views $|\mathcal{S}|$ & 4 (TnT), 3 (DTU) \\
Patch size $k \times k$ & $5 \times 5$ \\
\midrule
\multicolumn{2}{l}{\textit{Uncertainty Estimation}} \\
Number of virtual cameras & 6 \\
Sampling radius fractions $(p_1,p_2)$ & $(0.3,0.3)$ \\
Confidence range $[\gamma_{\min},\gamma_{\max}]$
& $[10^{-3},5]$ \\
Mask threshold $\tau_A$ & 0.5 \\
Splat-observation threshold $\tau_w$ & $10^{-3}$ \\
Unobserved-splat uncertainty $\beta_{\max}$ & $10^3$ \\
\bottomrule
\end{tabular}
}
\label{tab:udh_params}
\end{table}

%% file: supplement_files/sec_supplement/quant_results.tex
\section{Additional Quantitative Results}
\label{sec:quant_results}

Table \ref{tab:uni_sample_abl} shows an ablation study on uncertainty-weighted sampling vs uniform sampling. We select  the same percentage of pixels in a view as UDH would select with uncertainty-weighted sampling, by setting the importance weight the same for every pixel, equal to the mean of the uncertainty weight used by UDH. We then do the same for splat selection by uniformly selecting active splats.

\input{supplement_files/tables_supp/uniform_sampling_abl}
\input{supplement_files/tables_supp/tnt_nvs}

In addition, we show the average PSNR, Precision, Recall and F1 scores of UDH along with those of the baselines for the TnT dataset in Table \ref{tab:tnt_psnr_results}. These are the data used to generate the bubble chart in Fig. 1 of the main paper. We have also included the statistics of the meshes extracted from the depth maps estimated by our initialization methodMASt3R-SfM~\cite{duisterhof2025mast3r} to show the additional gains in surface reconstruction over the initialization. UDH is able to improve upon the initialization by about 40\%.

We also present the per-scene Chamfer distances for the DTU large and small-overlap splits (see Table \ref{tab:dtu_large_small_mesh_merged}) evaluated on the extracted meshes, as an extension of Table 2 of the main paper.

\input{supplement_files/tables_supp/dtu_small_large_merged}

%% file: supplement_files/tables_supp/uniform_sampling_abl.tex
\begin{table}[h]
\centering
\caption{Ablation study of uniform sampling against our uncertainty weighted sampling on surface reconstruction on the TnT dataset. \textit{Random} here means uniform sampling of the pixels and the contributing splats during depth updates. We draw at random the same number of pixels as UDH in a view, and for those drawn pixels, we generate the hypotheses using 20 splats drawn randomly from the set of contributing splats for each pixel. Using uncertainty-weighted sampling produces better reconstructions since more importance is given to poorly reconstructed regions, and do not disturb the already well constrained regions.}
  \begin{tabular}{l|cc}
  \hline
    {} & \textbf{UDH} & \textbf{Random} \\
    \hline
    Barn & 0.34 & 0.33 \\
    Caterpillar & 0.25 & 0.21 \\
    Ignatius & 0.50 & 0.45 \\
    Meetingroom & 0.17 & 0.13 \\
    Truck & 0.48 & 0.44 \\
    \hline
    \textbf{Avg. F1} & 0.35 & 0.31 \\
    \hline
  \end{tabular}
  \label{tab:uni_sample_abl}
\end{table}

%% file: supplement_files/tables_supp/tnt_nvs.tex
\begin{table}[htbp]
\centering
\caption{Average reconstruction performance on \textbf{TnT}. We have also included the F1 scores of the extracted meshes using the initial depthmaps estimated by MASt3R-SfM to show the additional gain in surface reconstruction over the chosen initialization method. UDH is able to obtain the largest geometric gains over the initialization without sacrificing novel view synthesis.}
\resizebox{\columnwidth}{!}{
\begin{tabular}{l|cccc}
\hline
\textbf{Method} & \textbf{PSNR}$\uparrow$
& \textbf{Precision}$\uparrow$ & \textbf{Recall}$\uparrow$
& \textbf{F1}$\uparrow$ \\
\hline
MASt3R-SfM~\cite{duisterhof2025mast3r} & NA & 0.287 & 0.261 & 0.249 \\
\hdashline
PGSR~\cite{Chen_2024_PGSR}    & 15.89 & 0.293 & 0.302 & 0.293 \\
FatesGS~\cite{huang2025fatesgs} & 16.17 & 0.301 & 0.314 & 0.304 \\
VGGS~\cite{xiang2026vggs}     & 17.11 & 0.250 & 0.265 & 0.253 \\
MAtCha~\cite{guedon2025matcha}  & \textbf{17.54} & 0.280 & 0.271 & 0.273 \\
DP-GS~\cite{han2026dpgs}   & 17.06 & 0.257 & 0.287 & 0.265 \\
\rowcolor{gray!25}
UDH     & 16.47 & \textbf{0.341} & \textbf{0.371} & \textbf{0.347} \\
\hline
\end{tabular}}
\label{tab:tnt_psnr_results}
\end{table}

%% file: supplement_files/tables_supp/dtu_small_large_merged.tex
\begin{table*}[hb!]
  \centering
  \setlength{\tabcolsep}{5pt}
  \caption{Geometric evaluation per scene on \textbf{DTU} using three views with \textbf{small} and \textbf{large} overlap and MASt3R-SfM initialization, as an extension of Table 2 in the main paper. The methods are divided into four categories, from top to bottom: (1) explicit dense-view inference time optimization methods trained on three views, (2)  generalizable sparse-view reconstruction methods, (3) implicit sparse-view inference time optimization methods, and (4) explicit sparse-view inference time optimization methods. We ran all explicit methods in the last category  with the same initialization, and copied the metrics for all other methods from DP-GS \cite{han2026dpgs}.}
  \label{tab:dtu_large_small_mesh_merged}

  {\small (a) Geometric evaluation on \textbf{DTU} using three views with
  \textbf{large} overlap, using \textbf{MASt3R-SfM}~\cite{duisterhof2025mast3r}
  initialization, evaluated on the extracted \textbf{mesh}.\par}
  \vspace{10pt}
  \noindent\resizebox{\linewidth}{!}{%
    \begin{tabular}{c|*{16}{c}}
      \hline
      \textbf{Scan} & \textbf{24} & \textbf{37} & \textbf{40} & \textbf{55} & \textbf{63} & \textbf{65} & \textbf{69} & \textbf{83} & \textbf{97} & \textbf{105} & \textbf{106} & \textbf{110} & \textbf{114} & \textbf{118} & \textbf{122} & \textbf{Avg} \\
      \hline
      2DGS~\cite{Huang_2024_2DGS} & 0.93 & 2.56 & 1.48 & 1.02 & 1.64 & 1.47 & 1.19 & 1.34 & 1.46 & 1.02 & 1.08 & 1.20 & 0.56 & 1.29 & 1.21 & 1.30 \\
      PGSR~\cite{Chen_2024_PGSR} & 1.40 & 3.61 & 1.67 & 1.54 & 4.12 & 1.87 & 1.32 & 1.94 & 1.63 & 1.06 & 1.34 & 0.90 & 0.72 & 1.40 & 1.60 & 1.74 \\
      \hline
      SparseNeus~\cite{long2022sparseneus} & 1.29 & 2.27 & 1.57 & 0.88 & 1.61 & 1.86 & 1.06 & 1.27 & 1.42 & 1.07 & 0.99 & 0.87 & 0.54 & 1.15 & 1.18 & 1.27 \\
      VolRecon~\cite{Ren_2023_VolRecon} & 1.20 & 2.59 & 1.56 & 1.08 & 1.43 & 1.92 & 1.11 & 1.48 & 1.42 & 1.05 & 1.19 & 1.38 & 0.74 & 1.23 & 1.27 & 1.38 \\
      GenS~\cite{peng2023gens} & 0.91 & 2.33 & 1.46 & 0.75 & 1.02 & 1.58 & 0.74 & 1.16 & 1.05 & 0.77 & 0.88 & 0.56 & 0.49 & 0.78 & 0.93 & 1.03 \\
      ReTR~\cite{liang2023retr} & 1.05 & 2.31 & 1.44 & 0.98 & 1.18 & 1.52 & 0.88 & 1.35 & 1.30 & 0.87 & 1.07 & 0.77 & 0.59 & 1.05 & 1.12 & 1.17 \\
      UFORecon~\cite{na2024uforecon} & 0.76 & 2.05 & 1.31 & 0.82 & 1.12 & 1.18 & 0.74 & 1.17 & 1.11 & 0.71 & 0.88 & 0.58 & 0.54 & 0.86 & 0.99 & 0.99 \\
      \hline
      MonoSDF~\cite{yu2022monosdf} & 2.85 & 3.91 & 2.26 & 1.22 & 3.37 & 1.95 & 1.95 & 5.53 & 5.77 & 1.10 & 5.99 & 2.28 & 0.65 & 2.65 & 2.44 & 2.93 \\
      NeuSurf~\cite{huang2024neusurf} & 0.78 & 2.35 & 1.55 & 0.75 & 1.04 & 1.68 & 0.60 & 1.14 & 0.98 & 0.70 & 0.74 & 0.49 & 0.39 & 0.75 & 0.86 & 0.99 \\
      SparseRecon~\cite{han2025sparserecon} & 0.66 & 1.68 & 1.28 & 0.74 & 1.11 & 1.39 & 0.59 & 1.25 & 1.1 & 0.69 & 0.66 & 0.45 & 0.39 & 0.75 & 0.90 & 0.91 \\
      SparseCraft~\cite{younes2024sparsecraft} & 1.17 & 1.74 & 1.80 & 0.70 & 1.19 & 1.53 & 0.83 & 1.05 & 1.42 & 0.78 & 0.80 & 0.56 & 0.44 & 0.77 & 0.84 & 1.04 \\
      \hline
      Sparse2DGS~\cite{wu2025sparse2dgs} & 1.15 & 2.29 & 1.20 & 0.91 & 1.46 & 1.35 & 0.79 & 0.98 & 1.46 & 0.61 & 0.99 & 0.81 & 0.58 & 0.98 & 1.39 & 1.13 \\
      VGGS~\cite{xiang2026vggs} & 0.90 & 2.08 & 1.49 & 1.07 & 2.30 & 1.43 & 0.92 & 1.44 & 1.81 & 1.11 & 0.98 & 0.81 & 0.56 & 1.25 & 1.14 & 1.29 \\
      FatesGS~\cite{huang2025fatesgs} & 0.71 & 2.18 & 1.17 & 0.80 & 1.05 & 1.33 & 0.65 & 1.15 & 1.05 & 0.66 & 0.80 & 0.50 & 0.41 & 0.76 & 0.96 & 0.95 \\
      MAtCha~\cite{guedon2025matcha} & 1.16 & 2.87 & 1.44 & 1.14 & 1.04 & 1.50 & 0.96 & 1.51 & 1.84 & 1.04 & 1.07 & 0.82 & 0.92 & 1.02 & 1.02 & 1.29 \\
      DP-GS~\cite{han2026dpgs} & 0.95 & 2.42 & 1.48 & 0.82 & 1.24 & 1.17 & 0.65 & 1.20 & 0.98 & 0.73 & 0.71 & 0.50 & 0.43 & 0.82 & 0.93 & 1.01 \\
      \rowcolor{gray!25}
      UDH & 0.78 & 2.14 & 1.25 & 0.80 & 1.05 & 1.20 & 0.70 & 1.15 & 0.98 & 0.73 & 0.69 & 0.46 & 0.44 & 0.82 & 0.94 & 0.94 \\
      \hline
    \end{tabular}%
  }\par
  \vspace{2pt}

  {\small (b) Geometric evaluation on \textbf{DTU} using three views with
  \textbf{small} overlap, using \textbf{MASt3R-SfM}~\cite{duisterhof2025mast3r}
  initialization, evaluated on the extracted \textbf{mesh}.\par}
  \vspace{2pt}
  \noindent\resizebox{\linewidth}{!}{%
    \begin{tabular}{c|*{16}{c}}
      \hline
      \textbf{Scan} & \textbf{24} & \textbf{37} & \textbf{40} & \textbf{55} & \textbf{63} & \textbf{65} & \textbf{69} & \textbf{83} & \textbf{97} & \textbf{105} & \textbf{106} & \textbf{110} & \textbf{114} & \textbf{118} & \textbf{122} & \textbf{Avg} \\
      \hline
      2DGS~\cite{Huang_2024_2DGS} & 0.85 & 2.72 & 1.61 & 0.92 & 0.95 & 1.45 & 1.16 & 1.43 & 1.31 & 1.10 & 1.40 & 1.79 & 0.58 & 1.66 & 1.26 & 1.34 \\
      PGSR~\cite{Chen_2024_PGSR} & 2.00 & 3.34 & 2.76 & 1.62 & 2.75 & 2.30 & 1.58 & 2.10 & 2.18 & 1.96 & 2.13 & 2.32 & 1.37 & 2.13 & 2.14 & 2.18 \\
      \hline
      SparseNeus~\cite{long2022sparseneus} & 4.81 & 5.56 & 5.81 & 2.68 & 3.3 & 3.88 & 2.39 & 2.91 & 3.08 & 2.33 & 2.64 & 3.12 & 1.74 & 3.55 & 2.31 & 3.34 \\
      VolRecon~\cite{Ren_2023_VolRecon} & 3.05 & 4.45 & 3.36 & 3.09 & 2.78 & 3.68 & 3.01 & 2.87 & 3.07 & 2.55 & 3.07 & 2.77 & 1.59 & 3.44 & 2.51 & 3.02 \\
      Gens~\cite{peng2023gens} & 7.67 & 8.58 & 5.41 & 5.88 & 7.18 & 5.26 & 4.40 & 6.29 & 6.19 & 4.08 & 6.04 & 5.29 & 4.69 & 4.35 & 4.01 & 5.69 \\
      ReTR~\cite{liang2023retr} & 3.30 & 3.60 & 3.37 & 2.85 & 2.91 & 3.07 & 2.26 & 2.29 & 2.25 & 2.05 & 2.80 & 2.80 & 1.52 & 2.29 & 2.11 & 2.63 \\
      UFORecon~\cite{na2024uforecon} & 1.51 & 2.58 & 1.82 & 1.44 & 1.60 & 1.81 & 1.04 & 1.56 & 0.96 & 1.40 & 1.20 & 0.93 & 0.66 & 1.26 & 1.26 & 1.40 \\
      \hline
      MonoSDF~\cite{yu2022monosdf} & 3.47 & 3.61 & 2.10 & 1.05 & 2.37 & 1.38 & 1.41 & 1.85 & 1.74 & 1.10 & 1.46 & 2.28 & 1.25 & 1.44 & 1.45 & 1.86 \\
      Neusurf~\cite{huang2024neusurf} & 1.35 & 3.25 & 2.5 & 0.80 & 1.21 & 2.35 & 0.77 & 1.19 & 1.20 & 1.05 & 1.05 & 1.21 & 0.41 & 0.80 & 1.08 & 1.35 \\
      SparseRecon~\cite{han2025sparserecon} & 1.26 & 1.46 & 1.39 & 0.71 & 1.20 & 2.38 & 0.70 & 1.23 & 0.92 & 0.80 & 0.94 & 0.77 & 0.44 & 0.83 & 0.91 & 1.06 \\
      SparseCraft~\cite{younes2024sparsecraft} & 2.42 & 2.79 & 2.78 & 0.74 & 1.44 & 2.51 & 1.26 & 1.42 & 1.65 & 1.10 & 1.34 & 5.24 & 0.65 & 0.88 & 1.16 & 1.83 \\
      \hline
      Sparse2DGS~\cite{wu2025sparse2dgs} & 0.81 & 2.10 & 1.25 & 0.78 & 1.22 & 1.24 & 0.92 & 1.20 & 1.01 & 0.81 & 0.82 & 1.48 & 0.52 & 0.90 & 0.92 & 1.07 \\
      VGGS~\cite{xiang2026vggs} & 0.73 & 1.71 & 1.02 & 0.73 & 1.56 & 1.21 & 0.71 & 1.28 & 0.92 & 0.78 & 0.79 & 2.23 & 0.46 & 0.80 & 0.90 & 1.06 \\
      FatesGS~\cite{huang2025fatesgs} & 0.68 & 2.56 & 1.45 & 0.70 & 1.09 & 1.80 & 0.89 & 1.20 & 1.07 & 0.77 & 0.90 & 0.85 & 0.47 & 0.78 & 0.83 & 1.07 \\
      MAtCha~\cite{guedon2025matcha} & 0.89 & 2.77 & 1.42 & 0.85 & 0.94 & 1.37 & 0.86 & 1.23 & 1.49 & 0.93 & 1.17 & 1.00 & 0.55 & 1.02 & 0.91 & 1.16 \\
      DP-GS~\cite{han2026dpgs} & 0.74 & 1.58 & 1.38 & 0.76 & 0.79 & 1.21 & 0.65 & 1.12 & 0.77 & 0.73 & 0.78 & 0.54 & 0.46 & 0.67 & 0.75 & 0.86 \\
      \rowcolor{gray!25}
      UDH & 0.67 & 1.66 & 1.38 & 0.74 & 0.89 & 1.04 & 0.68 & 1.04 & 0.75 & 0.75 & 0.67 & 0.86 & 0.43 & 0.67 & 0.75 & 0.86 \\
      \hline
    \end{tabular}%
  }\par
\end{table*}

%% file: supplement_files/sec_supplement/qual_results.tex
\section{Additional Qualitative Results}
\label{sec:qual_results}

We show some qualitative comparisons of rendered RGB images from \textit{held out test views} and also renderings of the meshes from the same viewpoints in Figures \ref{fig_supp:TnT_nvs_compare_qualitative} and \ref{fig_supp:TnT_mesh_compare_qualitative} for the TnT dataset and Figures \ref{fig_supp:dtu_large_nvs_compare}, \ref{fig_supp:dtu_large_mesh_compare}, \ref{fig_supp:dtu_small_nvs_compare} and \ref{fig_supp:dtu_small_mesh_compare} for small and large-overlap DTU dataset, \textit{illustrating that UDH does not sacrifice rendering quality to obtain better geometry.}

\input{supplement_files/figs_supplement/tnt_nvs}
\input{supplement_files/figs_supplement/tnt_mesh_equal_height}
\input{supplement_files/figs_supplement/dtu_large_nvs}
\input{supplement_files/figs_supplement/dtu_large_mesh_square_crop}
\input{supplement_files/figs_supplement/dtu_small_nvs}
\input{supplement_files/figs_supplement/dtu_small_mesh}

%% file: supplement_files/figs_supplement/tnt_nvs.tex
\newcommand\quartlwrend{0.17\linewidth}
\renewcommand\rotvert{0.25cm}
\clearpage
\begin{figure*}[tb]
    \centering
    \textbf{Novel View Synthesis}\\[3pt]
    \setlength{\tabcolsep}{2pt}
    \renewcommand{\arraystretch}{1}
    \begin{tabular}{@{}lccccc@{}}
        
        \rotatebox{90}{\hspace{\rotvert} GT} &
        \includegraphics[width=\quartlwrend]{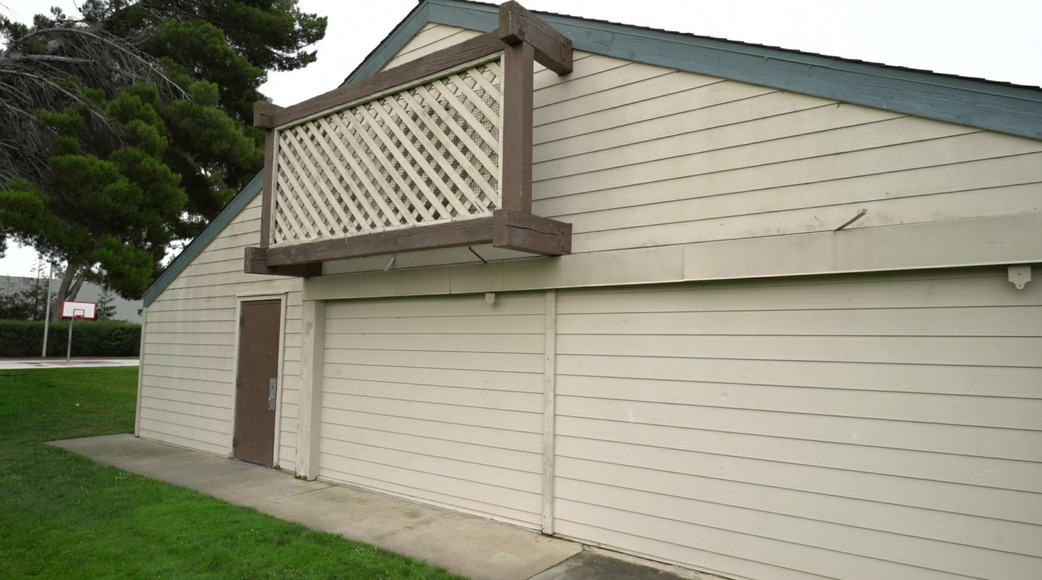} &
        \includegraphics[width=\quartlwrend]{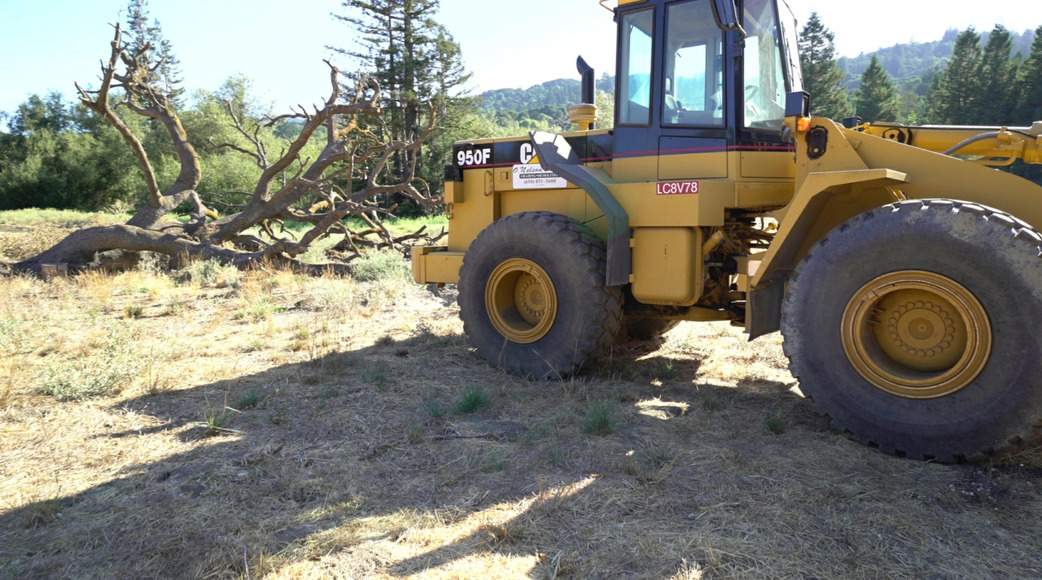} &
        \includegraphics[width=\quartlwrend]{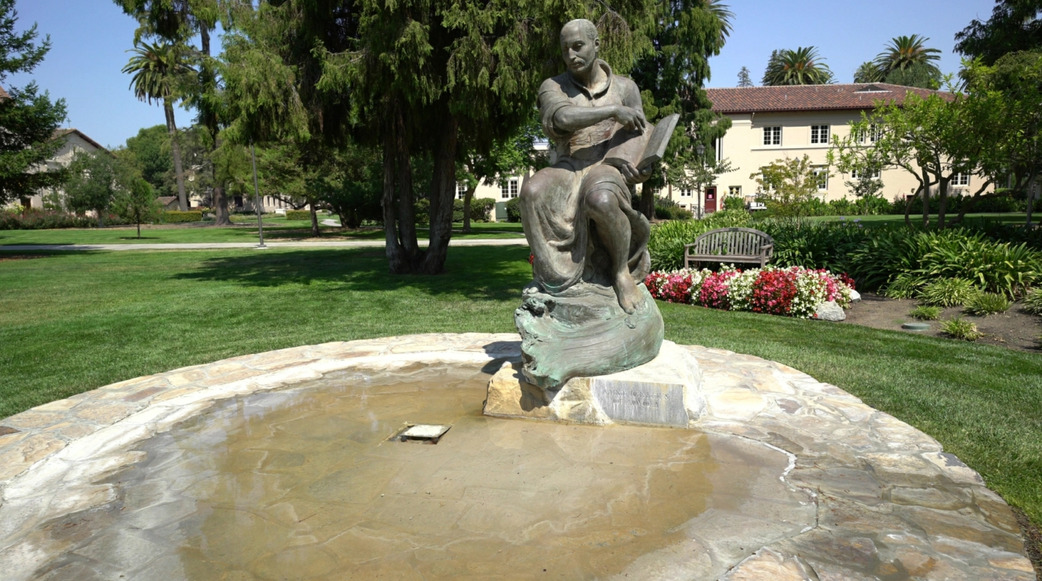} &
        \includegraphics[width=\quartlwrend]{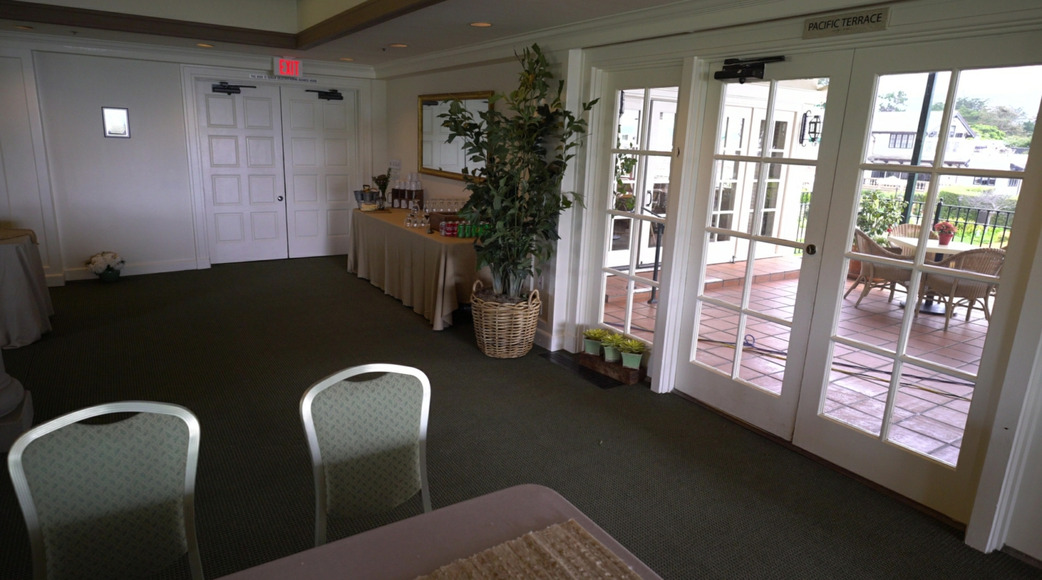} &
        \includegraphics[width=\quartlwrend]{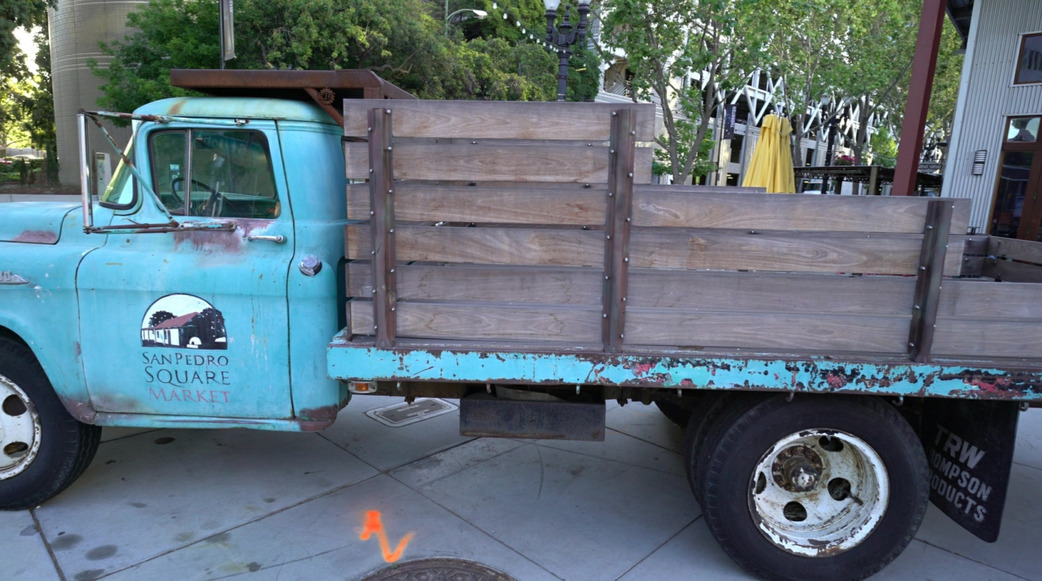} \\

        \rotatebox{90}{\hspace{\rotvert} PGSR} &
        \includegraphics[width=\quartlwrend]{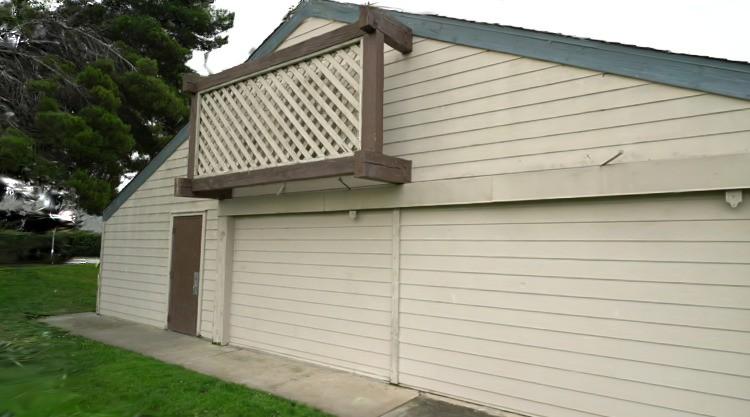} &
        \includegraphics[width=\quartlwrend]{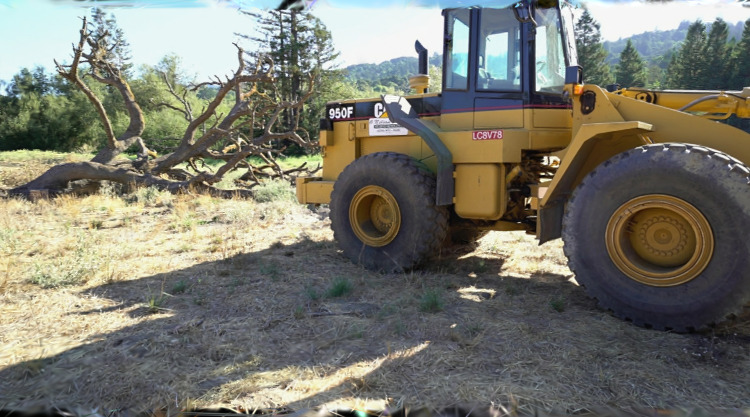} &
        \includegraphics[width=\quartlwrend]{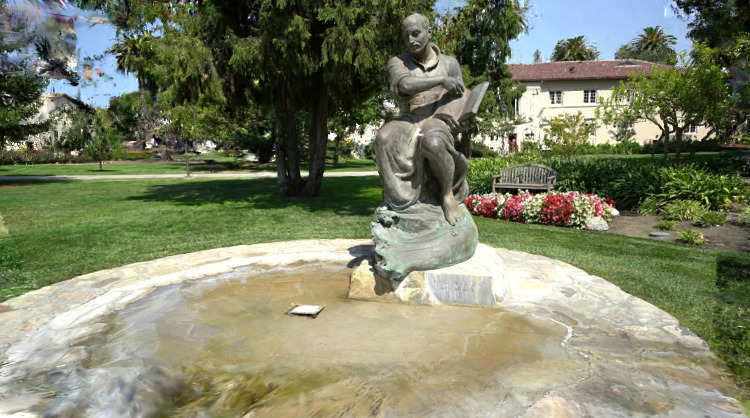} &
        \includegraphics[width=\quartlwrend]{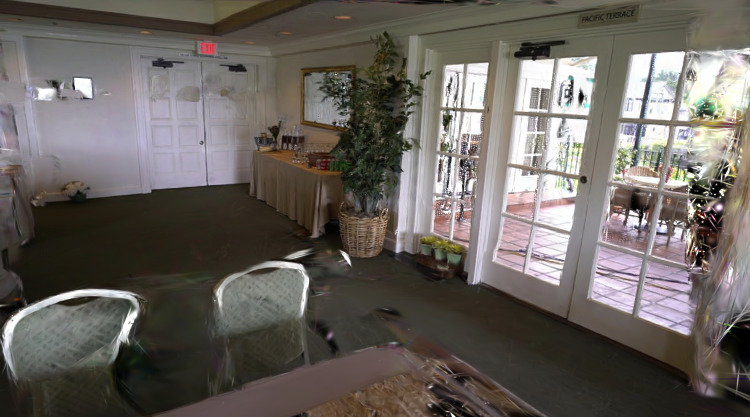} &
        \includegraphics[width=\quartlwrend]{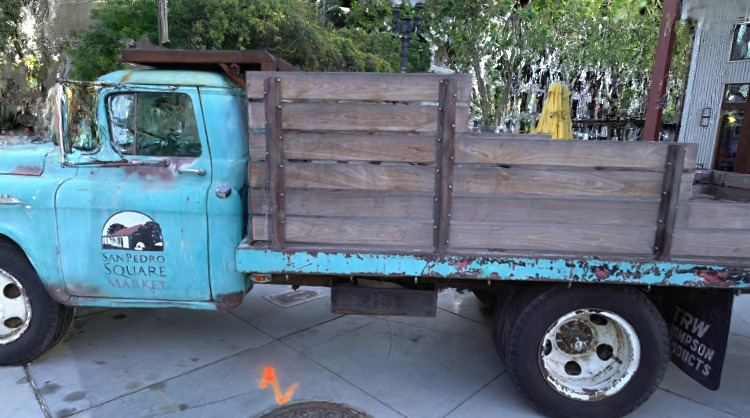} \\

        \rotatebox{90}{\hspace{\rotvert} FatesGS} &
        \includegraphics[width=\quartlwrend]{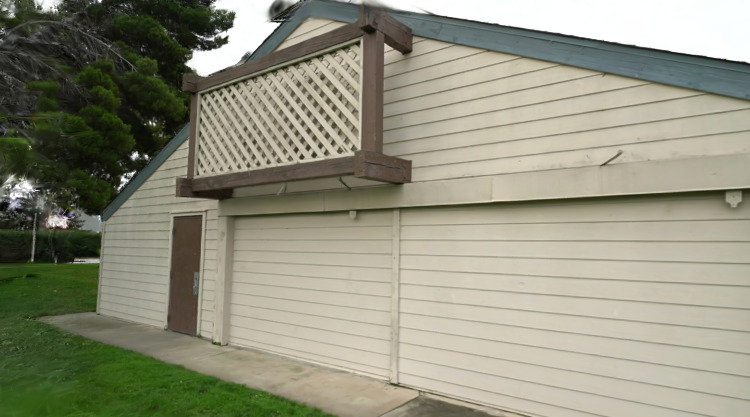} &
        \includegraphics[width=\quartlwrend]{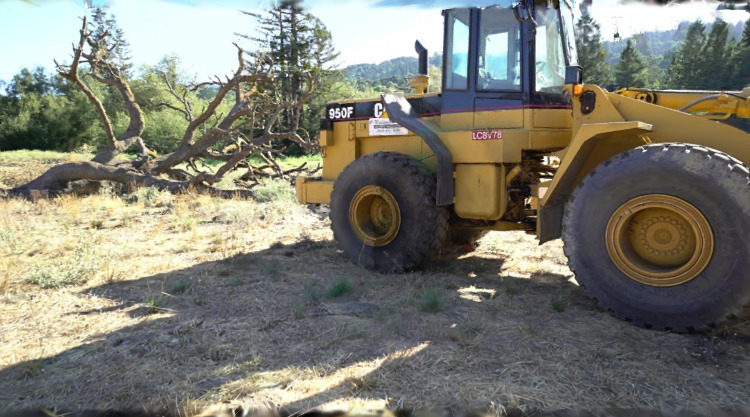} &
        \includegraphics[width=\quartlwrend]{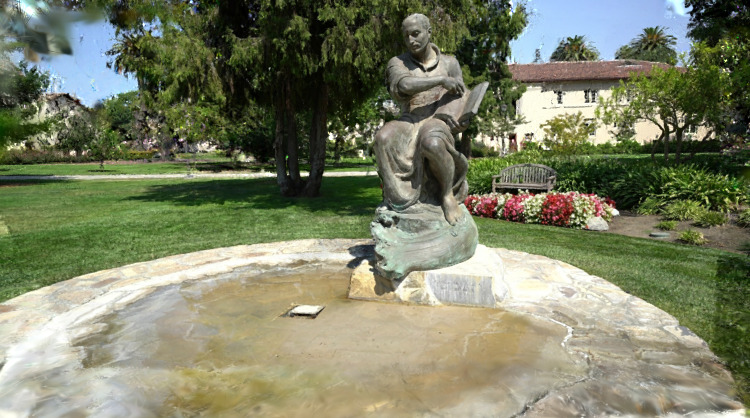} &
        \includegraphics[width=\quartlwrend]{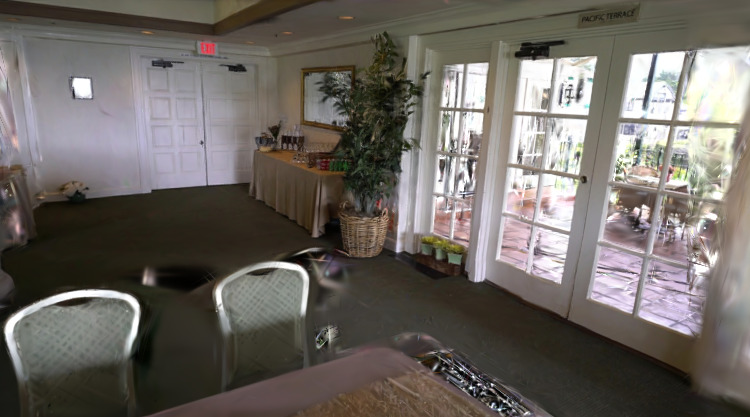} &
        \includegraphics[width=\quartlwrend]{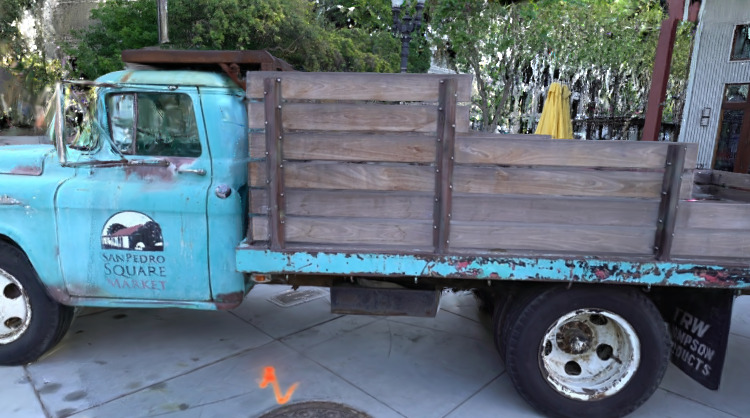} \\

        \rotatebox{90}{\hspace{\rotvert} VGGS} &
        \includegraphics[width=\quartlwrend]{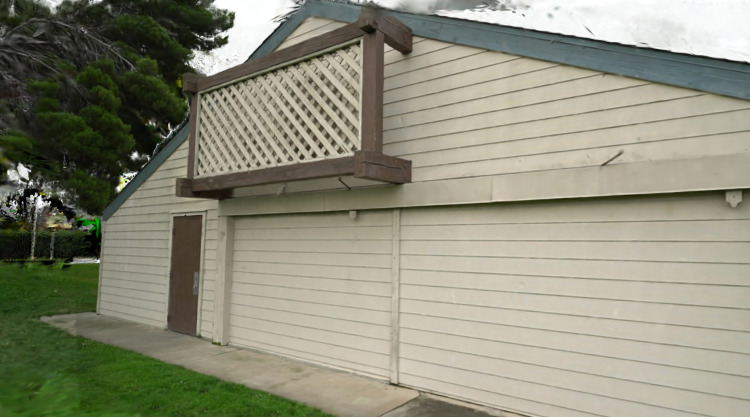} &
        \includegraphics[width=\quartlwrend]{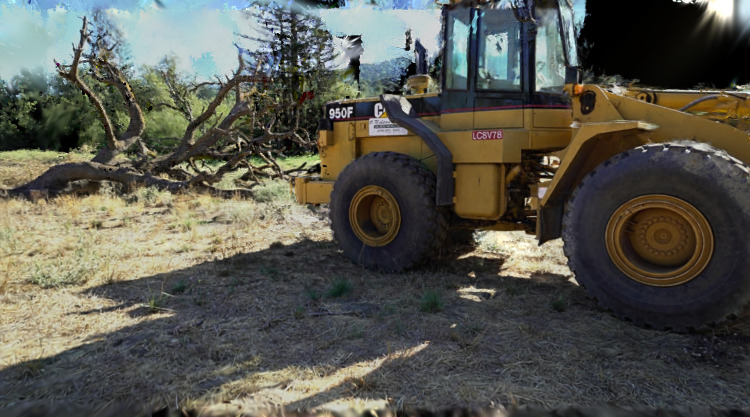} &
        \includegraphics[width=\quartlwrend]{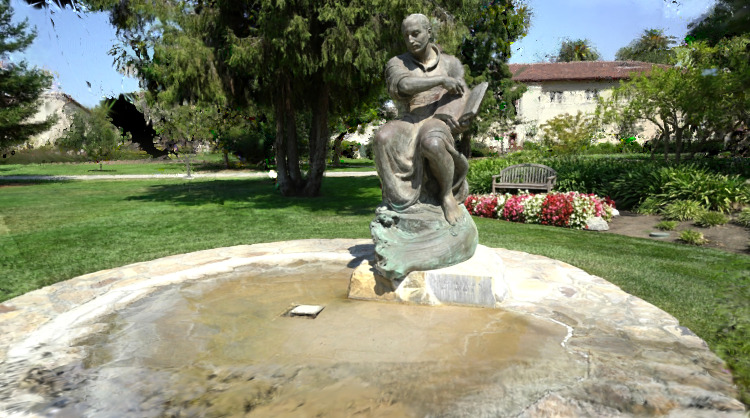} &
        \includegraphics[width=\quartlwrend]{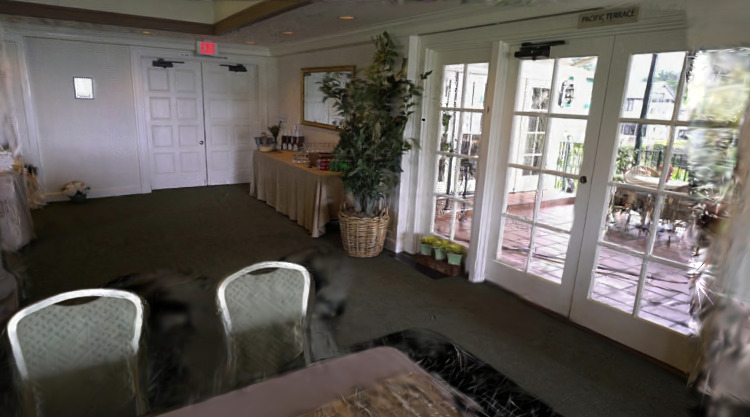} &
        \includegraphics[width=\quartlwrend]{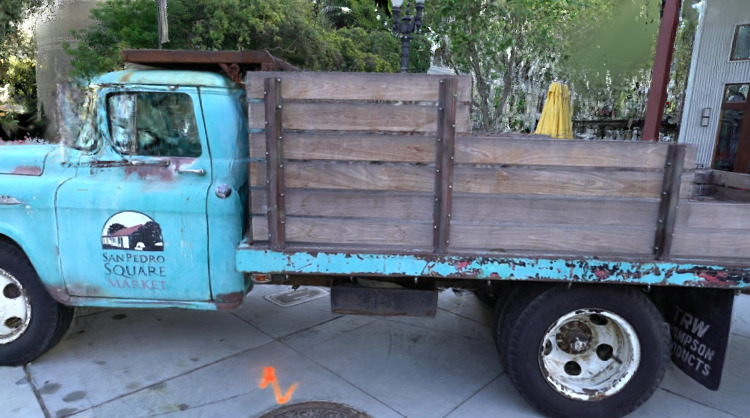} \\

        \rotatebox{90}{\hspace{\rotvert} MAtCha} &
        \includegraphics[width=\quartlwrend]{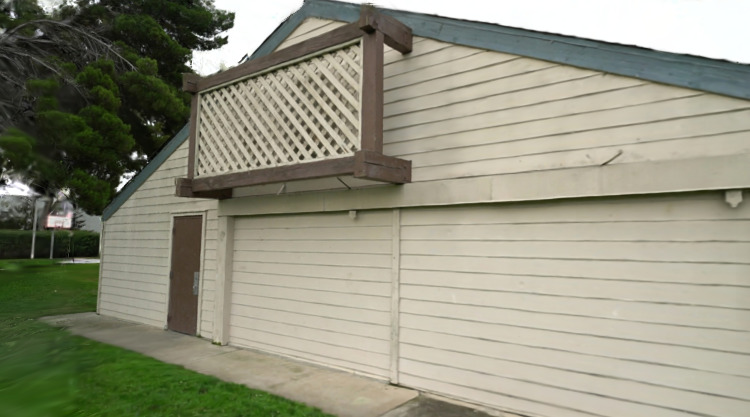} &
        \includegraphics[width=\quartlwrend]{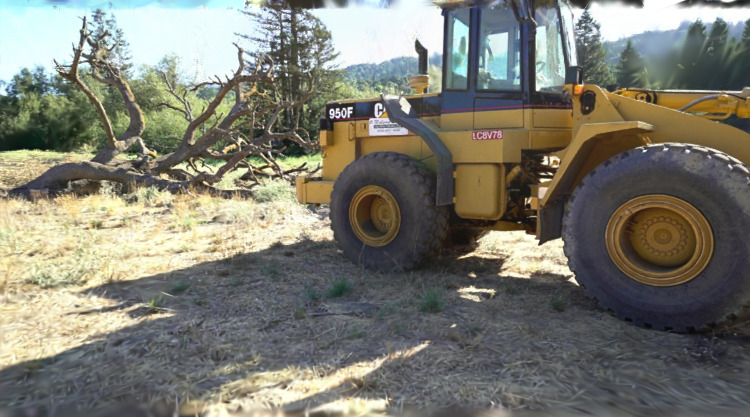} &
        \includegraphics[width=\quartlwrend]{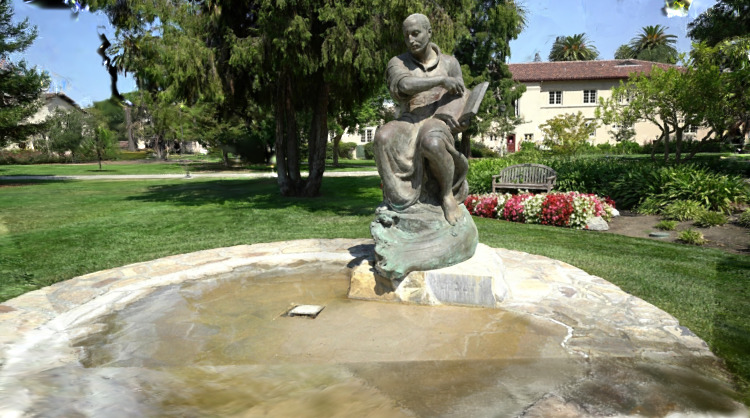} &
        \includegraphics[width=\quartlwrend]{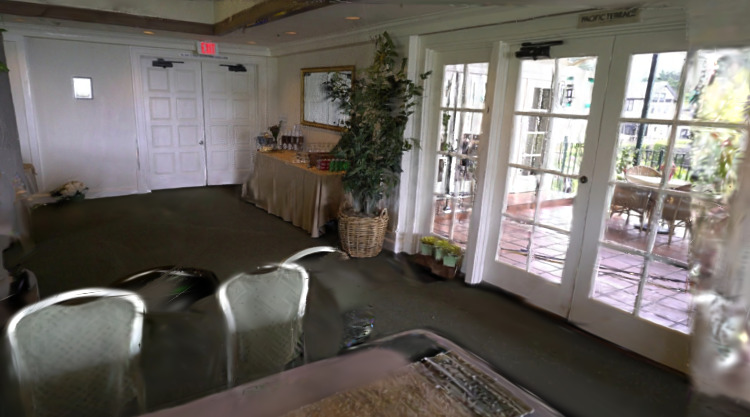} &
        \includegraphics[width=\quartlwrend]{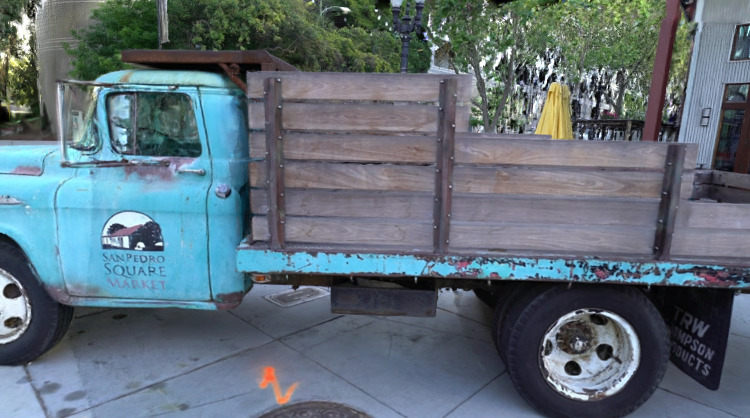} \\

        \rotatebox{90}{\hspace{\rotvert} DP-GS} &
        \includegraphics[width=\quartlwrend]{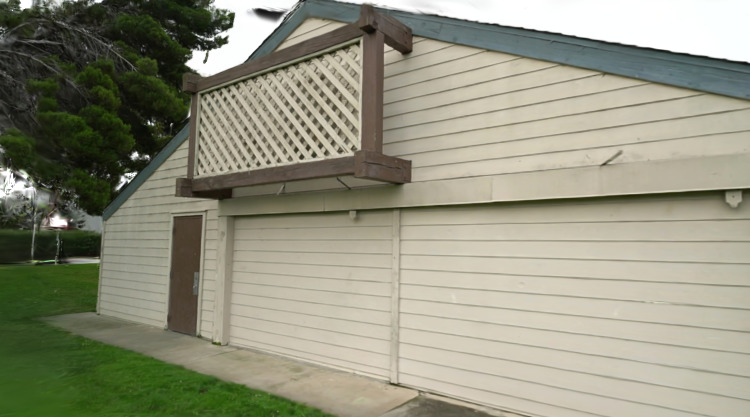} &
        \includegraphics[width=\quartlwrend]{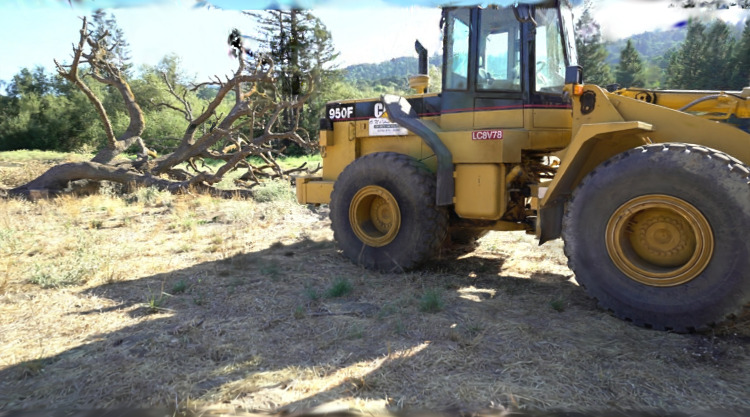} &
        \includegraphics[width=\quartlwrend]{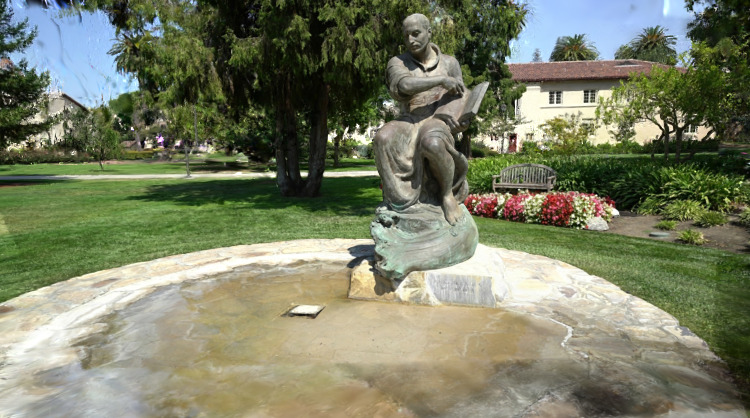} &
        \includegraphics[width=\quartlwrend]{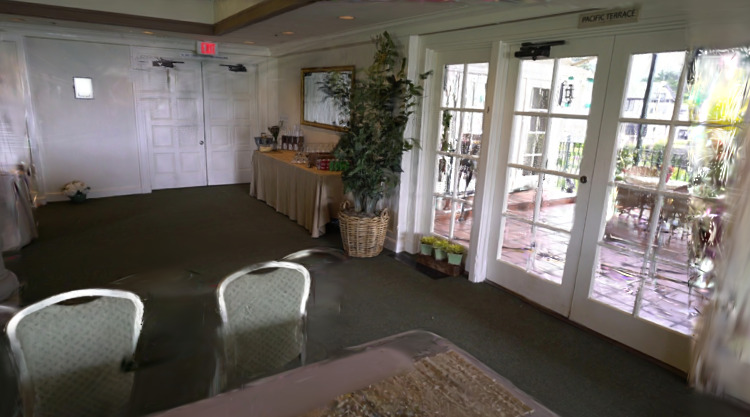} &
        \includegraphics[width=\quartlwrend]{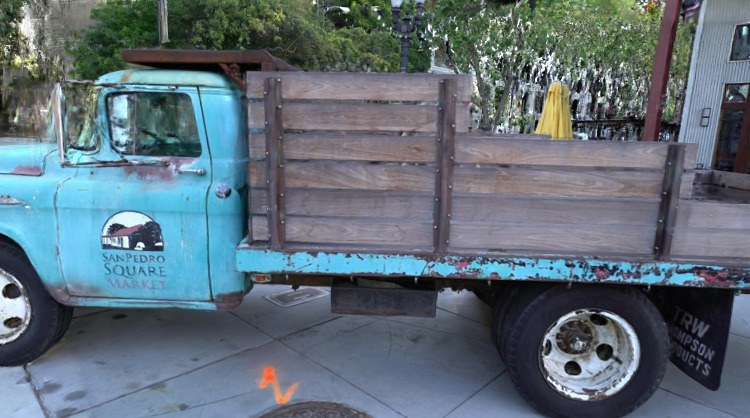} \\

        \rotatebox{90}{\hspace{\rotvert} UDH} &
        \includegraphics[width=\quartlwrend]{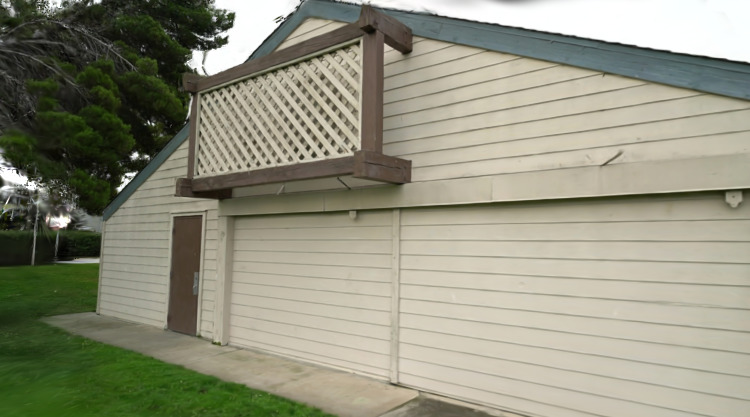} &
        \includegraphics[width=\quartlwrend]{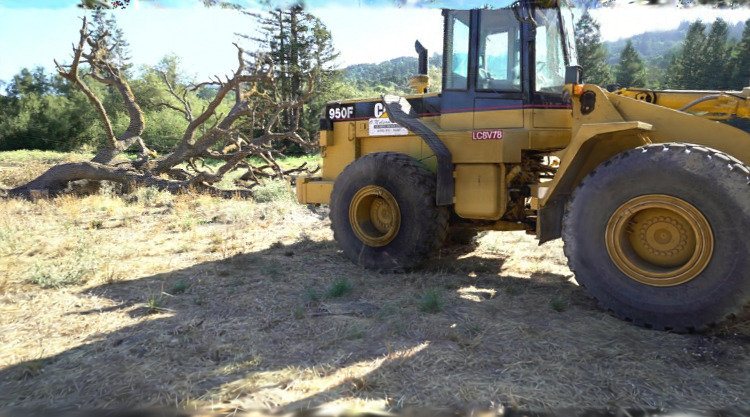} &
        \includegraphics[width=\quartlwrend]{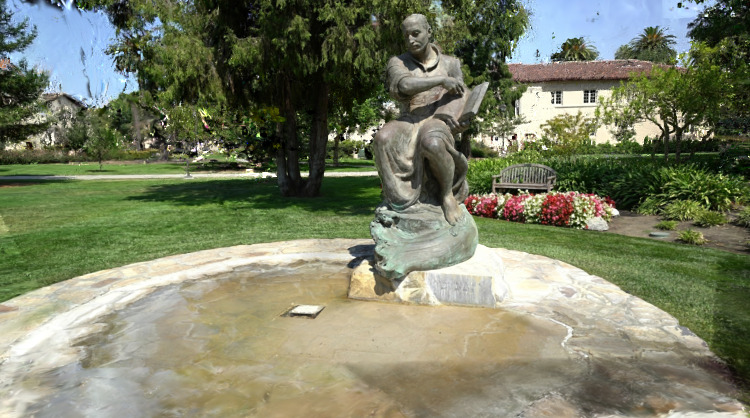} &
        \includegraphics[width=\quartlwrend]{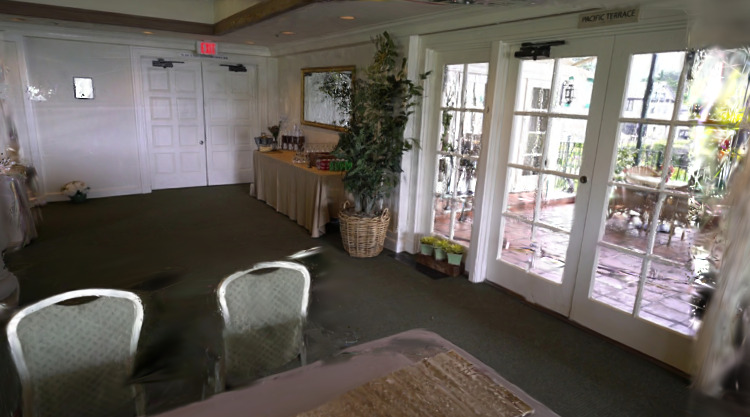} &
        \includegraphics[width=\quartlwrend]{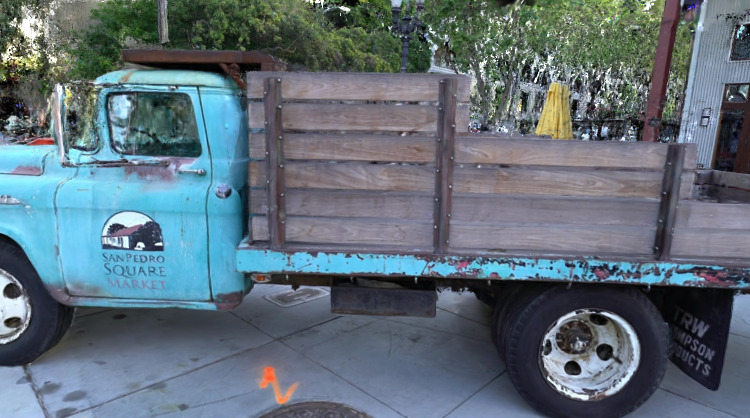} \\

        \end{tabular}
    \caption{Qualitative comparison of RGB renderings between UDH and the  baselines on the TnT dataset on test views. 
    Differences across the top-performing methods are small and hard to see.}
    \label{fig_supp:TnT_nvs_compare_qualitative}
\end{figure*}
\clearpage

%% file: supplement_files/figs_supplement/tnt_mesh_equal_height.tex
\renewcommand\quartlwrend{0.17\linewidth}
\renewcommand\rotvert{0.42cm}
\providecommand\tntrowh{}\renewcommand\tntrowh{0.121\linewidth}
\clearpage
\begin{figure*}[tb]
    \centering
    \textbf{Surface Reconstruction}\\[3pt]
    \setlength{\tabcolsep}{2pt}
    \renewcommand{\arraystretch}{1}
    \begin{tabular}{@{}lccccc@{}}
        
        \rotatebox{90}{\hspace{\rotvert} GT} &
        \includegraphics[height=\tntrowh]{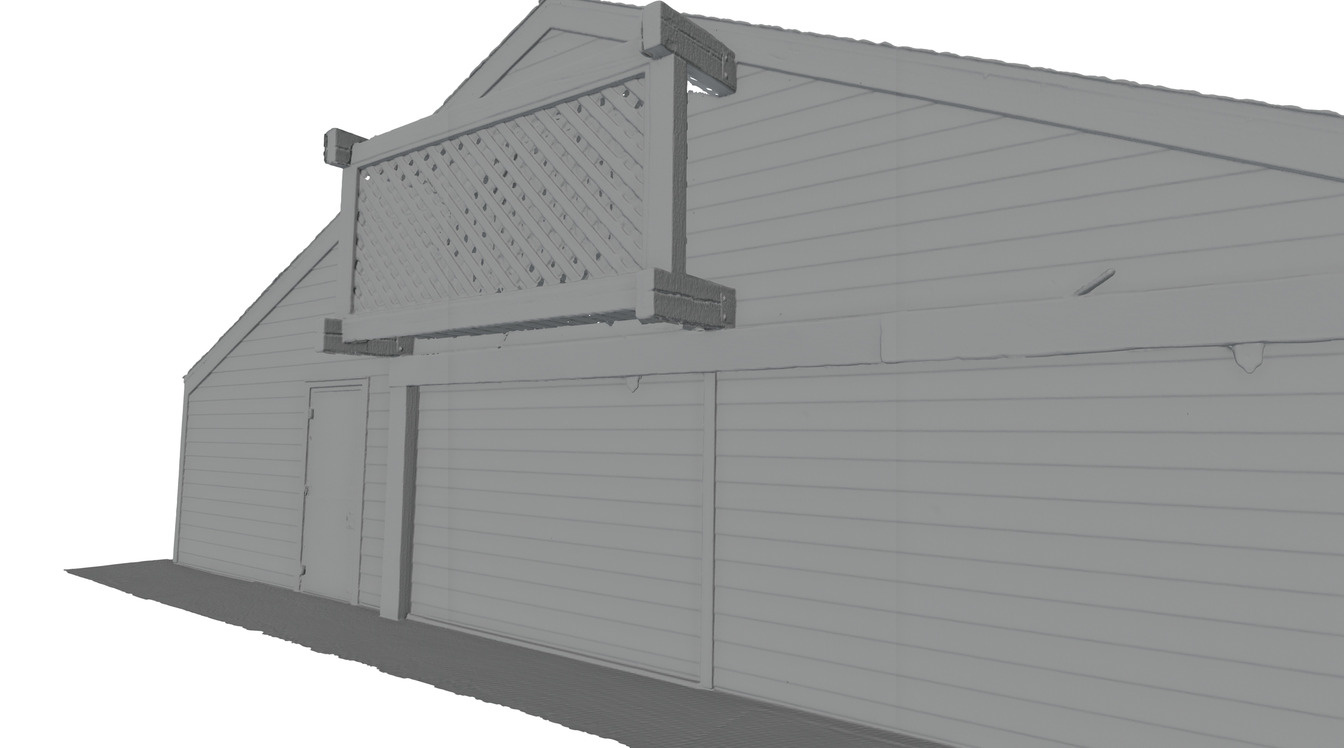} &
        \includegraphics[height=\tntrowh, trim={750 0 0 0}, clip]{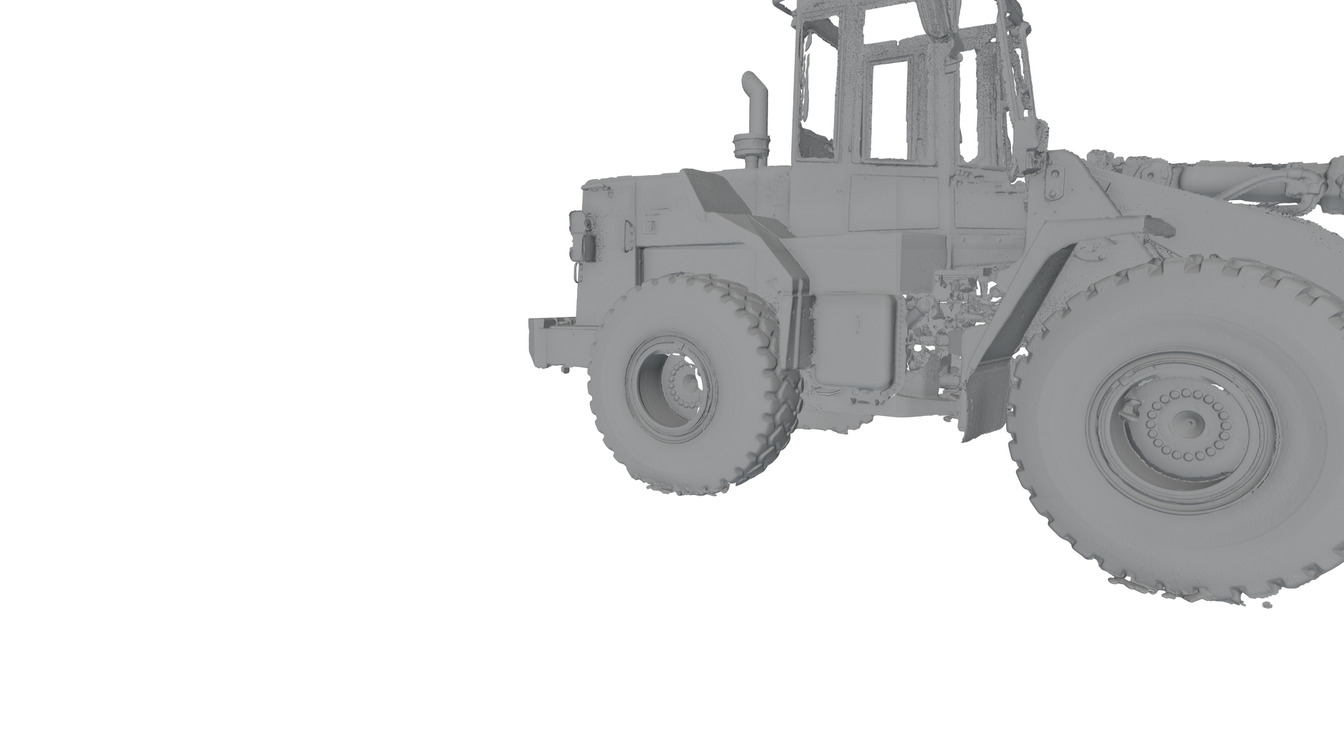} &
        \includegraphics[height=\tntrowh, trim={736 0 258 0}, clip]{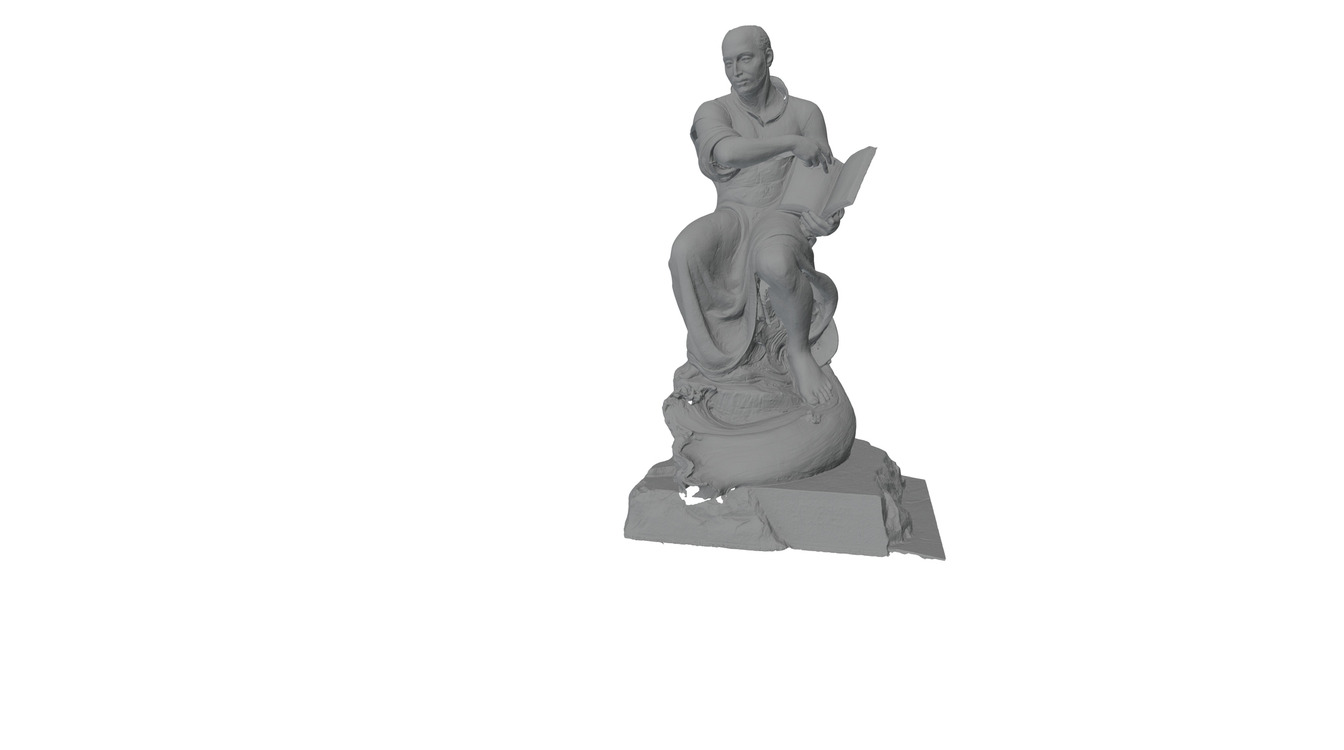} &
        \includegraphics[height=\tntrowh]{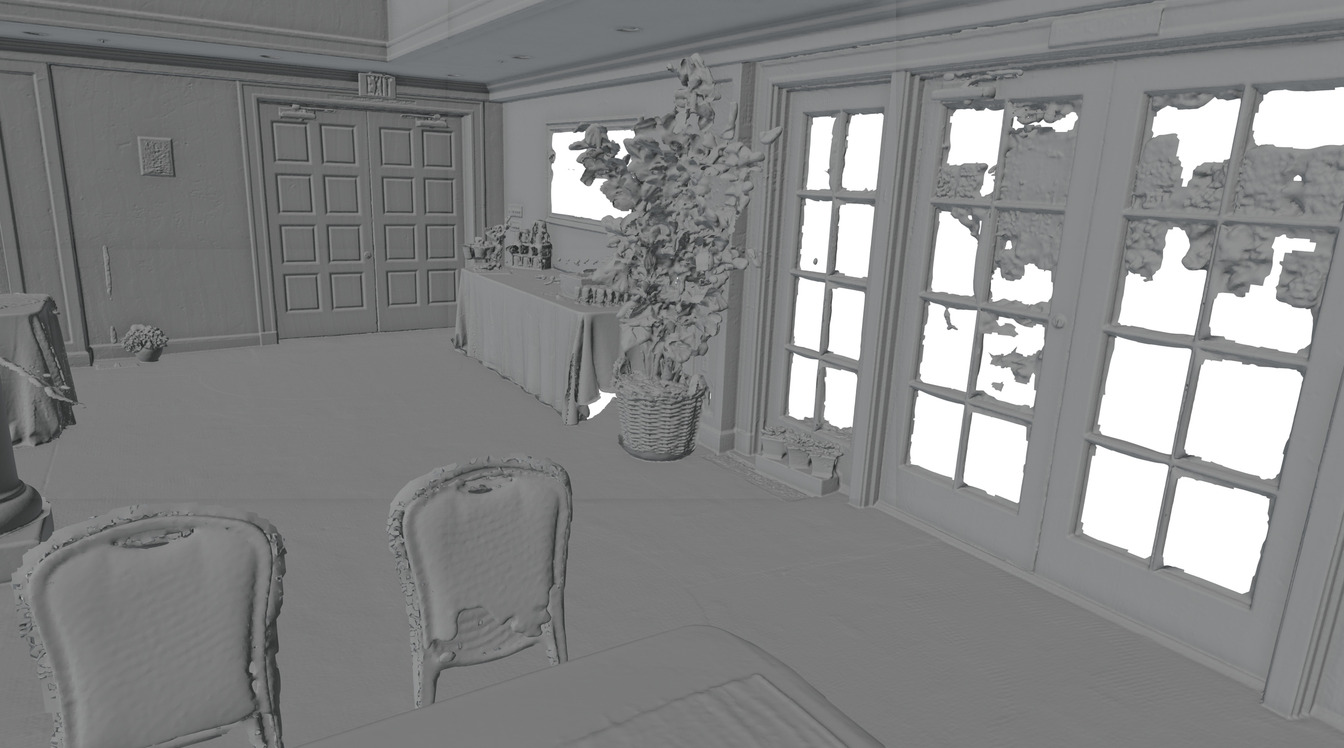} &
        \includegraphics[height=\tntrowh]{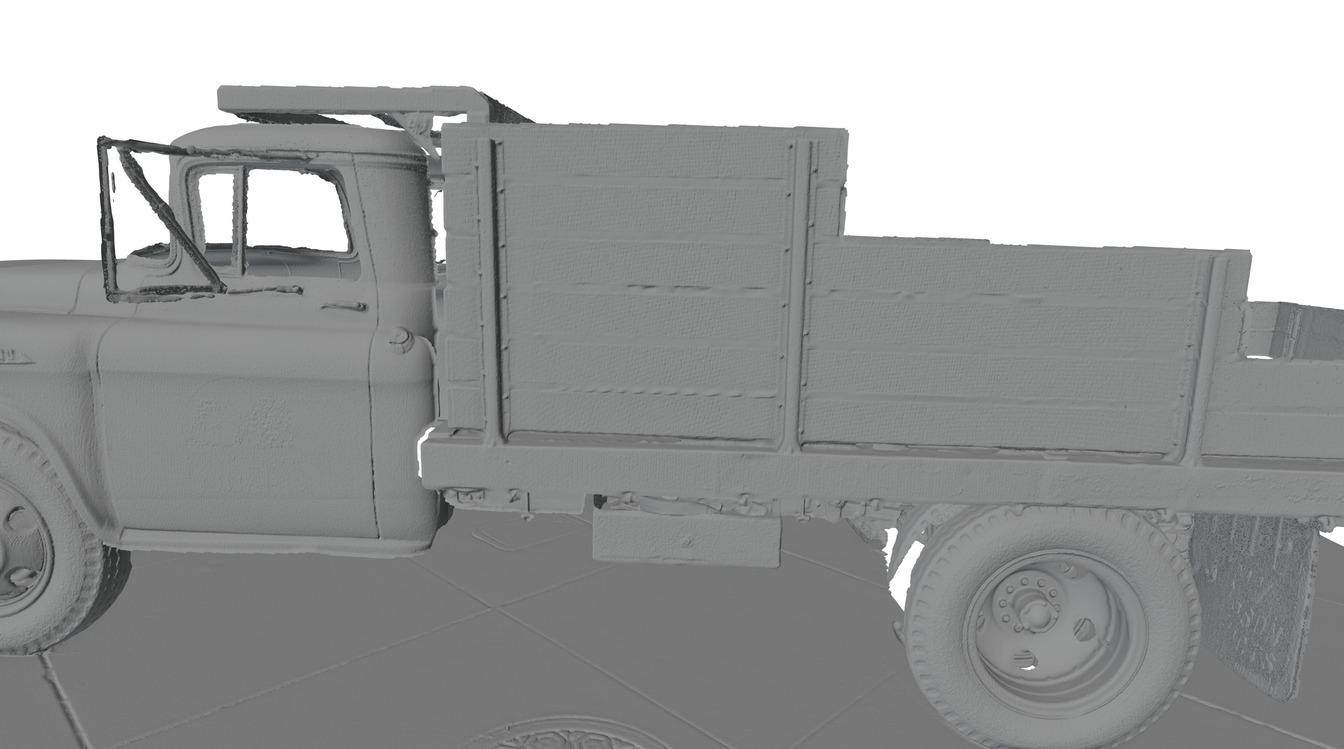} \\

        \rotatebox{90}{\hspace{\rotvert} PGSR} &
        \includegraphics[height=\tntrowh]{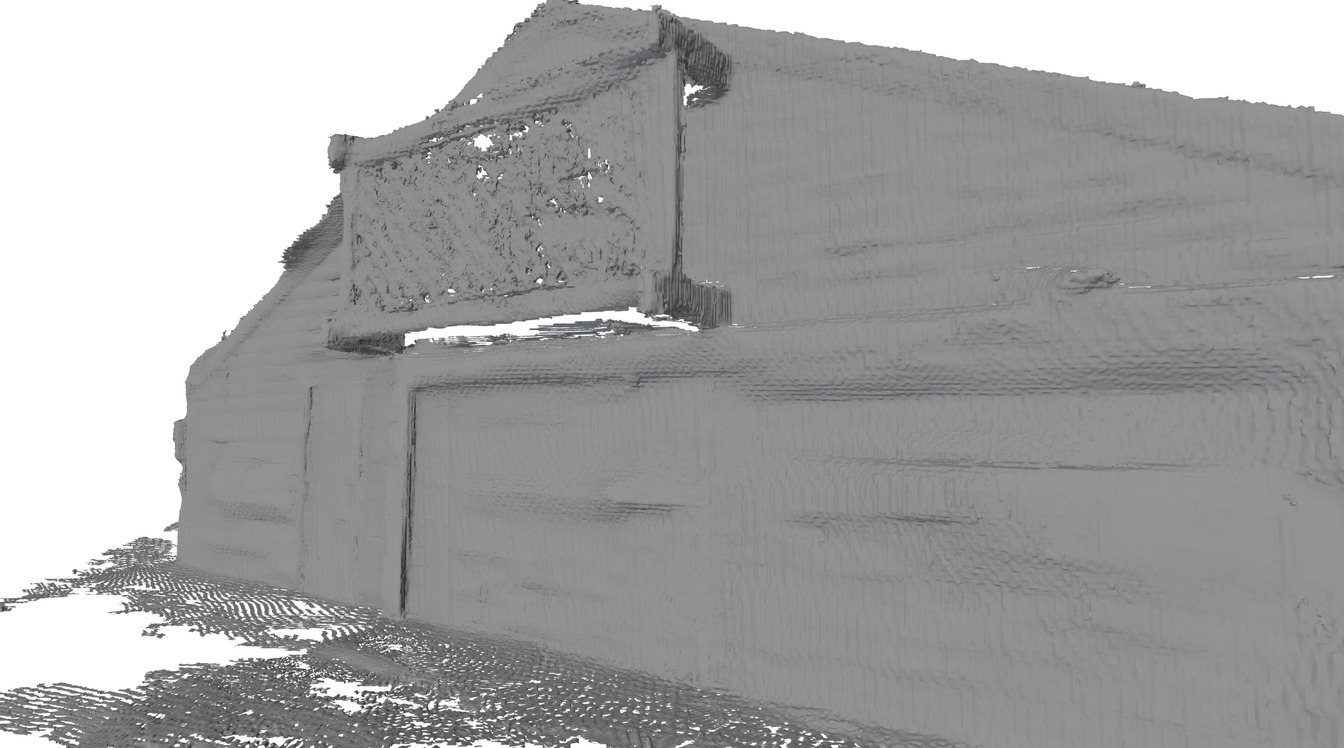} &
        \includegraphics[height=\tntrowh, trim={750 0 0 0}, clip]{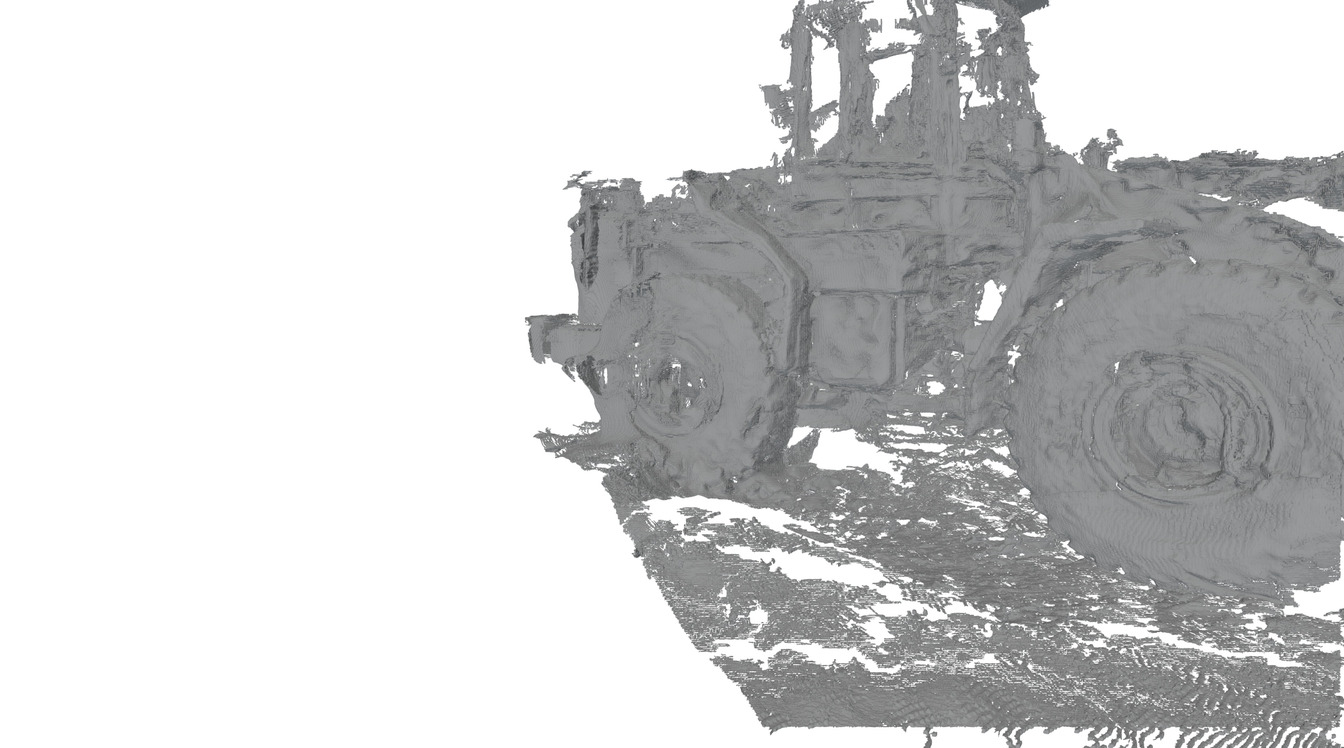} &
        \includegraphics[height=\tntrowh, trim={736 0 258 0}, clip]{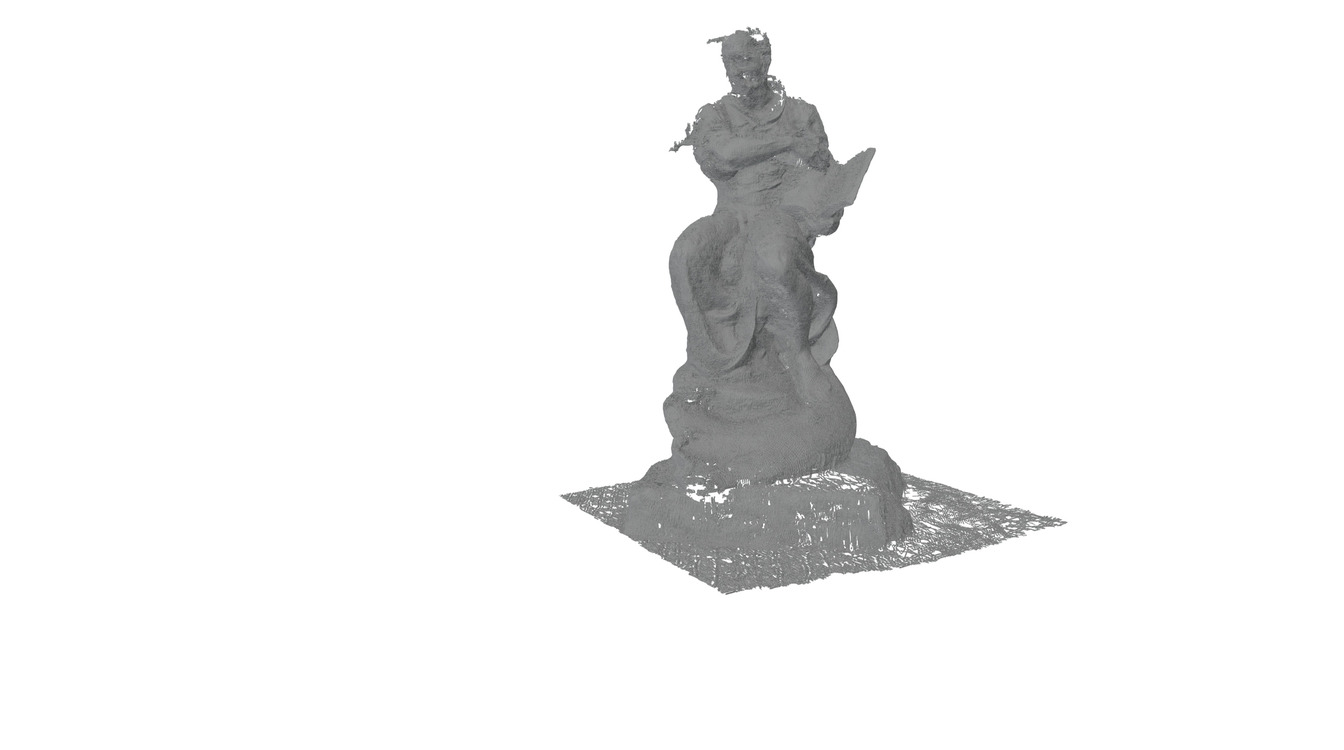} &
        \includegraphics[height=\tntrowh]{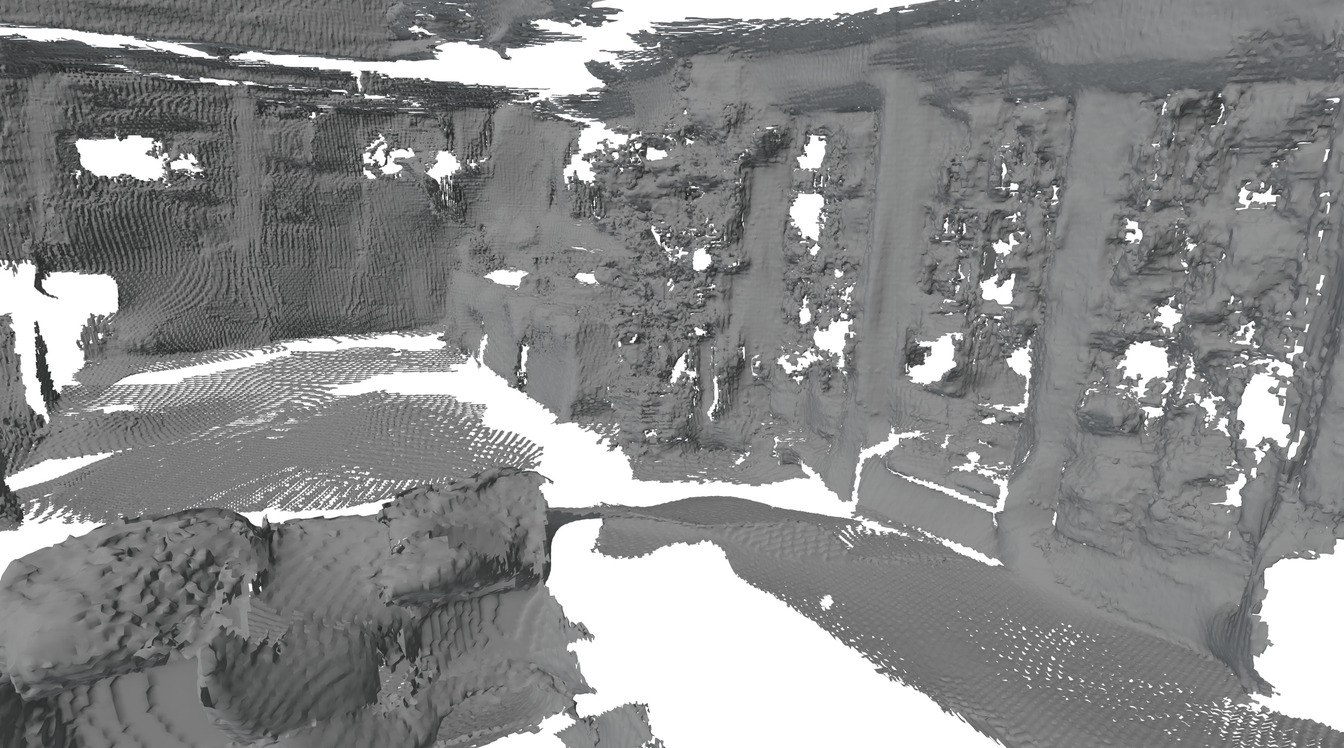} &
        \includegraphics[height=\tntrowh]{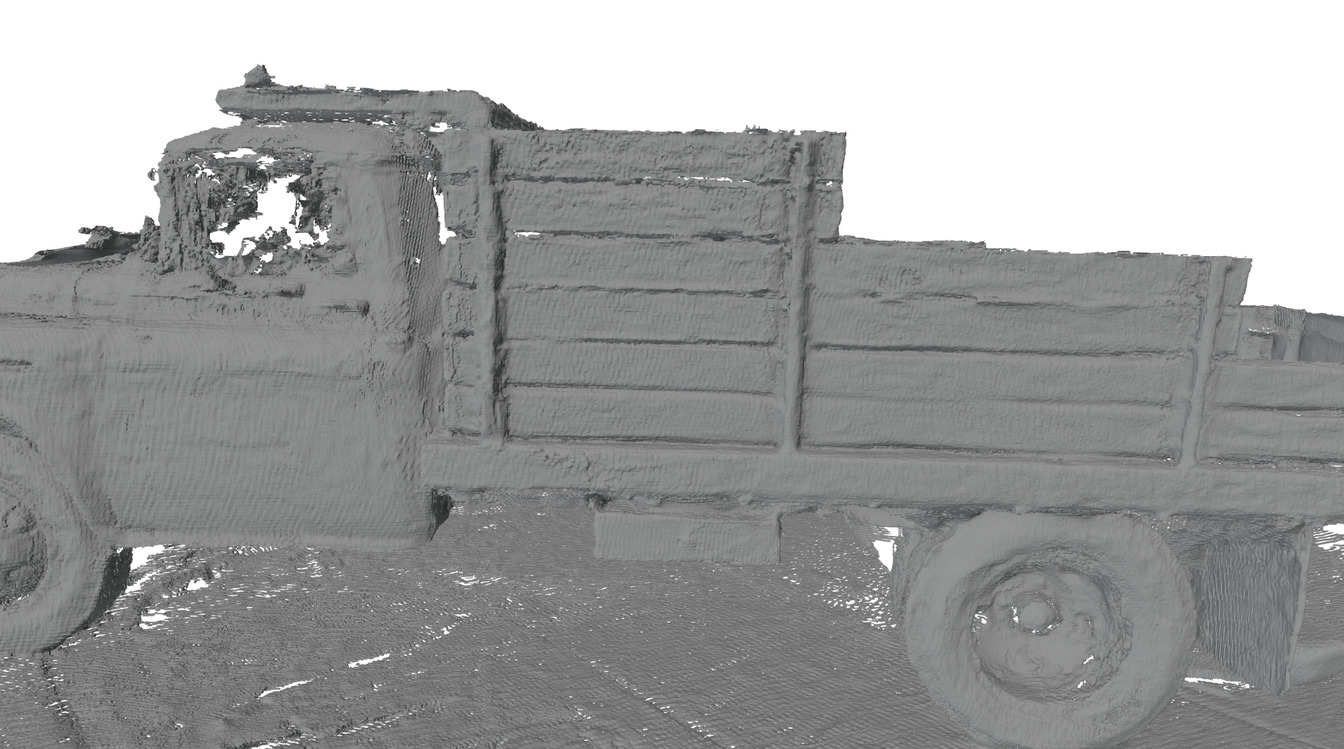} \\

        \rotatebox{90}{\hspace{\rotvert} FatesGS} &
        \includegraphics[height=\tntrowh]{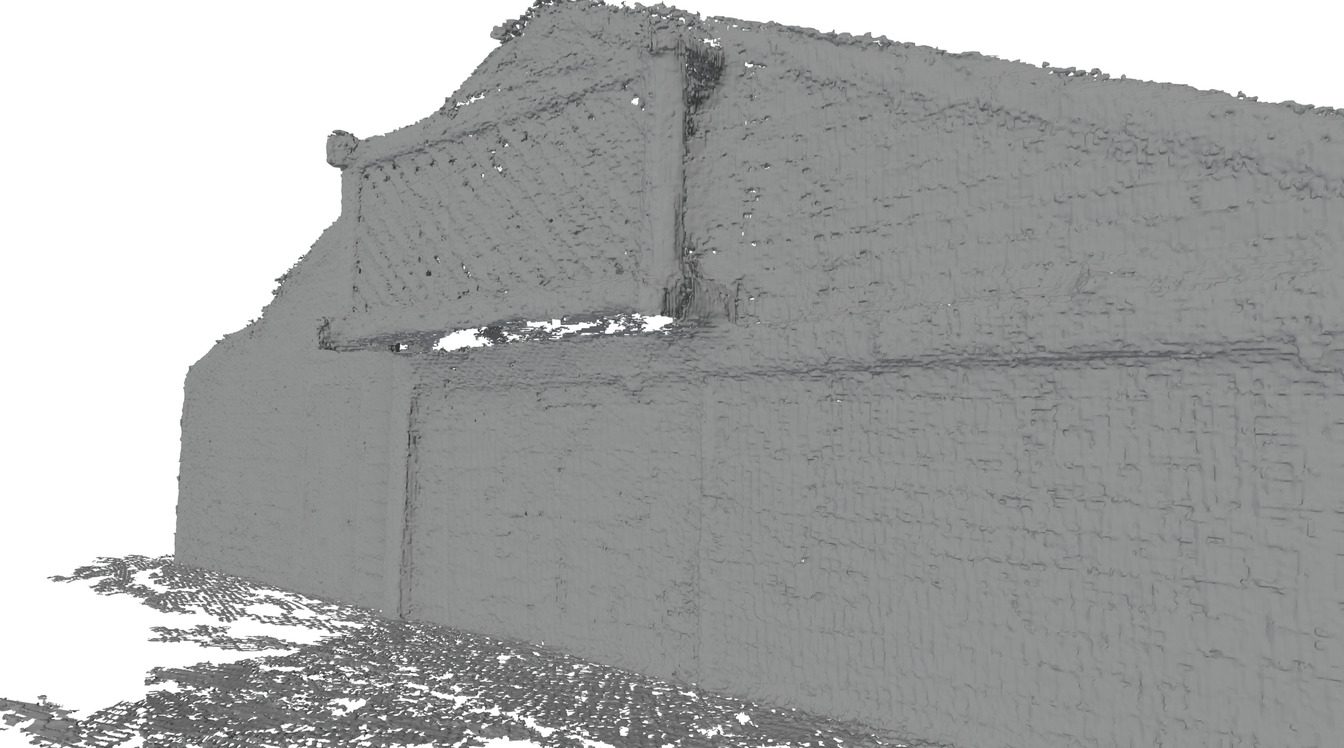} &
        \includegraphics[height=\tntrowh, trim={750 0 0 0}, clip]{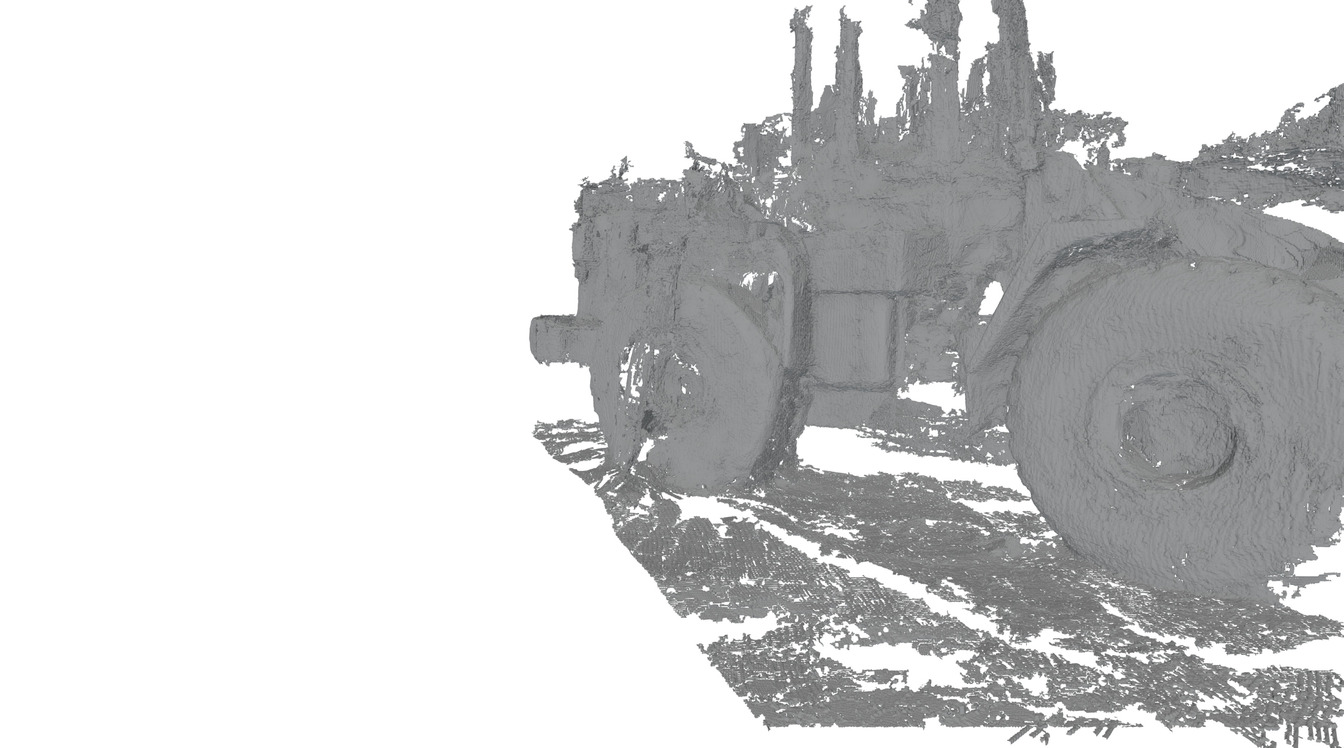} &
        \includegraphics[height=\tntrowh, trim={736 0 258 0}, clip]{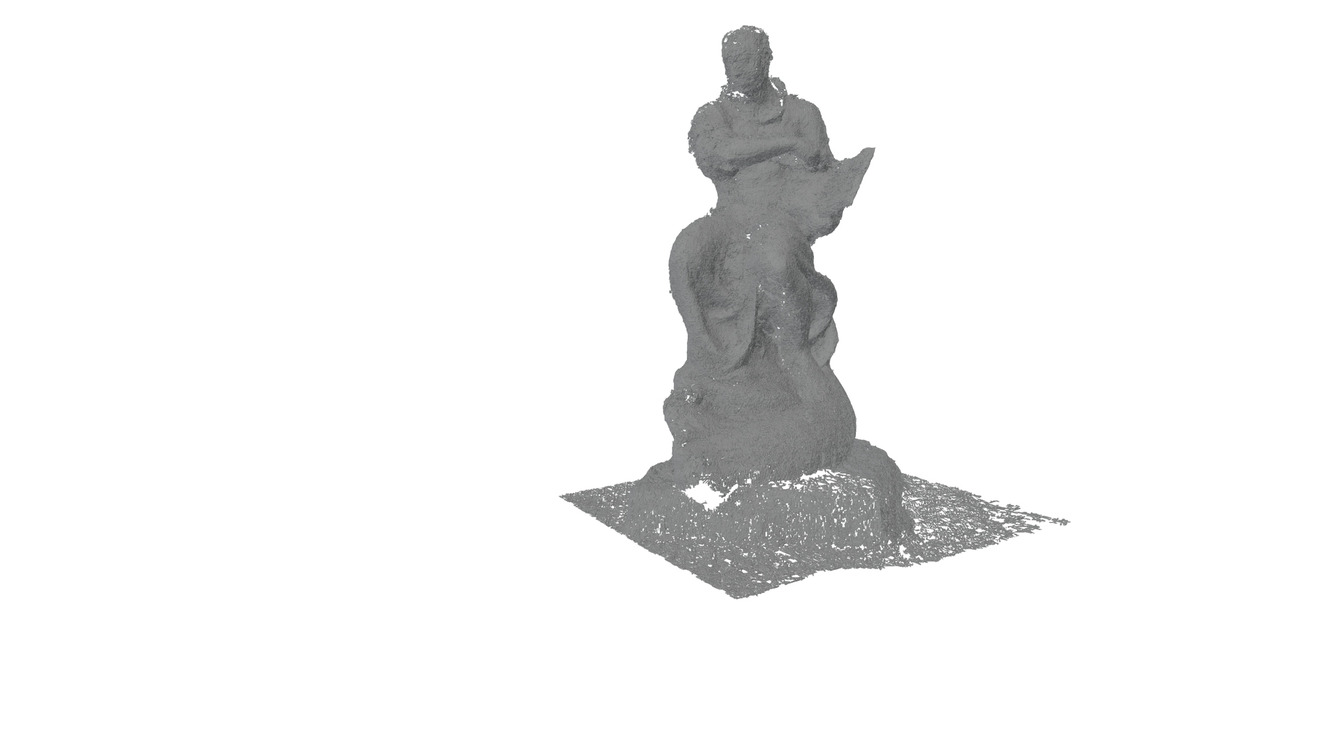} &
        \includegraphics[height=\tntrowh]{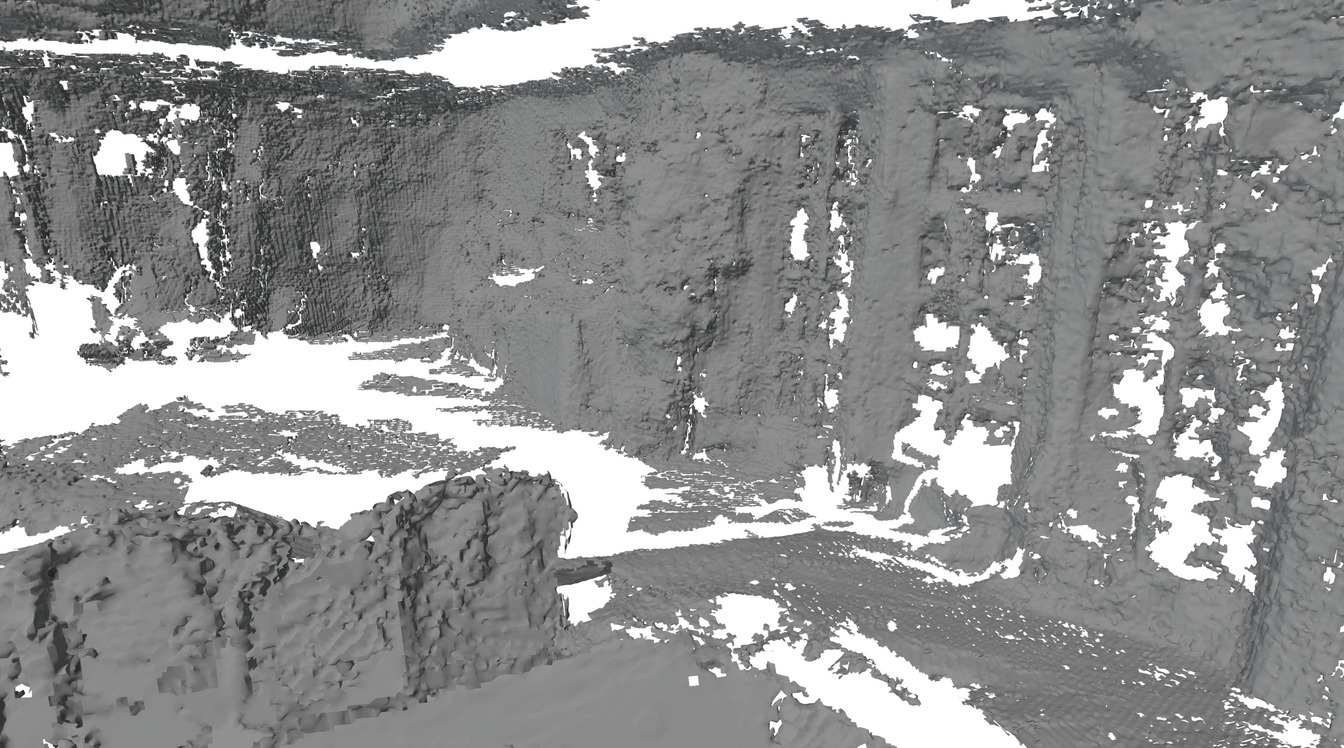} &
        \includegraphics[height=\tntrowh]{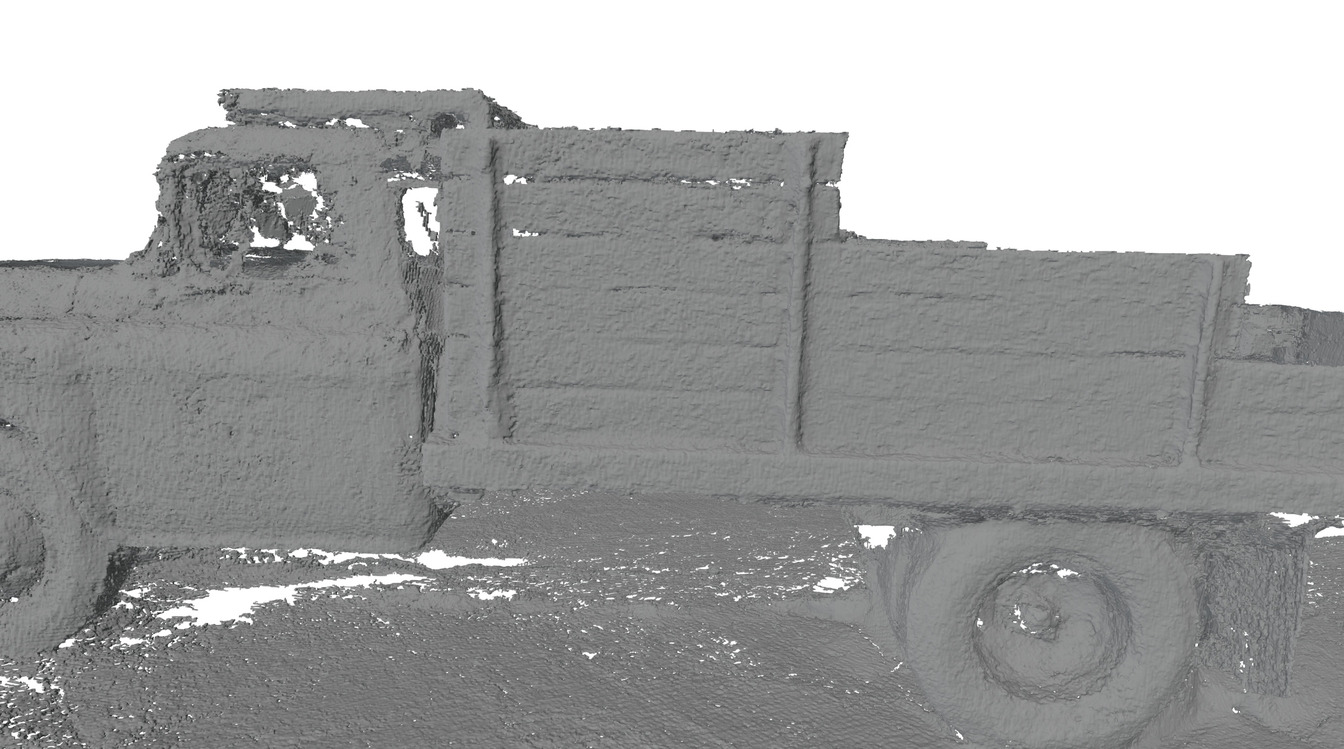} \\

        \rotatebox{90}{\hspace{\rotvert} VGGS} &
        \includegraphics[height=\tntrowh]{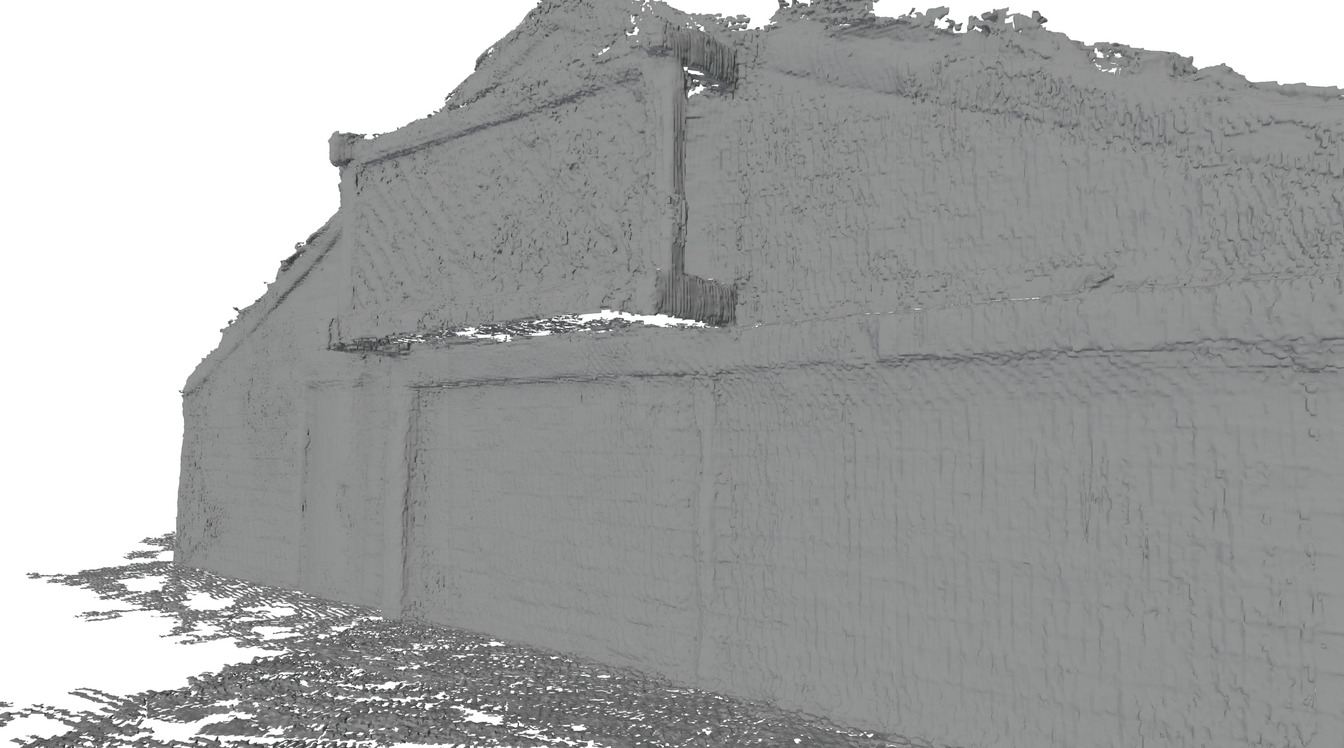} &
        \includegraphics[height=\tntrowh, trim={750 0 0 0}, clip]{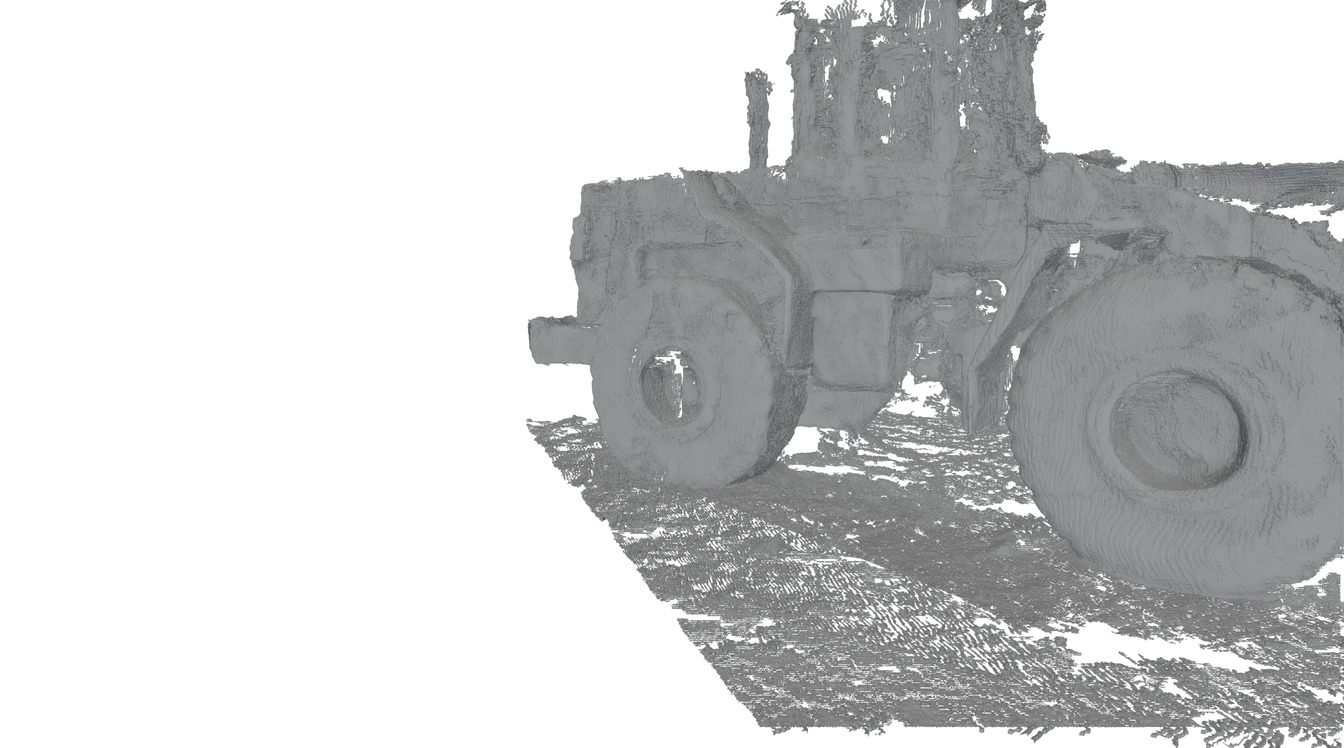} &
        \includegraphics[height=\tntrowh, trim={736 0 258 0}, clip]{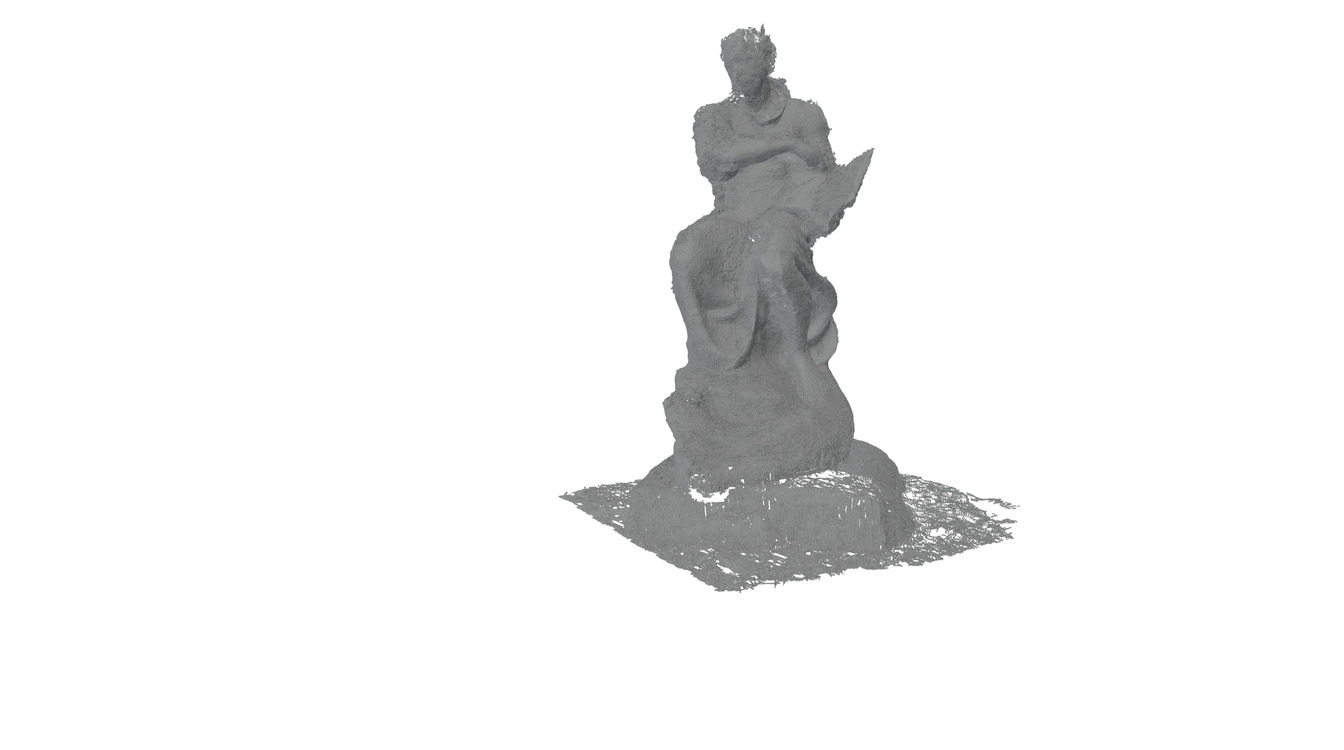} &
        \includegraphics[height=\tntrowh]{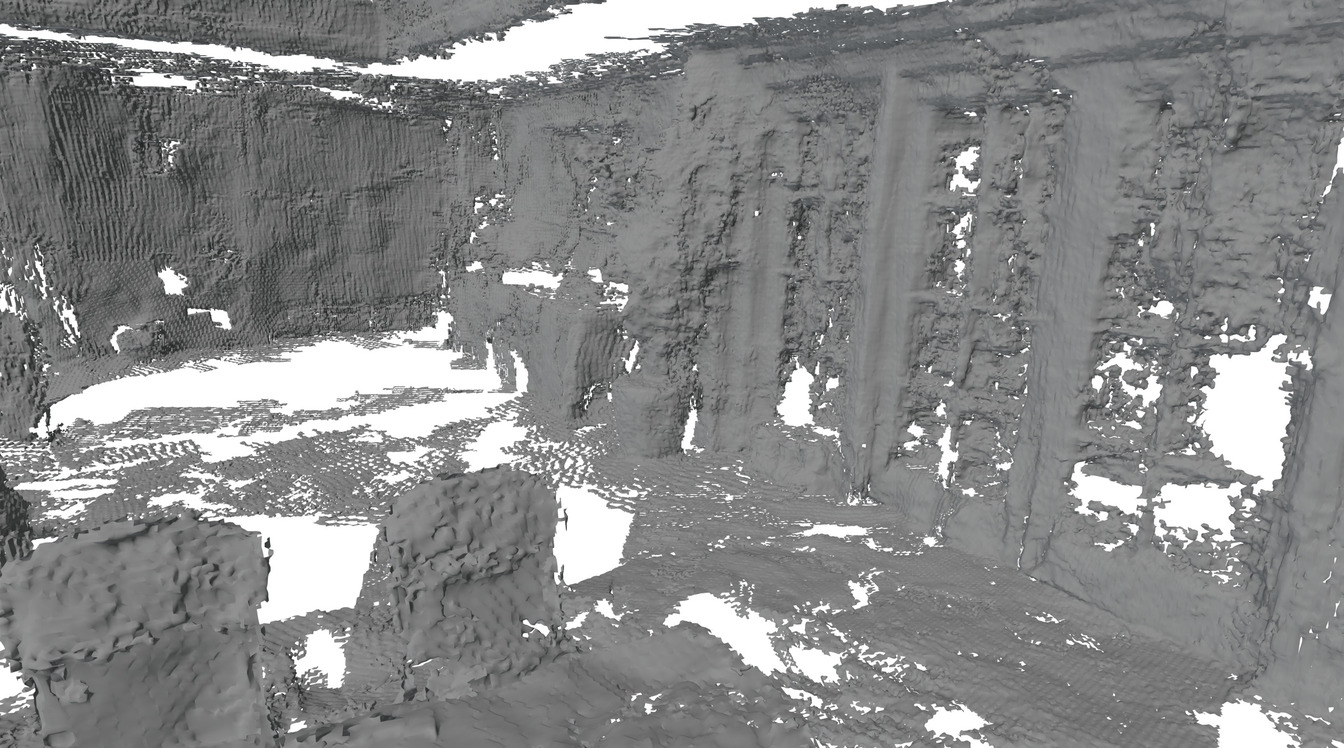} &
        \includegraphics[height=\tntrowh]{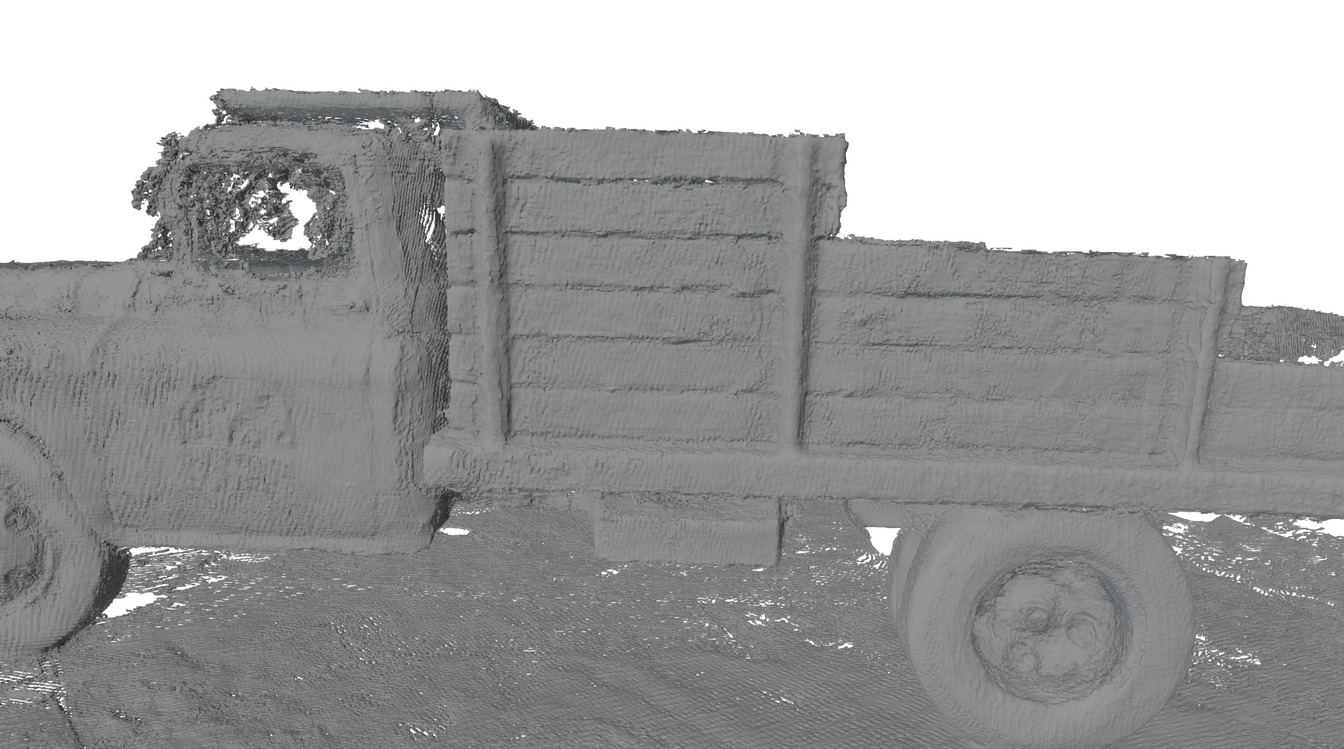} \\

        \rotatebox{90}{\hspace{\rotvert} MAtCha} &
        \includegraphics[height=\tntrowh]{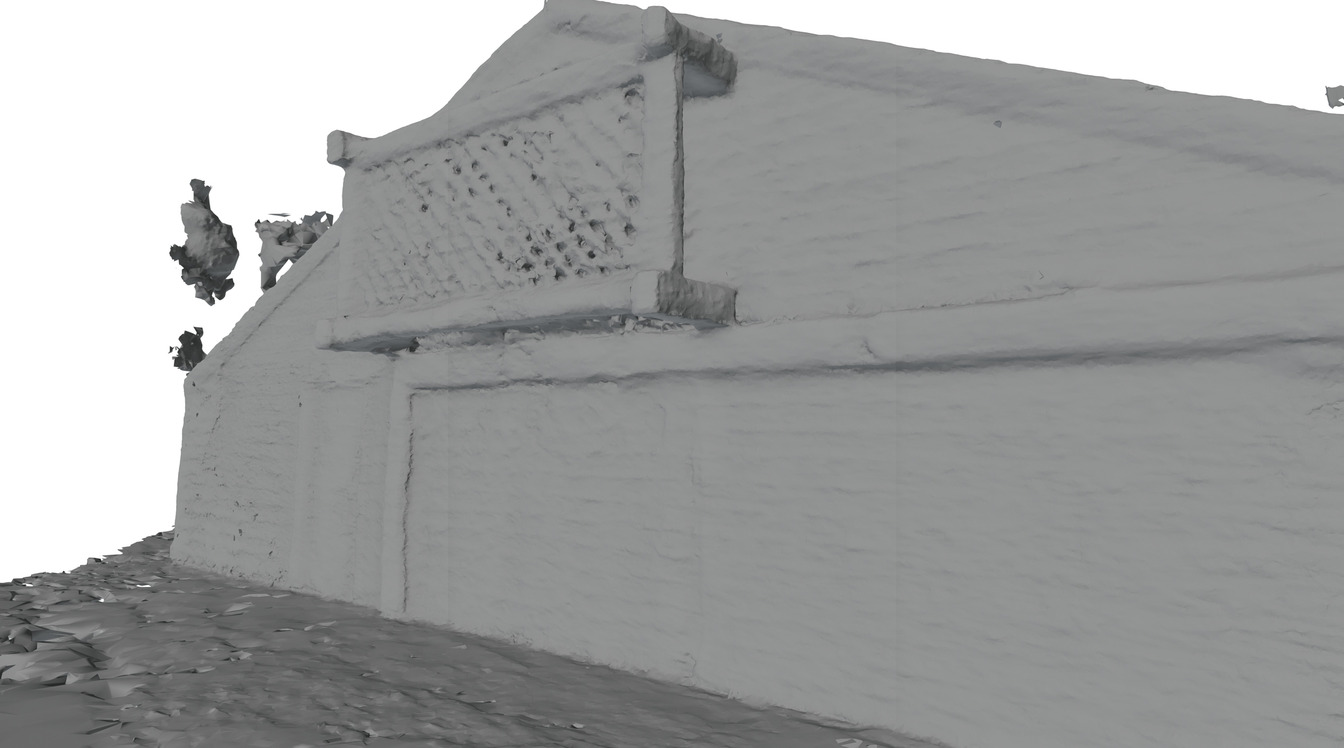} &
        \includegraphics[height=\tntrowh, trim={750 0 0 0}, clip]{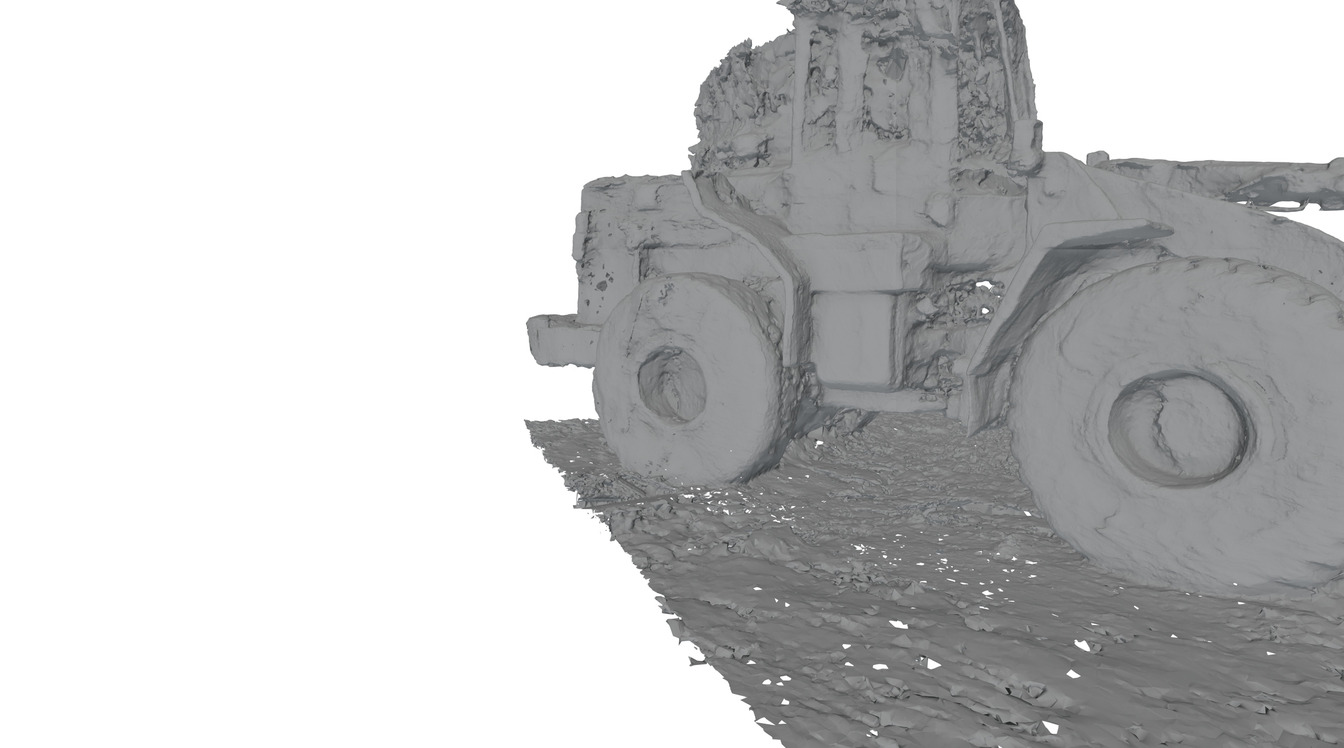} &
        \includegraphics[height=\tntrowh, trim={736 0 258 0}, clip]{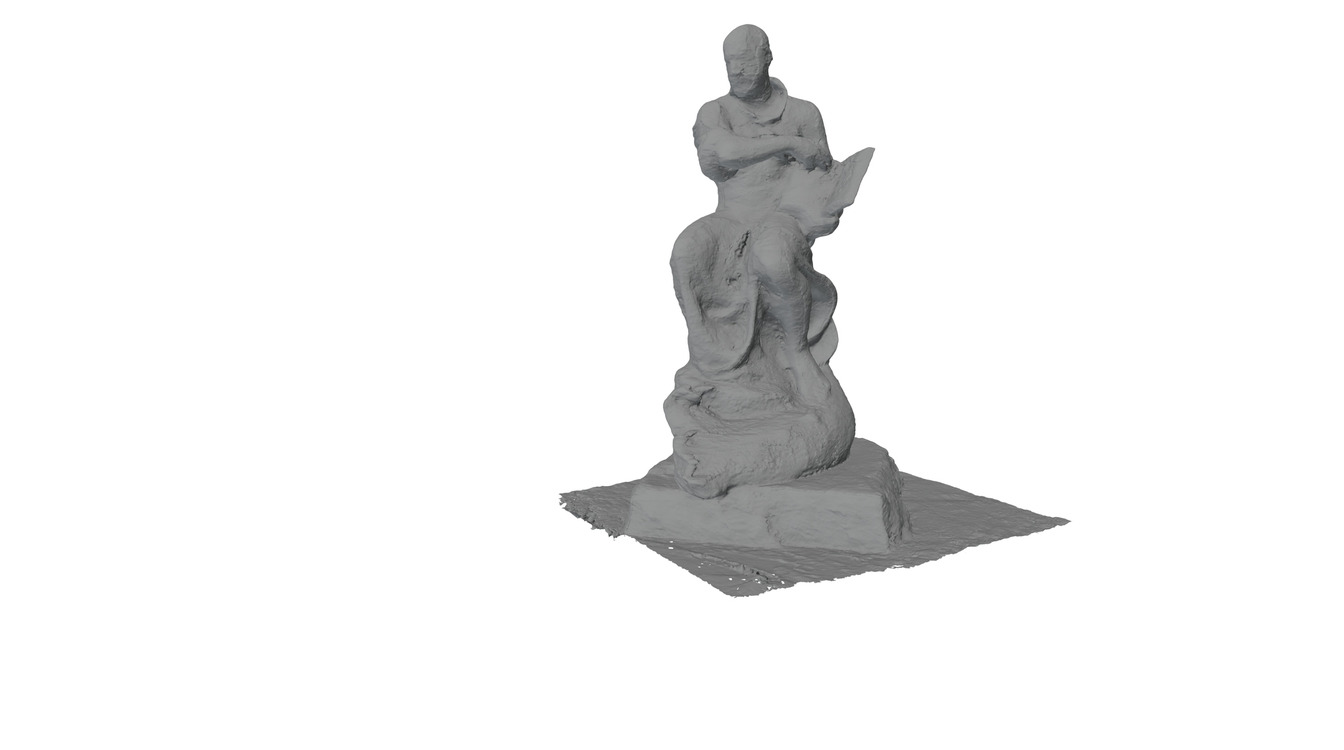} &
        \includegraphics[height=\tntrowh]{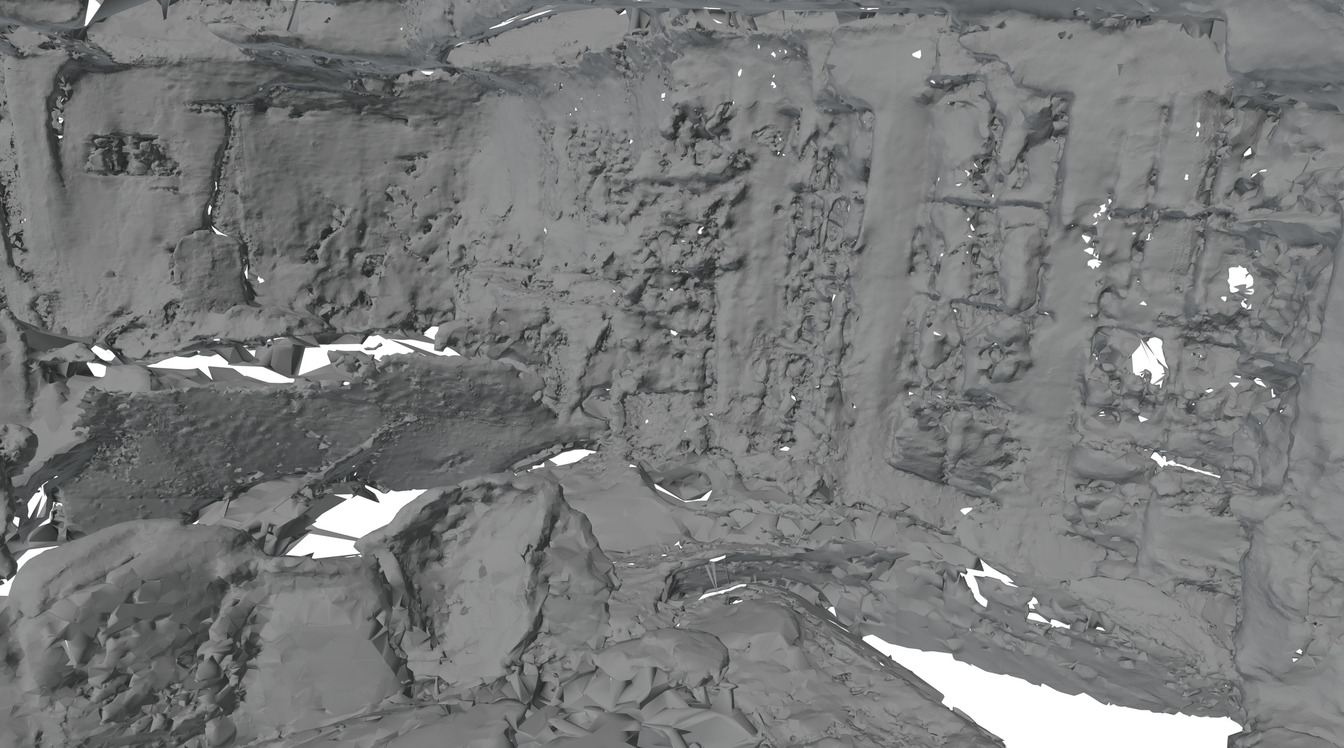} &
        \includegraphics[height=\tntrowh]{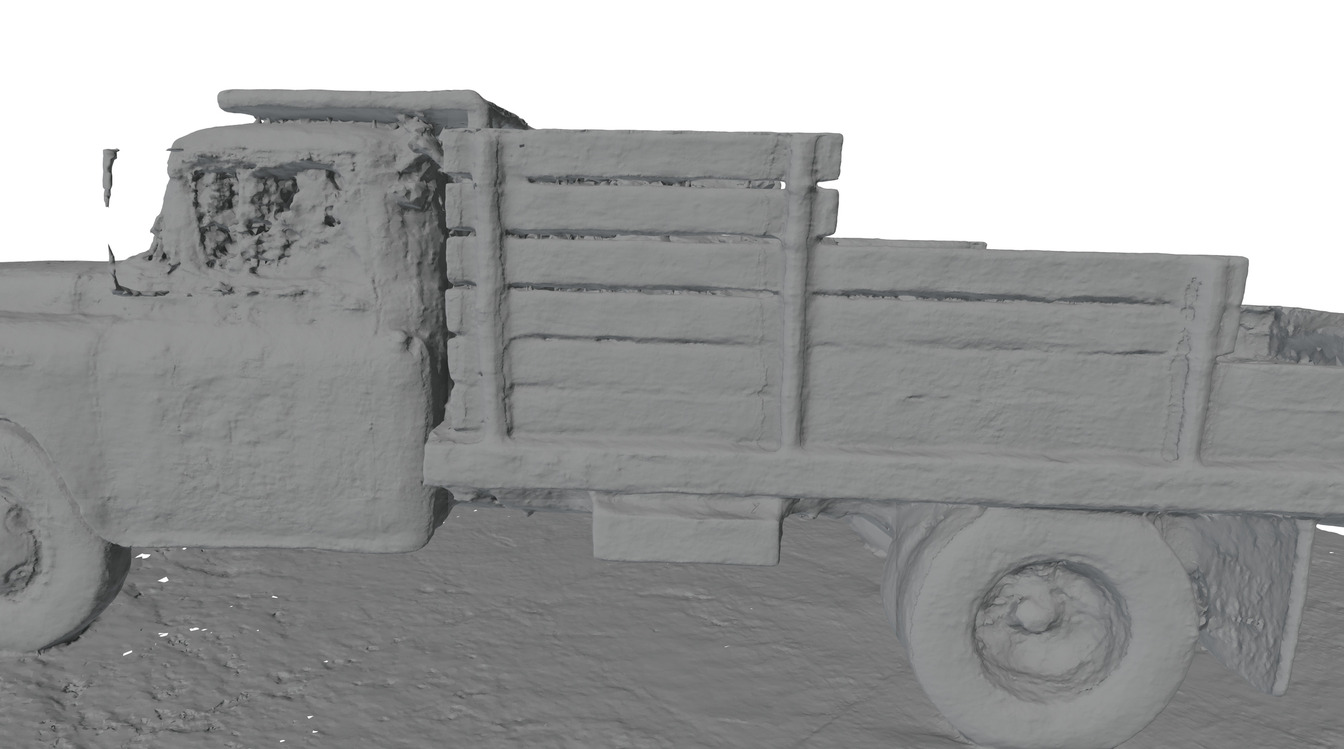} \\

        \rotatebox{90}{\hspace{\rotvert} DP-GS} &
        \includegraphics[height=\tntrowh]{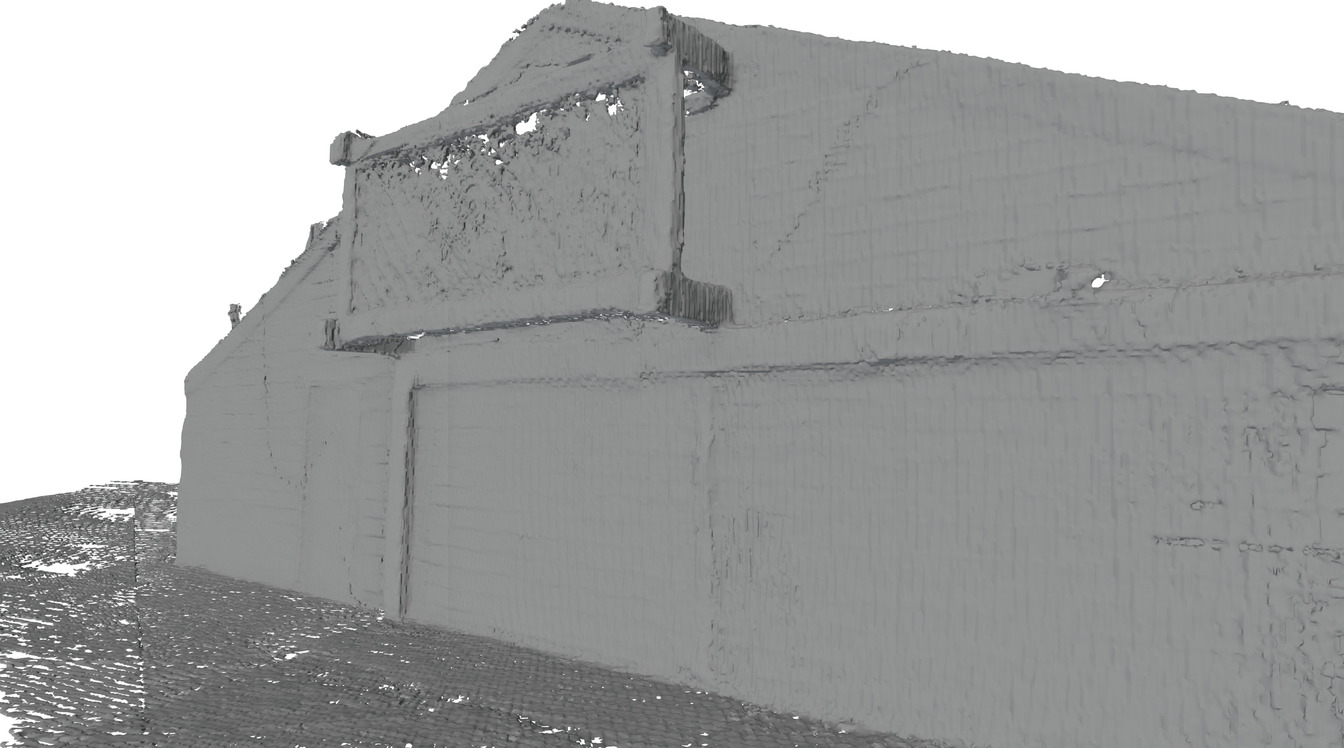} &
        \includegraphics[height=\tntrowh, trim={750 0 0 0}, clip]{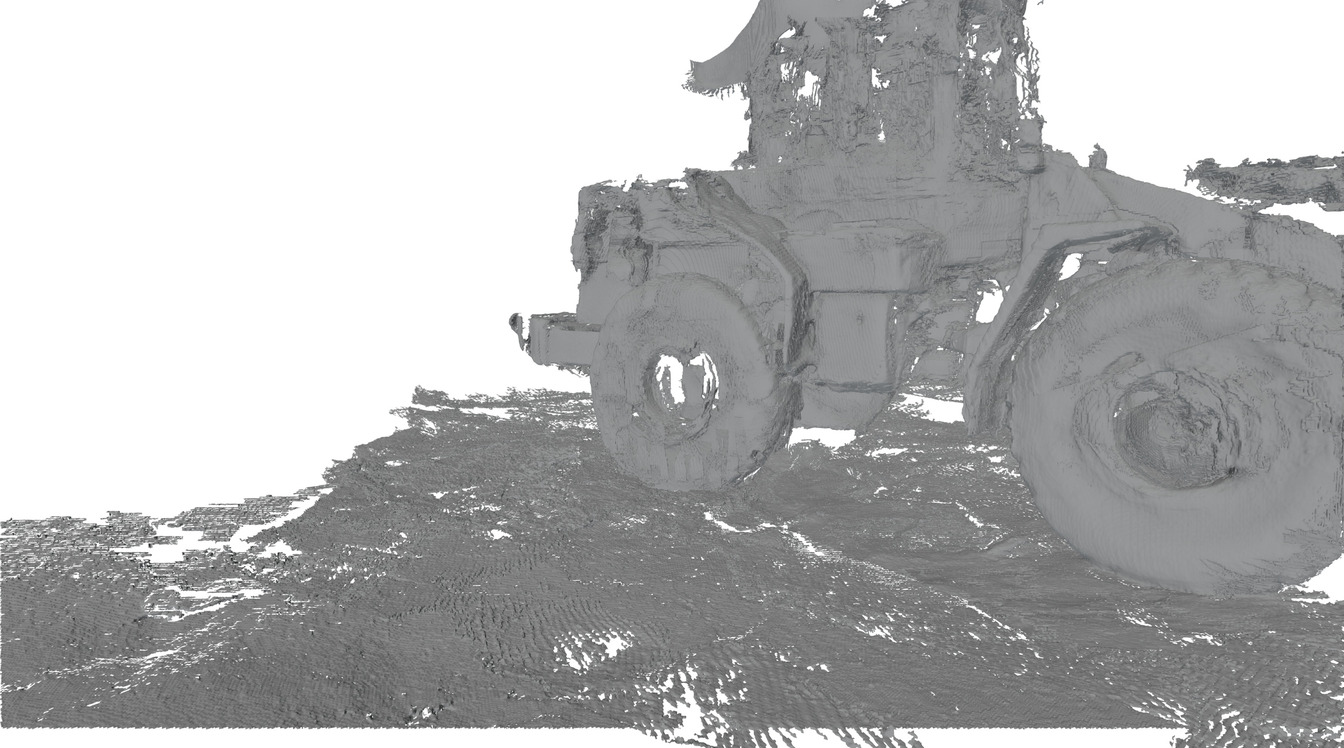} &
        \includegraphics[height=\tntrowh, trim={736 0 258 0}, clip]{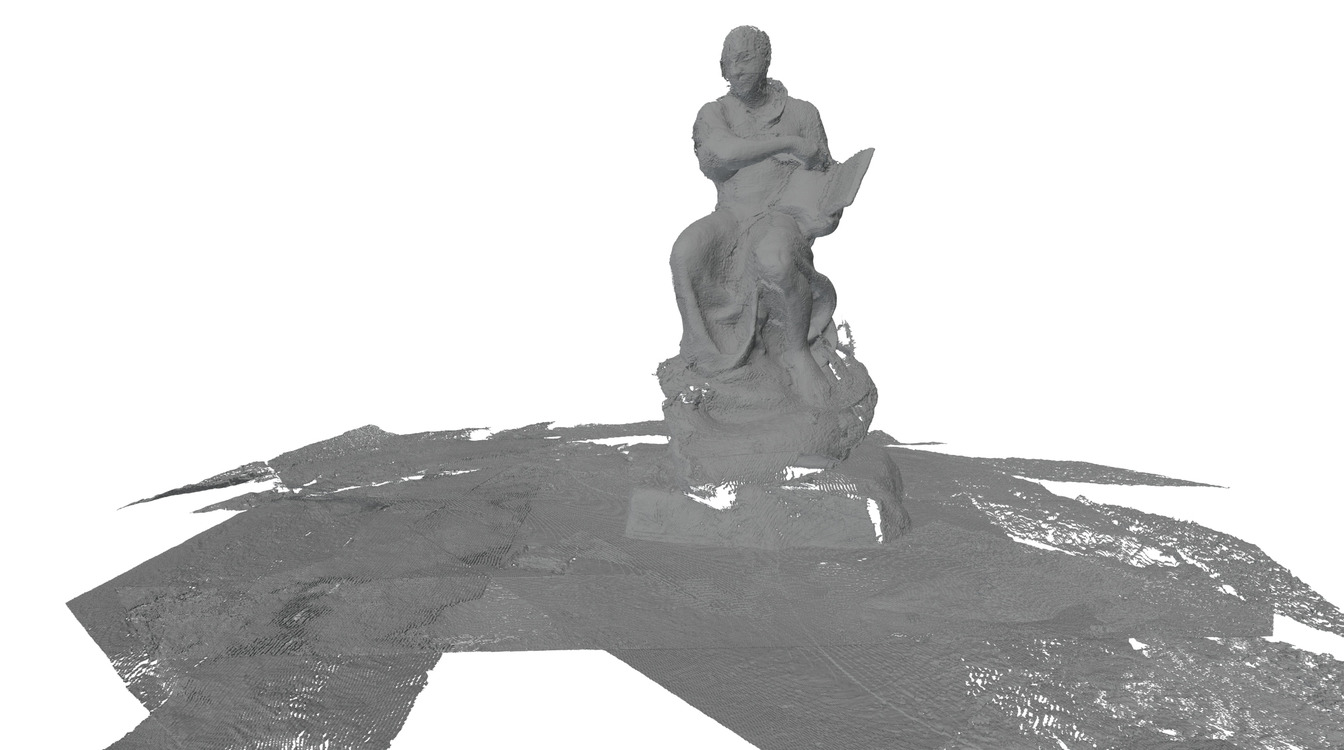} &
        \includegraphics[height=\tntrowh]{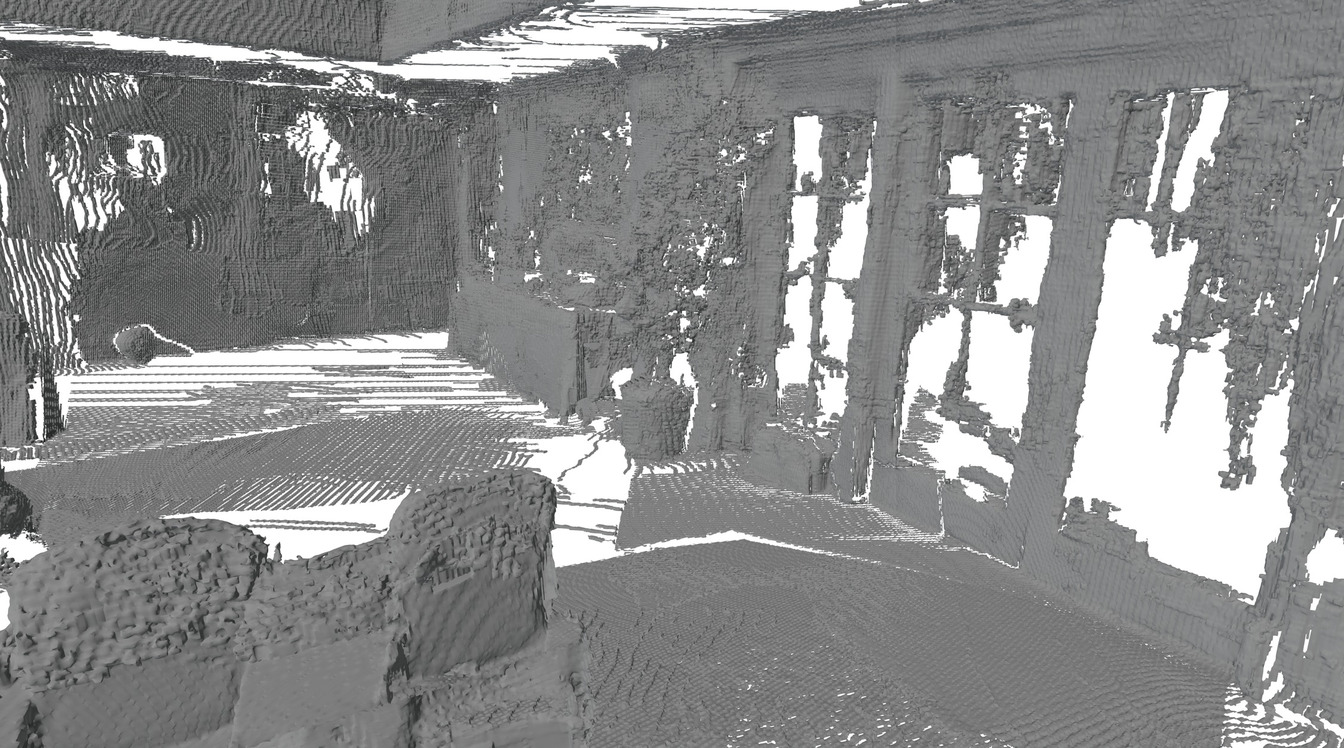} &
        \includegraphics[height=\tntrowh]{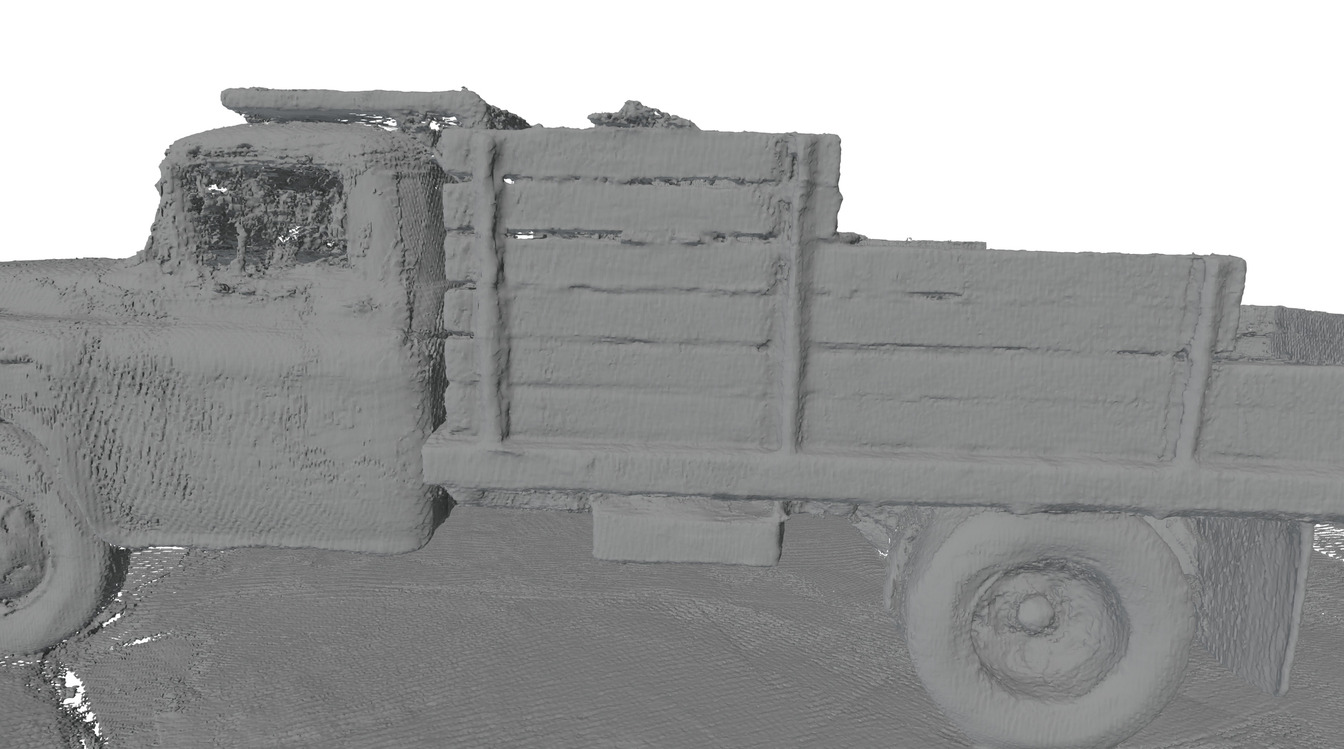} \\

        \rotatebox{90}{\hspace{\rotvert} UDH} &
        \includegraphics[height=\tntrowh]{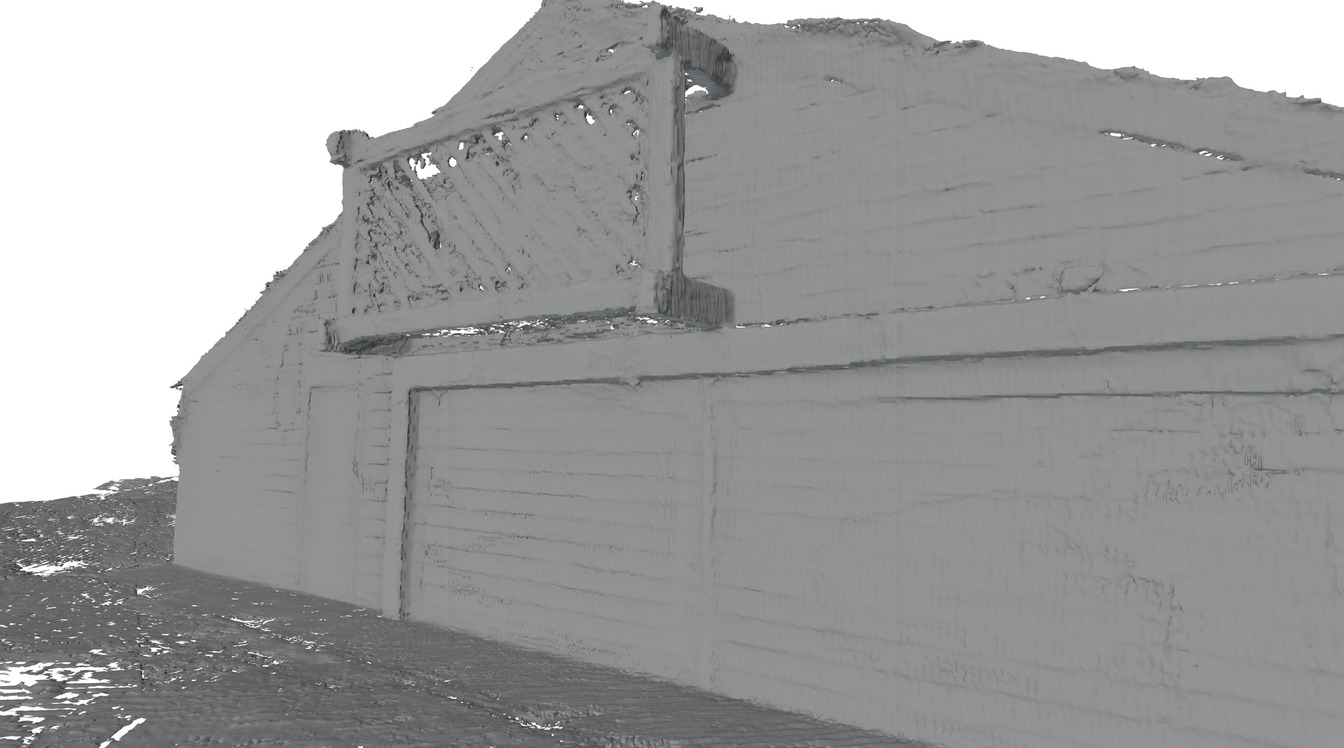} &
        \includegraphics[height=\tntrowh, trim={750 0 0 0}, clip]{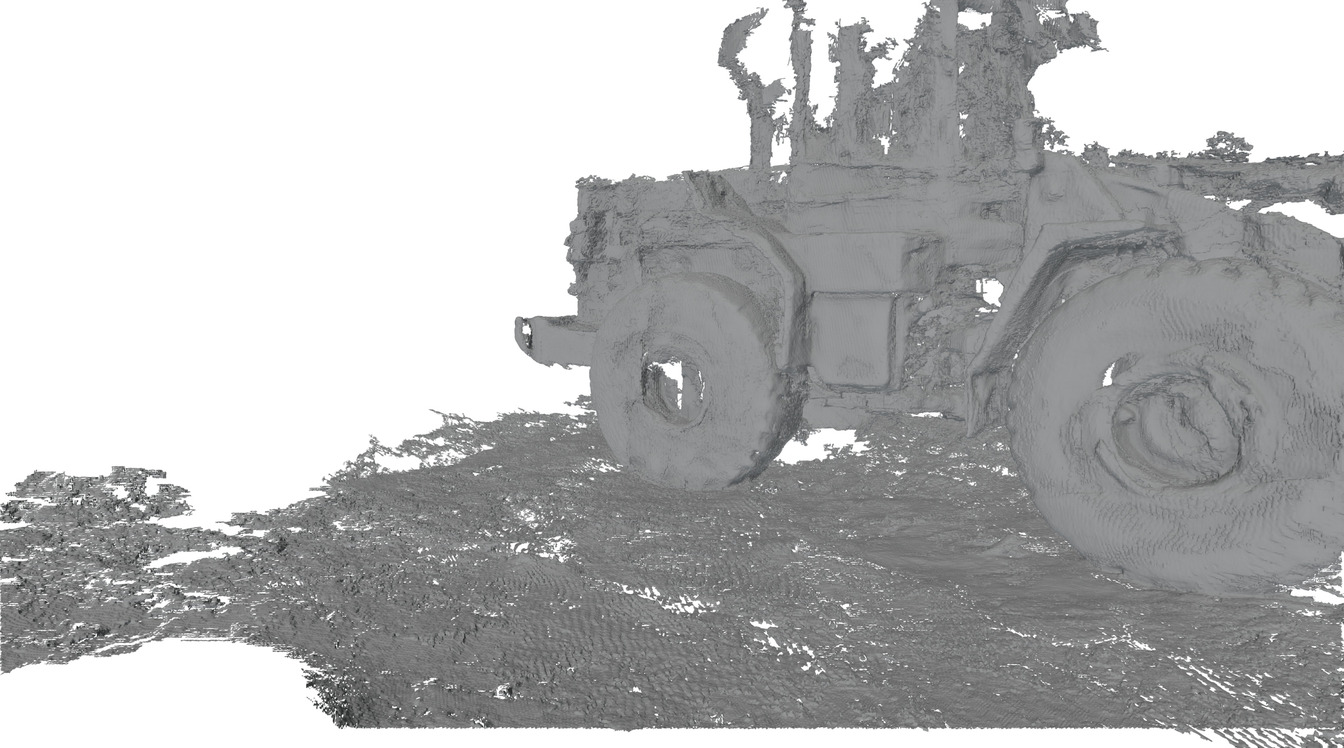} &
        \includegraphics[height=\tntrowh, trim={736 0 258 0}, clip]{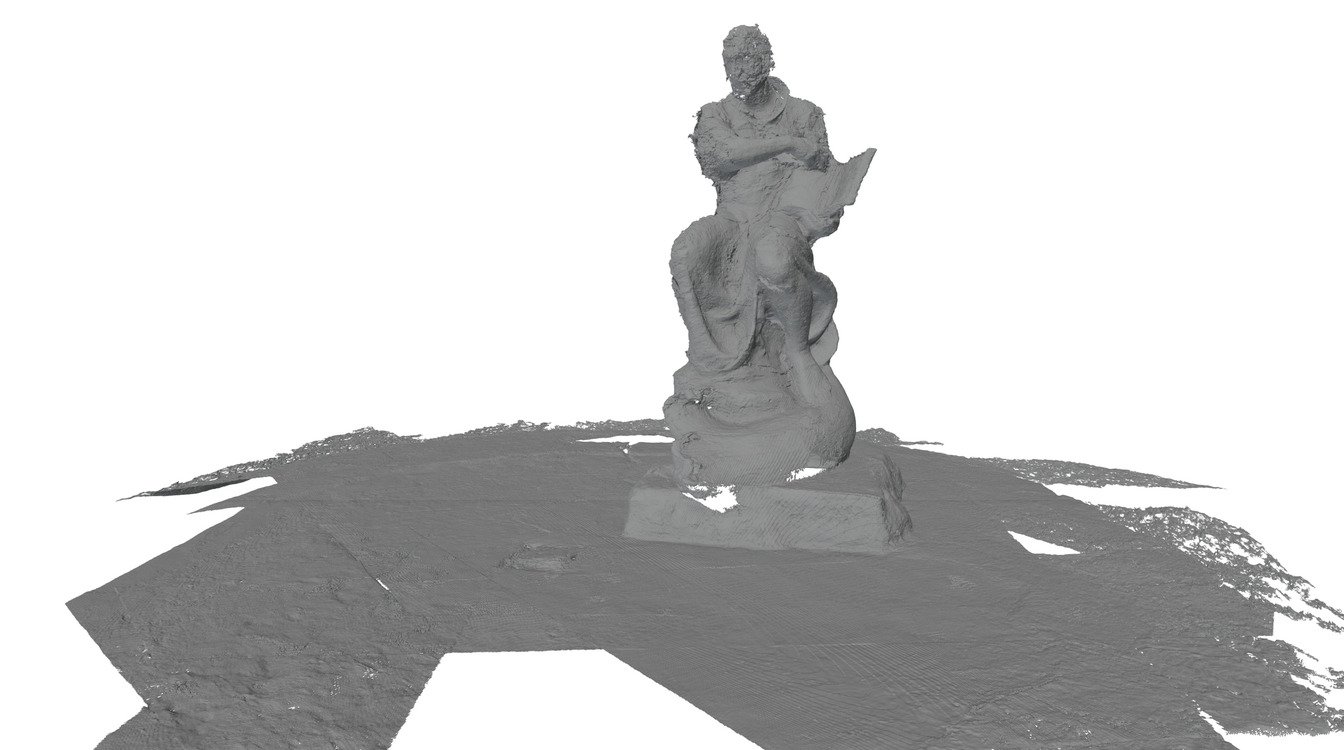} &
        \includegraphics[height=\tntrowh]{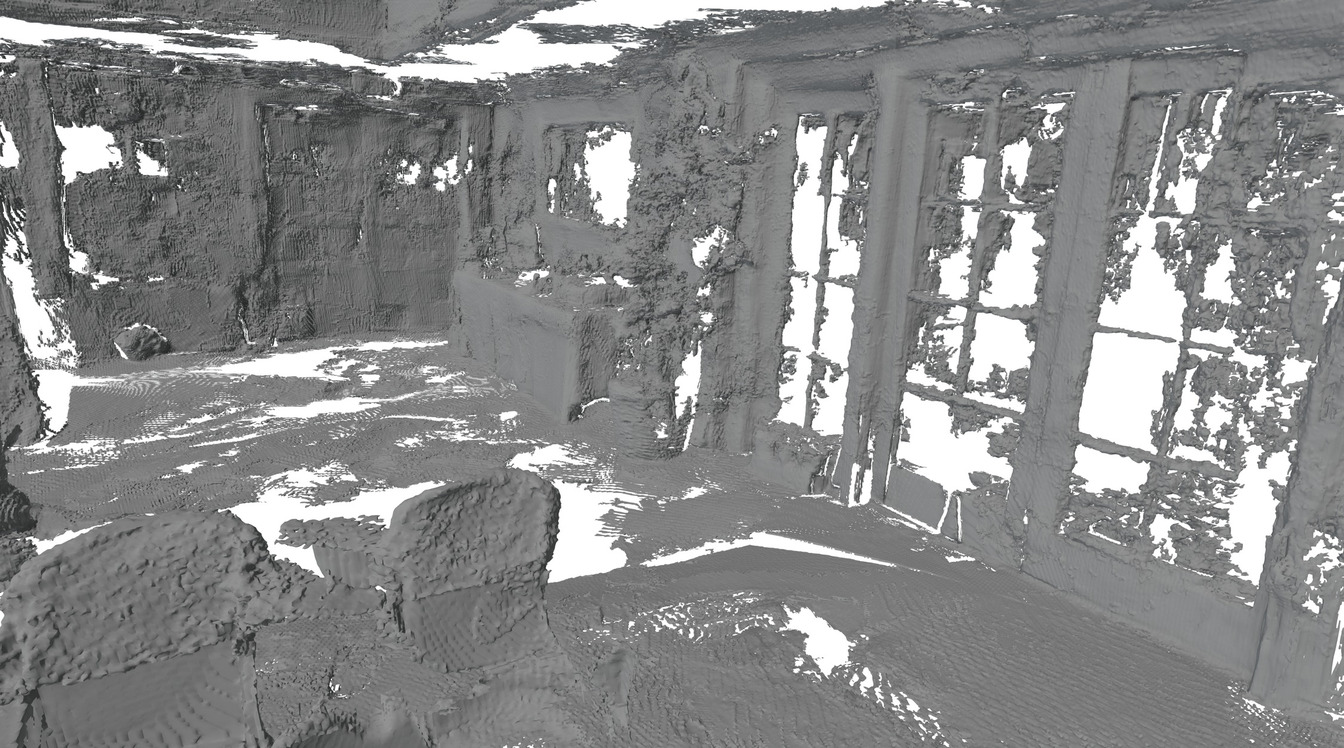} &
        \includegraphics[height=\tntrowh]{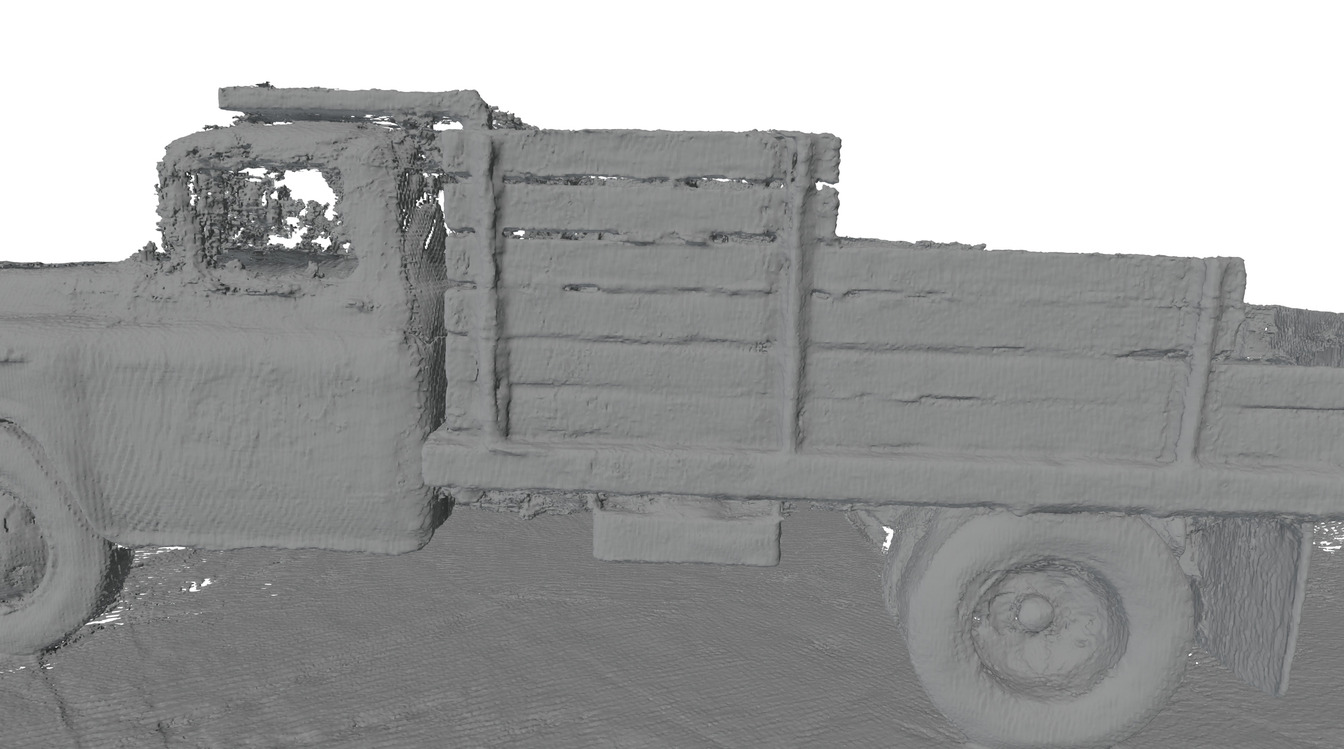} \\

        \end{tabular}
    \caption{Qualitative comparison of extracted meshes between UDH and the  baselines on the TnT dataset using \textbf{only  20 training views}.}
    \label{fig_supp:TnT_mesh_compare_qualitative}
\end{figure*}
\clearpage

%% file: supplement_files/figs_supplement/dtu_large_nvs.tex
\renewcommand\cellwt{0.135\linewidth} 
\renewcommand\hgapt{1.0pt}             
\renewcommand\vgapt{0.5pt}             
\renewcommand\rotvert{0.85cm}
\begin{figure*}[t!]
\centering
\setlength{\tabcolsep}{\hgapt}

\begin{tabular}{lccccccc}
{} & GT Image & PGSR & FatesGS & VGGS & MAtCha & DP-GS & UDH \\
\rotatebox{90}{\hspace{0.38cm} Scan37} &
\includegraphics[width=\cellwt]{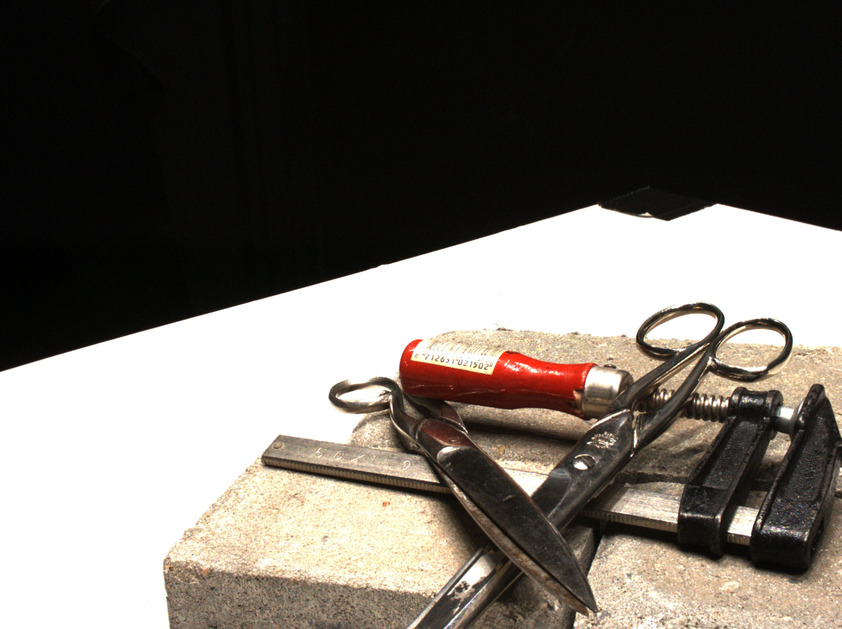} &
\includegraphics[width=\cellwt]{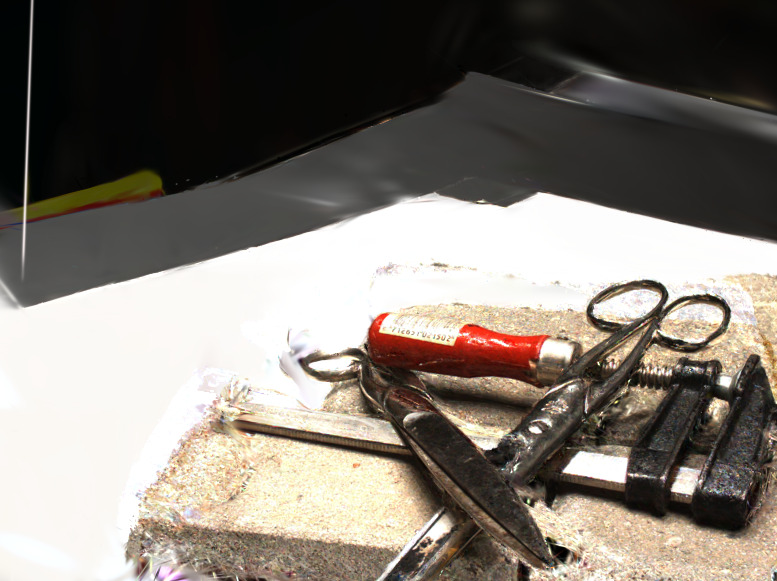} &
\includegraphics[width=\cellwt]{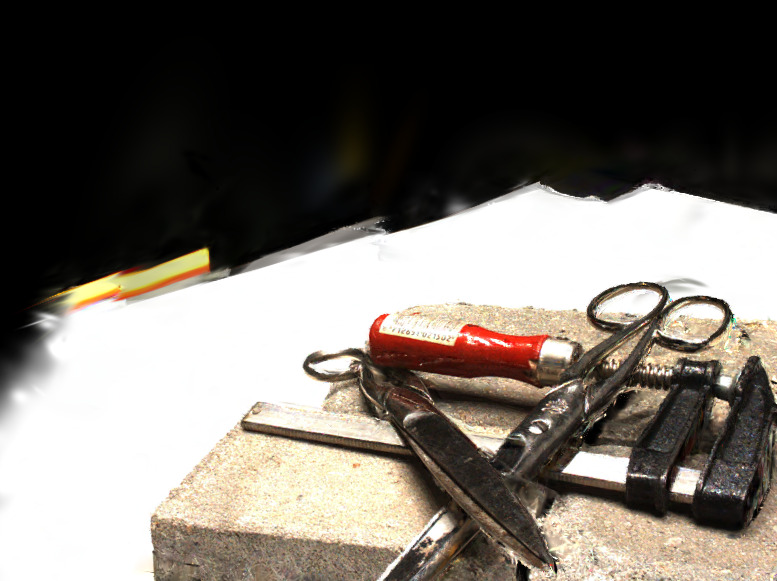} &
\includegraphics[width=\cellwt]{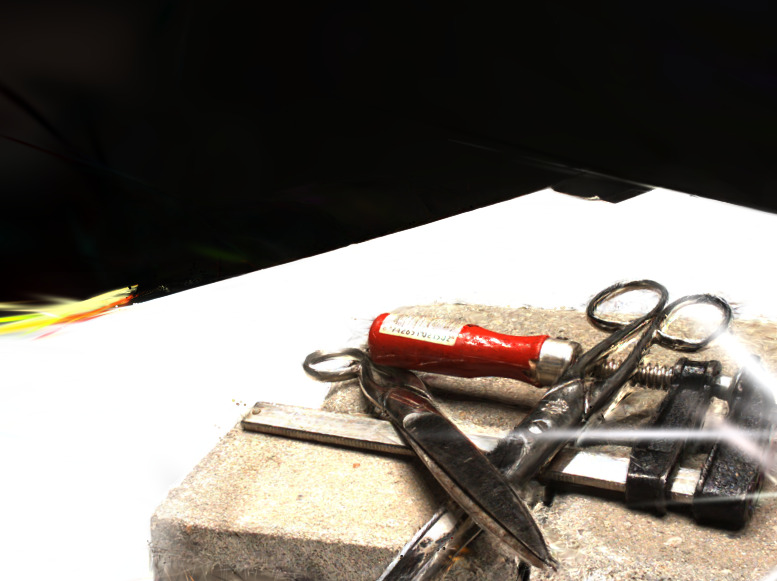} &
\includegraphics[width=\cellwt]{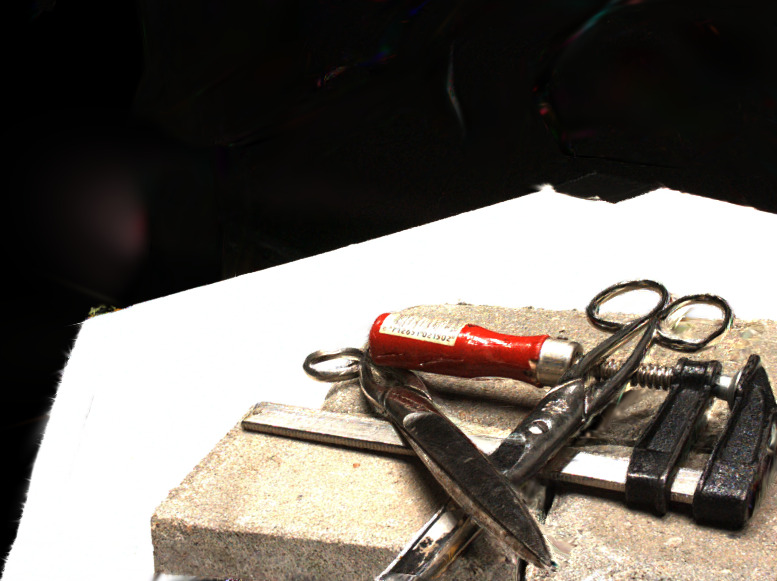} &
\includegraphics[width=\cellwt]{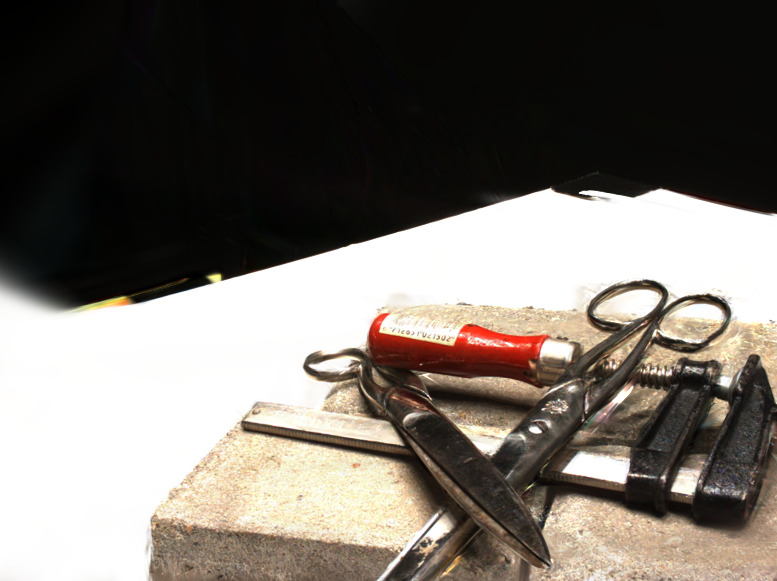} &
\includegraphics[width=\cellwt]{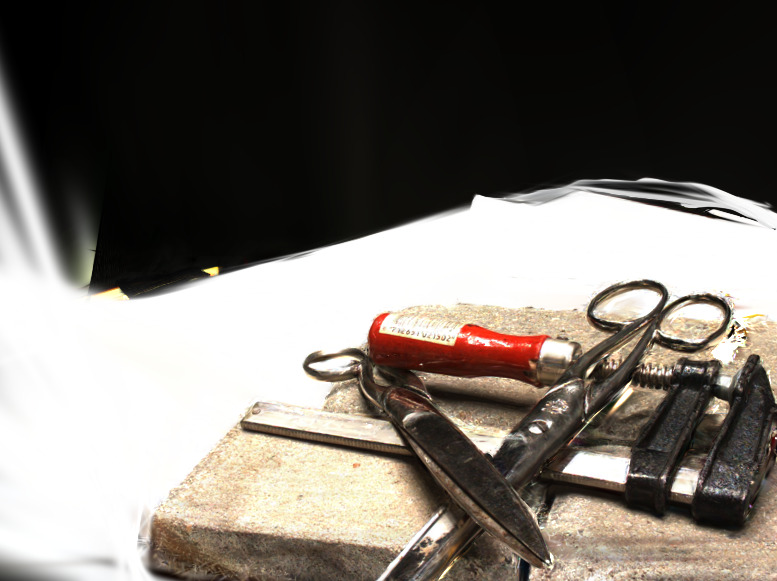} \\
\rotatebox{90}{\hspace{0.38cm} Scan55} &
\includegraphics[width=\cellwt]{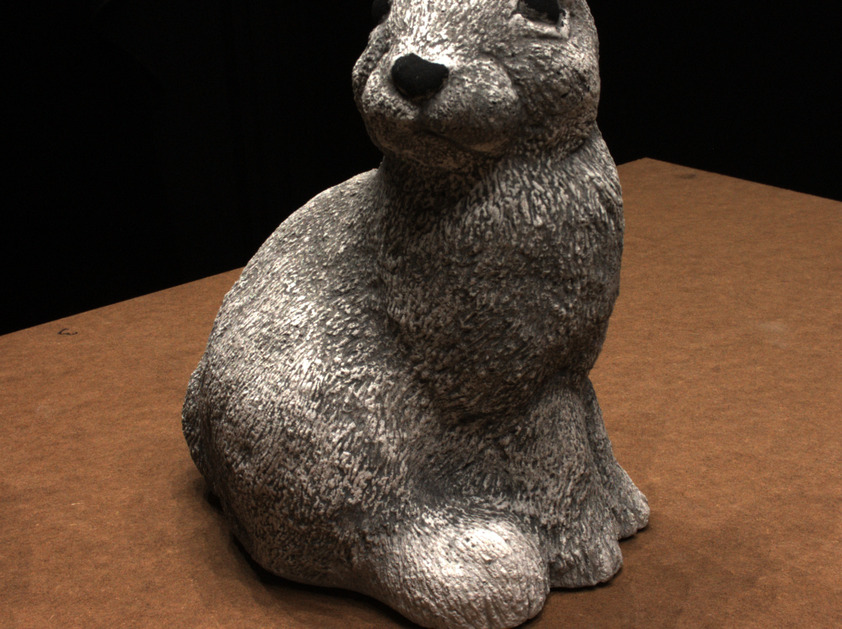} &
\includegraphics[width=\cellwt]{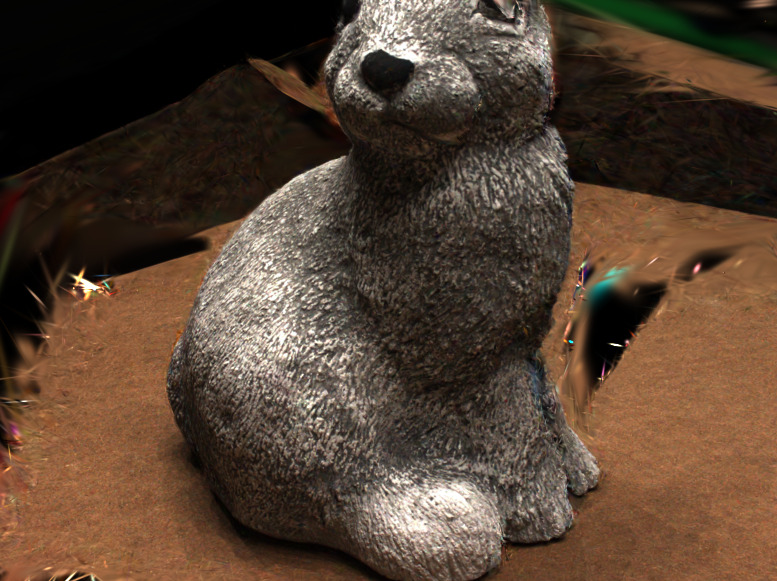} &
\includegraphics[width=\cellwt]{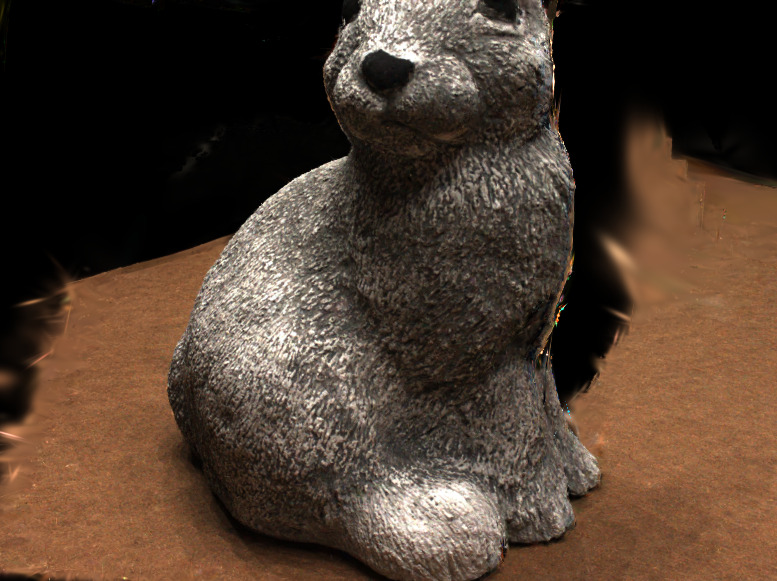} &
\includegraphics[width=\cellwt]{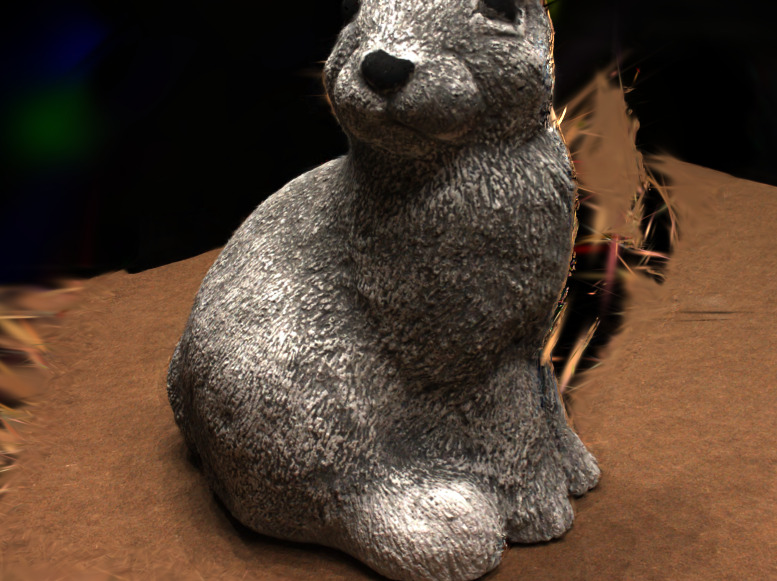} &
\includegraphics[width=\cellwt]{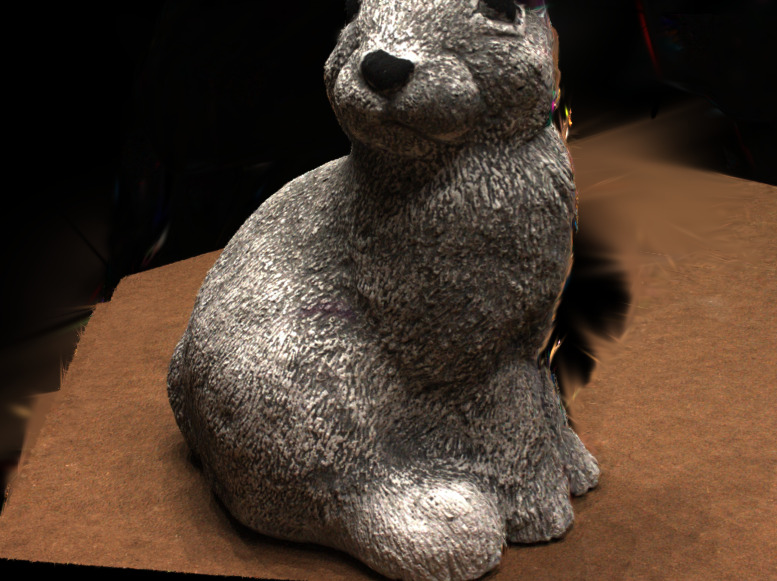} &
\includegraphics[width=\cellwt]{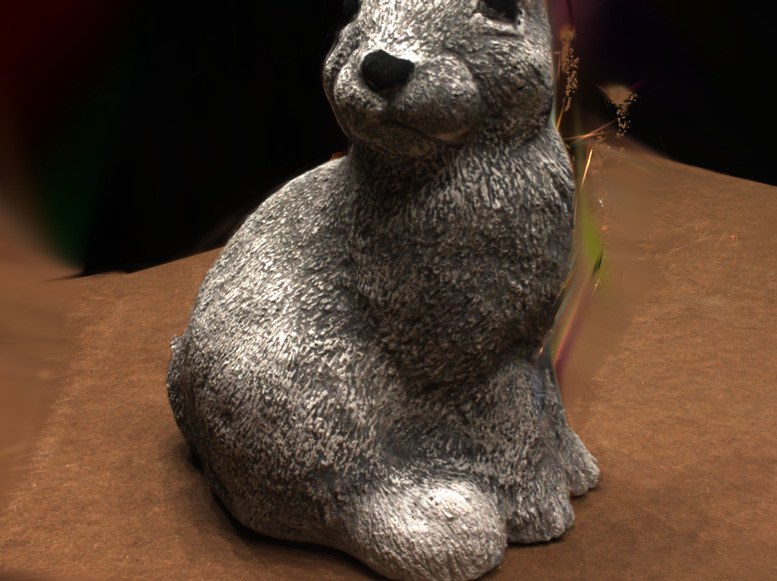} &
\includegraphics[width=\cellwt]{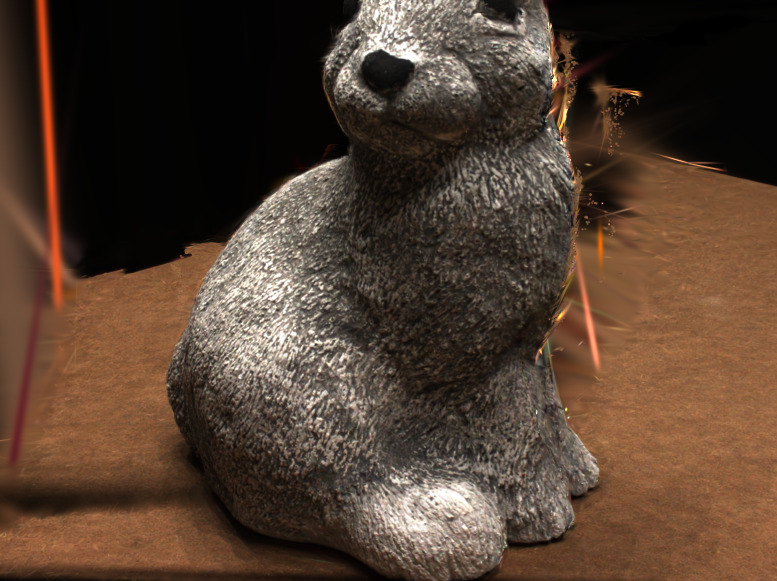} \\
\rotatebox{90}{\hspace{0.38cm} Scan65} &
\includegraphics[width=\cellwt]{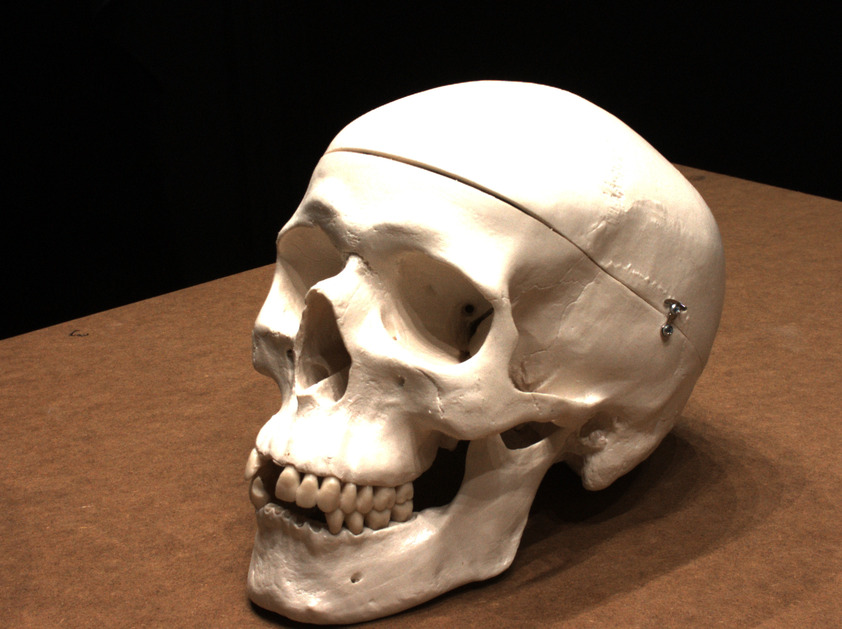} &
\includegraphics[width=\cellwt]{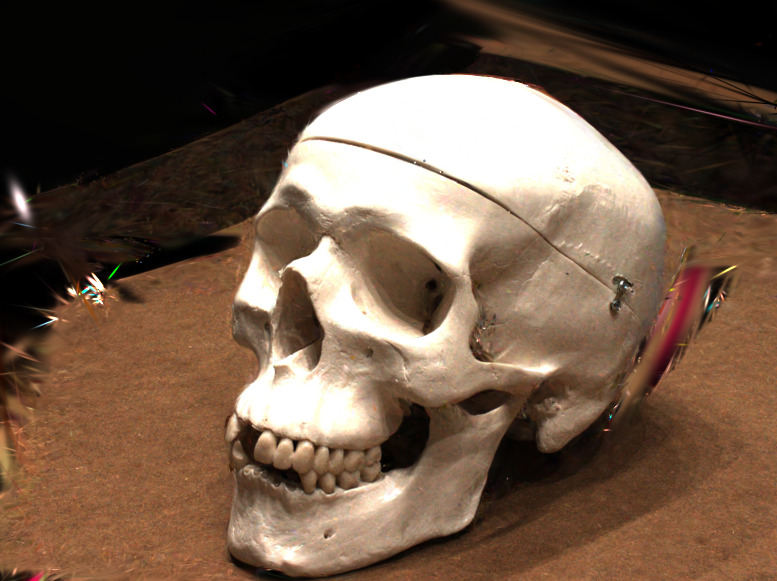} &
\includegraphics[width=\cellwt]{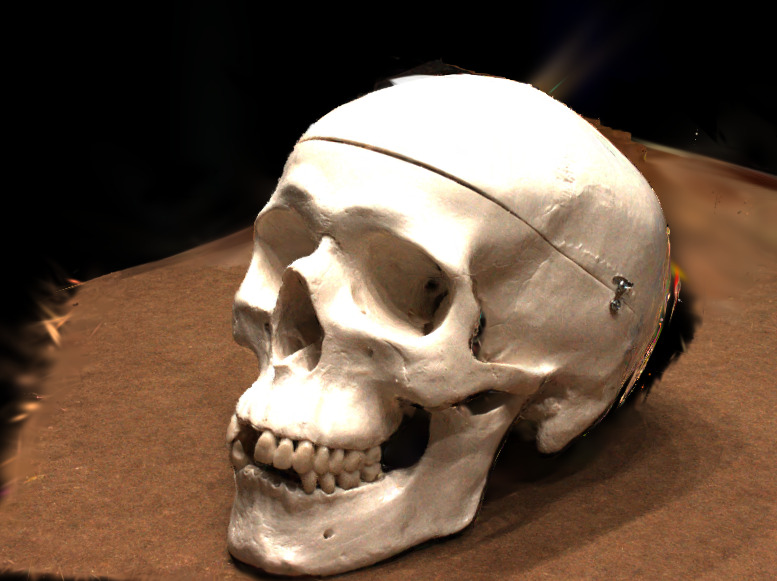} &
\includegraphics[width=\cellwt]{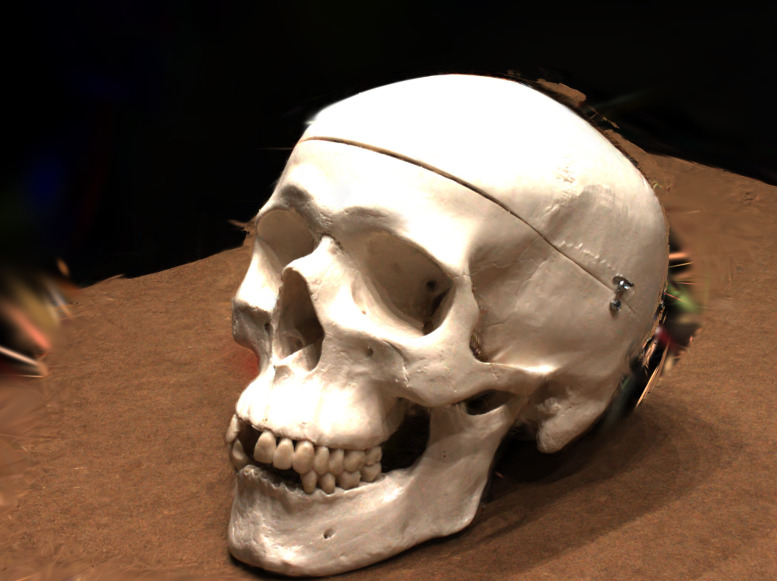} &
\includegraphics[width=\cellwt]{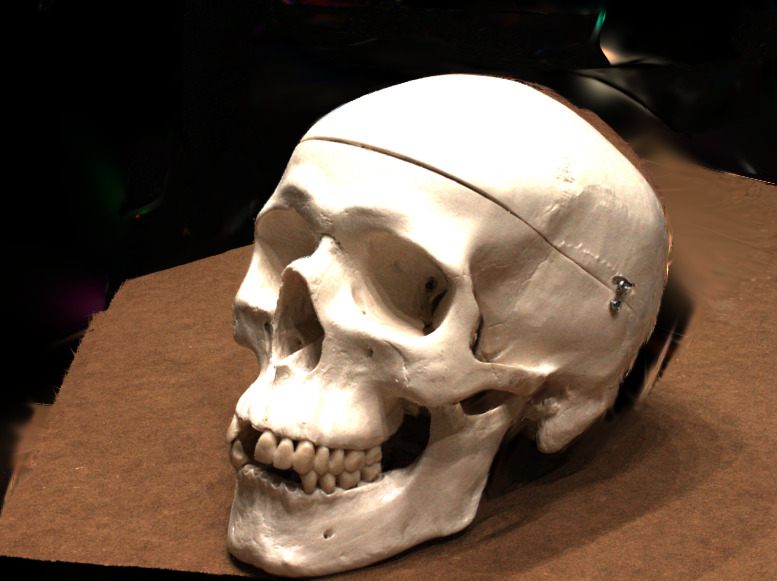} &
\includegraphics[width=\cellwt]{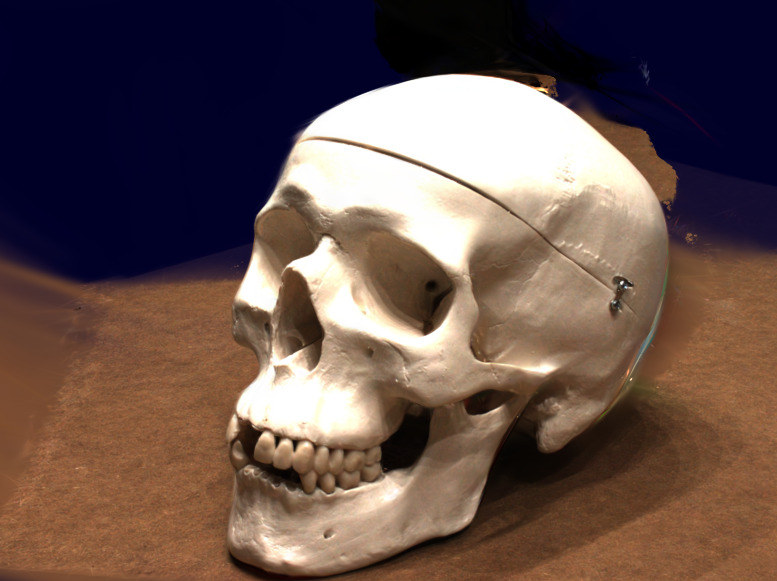} &
\includegraphics[width=\cellwt]{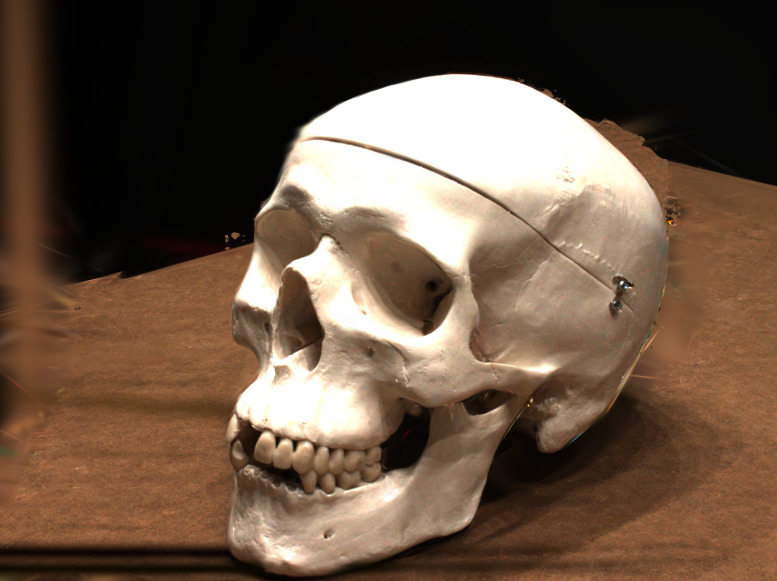} \\
\rotatebox{90}{\hspace{0.38cm} Scan97} &
\includegraphics[width=\cellwt]{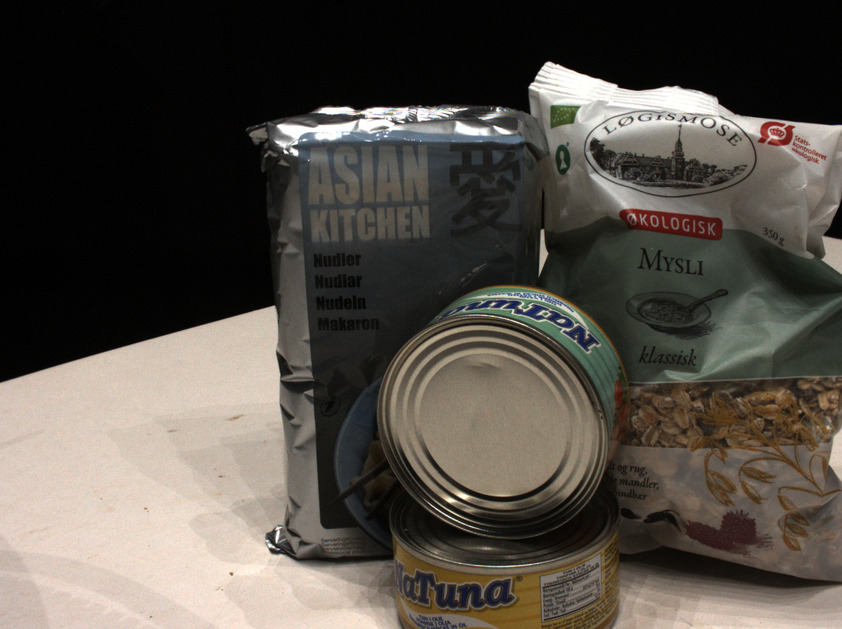} &
\includegraphics[width=\cellwt]{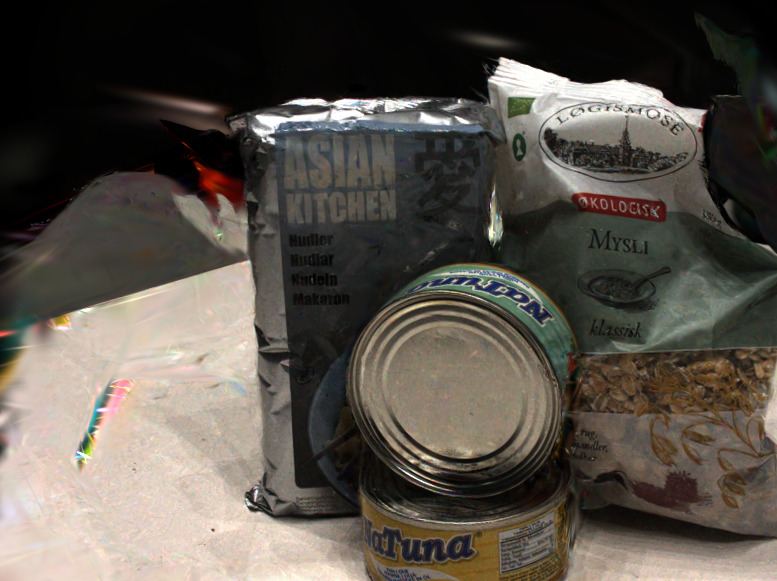} &
\includegraphics[width=\cellwt]{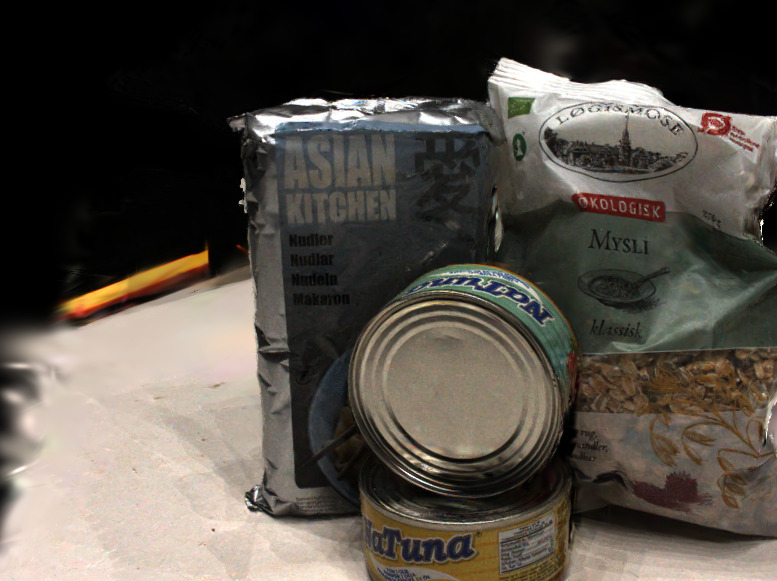} &
\includegraphics[width=\cellwt]{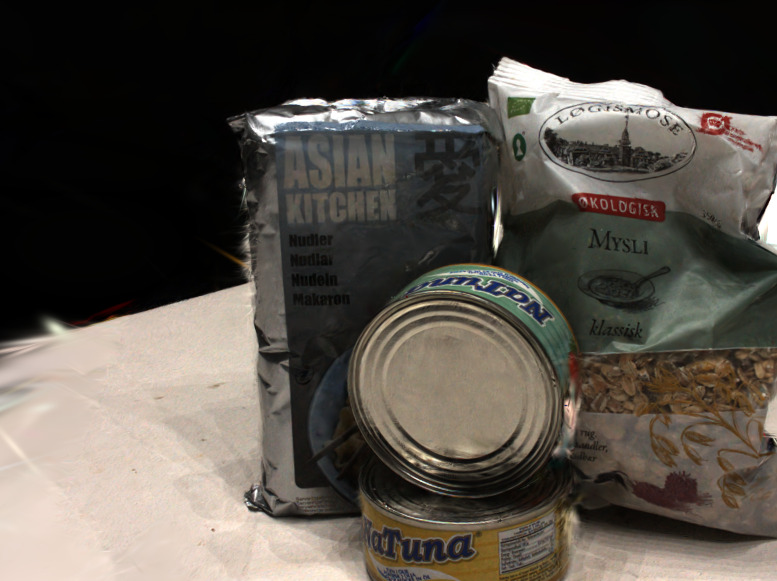} &
\includegraphics[width=\cellwt]{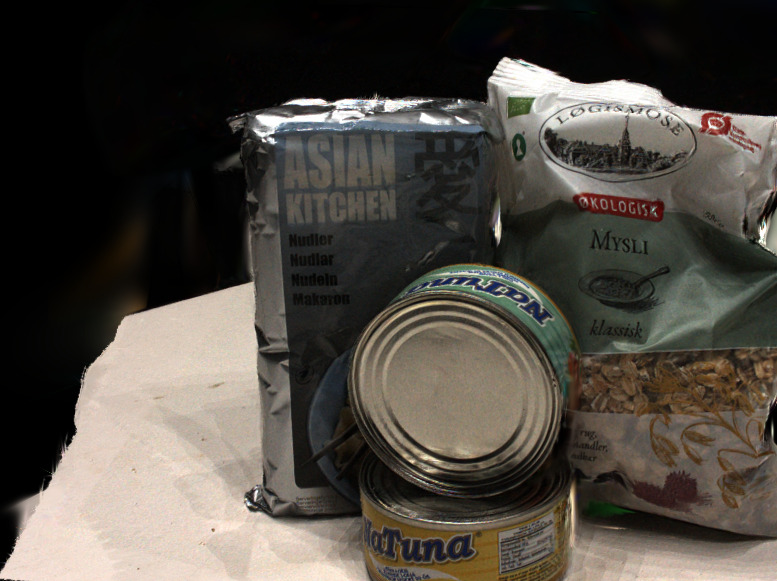} &
\includegraphics[width=\cellwt]{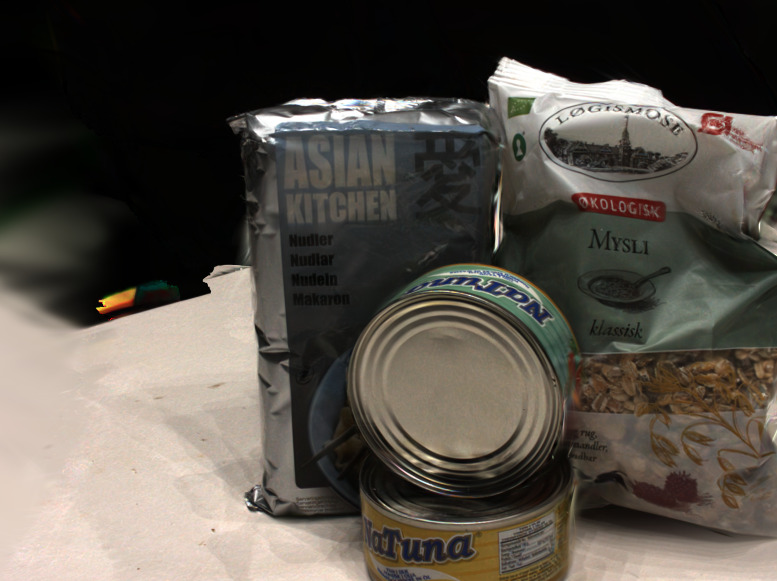} &
\includegraphics[width=\cellwt]{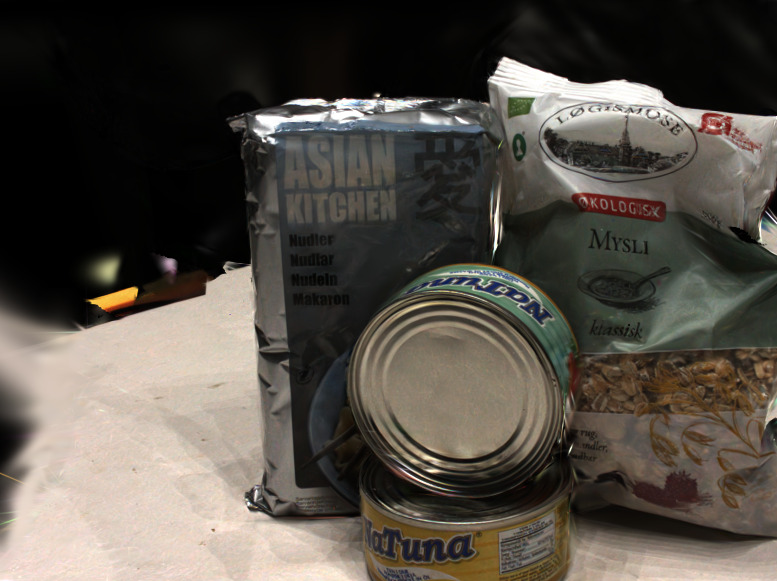} \\
\rotatebox{90}{\hspace{0.38cm} Scan110} &
\includegraphics[width=\cellwt]{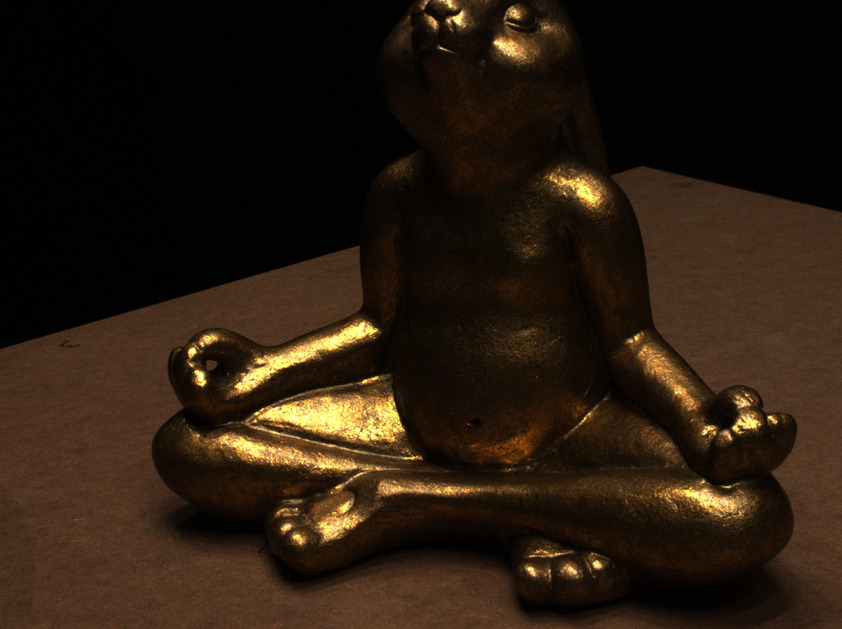} &
\includegraphics[width=\cellwt]{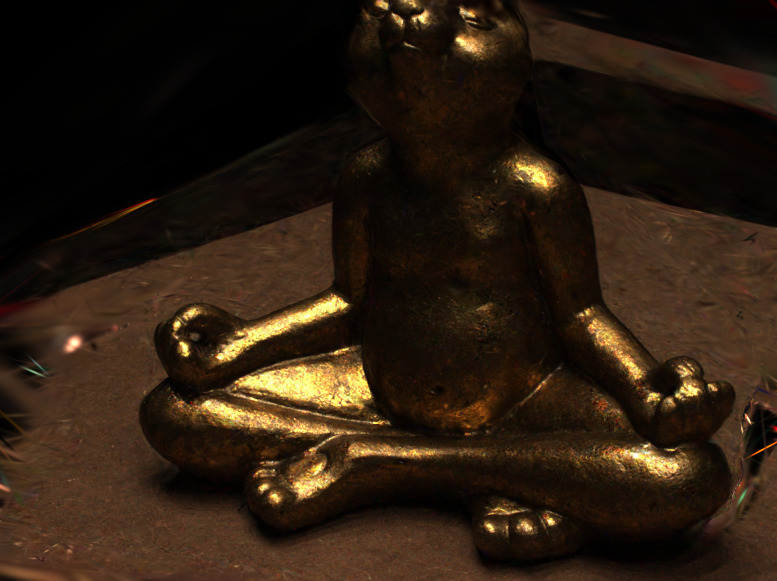} &
\includegraphics[width=\cellwt]{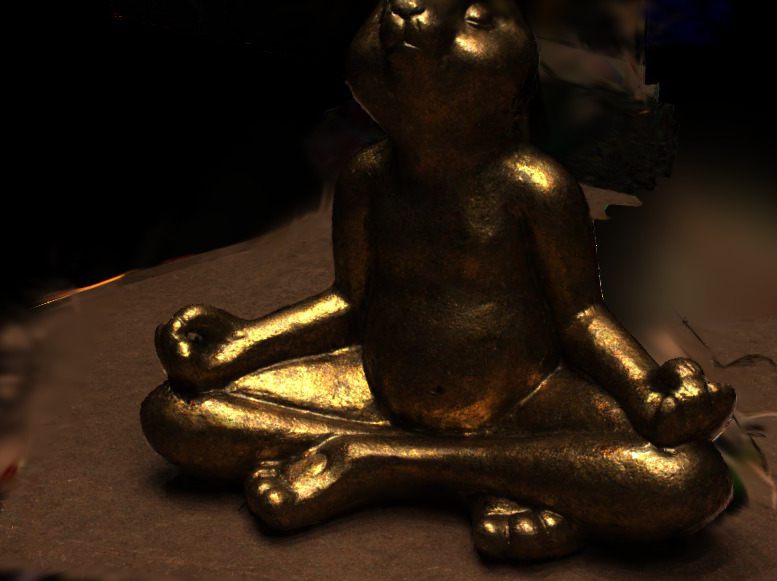} &
\includegraphics[width=\cellwt]{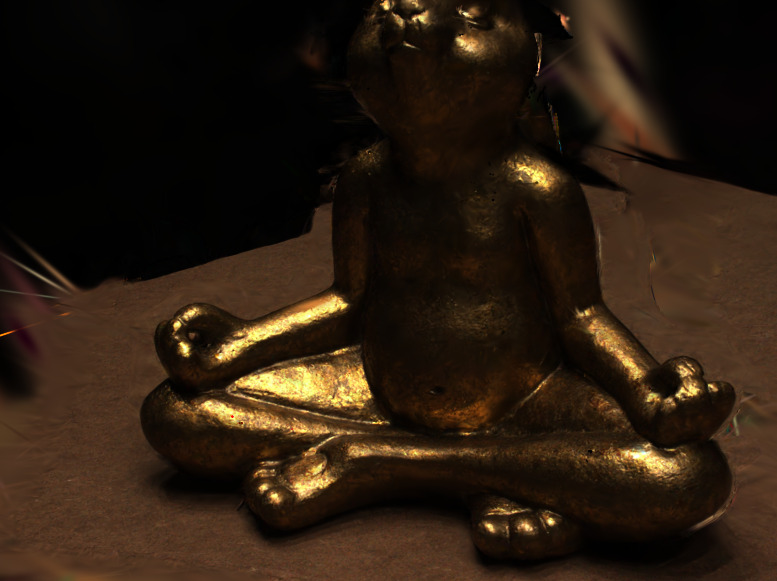} &
\includegraphics[width=\cellwt]{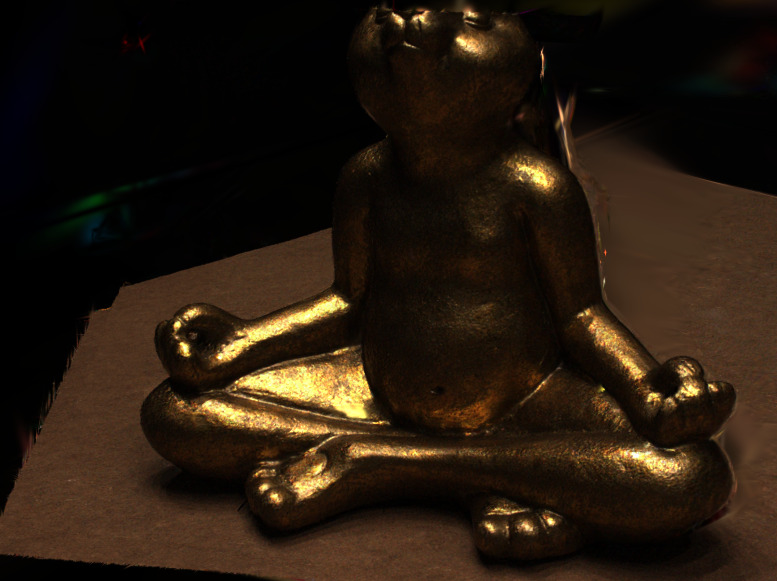} &
\includegraphics[width=\cellwt]{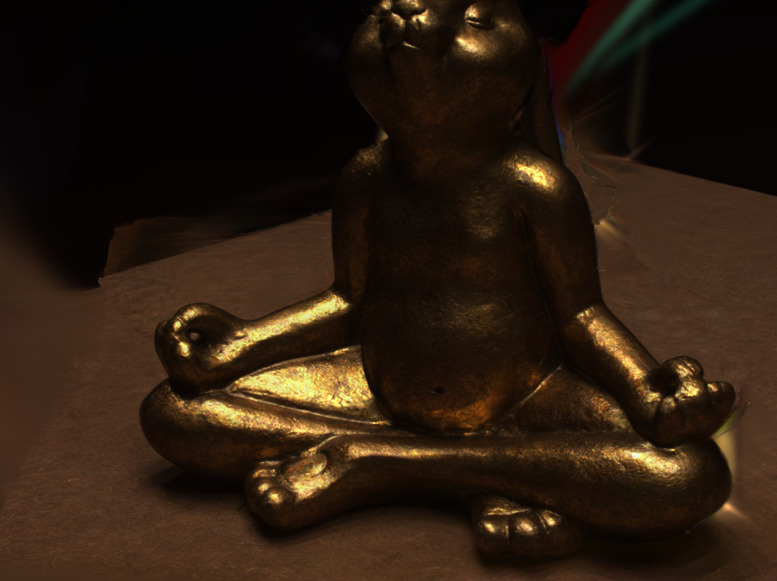} &
\includegraphics[width=\cellwt]{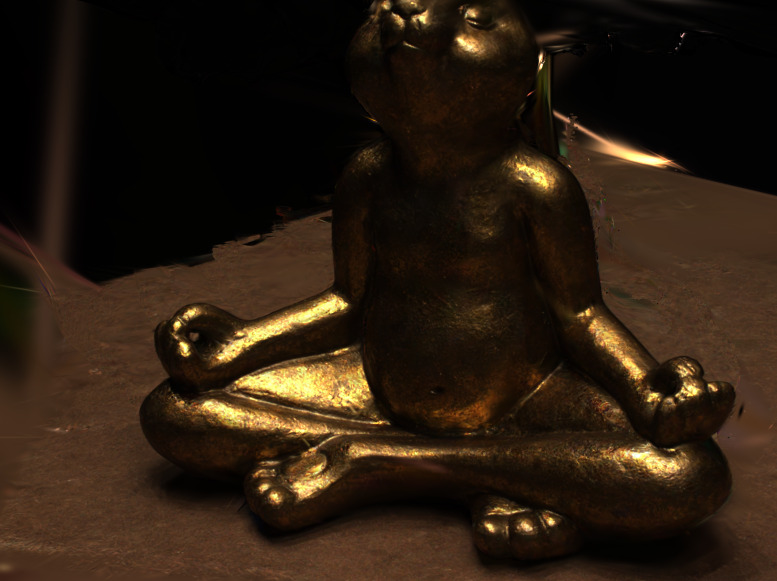} \\
\rotatebox{90}{\hspace{0.38cm} Scan122} &
\includegraphics[width=\cellwt]{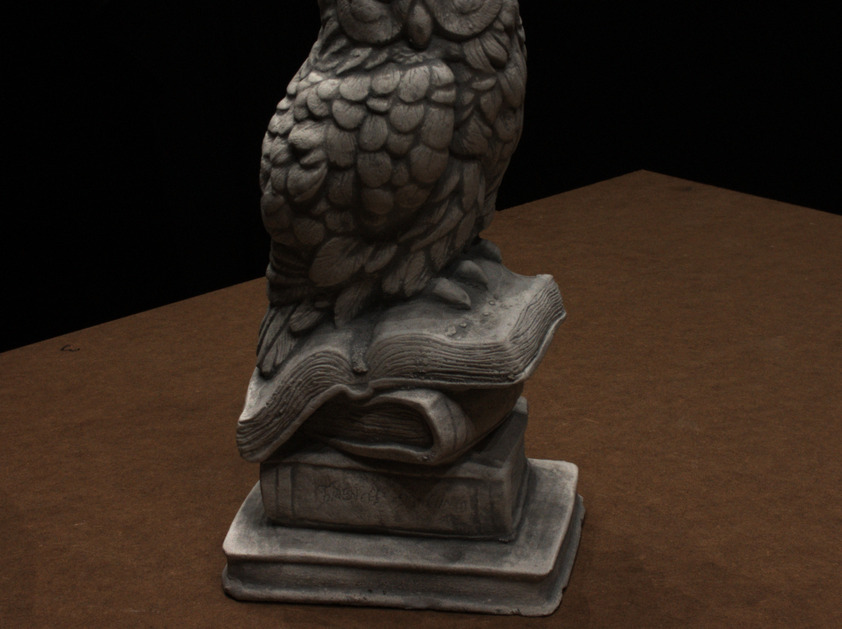} &
\includegraphics[width=\cellwt]{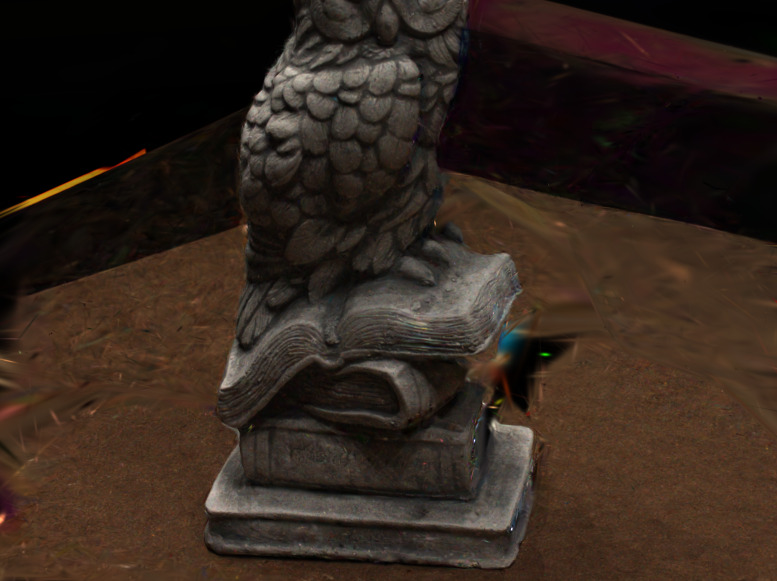} &
\includegraphics[width=\cellwt]{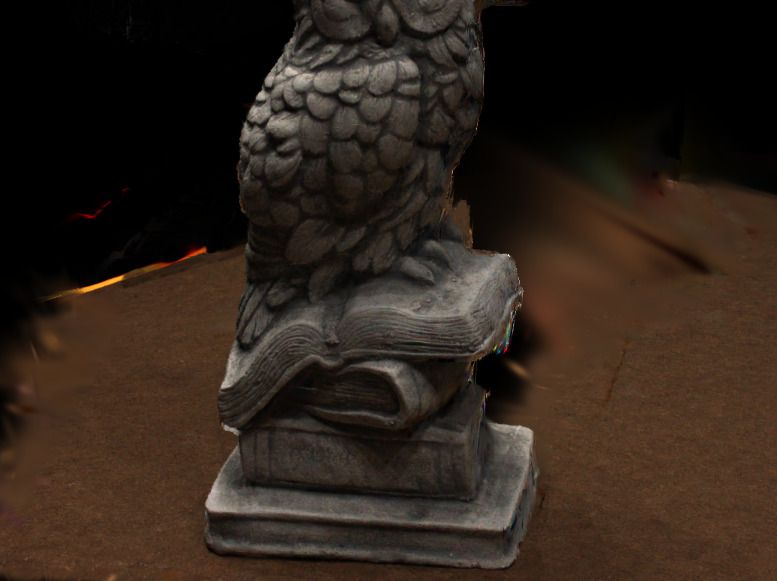} &
\includegraphics[width=\cellwt]{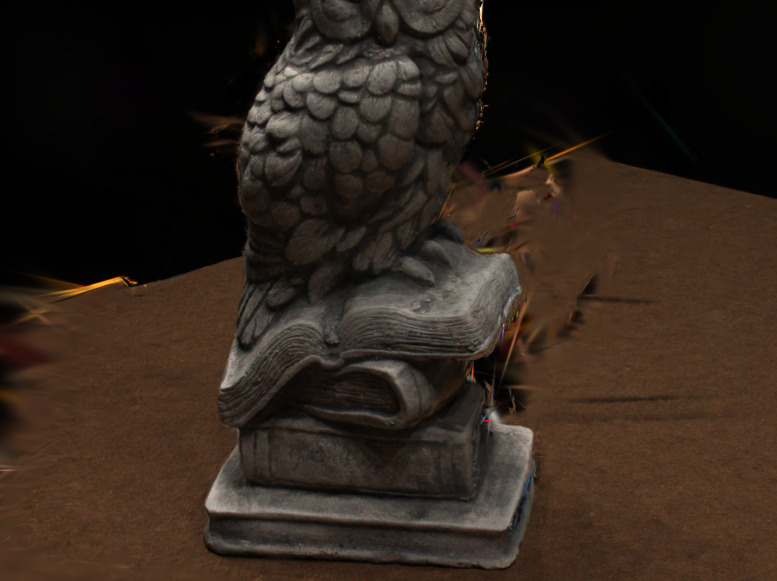} &
\includegraphics[width=\cellwt]{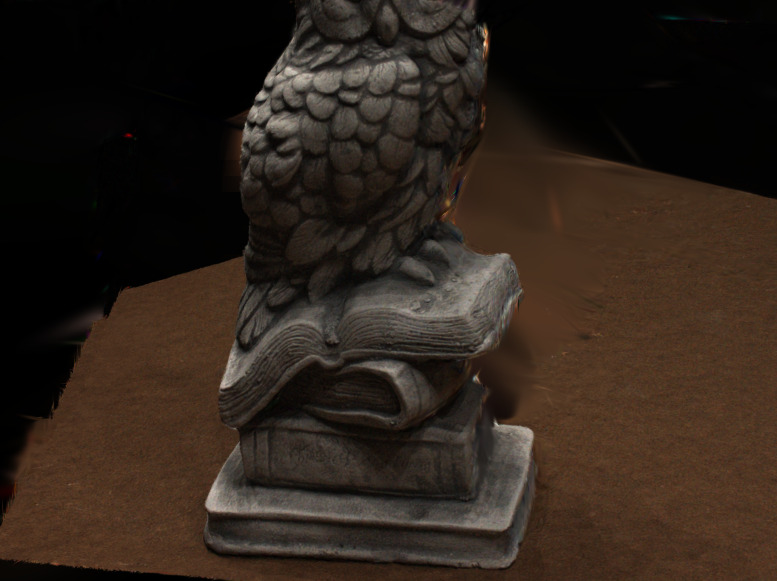} &
\includegraphics[width=\cellwt]{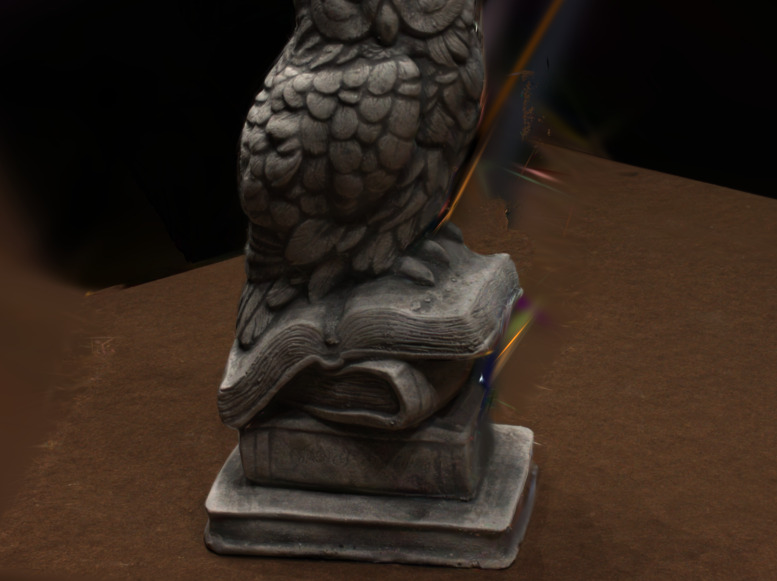} &
\includegraphics[width=\cellwt]{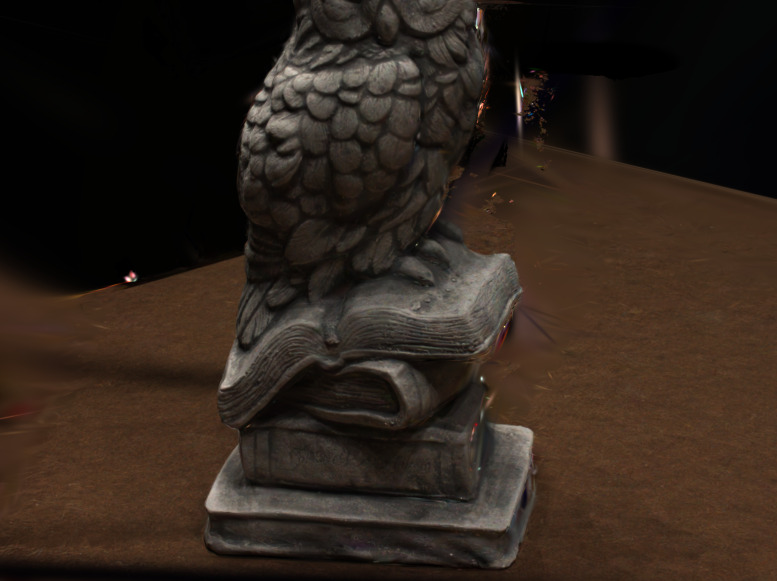} \\
\end{tabular}

\caption{Qualitative comparison of RGB renderings of a held out test view between UDH and the baselines on the DTU \textit{large overlap} setting using \textbf{only  3 training views}.}
\label{fig_supp:dtu_large_nvs_compare}
\end{figure*}

%% file: supplement_files/figs_supplement/dtu_large_mesh_square_crop.tex
\renewcommand\cellwt{0.135\linewidth} 
\renewcommand\hgapt{1.0pt}             
\renewcommand\vgapt{0.5pt}             
\renewcommand\rotvert{0.85cm}
\begin{figure*}[t!]
\centering
\setlength{\tabcolsep}{\hgapt}

\begin{tabular}{lccccccc}
{} & GT Image & PGSR & FatesGS & VGGS & MAtCha & DP-GS & UDH \\
\rotatebox{90}{\hspace{0.38cm} Scan37} &
\includegraphics[width=\cellwt, trim={490 0 98 0}, clip]{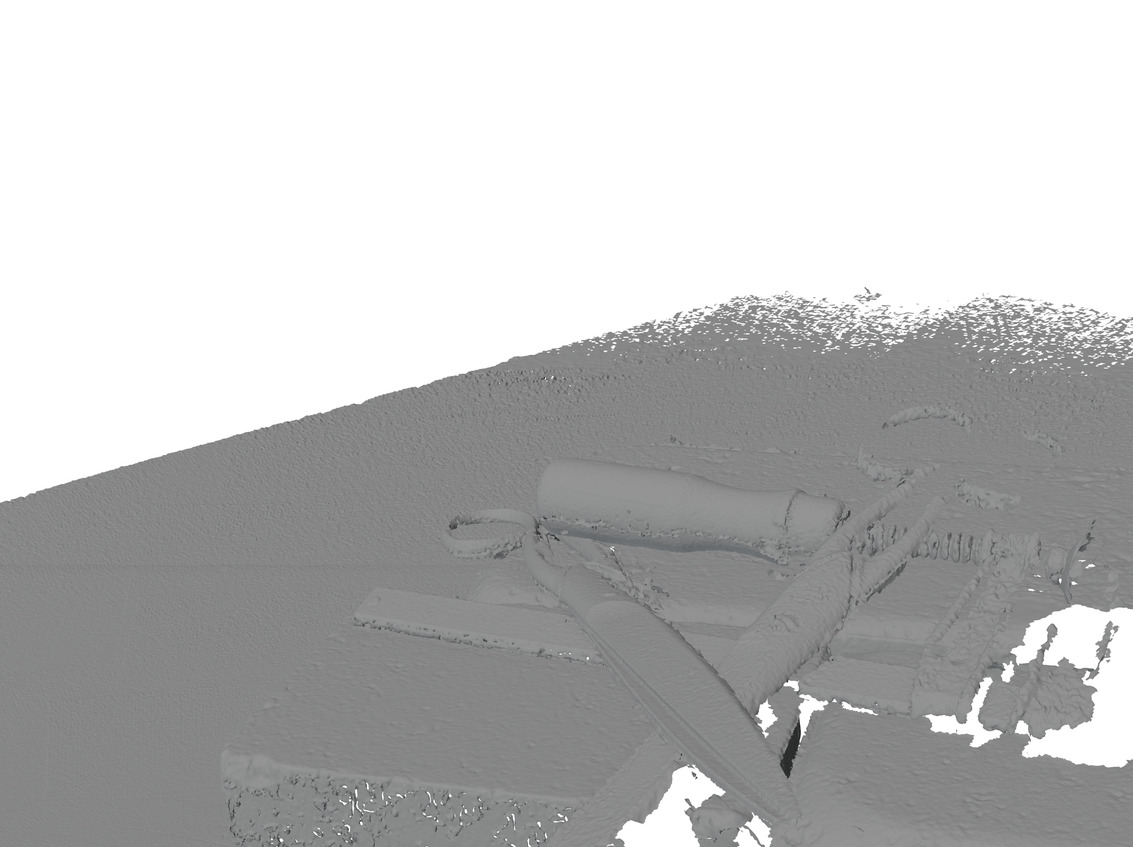} &
\includegraphics[width=\cellwt, trim={490 0 98 0}, clip]{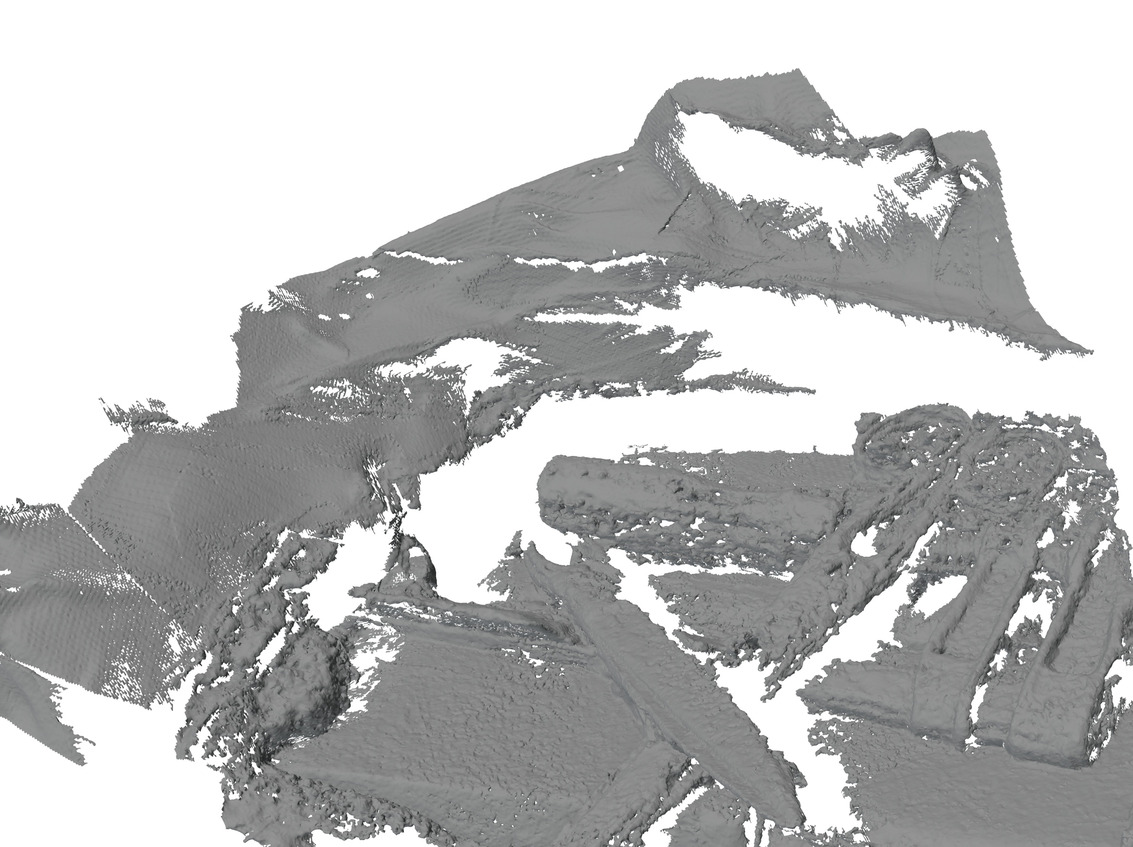} &
\includegraphics[width=\cellwt, trim={490 0 98 0}, clip]{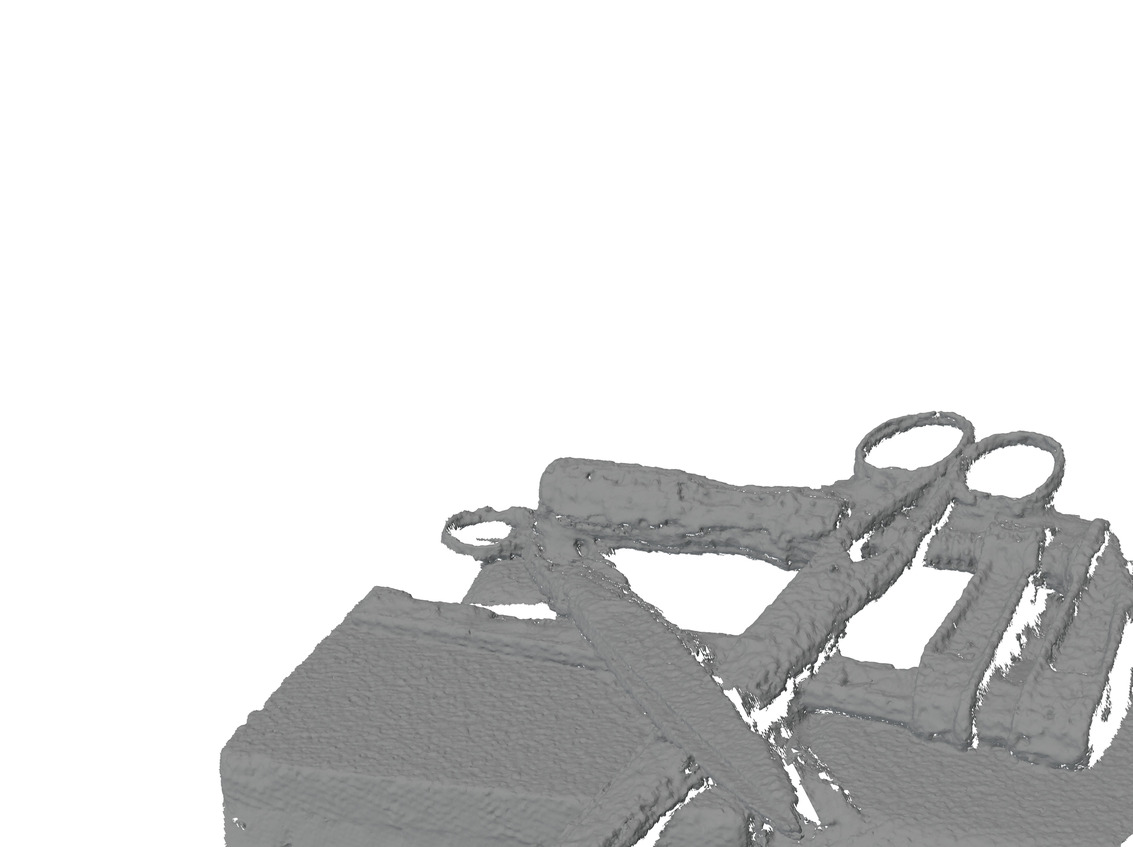} &
\includegraphics[width=\cellwt, trim={490 0 98 0}, clip]{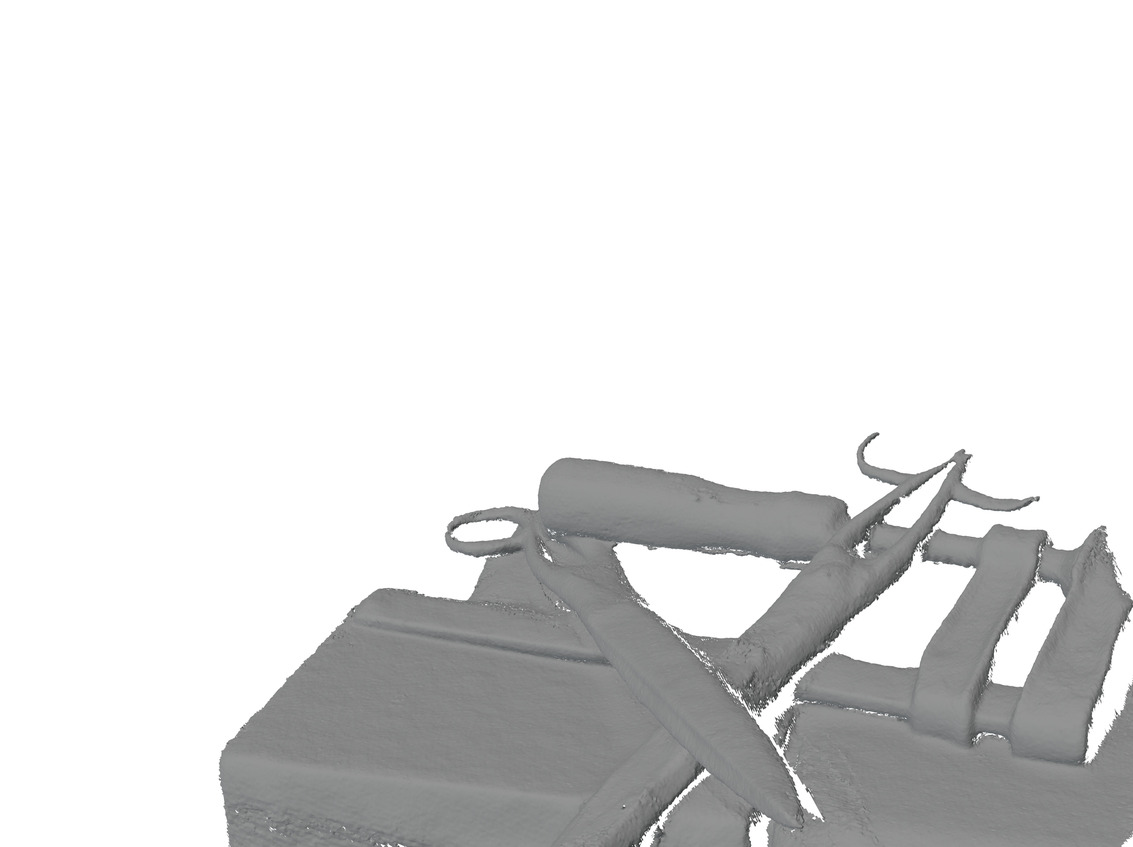} &
\includegraphics[width=\cellwt, trim={490 0 98 0}, clip]{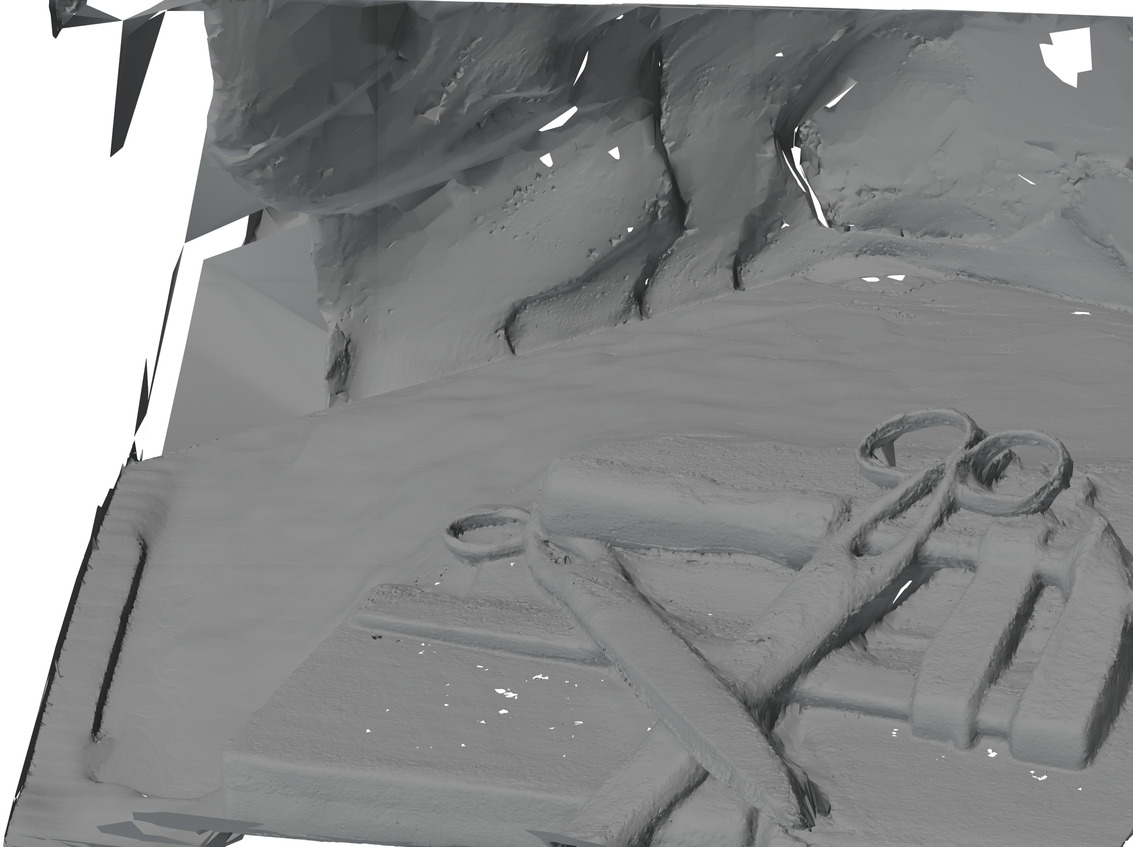} &
\includegraphics[width=\cellwt, trim={490 0 98 0}, clip]{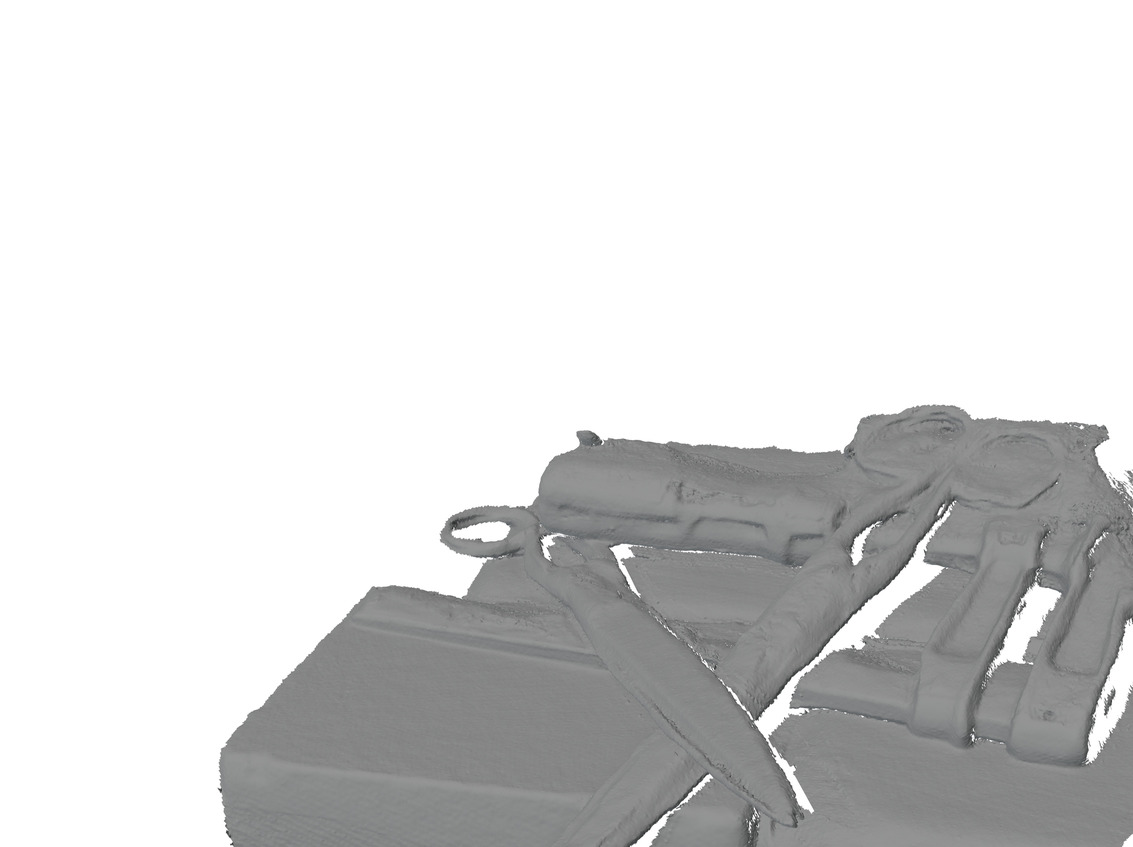} &
\includegraphics[width=\cellwt, trim={490 0 98 0}, clip]{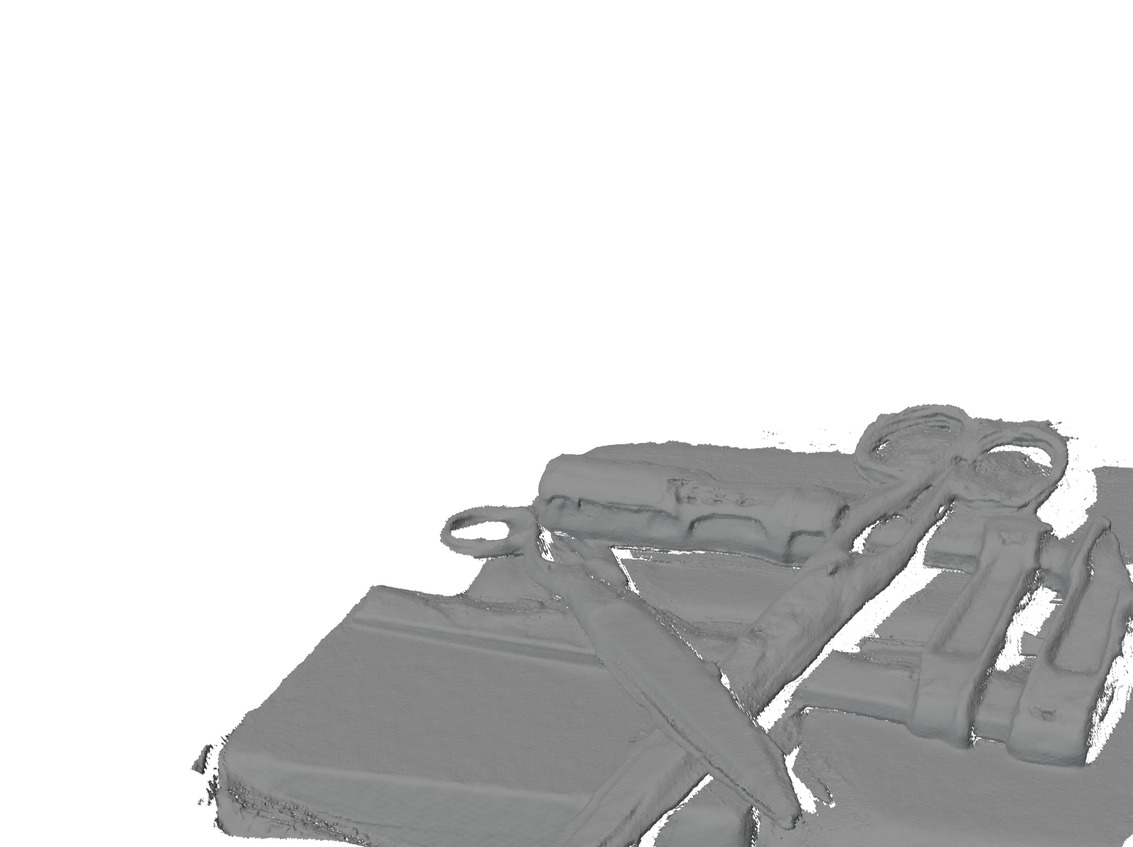} \\

\rotatebox{90}{\hspace{0.38cm} Scan55} &
\includegraphics[width=\cellwt, trim={277 0 311 0}, clip]{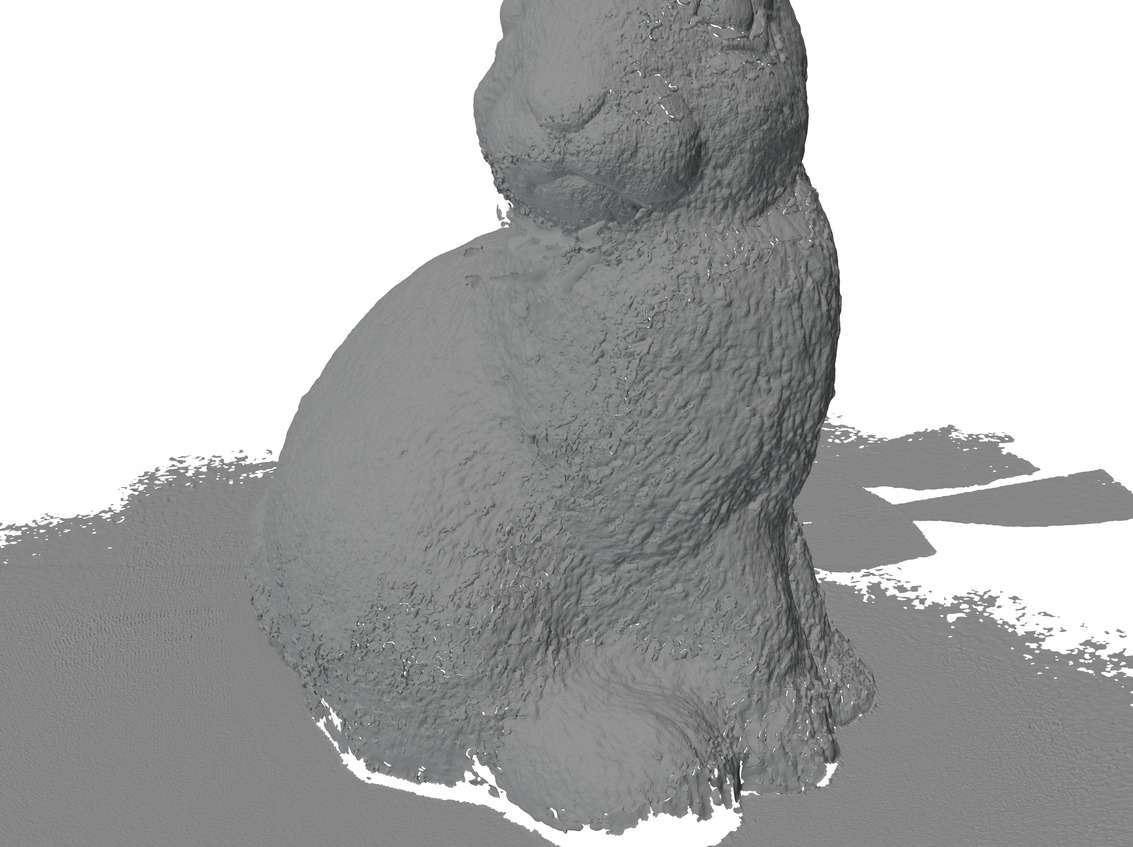} &
\includegraphics[width=\cellwt, trim={277 0 311 0}, clip]{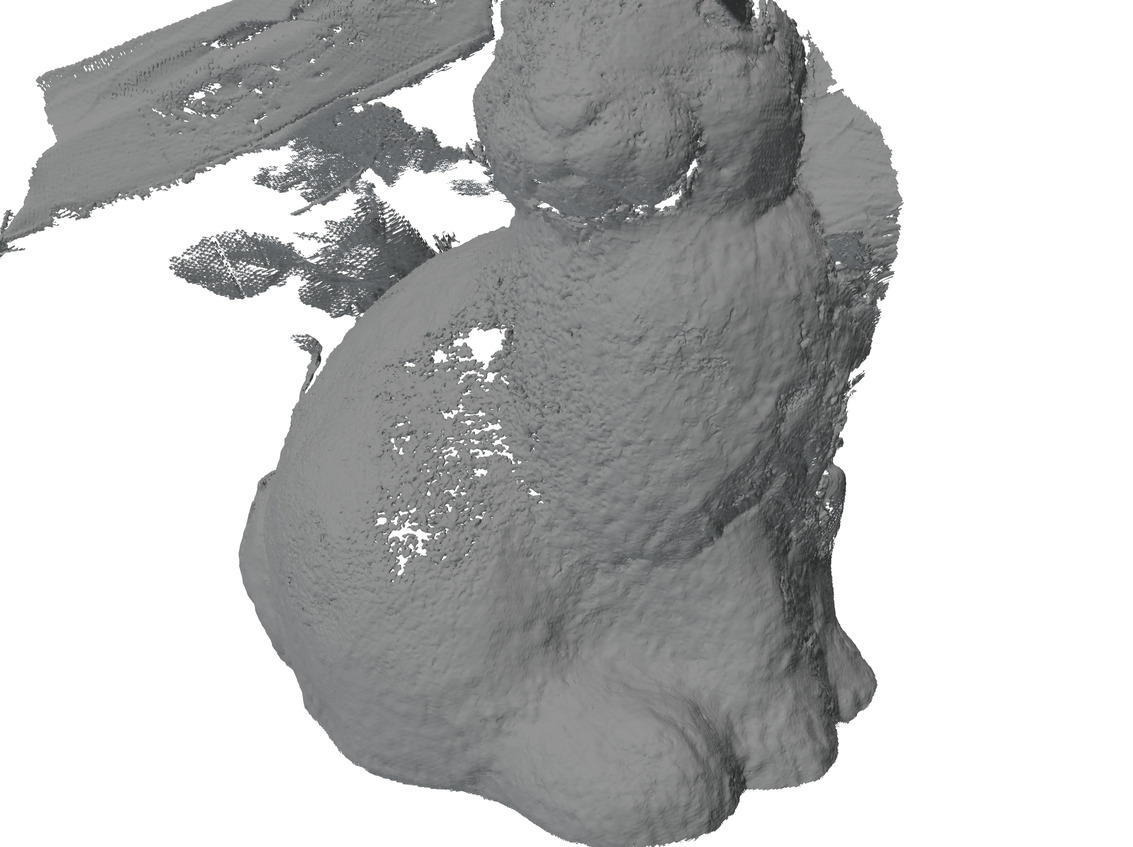} &
\includegraphics[width=\cellwt, trim={277 0 311 0}, clip]{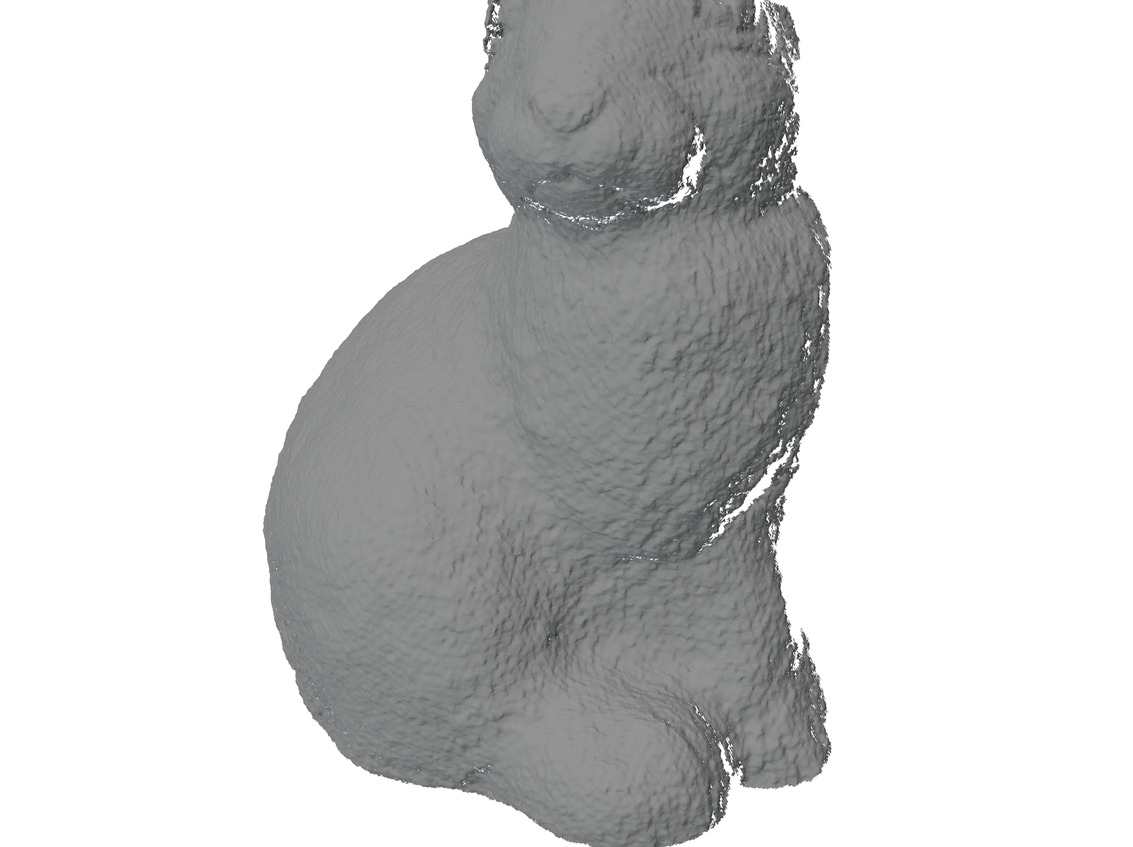} &
\includegraphics[width=\cellwt, trim={277 0 311 0}, clip]{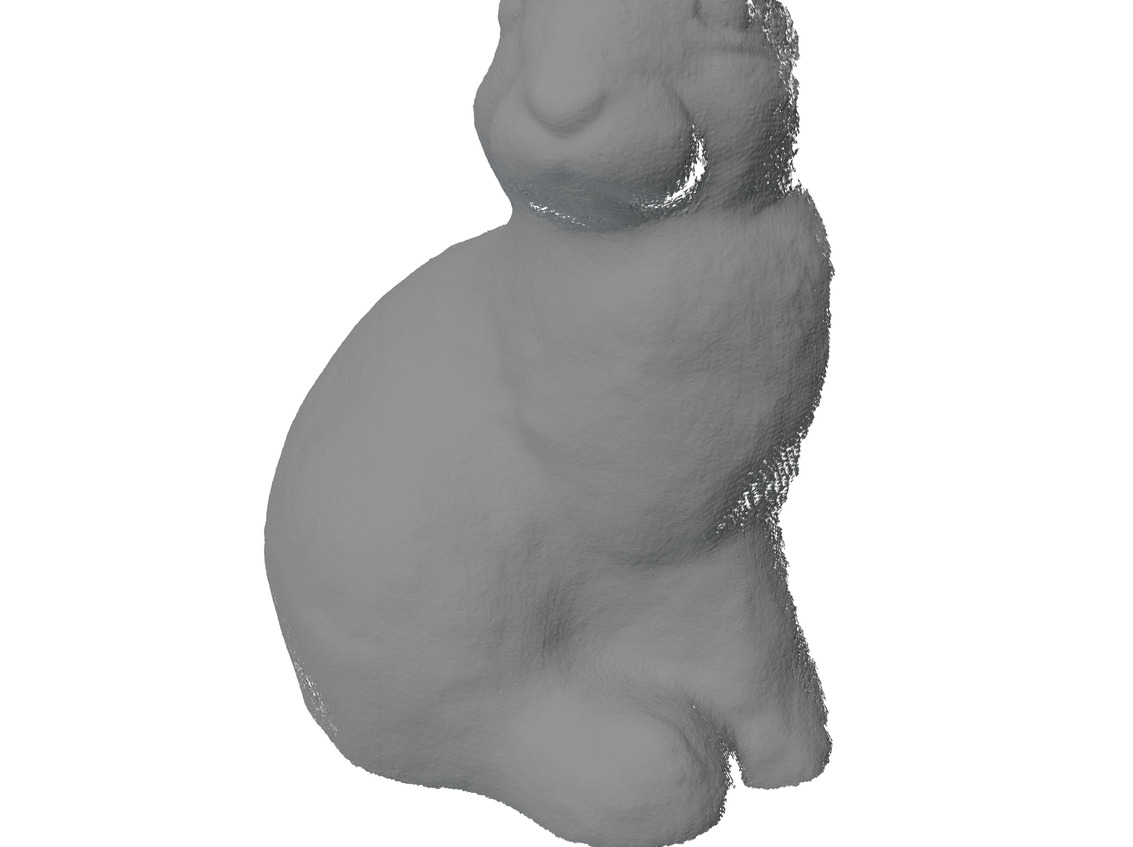} &
\includegraphics[width=\cellwt, trim={277 0 311 0}, clip]{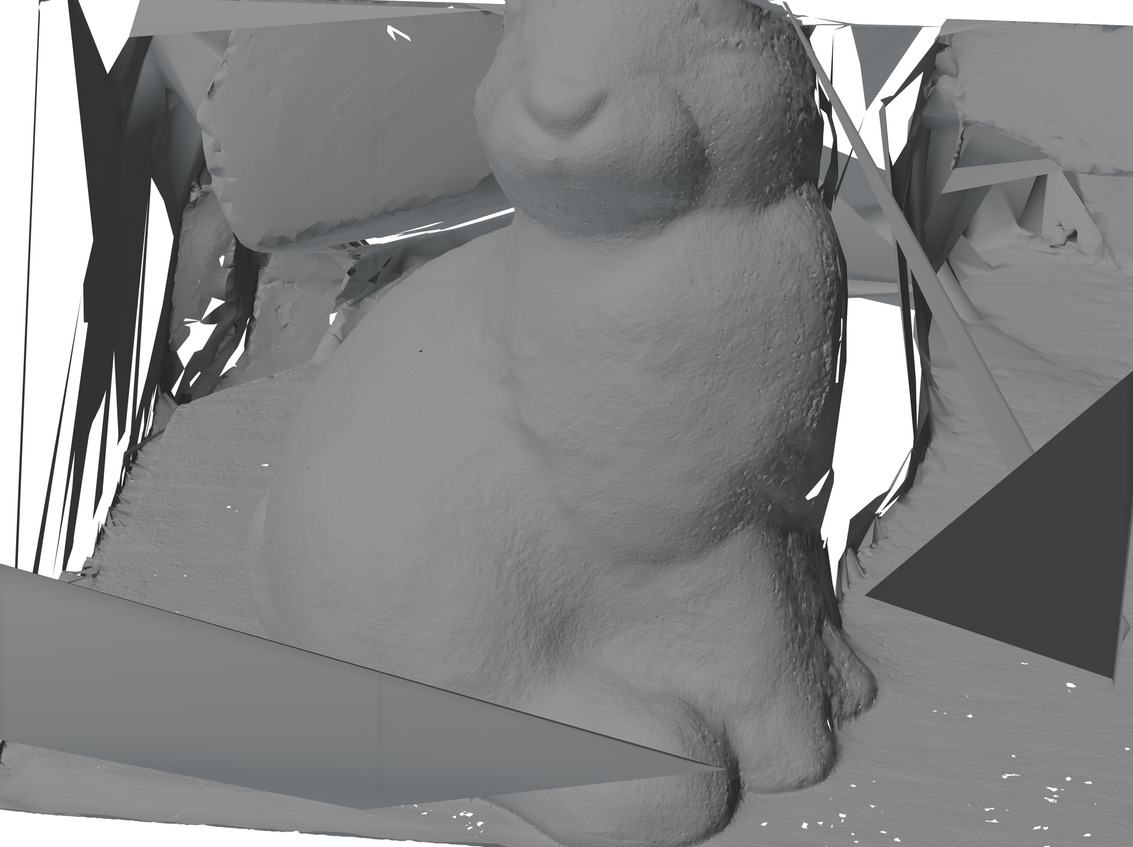} &
\includegraphics[width=\cellwt, trim={277 0 311 0}, clip]{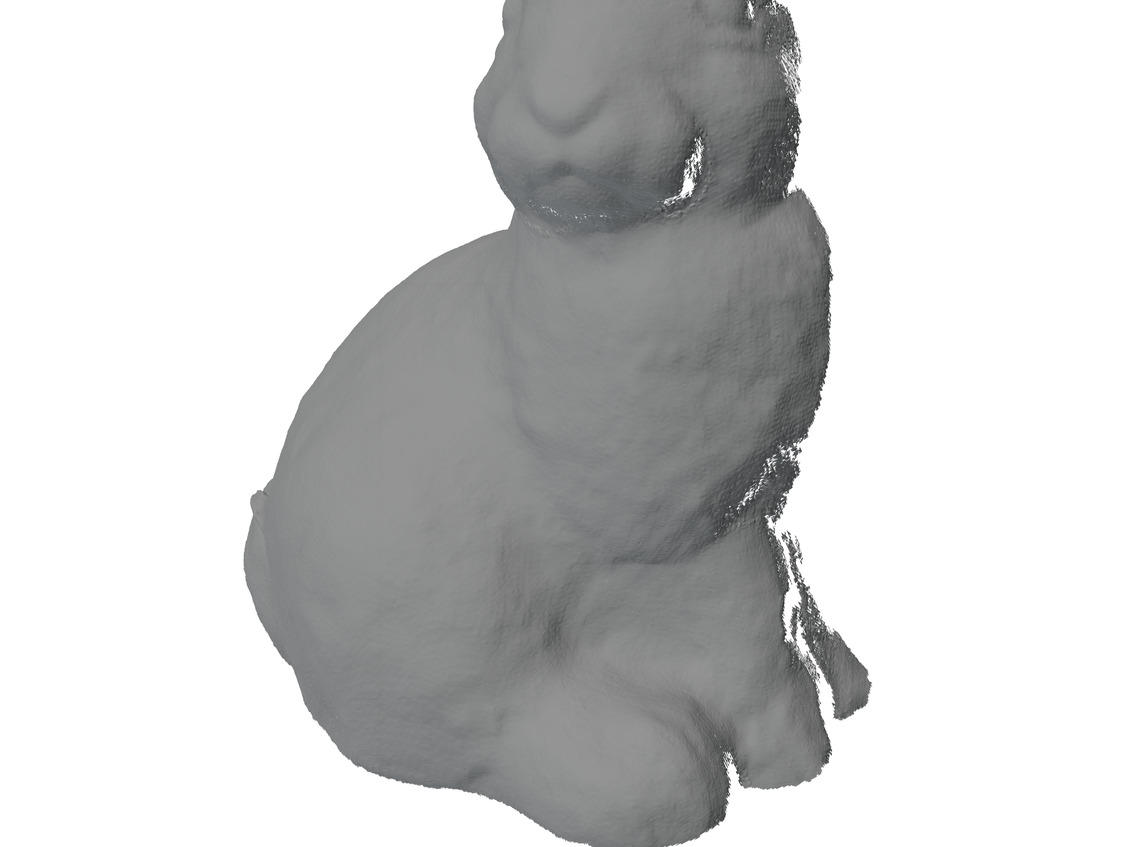} &
\includegraphics[width=\cellwt, trim={277 0 311 0}, clip]{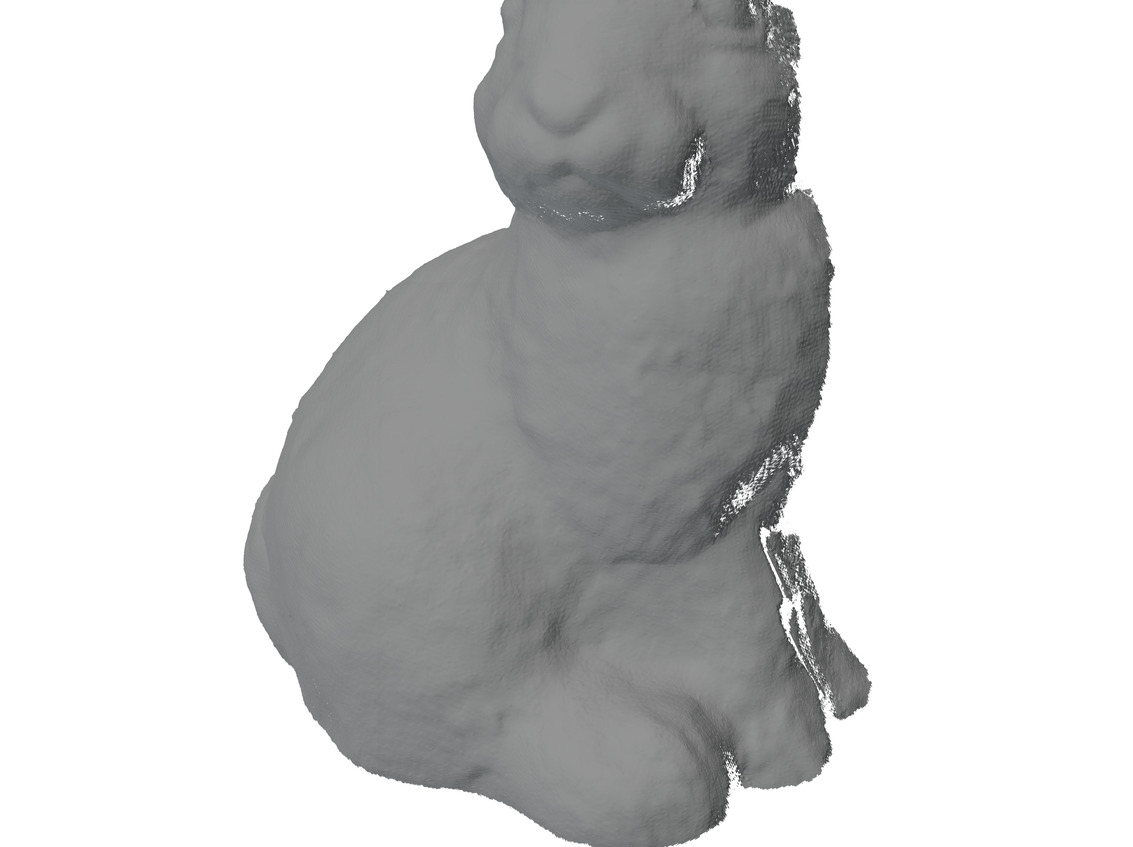} \\

\rotatebox{90}{\hspace{0.38cm} Scan65} &
\includegraphics[width=\cellwt, trim={494 0 94 0}, clip]{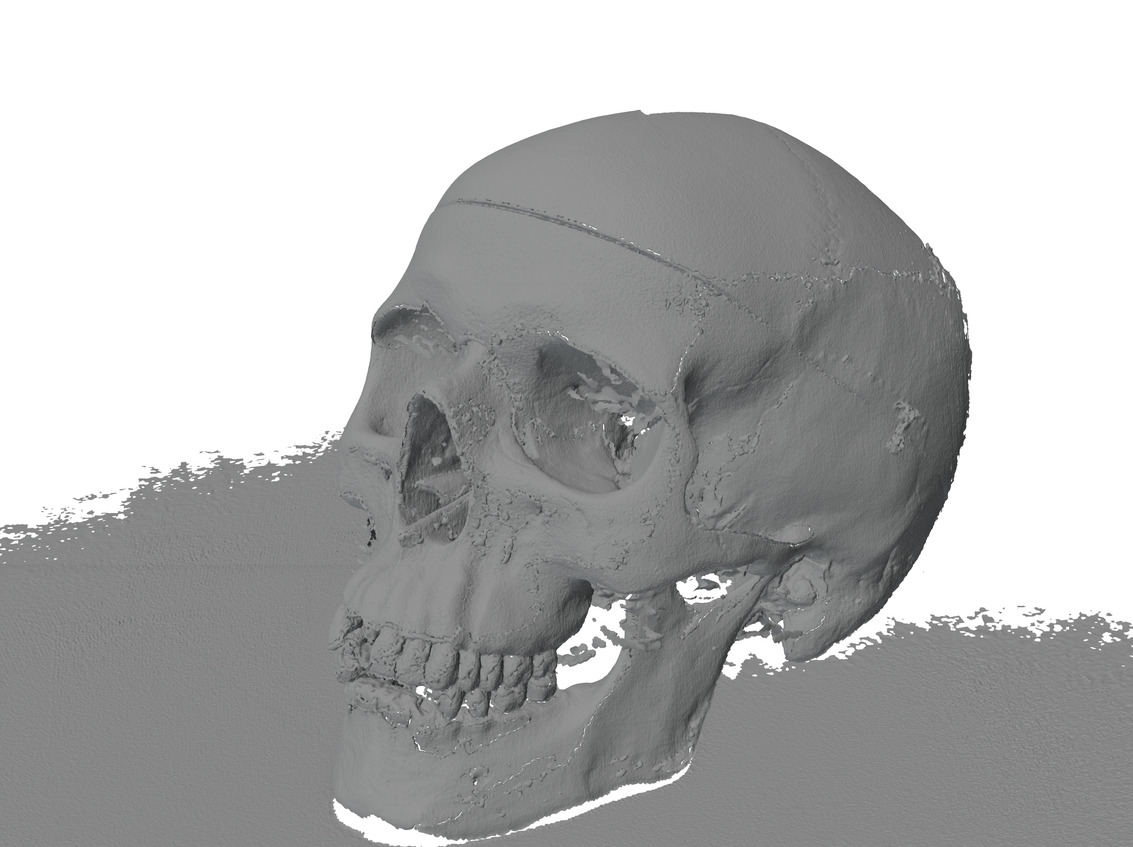} &
\includegraphics[width=\cellwt, trim={494 0 94 0}, clip]{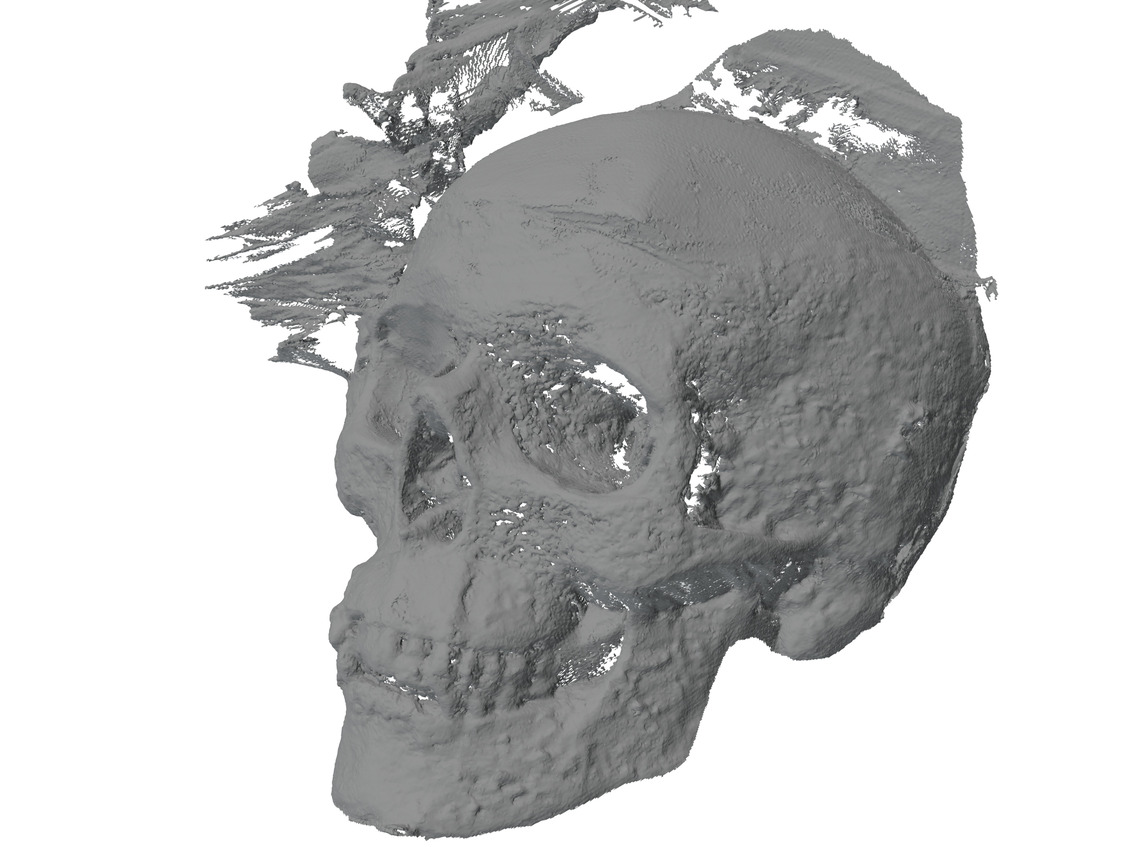} &
\includegraphics[width=\cellwt, trim={494 0 94 0}, clip]{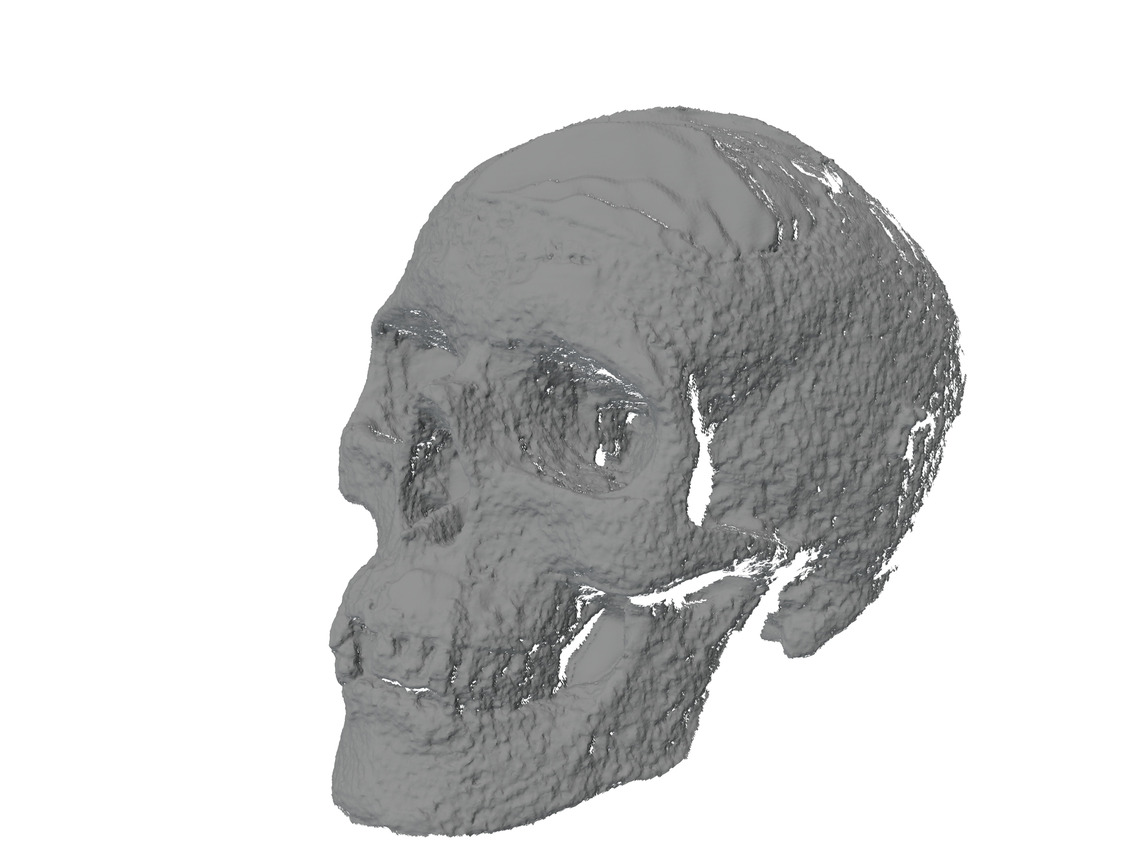} &
\includegraphics[width=\cellwt, trim={494 0 94 0}, clip]{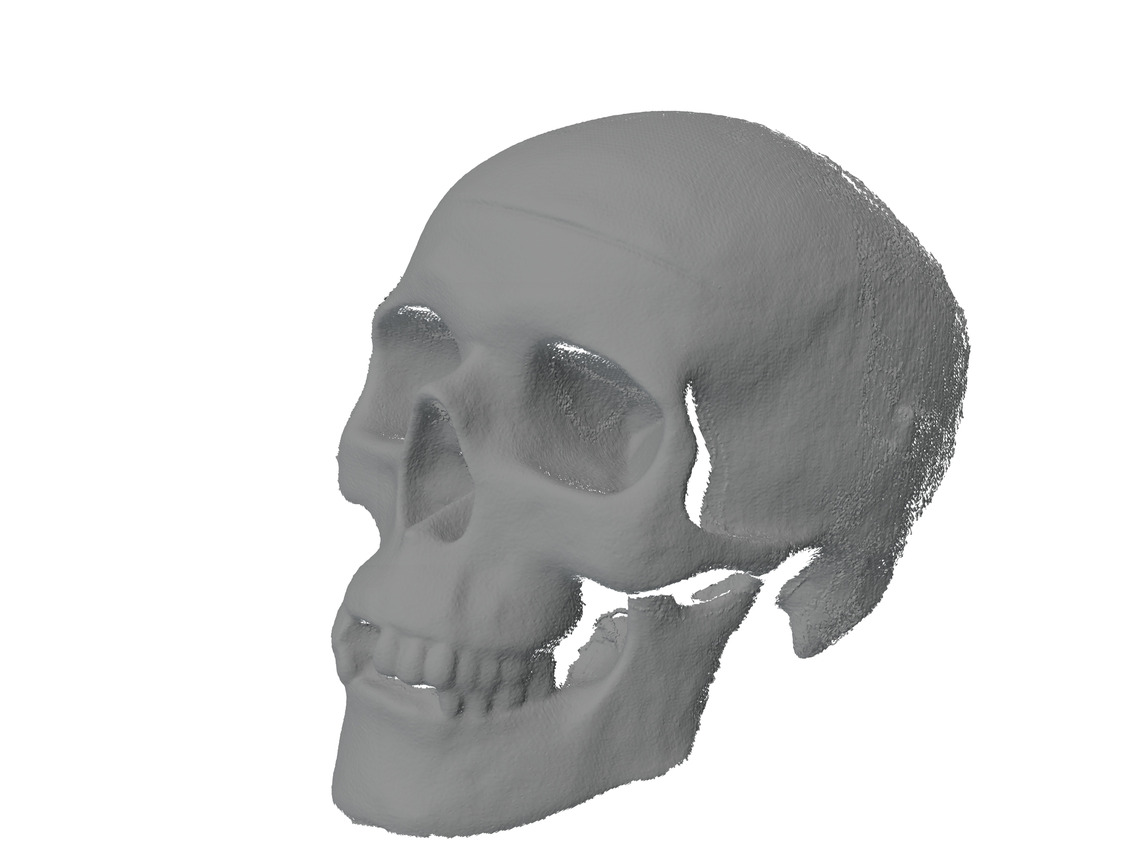} &
\includegraphics[width=\cellwt, trim={494 0 94 0}, clip]{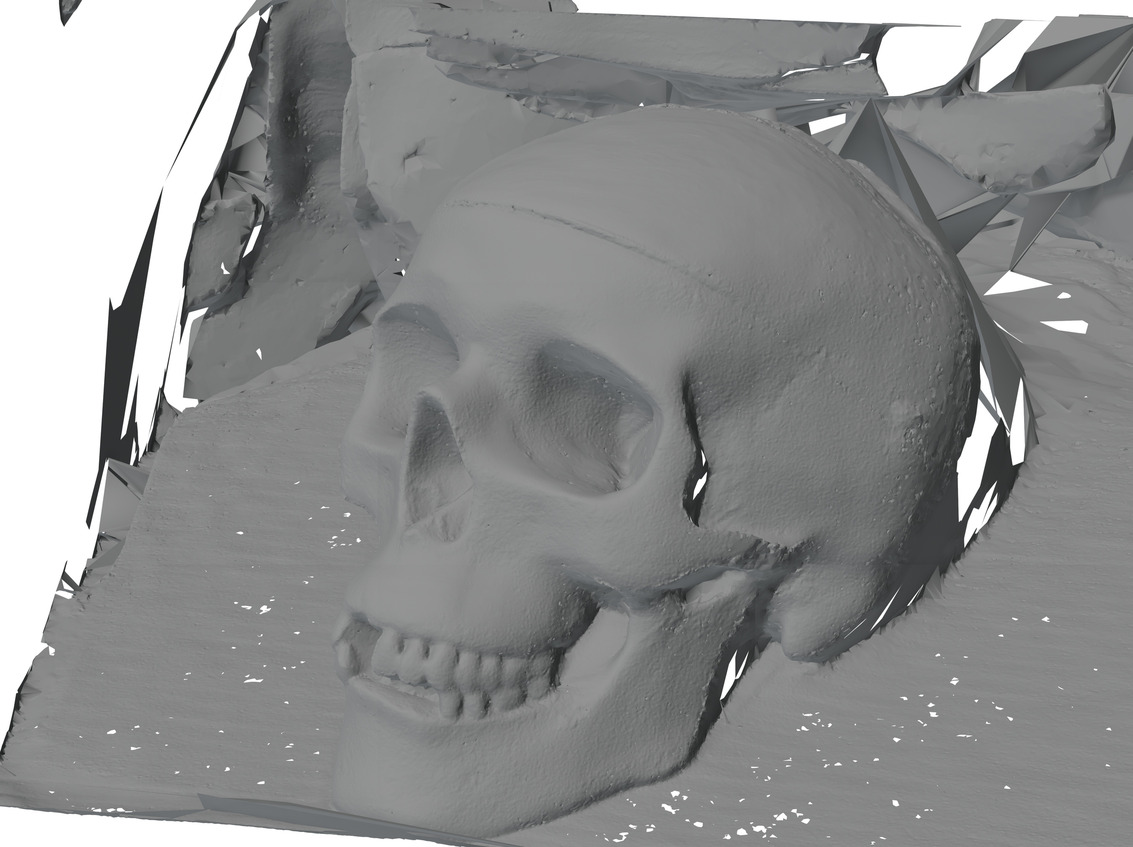} &
\includegraphics[width=\cellwt, trim={494 0 94 0}, clip]{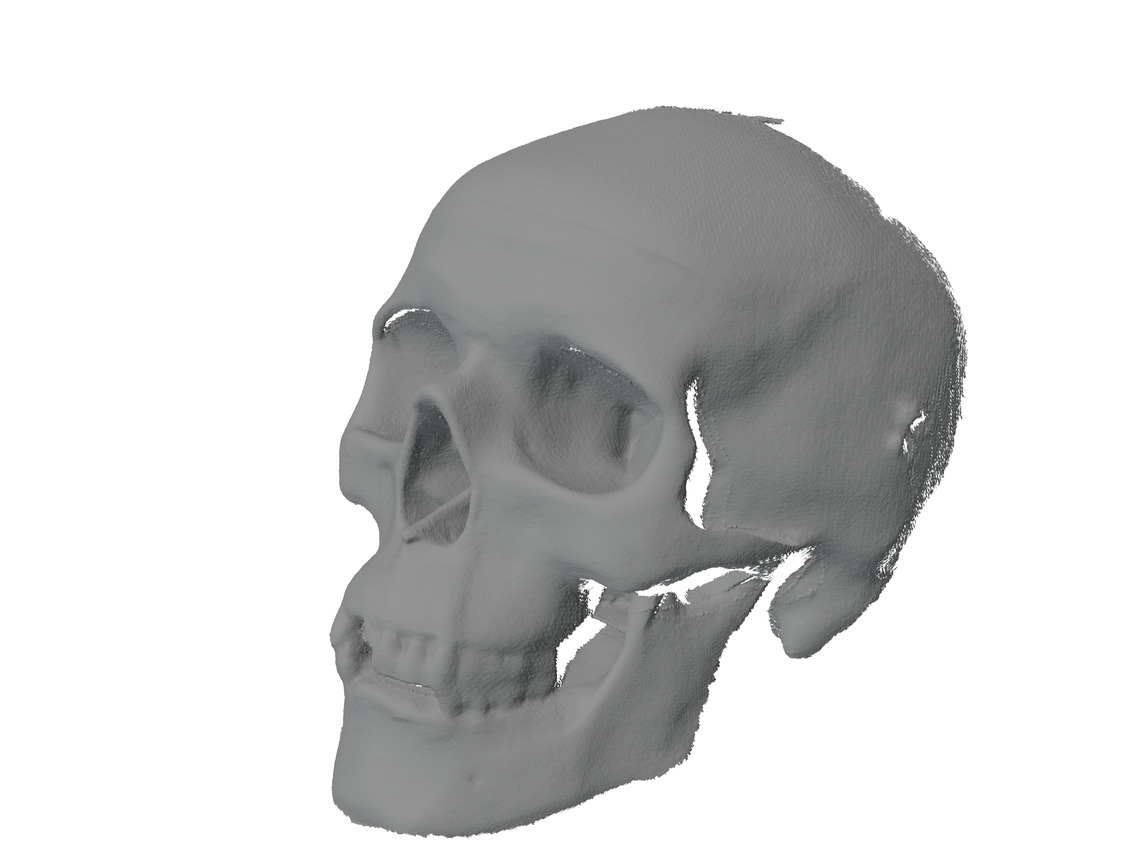} &
\includegraphics[width=\cellwt, trim={494 0 94 0}, clip]{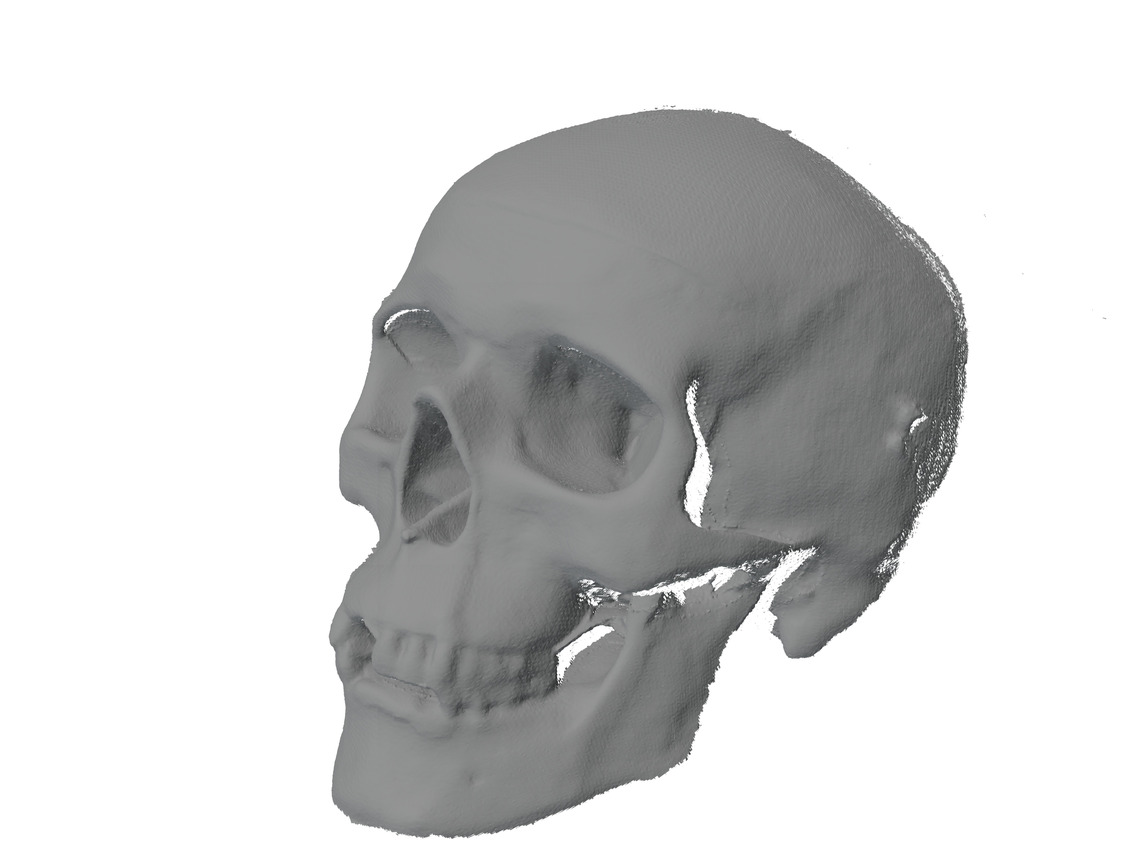} \\
\rotatebox{90}{\hspace{0.38cm} Scan97} &
\includegraphics[width=\cellwt, trim={588 0 0 0}, clip]{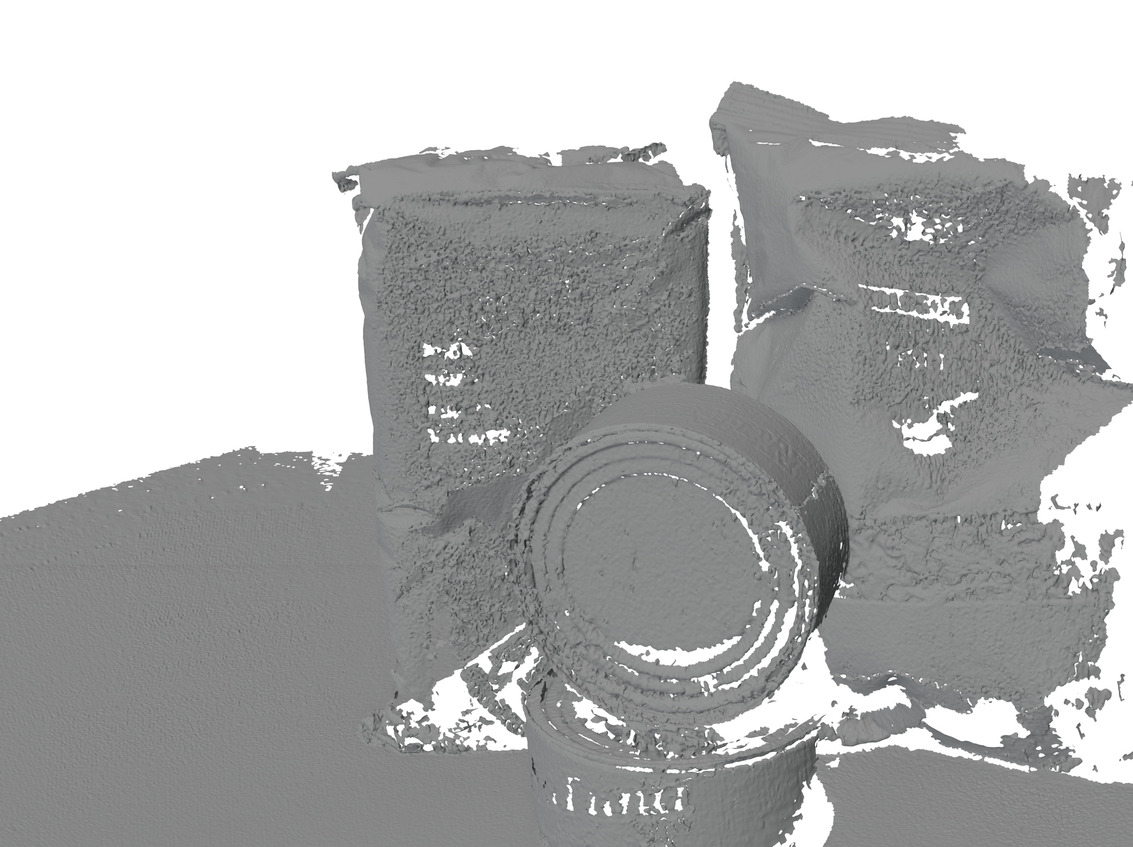} &
\includegraphics[width=\cellwt, trim={588 0 0 0}, clip]{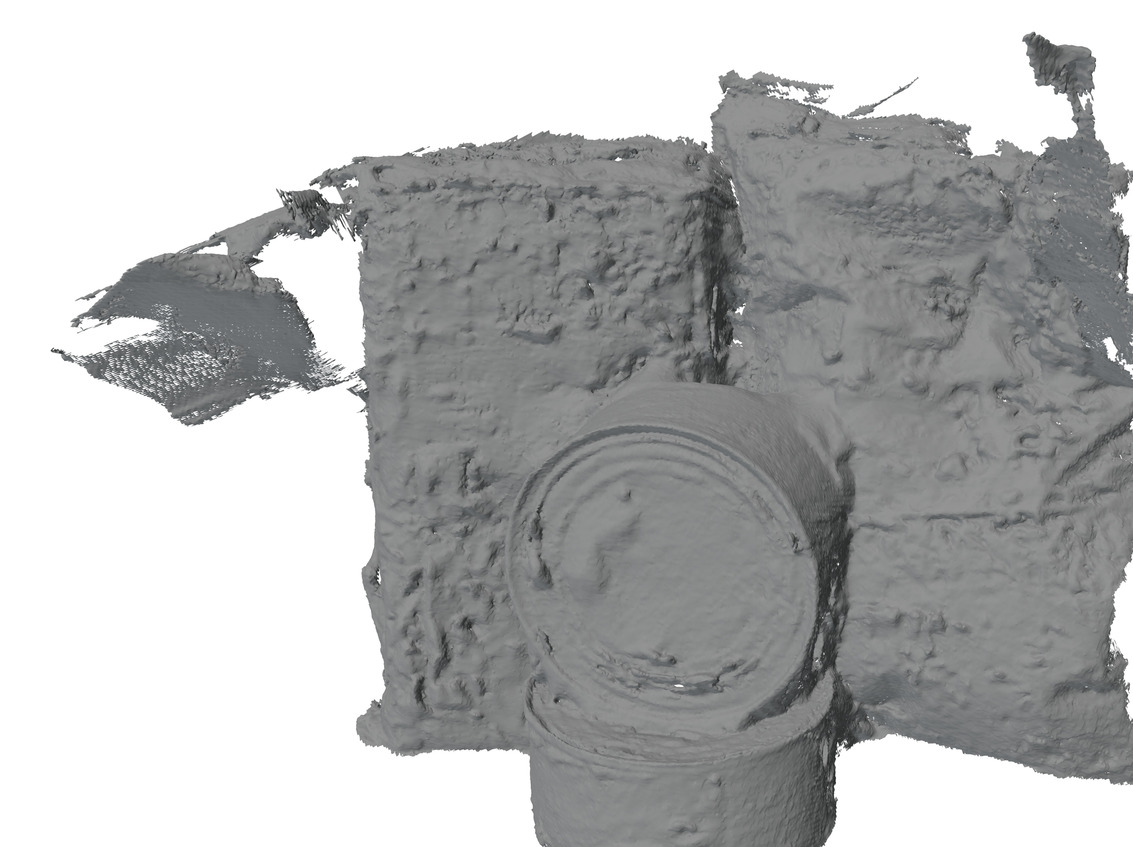} &
\includegraphics[width=\cellwt, trim={588 0 0 0}, clip]{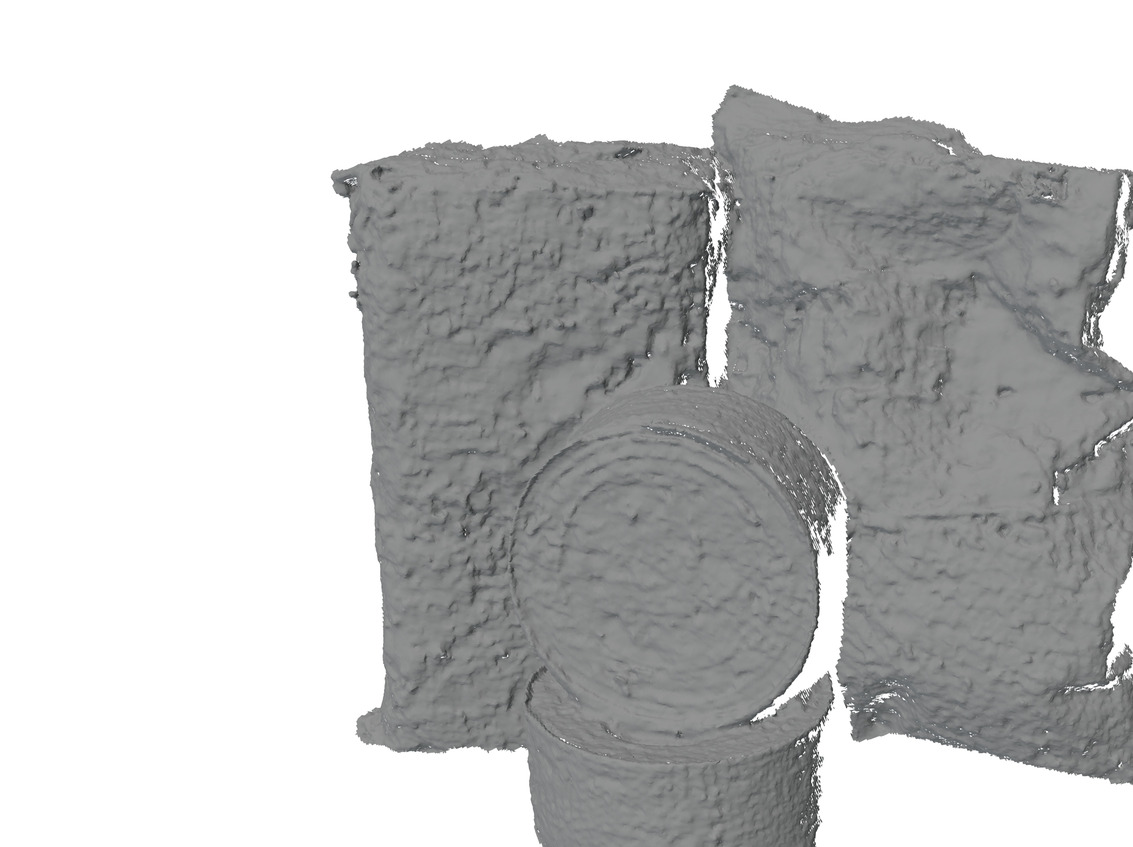} &
\includegraphics[width=\cellwt, trim={588 0 0 0}, clip]{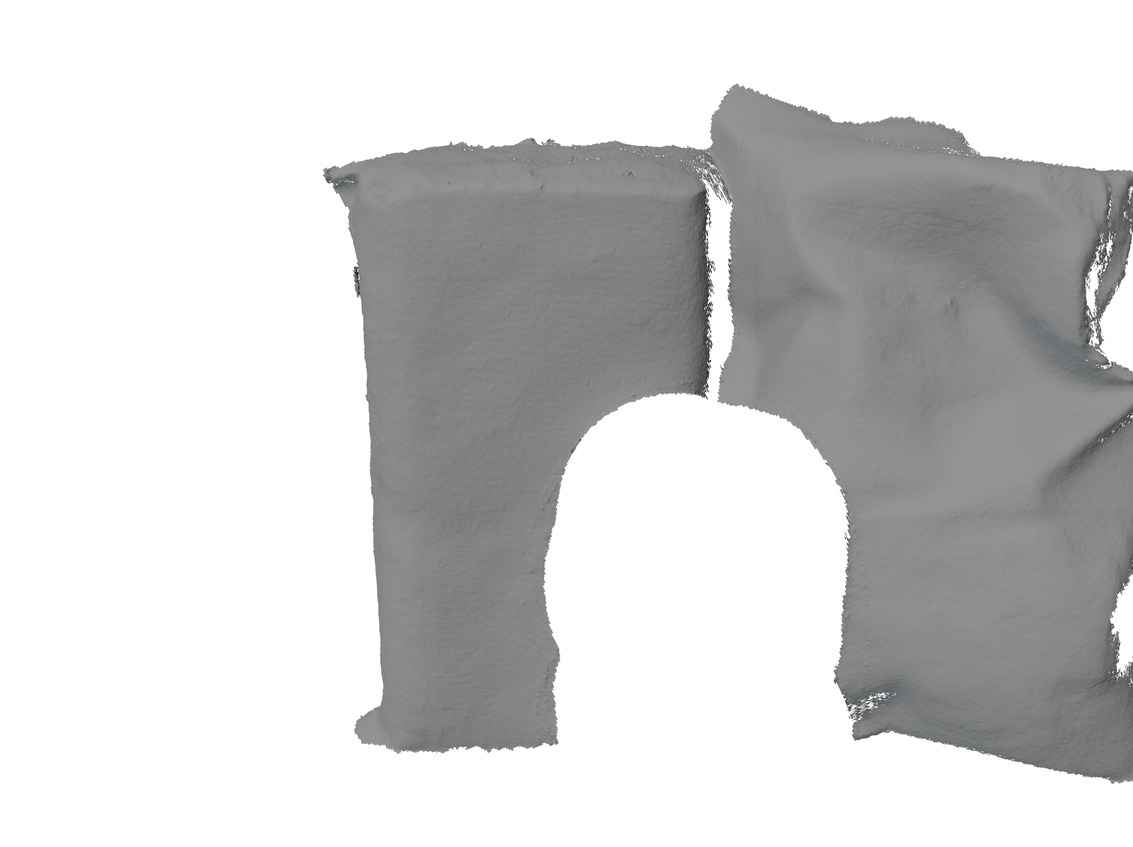} &
\includegraphics[width=\cellwt, trim={588 0 0 0}, clip]{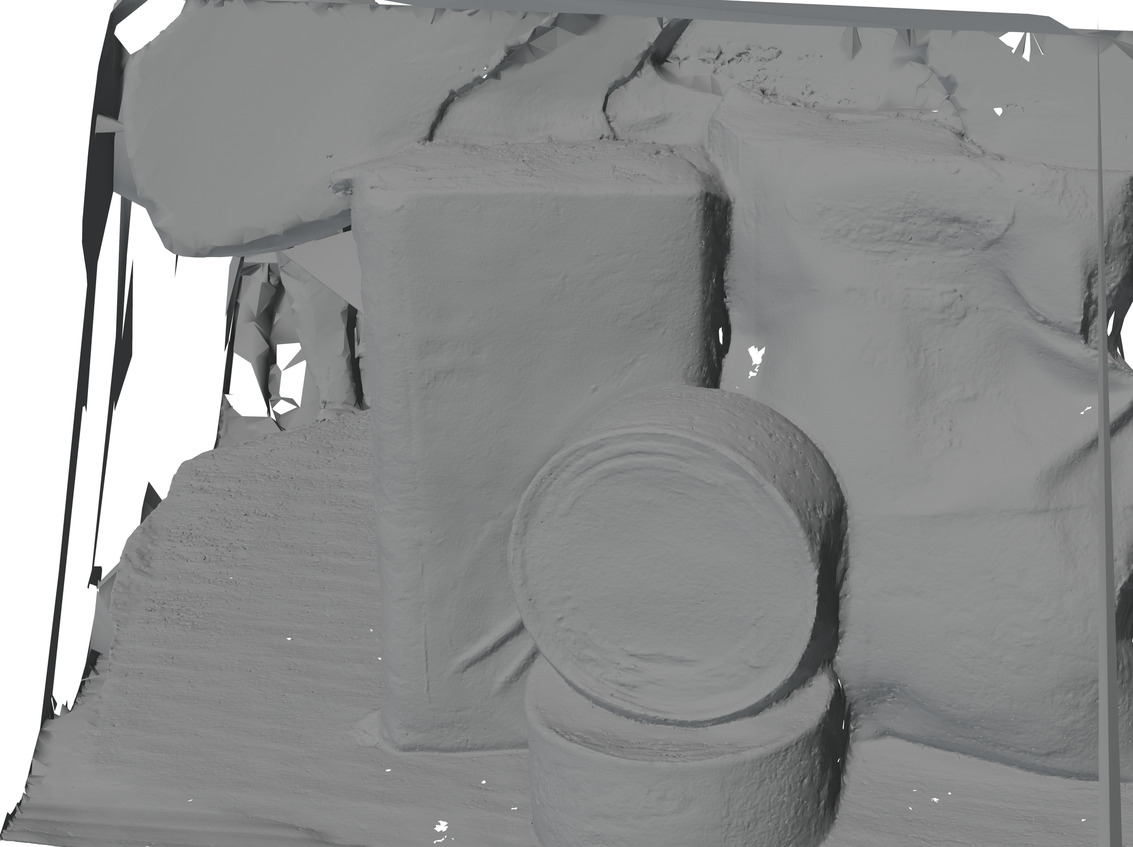} &
\includegraphics[width=\cellwt, trim={588 0 0 0}, clip]{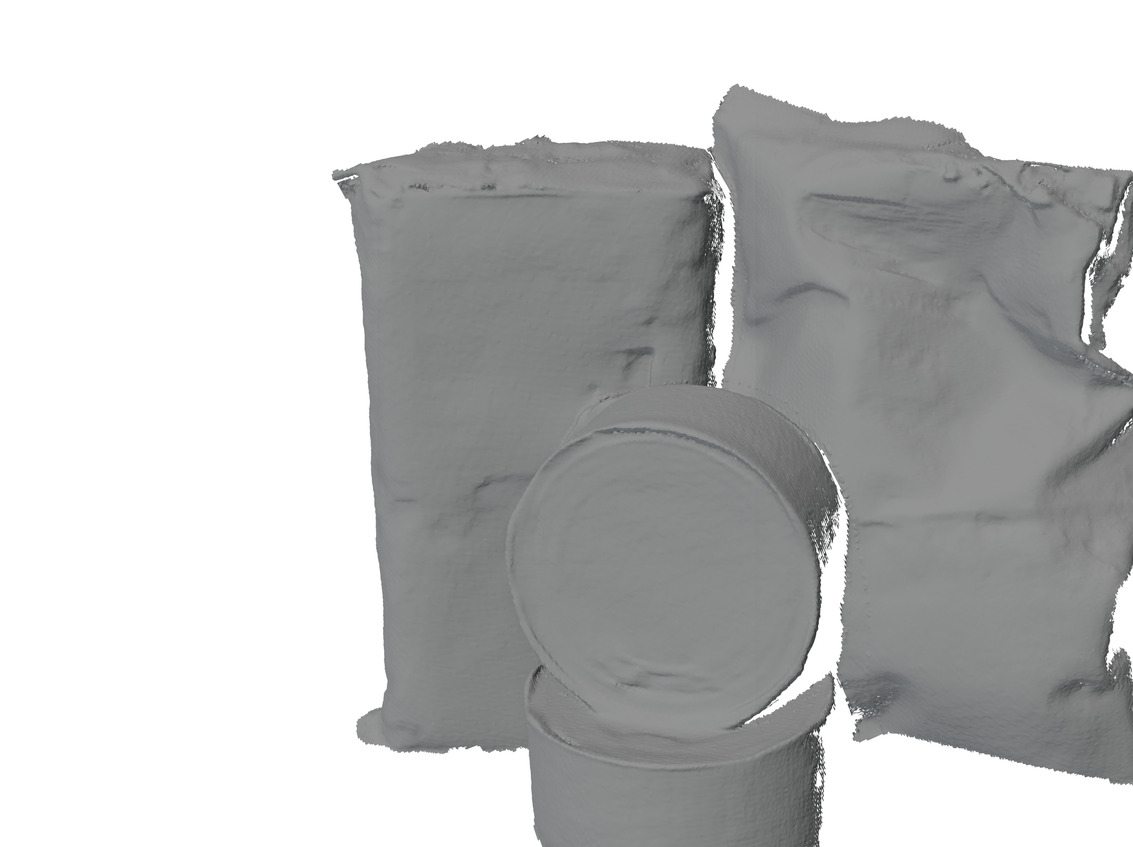} &
\includegraphics[width=\cellwt, trim={588 0 0 0}, clip]{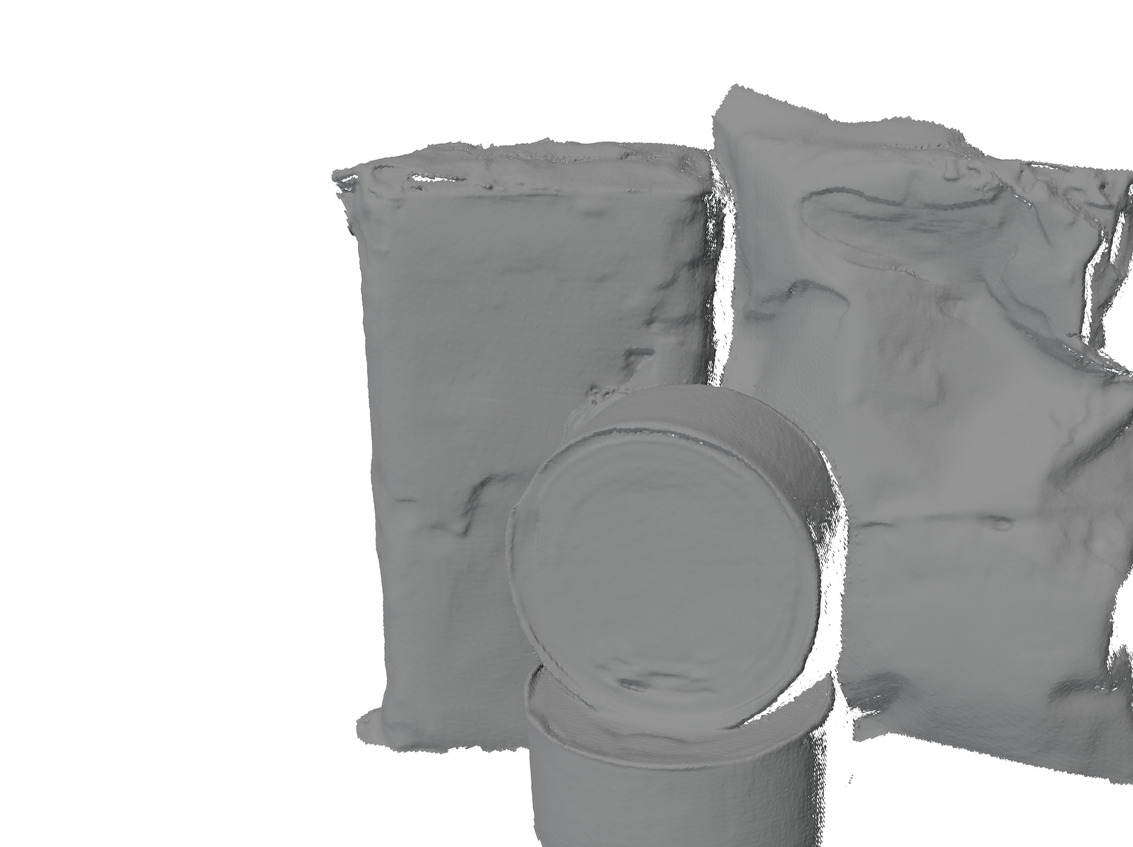} \\
\rotatebox{90}{\hspace{0.38cm} Scan110} &
\includegraphics[width=\cellwt, trim={441 0 147 0}, clip]{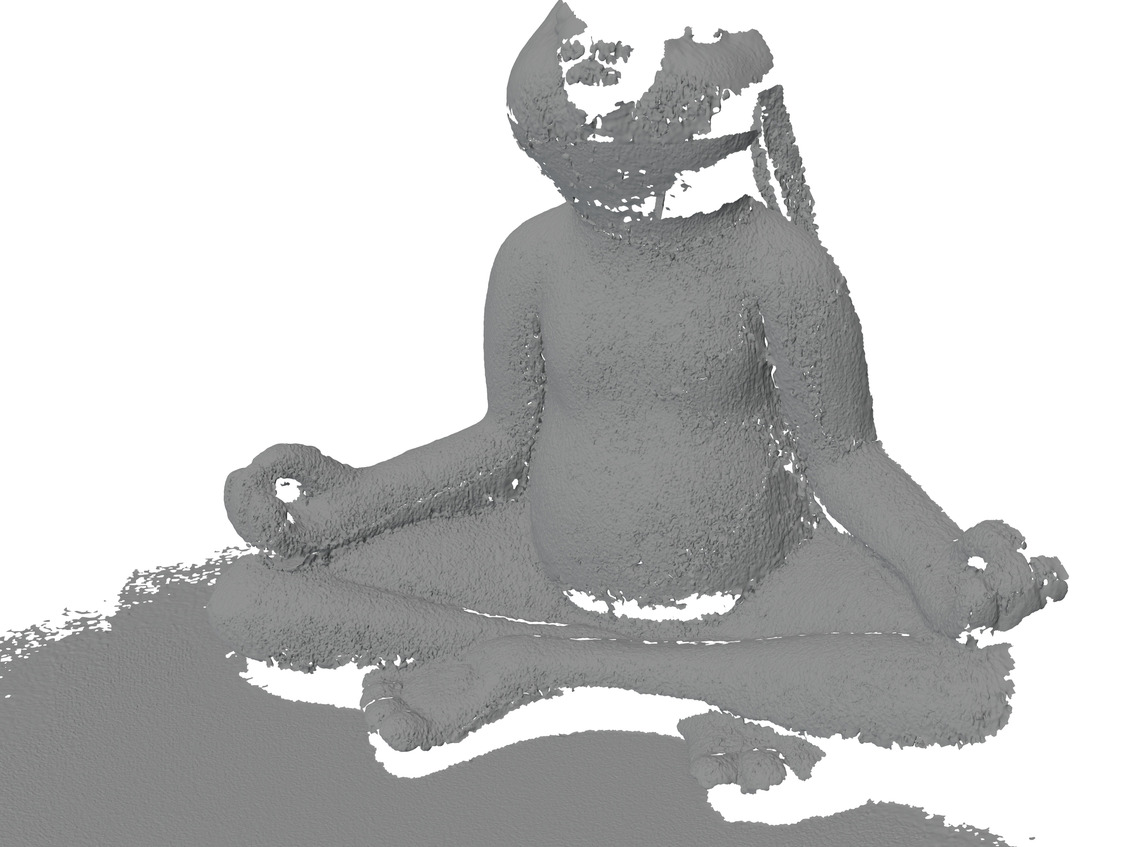} &
\includegraphics[width=\cellwt, trim={441 0 147 0}, clip]{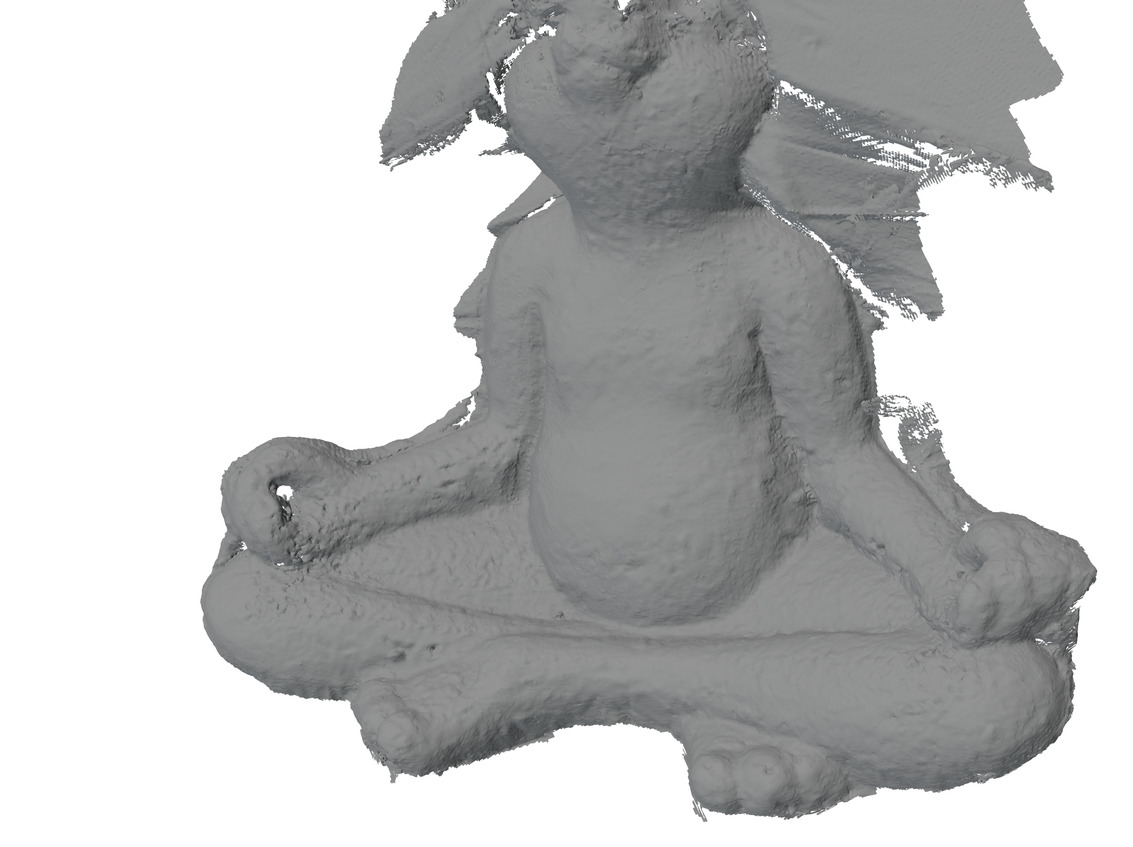} &
\includegraphics[width=\cellwt, trim={441 0 147 0}, clip]{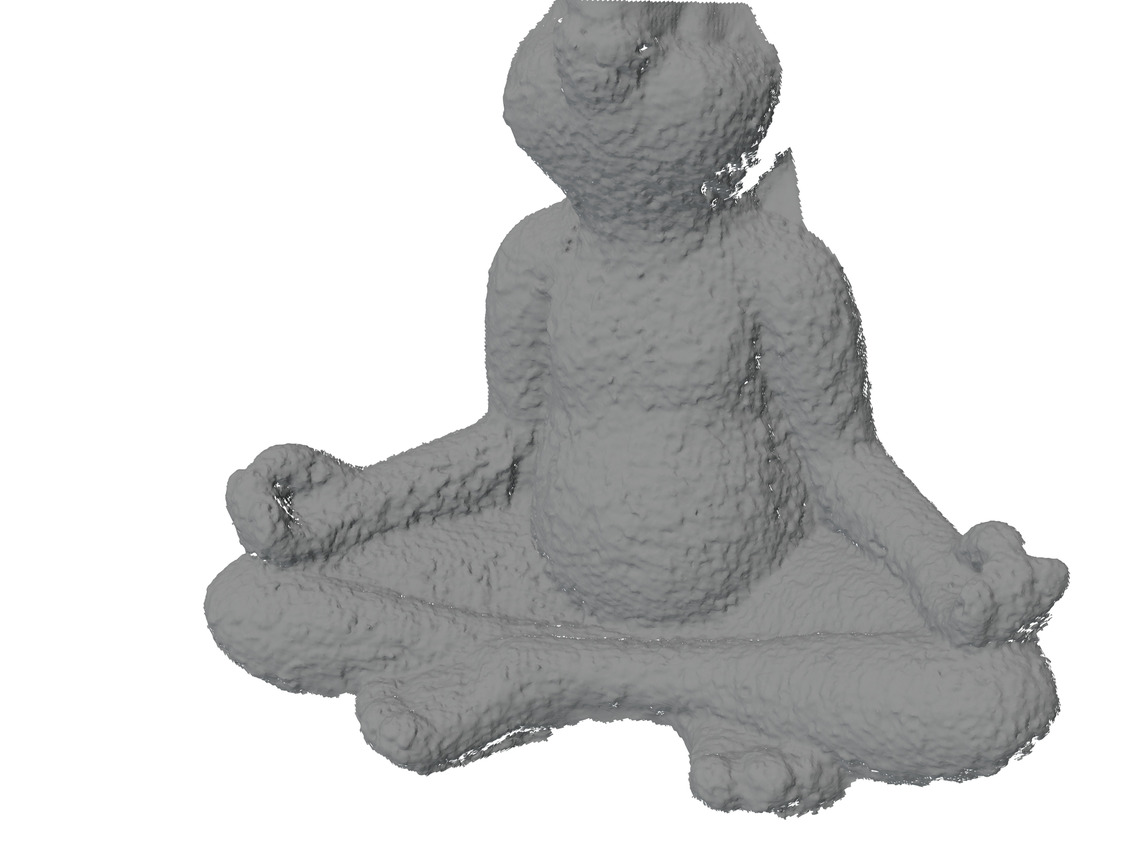} &
\includegraphics[width=\cellwt, trim={441 0 147 0}, clip]{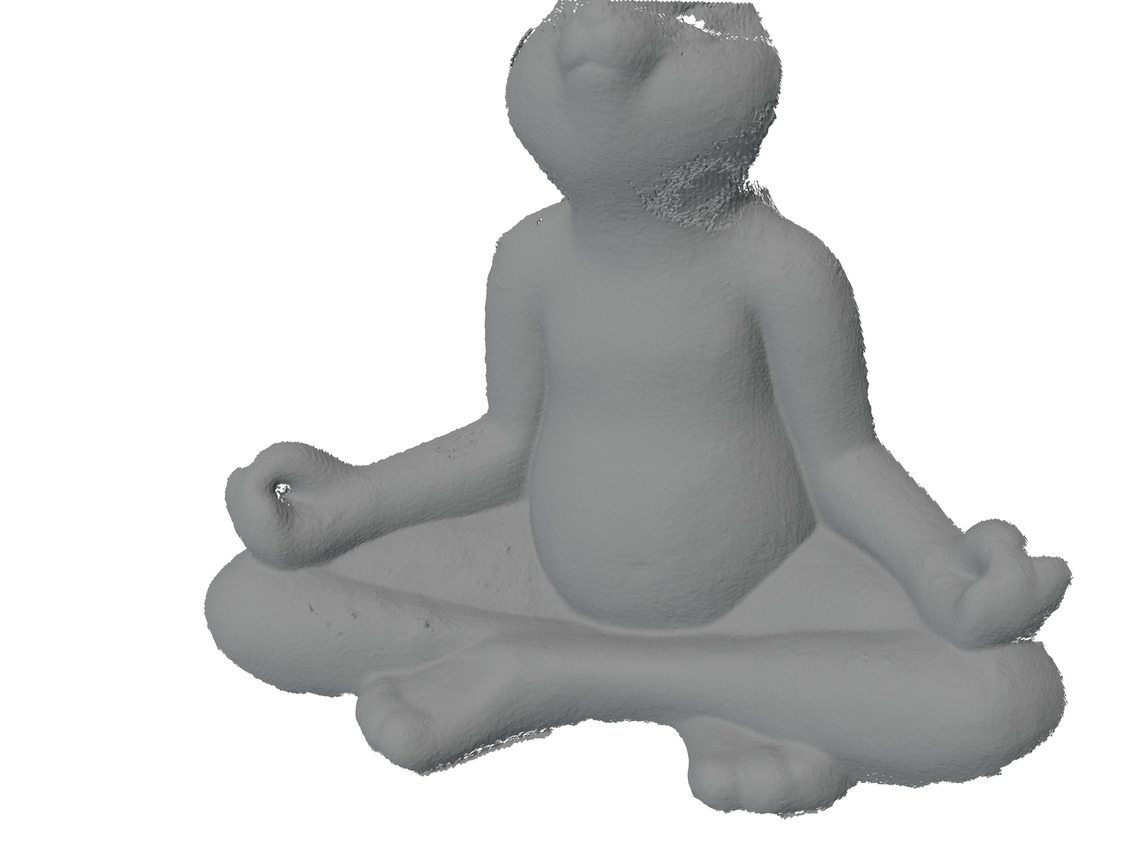} &
\includegraphics[width=\cellwt, trim={441 0 147 0}, clip]{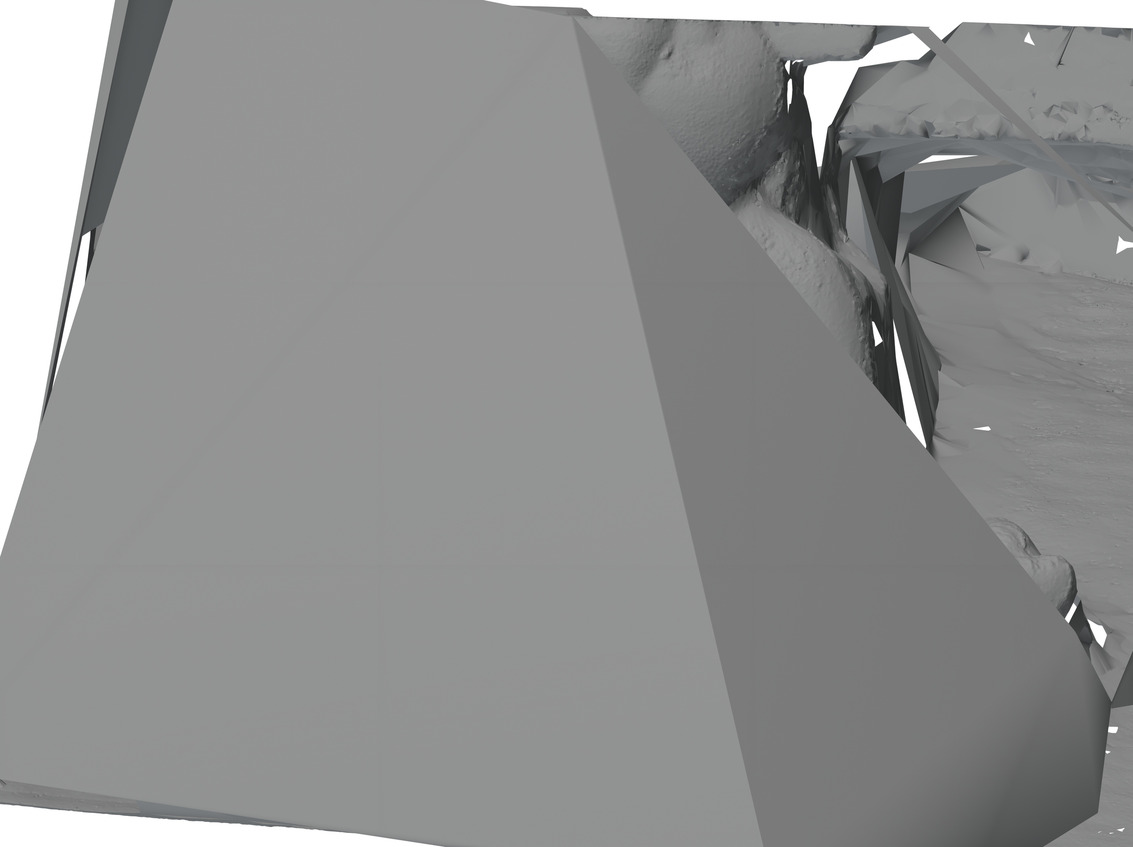} &
\includegraphics[width=\cellwt, trim={441 0 147 0}, clip]{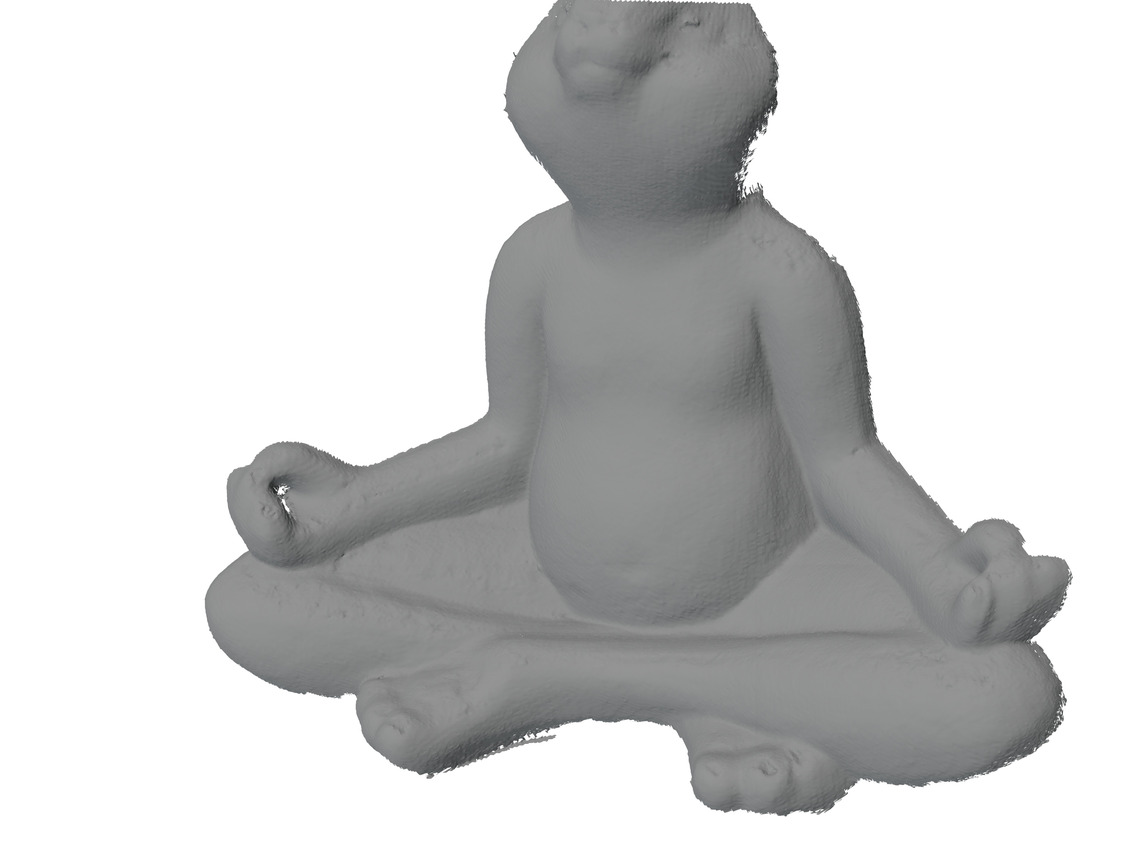} &
\includegraphics[width=\cellwt, trim={441 0 147 0}, clip]{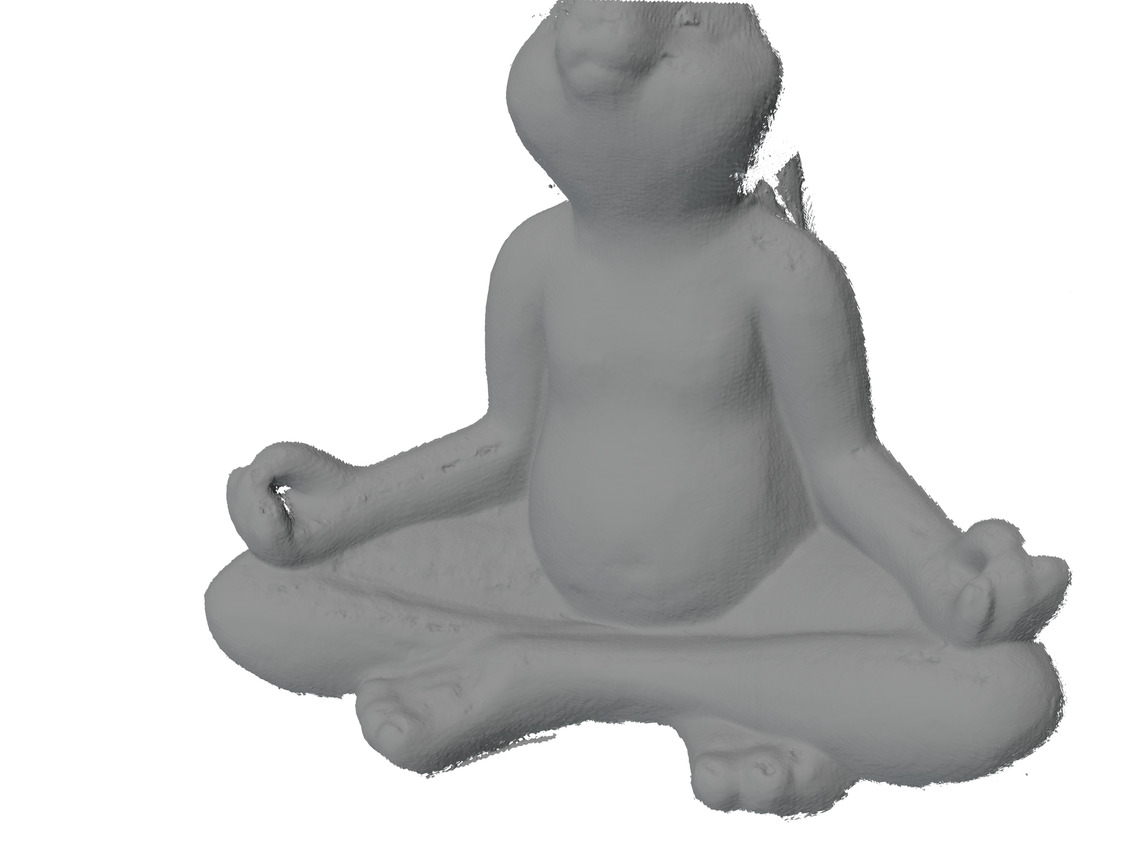} \\
\rotatebox{90}{\hspace{0.38cm} Scan122} &
\includegraphics[width=\cellwt, trim={239 0 349 0}, clip]{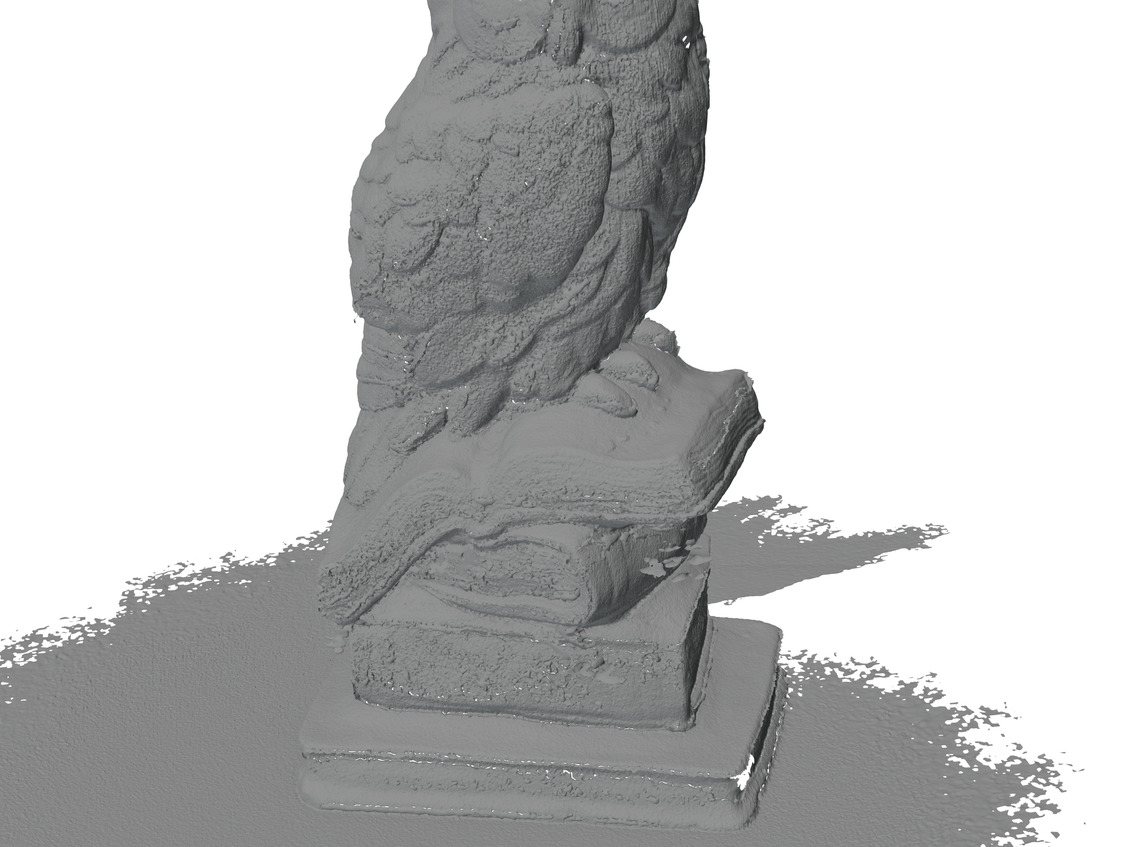} &
\includegraphics[width=\cellwt, trim={239 0 349 0}, clip]{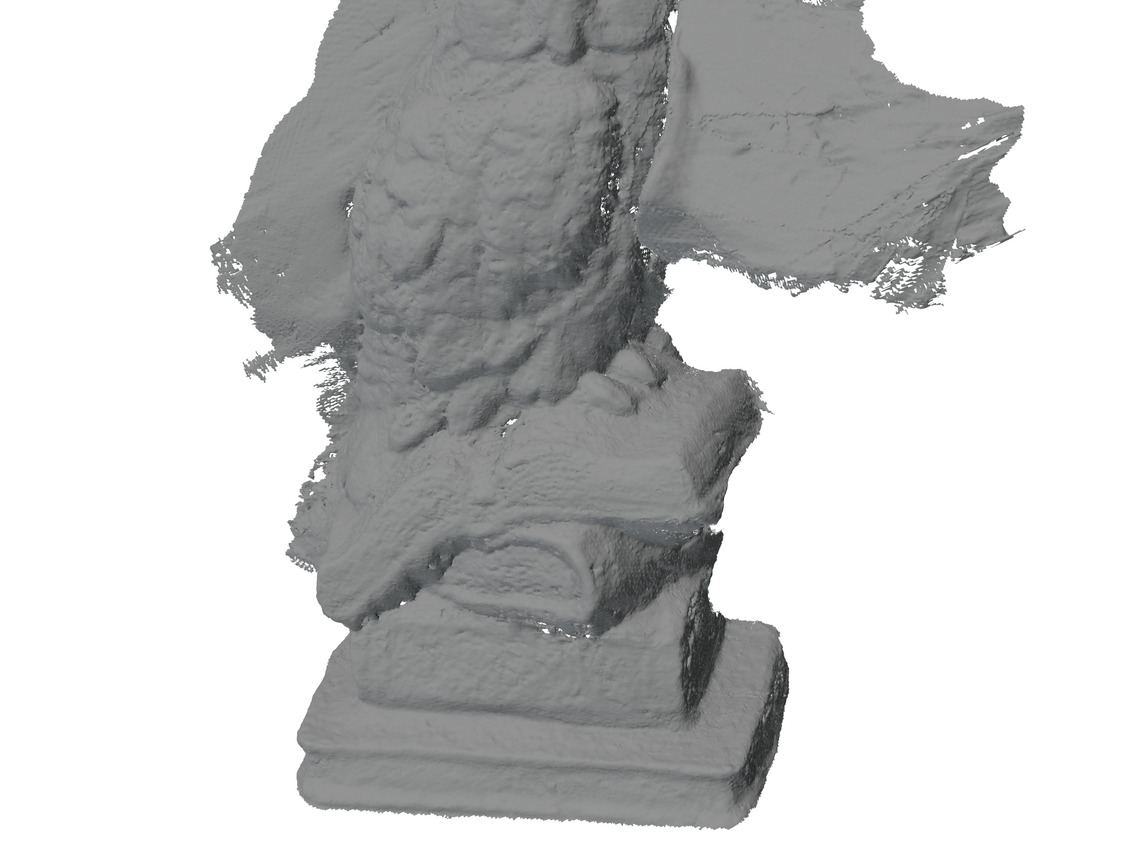} &
\includegraphics[width=\cellwt, trim={239 0 349 0}, clip]{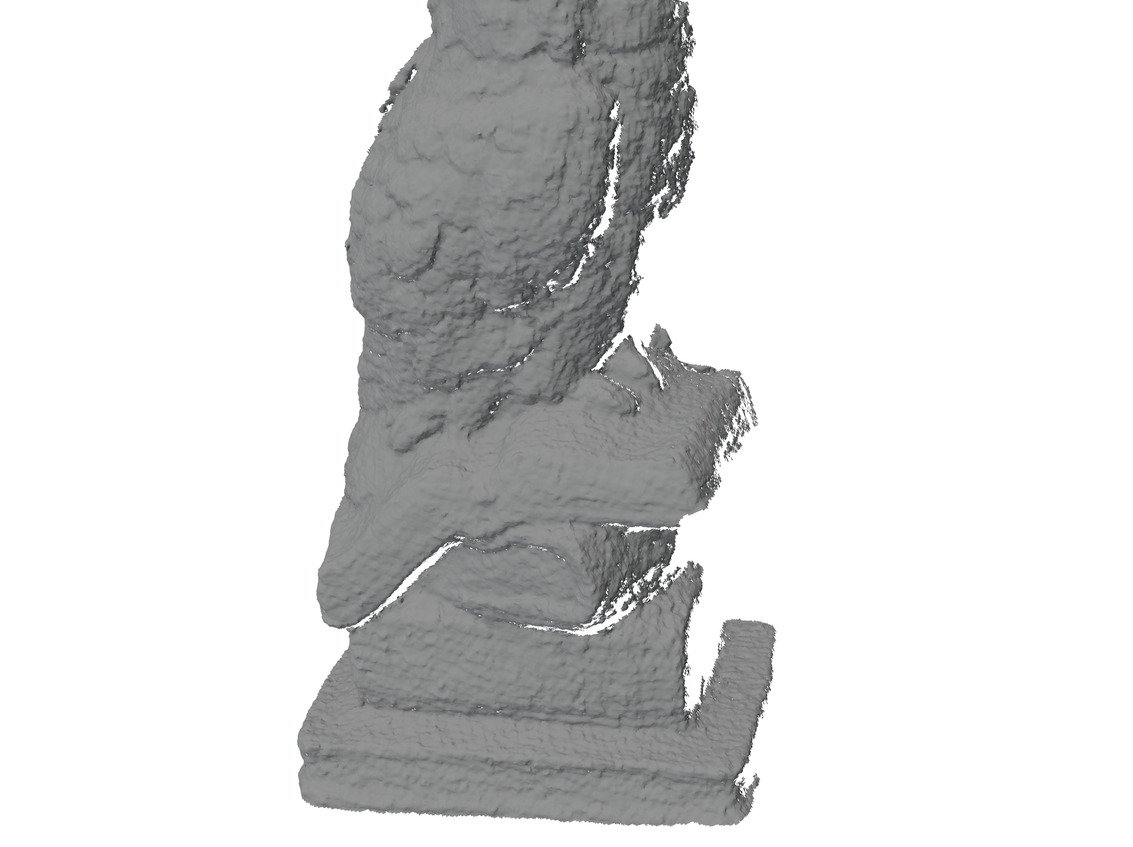} &
\includegraphics[width=\cellwt, trim={239 0 349 0}, clip]{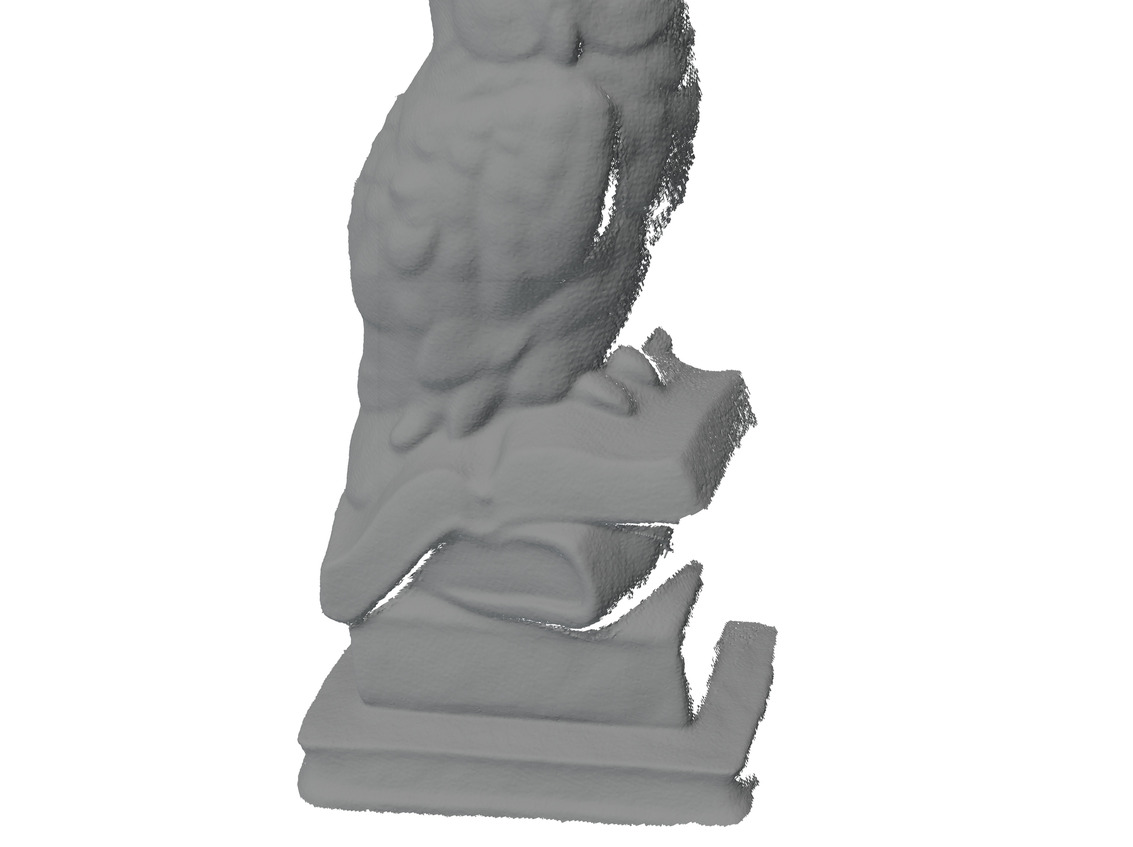} &
\includegraphics[width=\cellwt, trim={239 0 349 0}, clip]{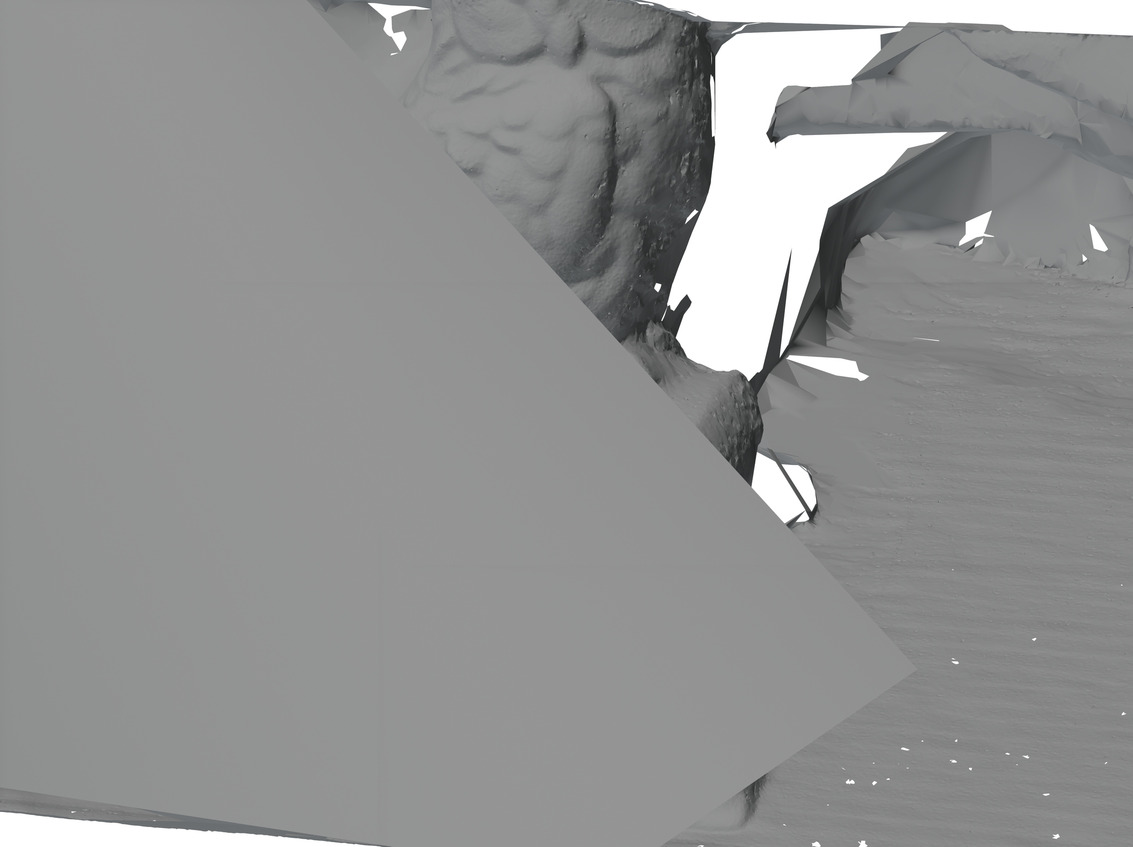} &
\includegraphics[width=\cellwt, trim={239 0 349 0}, clip]{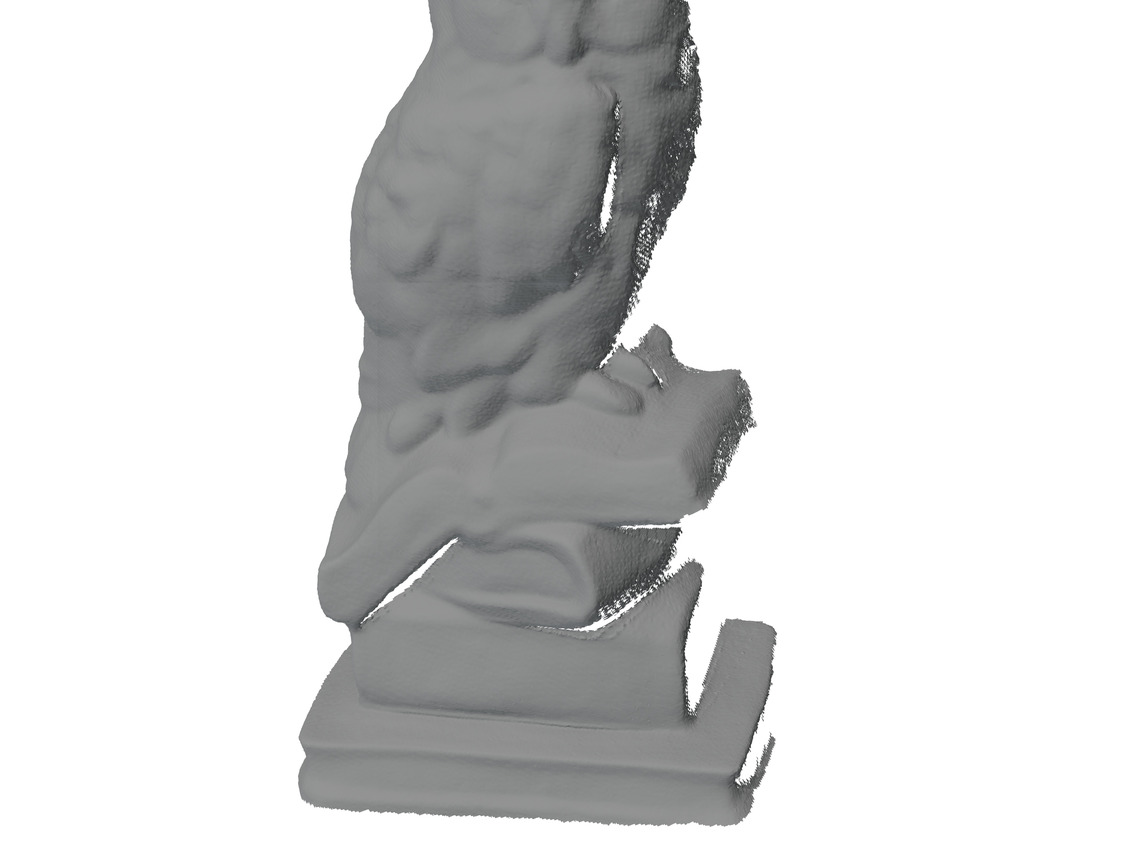} &
\includegraphics[width=\cellwt, trim={239 0 349 0}, clip]{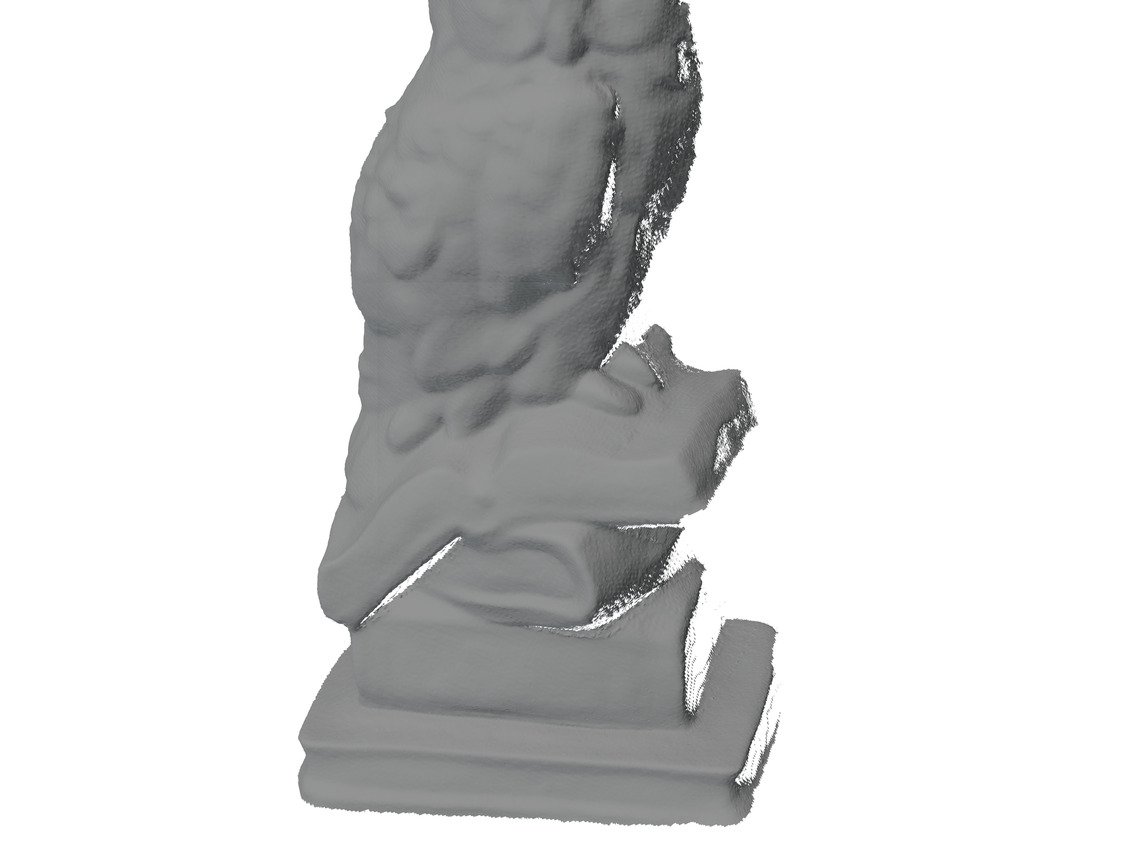} \\

\end{tabular}

\caption{Qualitative comparison of reconstructed surface between UDH and the  baselines on the DTU \textit{large overlap} setting using \textbf{only  3 training views}.}
\label{fig_supp:dtu_large_mesh_compare}
\end{figure*}

%% file: supplement_files/figs_supplement/dtu_small_nvs.tex
\providecommand\cellwt{}\renewcommand\cellwt{0.135\linewidth} 
\providecommand\hgapt{}\renewcommand\hgapt{1.0pt}             
\providecommand\vgapt{}\renewcommand\vgapt{0.5pt}             
\providecommand\rotvert{}\renewcommand\rotvert{0.85cm}
\begin{figure*}[t!]
\centering
\setlength{\tabcolsep}{\hgapt}

\begin{tabular}{lccccccc}
{} & GT Image & PGSR & FatesGS & VGGS & MAtCha & DP-GS & UDH \\
\rotatebox{90}{\hspace{0.38cm} Scan24} &
\includegraphics[width=\cellwt]{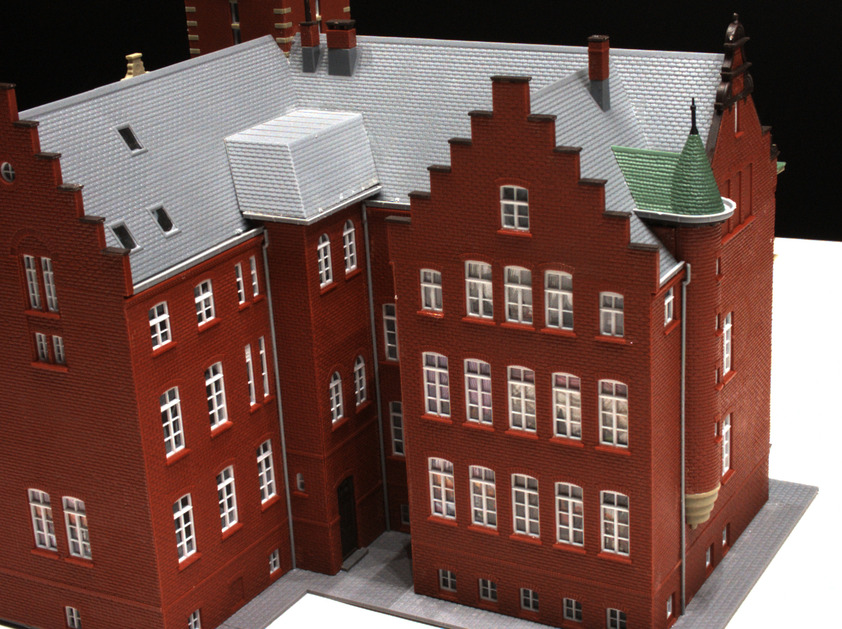} &
\includegraphics[width=\cellwt]{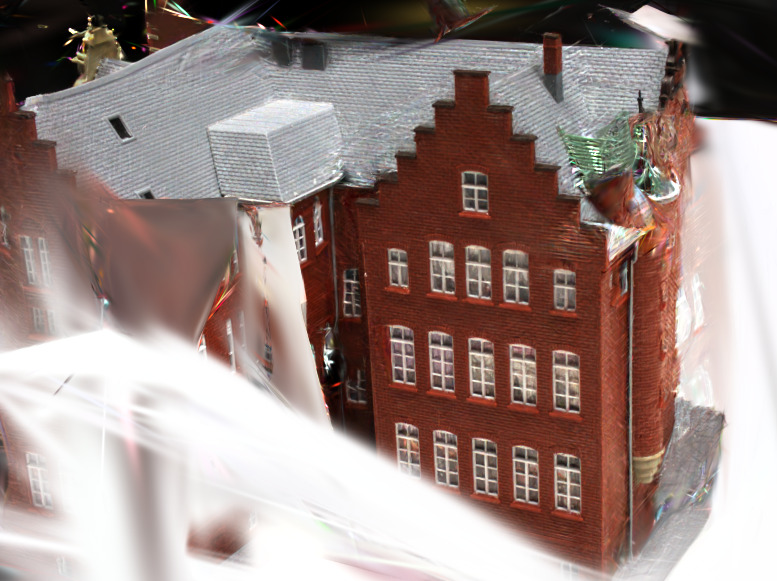} &
\includegraphics[width=\cellwt]{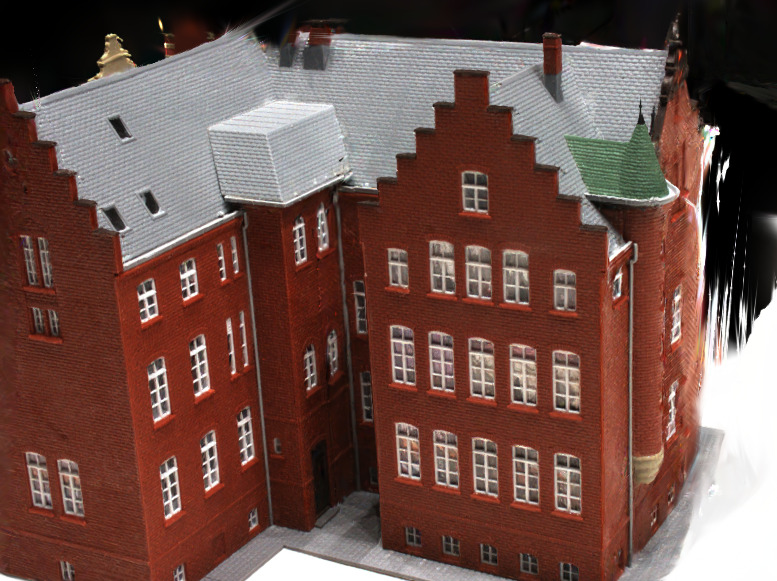} &
\includegraphics[width=\cellwt]{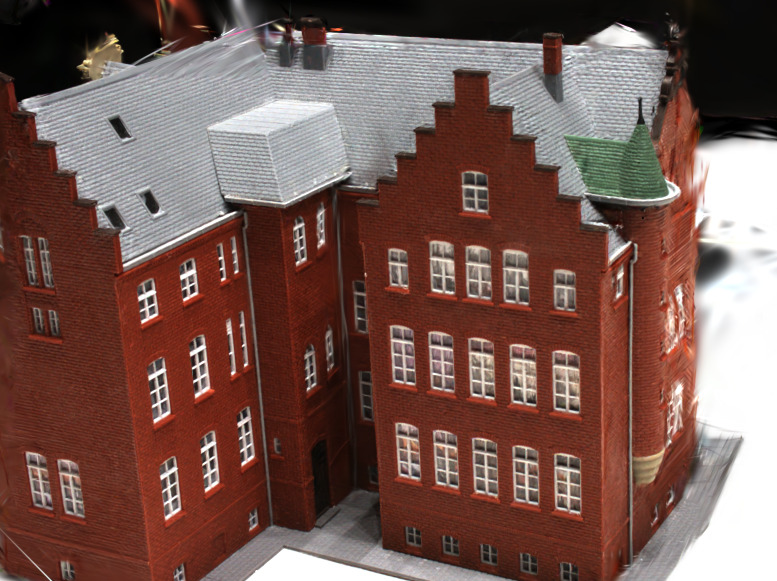} &
\includegraphics[width=\cellwt]{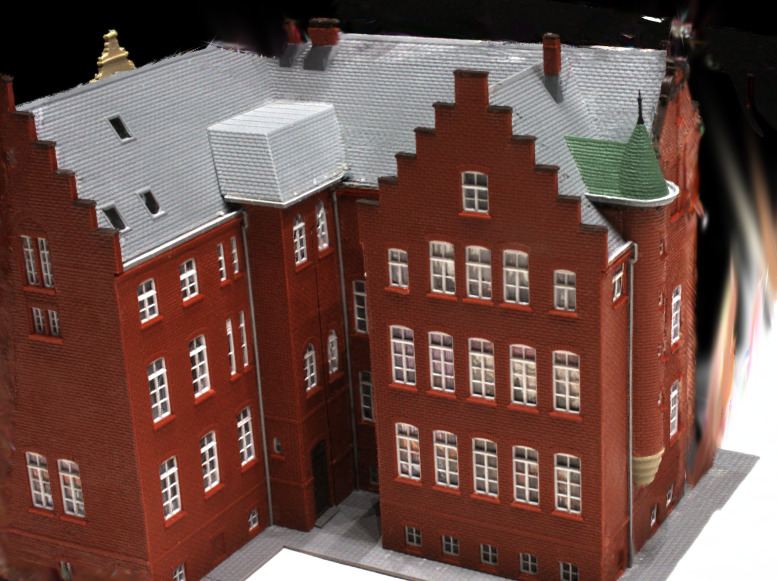} &
\includegraphics[width=\cellwt]{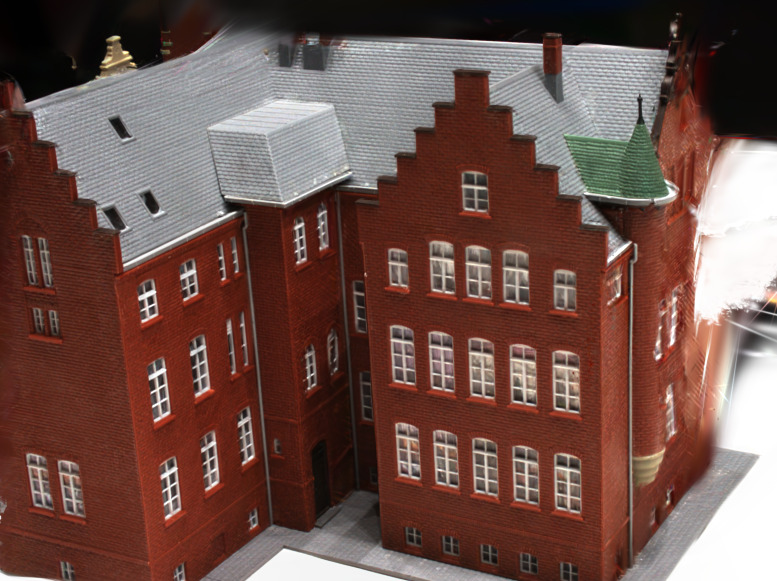} &
\includegraphics[width=\cellwt]{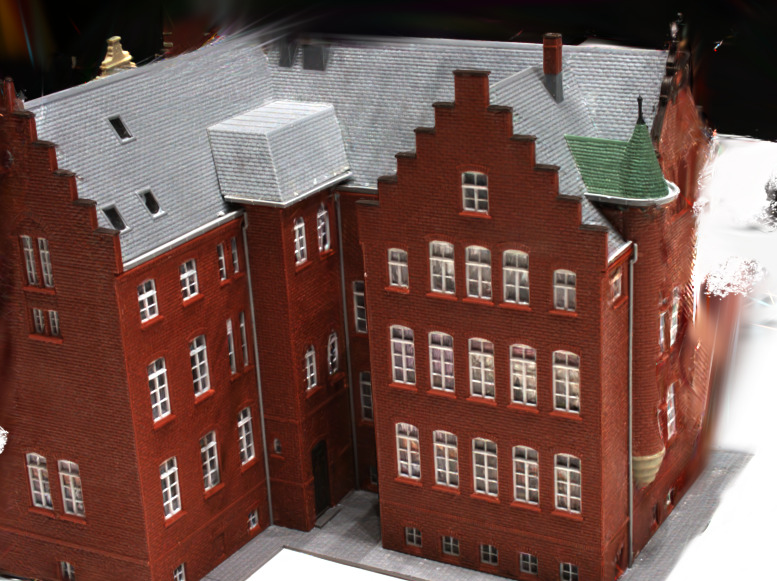} \\

\rotatebox{90}{\hspace{0.38cm} Scan65} &
\includegraphics[width=\cellwt]{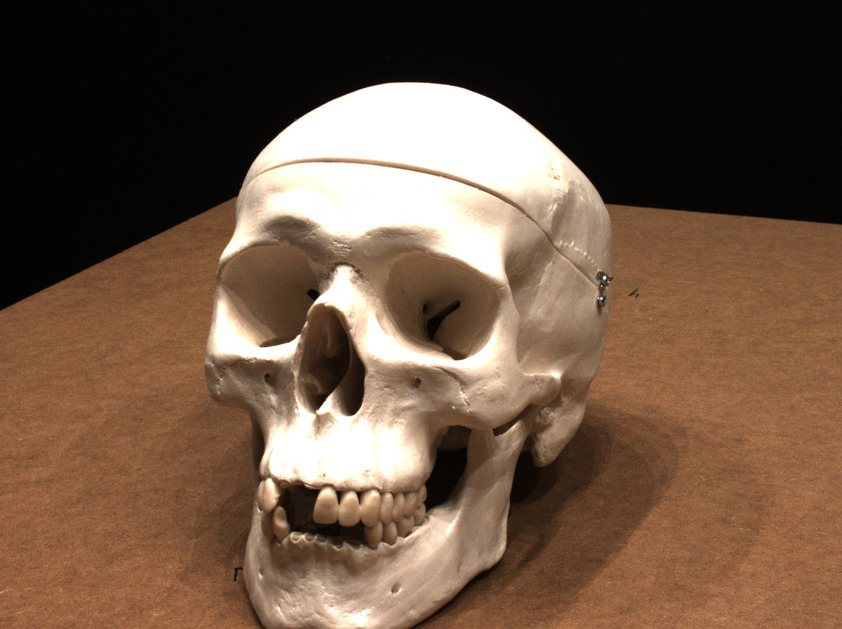} &
\includegraphics[width=\cellwt]{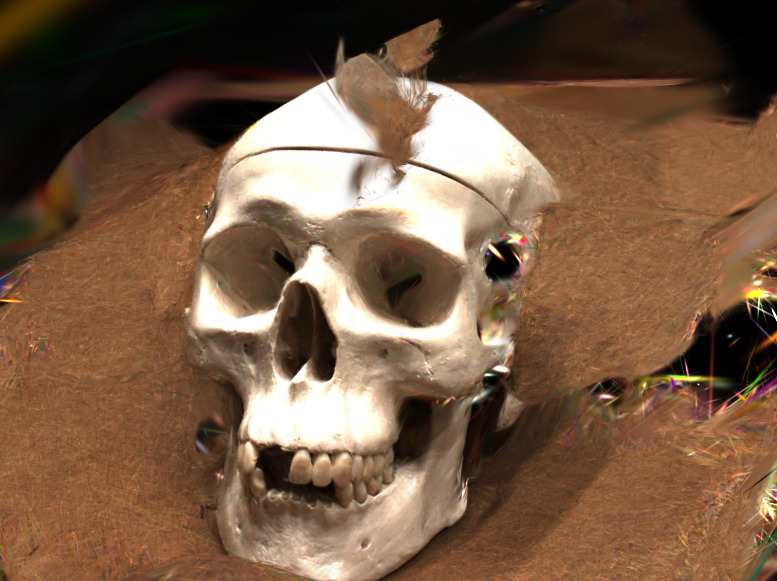} &
\includegraphics[width=\cellwt]{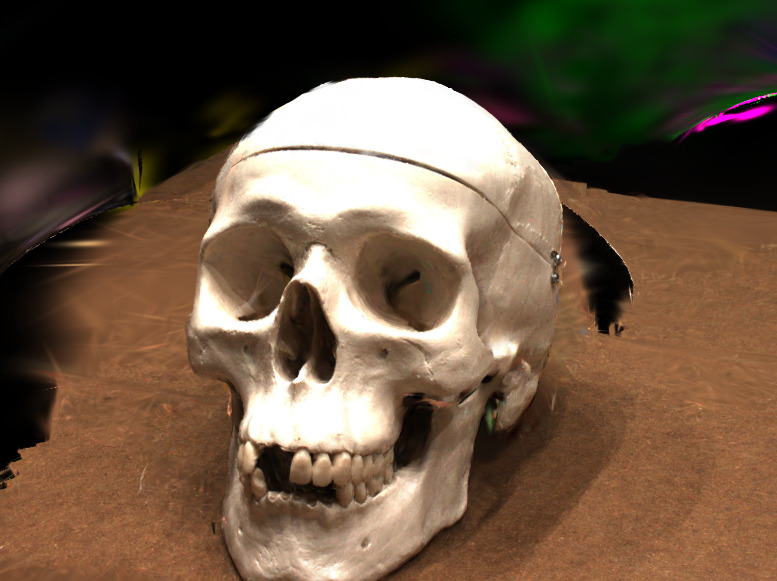} &
\includegraphics[width=\cellwt]{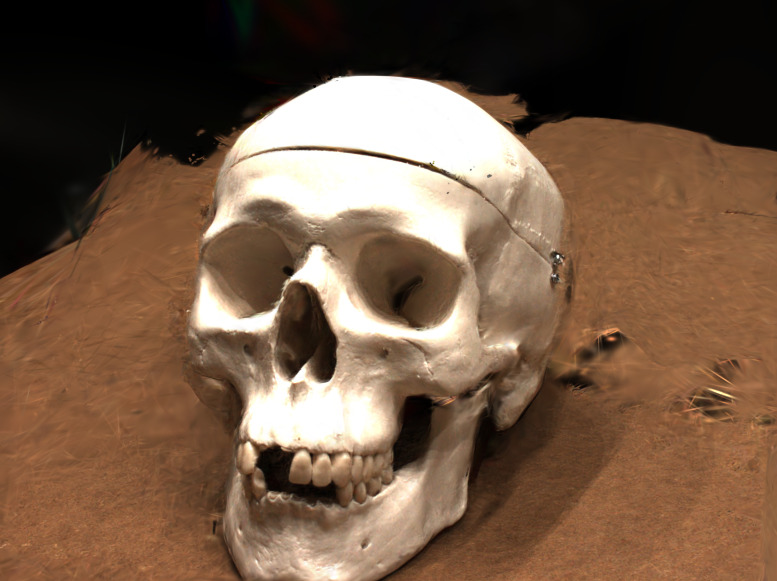} &
\includegraphics[width=\cellwt]{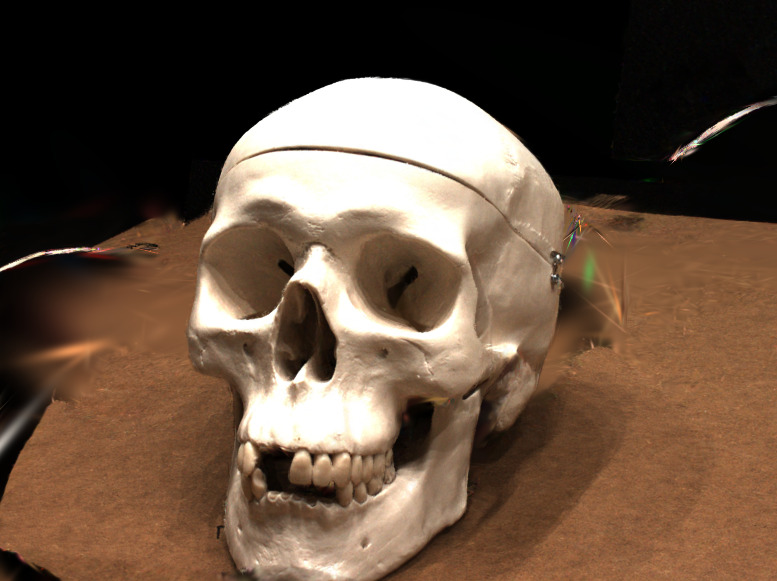} &
\includegraphics[width=\cellwt]{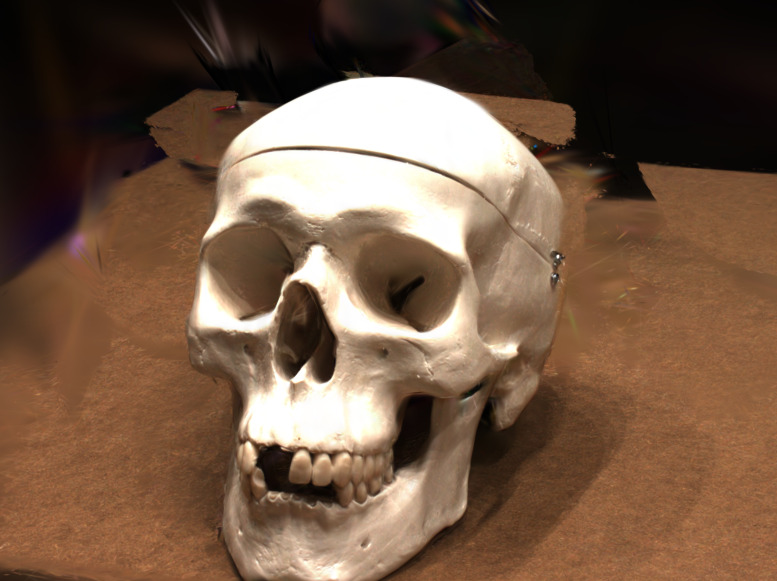} &
\includegraphics[width=\cellwt]{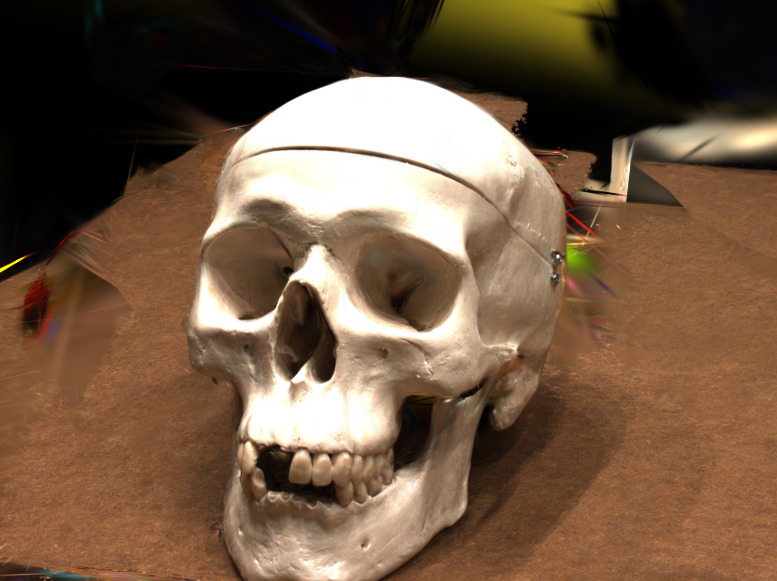} \\

\rotatebox{90}{\hspace{0.38cm} Scan83} &
\includegraphics[width=\cellwt]{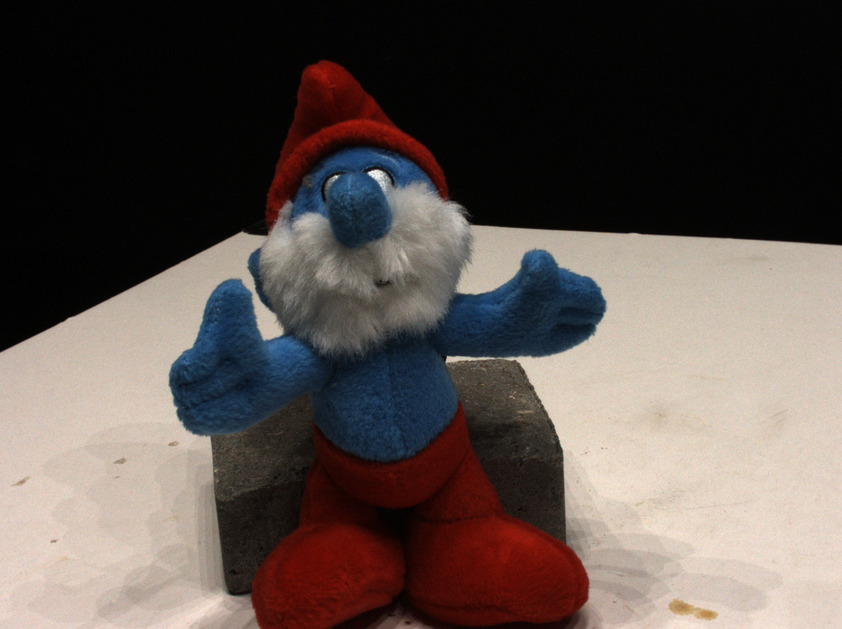} &
\includegraphics[width=\cellwt]{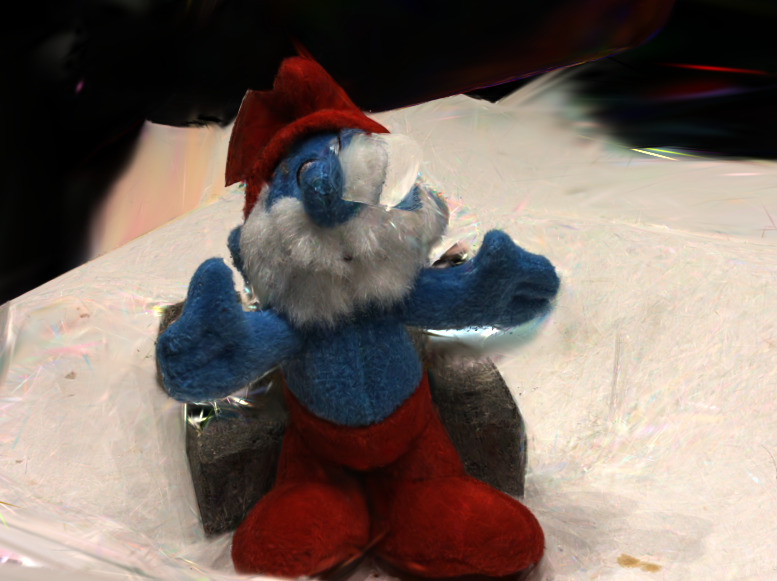} &
\includegraphics[width=\cellwt]{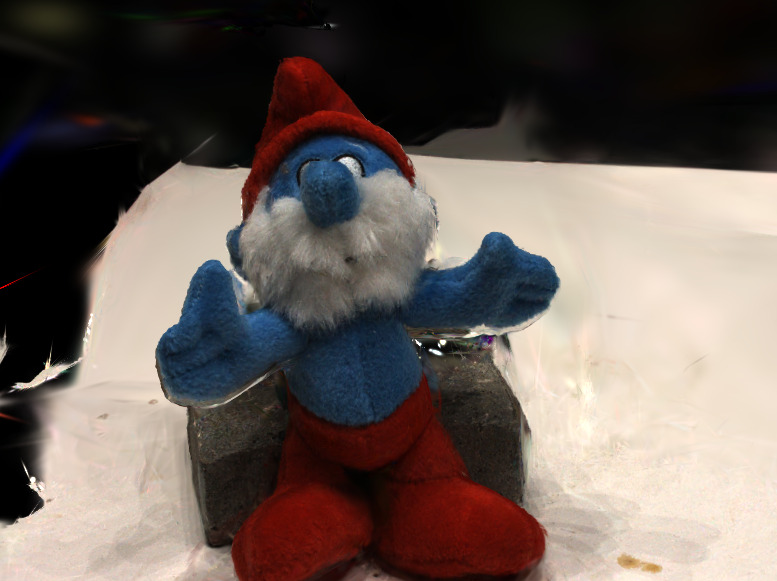} &
\includegraphics[width=\cellwt]{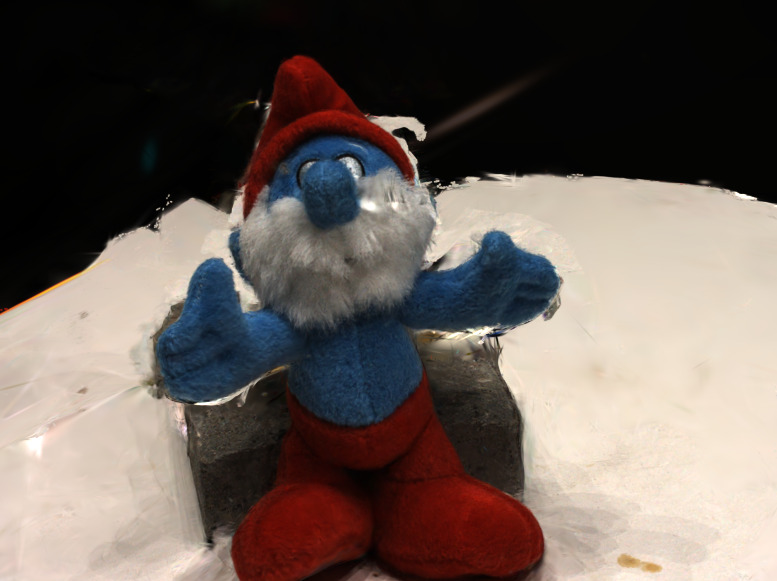} &
\includegraphics[width=\cellwt]{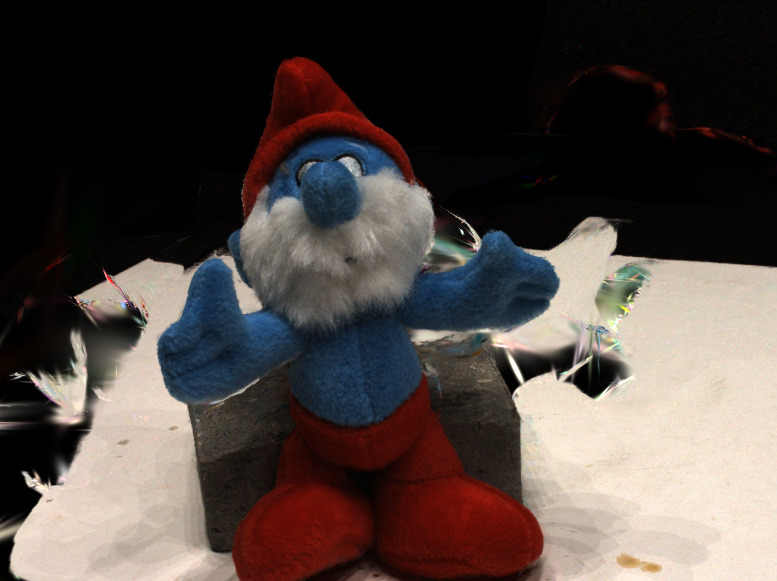} &
\includegraphics[width=\cellwt]{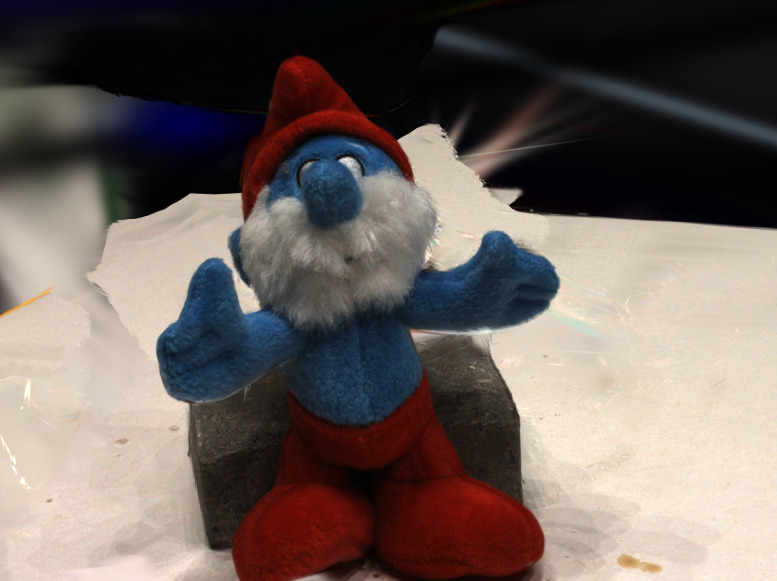} &
\includegraphics[width=\cellwt]{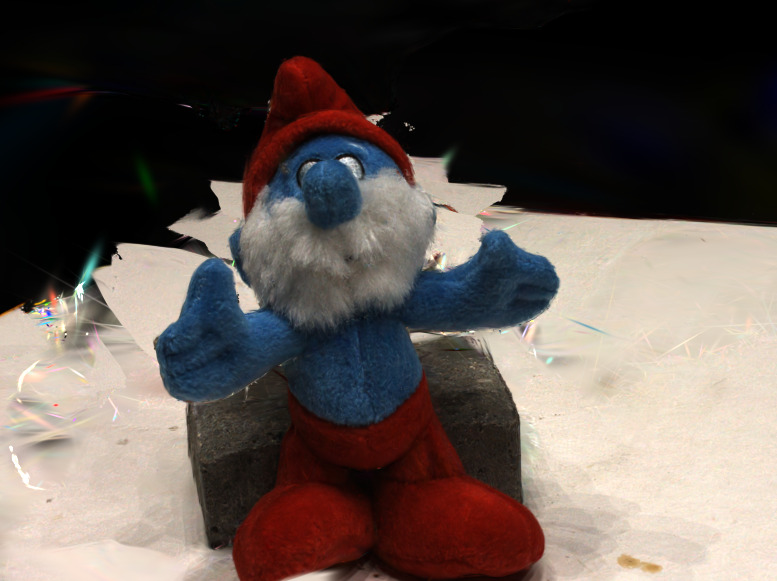} \\

\rotatebox{90}{\hspace{0.38cm} Scan106} &
\includegraphics[width=\cellwt]{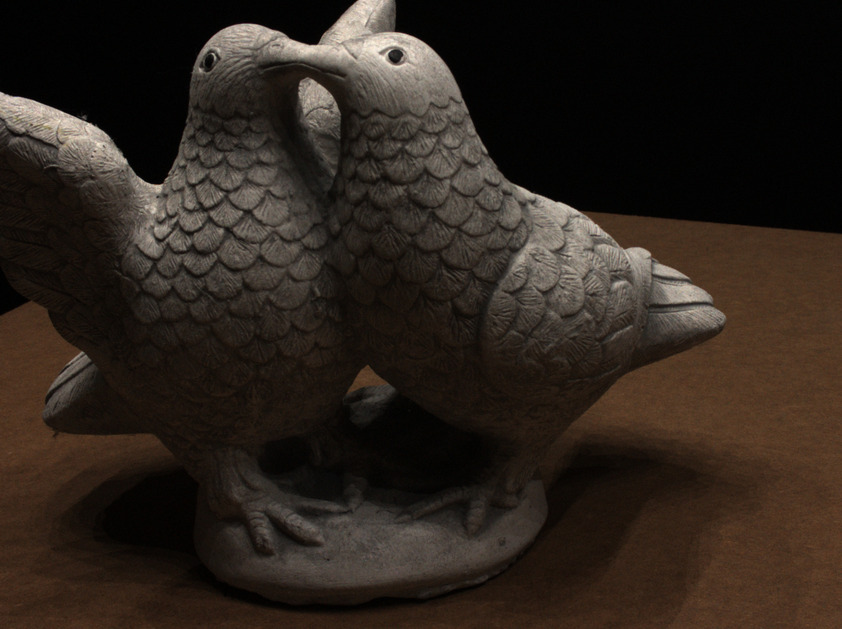} &
\includegraphics[width=\cellwt]{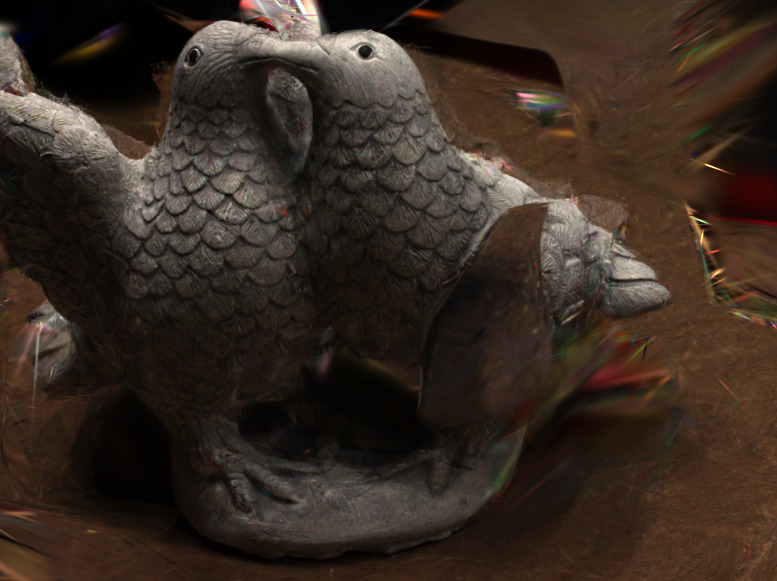} &
\includegraphics[width=\cellwt]{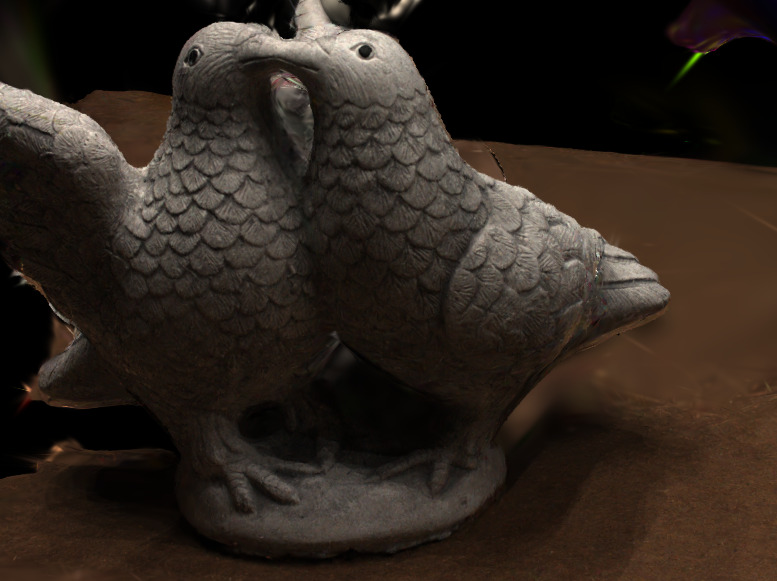} &
\includegraphics[width=\cellwt]{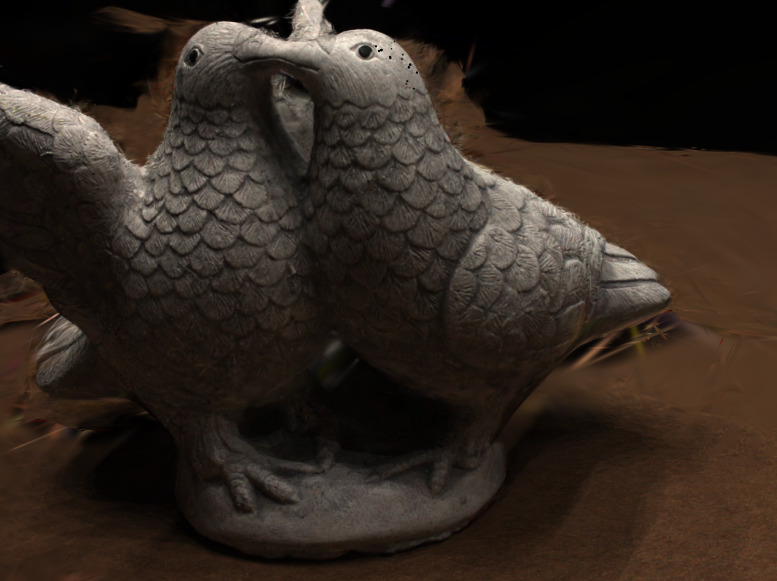} &
\includegraphics[width=\cellwt]{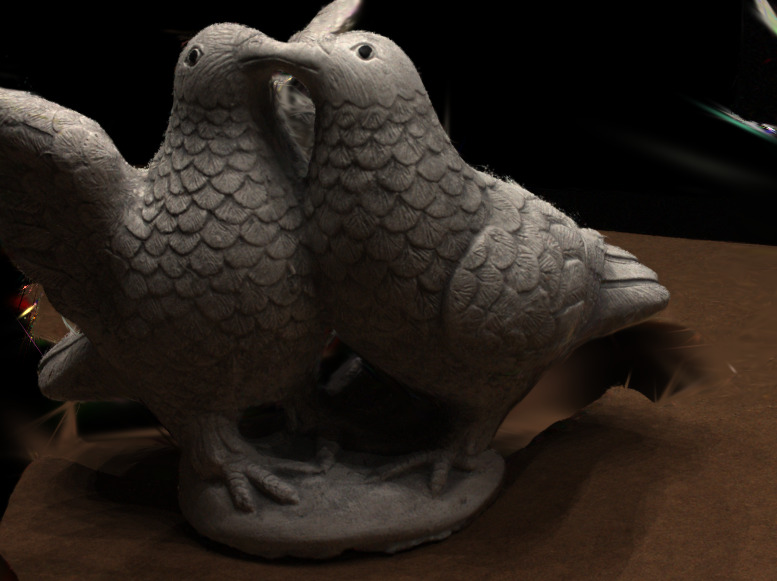} &
\includegraphics[width=\cellwt]{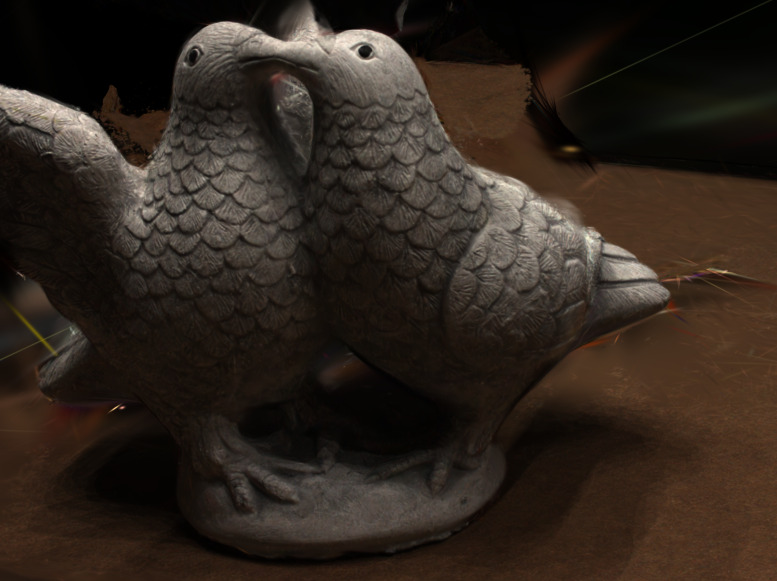} &
\includegraphics[width=\cellwt]{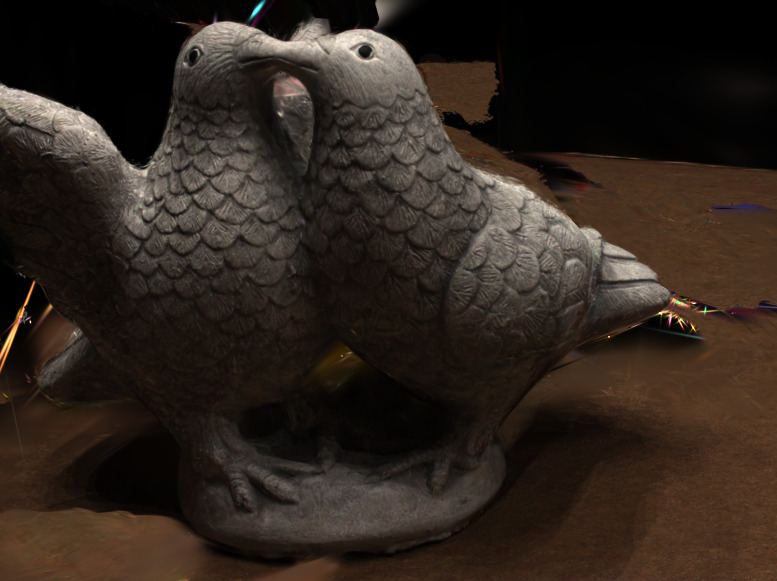} \\

\rotatebox{90}{\hspace{0.38cm} Scan114} &
\includegraphics[width=\cellwt]{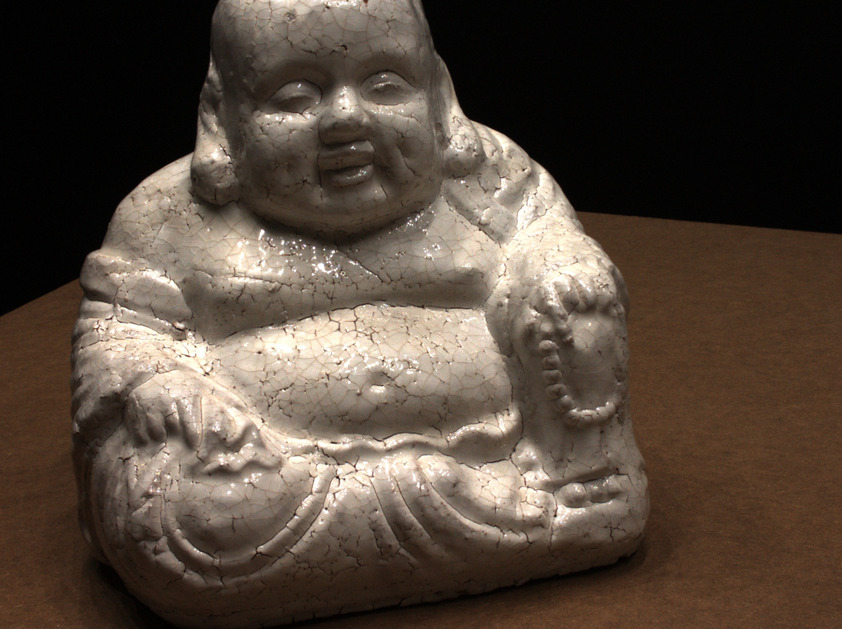} &
\includegraphics[width=\cellwt]{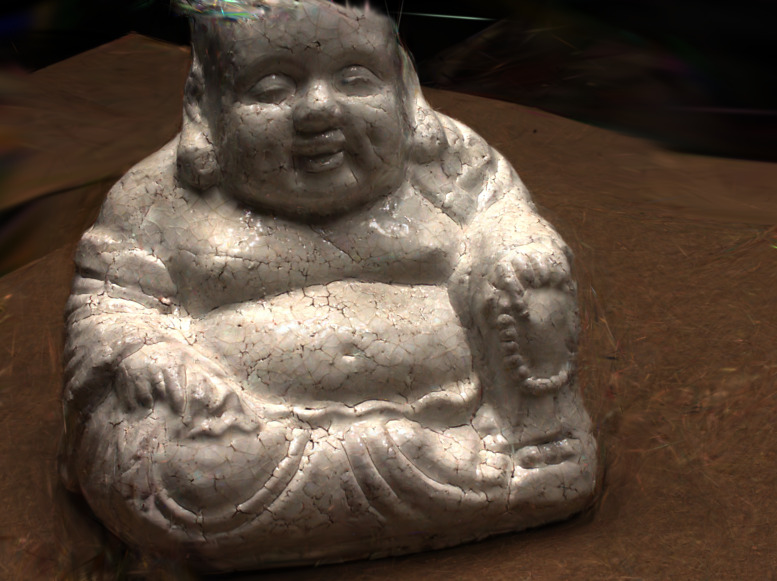} &
\includegraphics[width=\cellwt]{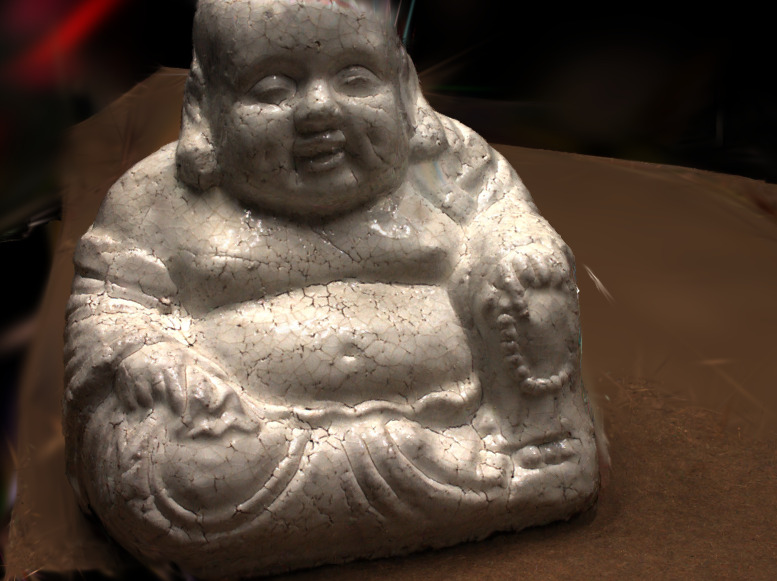} &
\includegraphics[width=\cellwt]{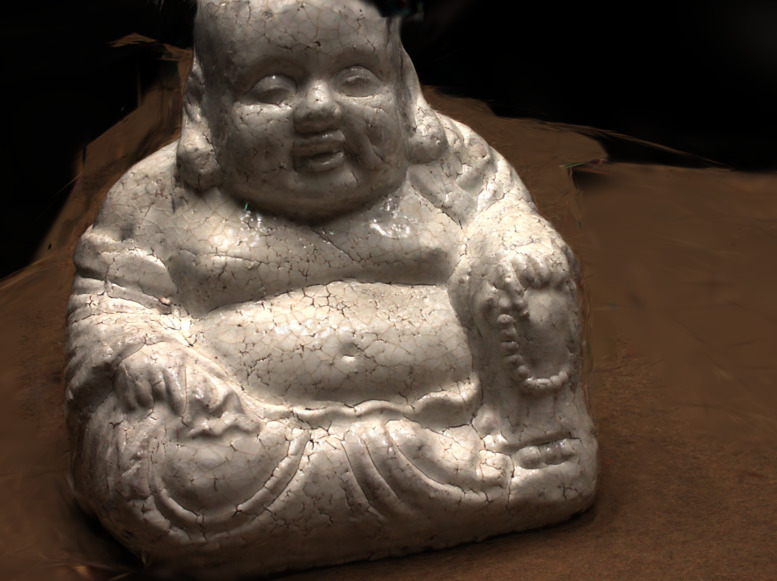} &
\includegraphics[width=\cellwt]{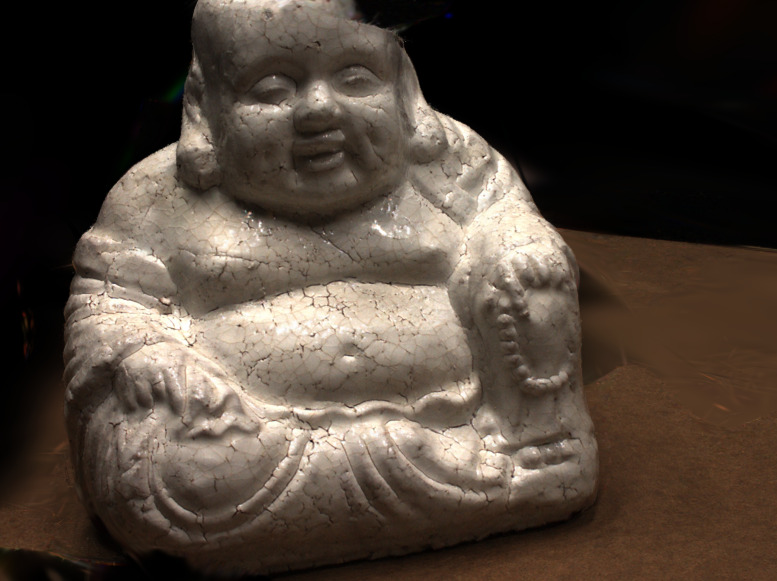} &
\includegraphics[width=\cellwt]{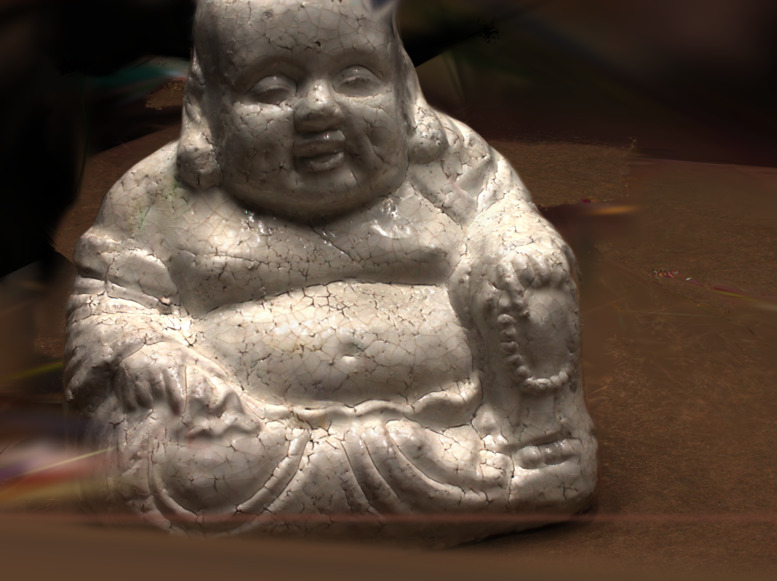} &
\includegraphics[width=\cellwt]{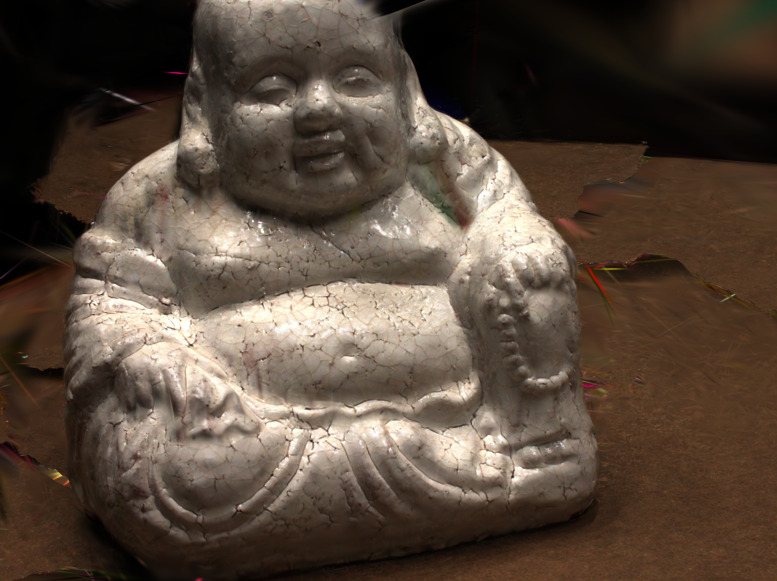} \\

\rotatebox{90}{\hspace{0.38cm} Scan118} &
\includegraphics[width=\cellwt]{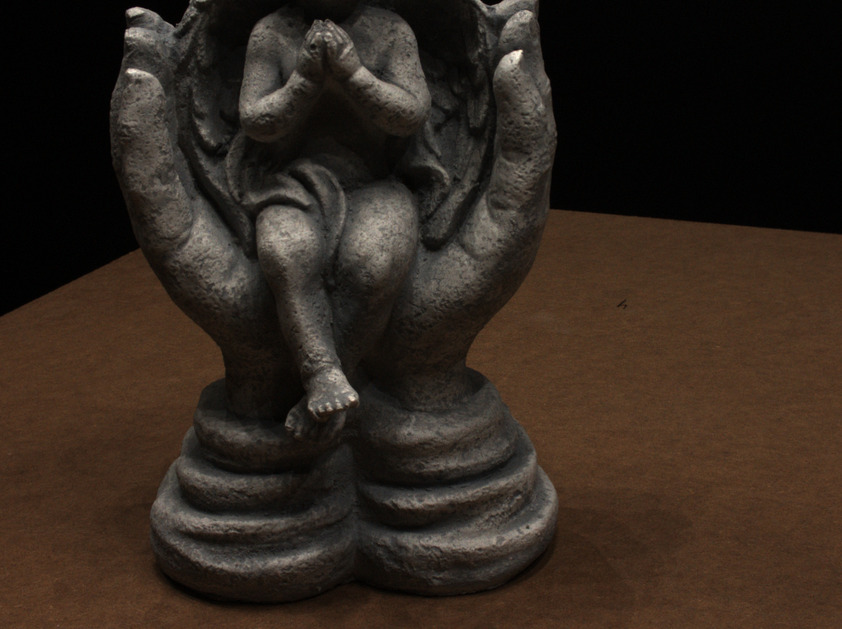} &
\includegraphics[width=\cellwt]{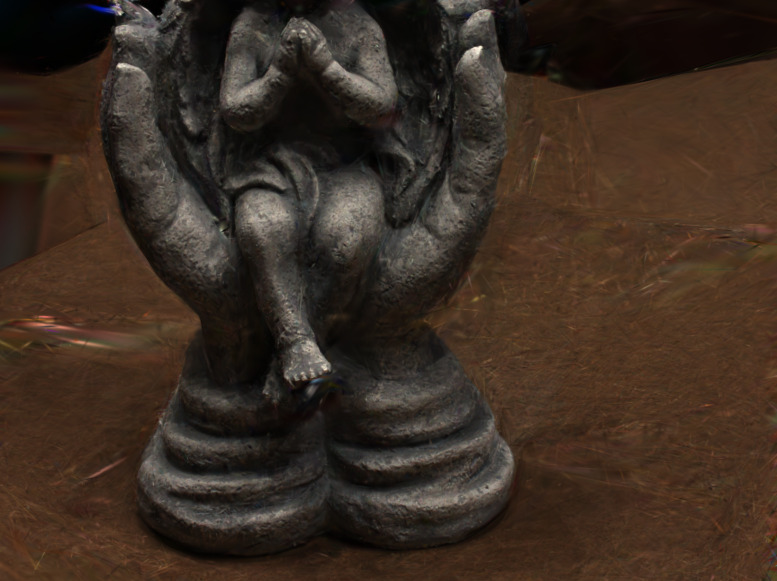} &
\includegraphics[width=\cellwt]{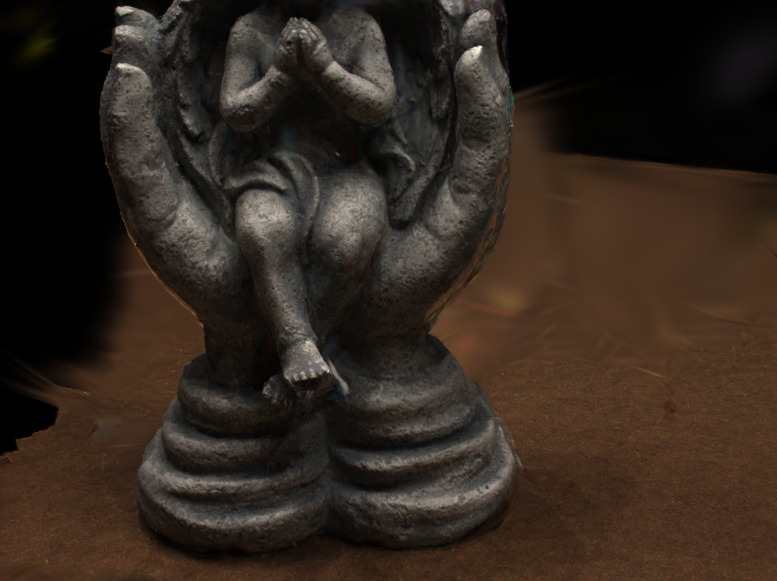} &
\includegraphics[width=\cellwt]{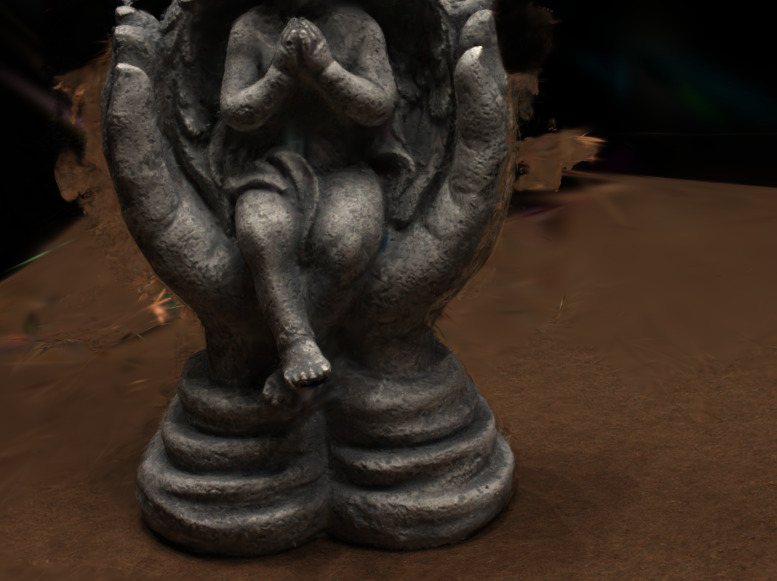} &
\includegraphics[width=\cellwt]{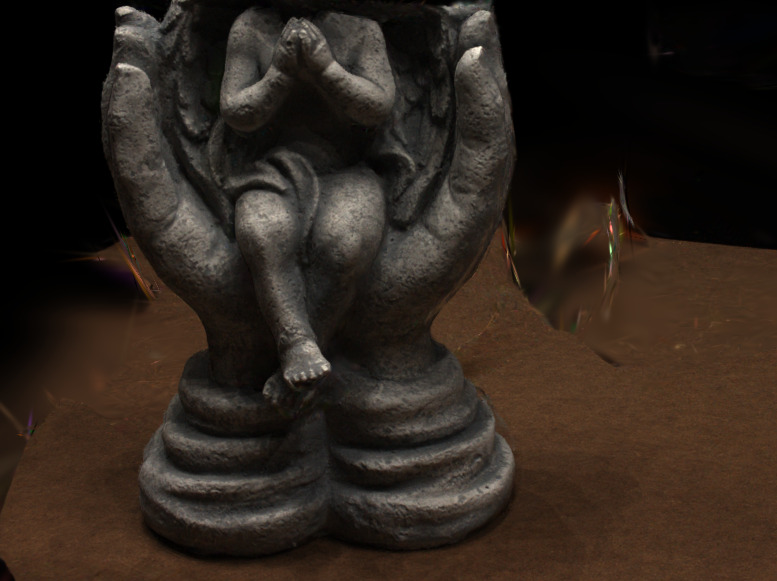} &
\includegraphics[width=\cellwt]{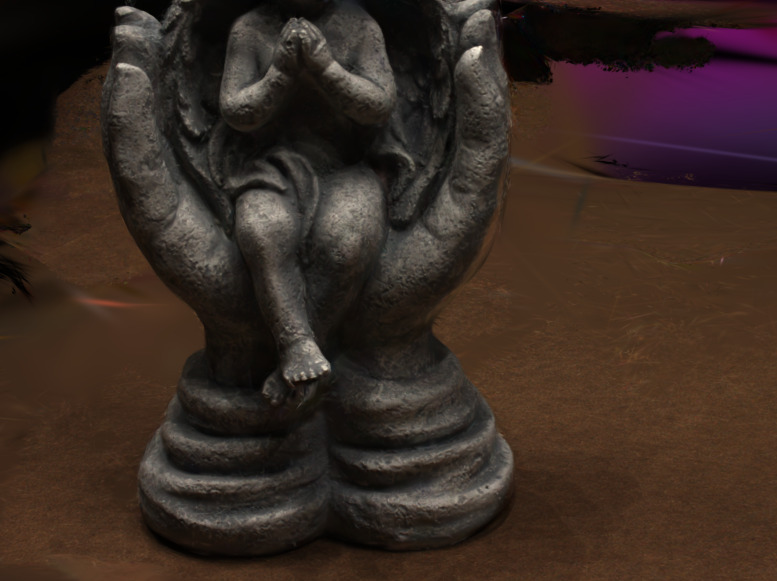} &
\includegraphics[width=\cellwt]{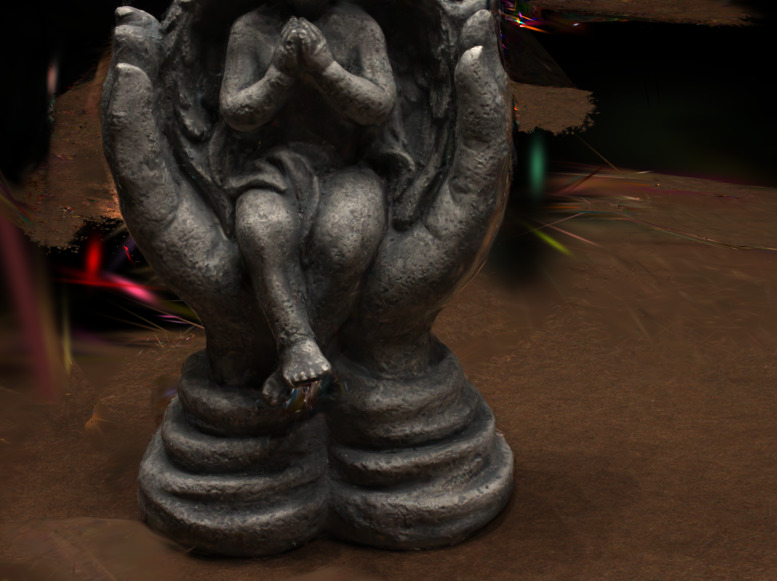} \\

\end{tabular}

\caption{Qualitative comparison of RGB renderings of a held out test view between UDH and the  baselines on the DTU \textit{small overlap} setting using \textbf{only  3 training views}.}
\label{fig_supp:dtu_small_nvs_compare}
\end{figure*}

%% file: supplement_files/figs_supplement/dtu_small_mesh.tex
\providecommand\cellwt{}\renewcommand\cellwt{0.135\linewidth} 
\providecommand\hgapt{}\renewcommand\hgapt{1.0pt}             
\providecommand\vgapt{}\renewcommand\vgapt{0.5pt}             
\providecommand\rotvert{}\renewcommand\rotvert{0.85cm}
\begin{figure*}[t!]
\centering
\setlength{\tabcolsep}{\hgapt}

\begin{tabular}{lccccccc}
{} & GT Image & PGSR & FatesGS & VGGS & MAtCha & DP-GS & UDH \\
\rotatebox{90}{\hspace{0.38cm} Scan24} &
\includegraphics[width=\cellwt, trim={266 0 322 0}, clip]{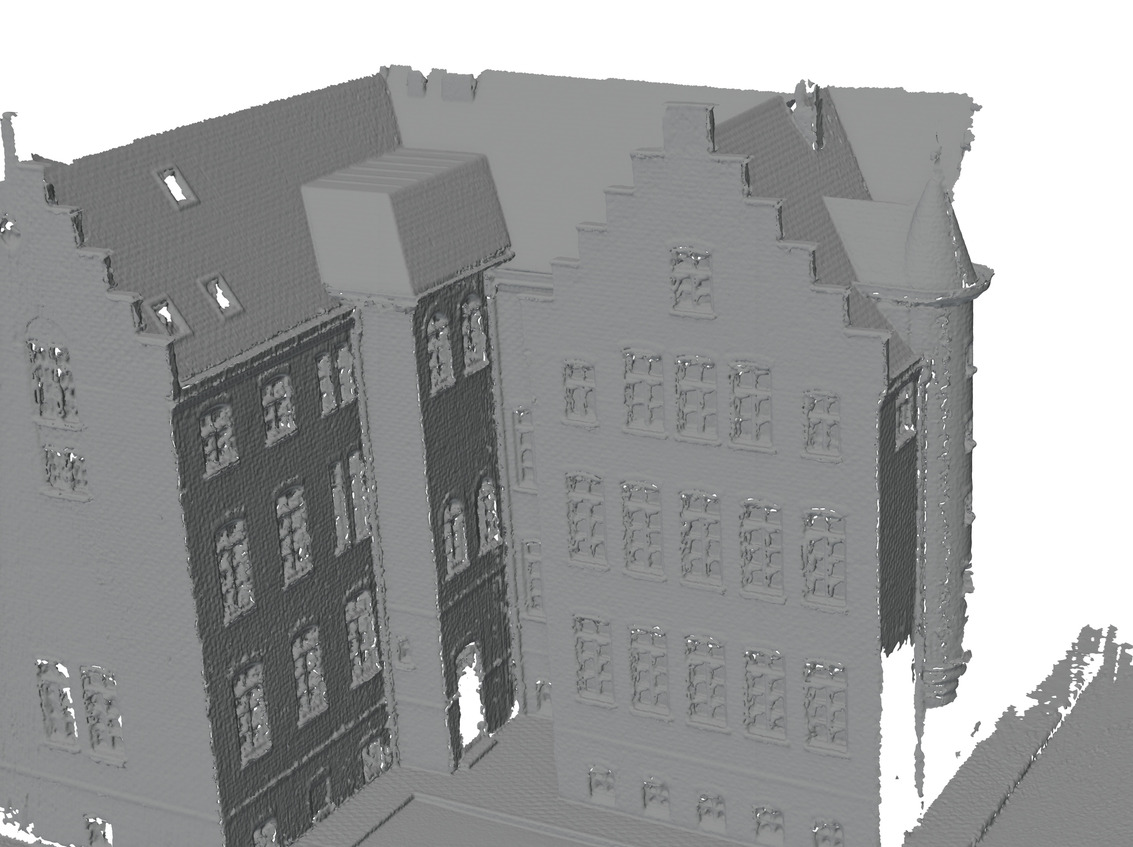} &
\includegraphics[width=\cellwt, trim={266 0 322 0}, clip]{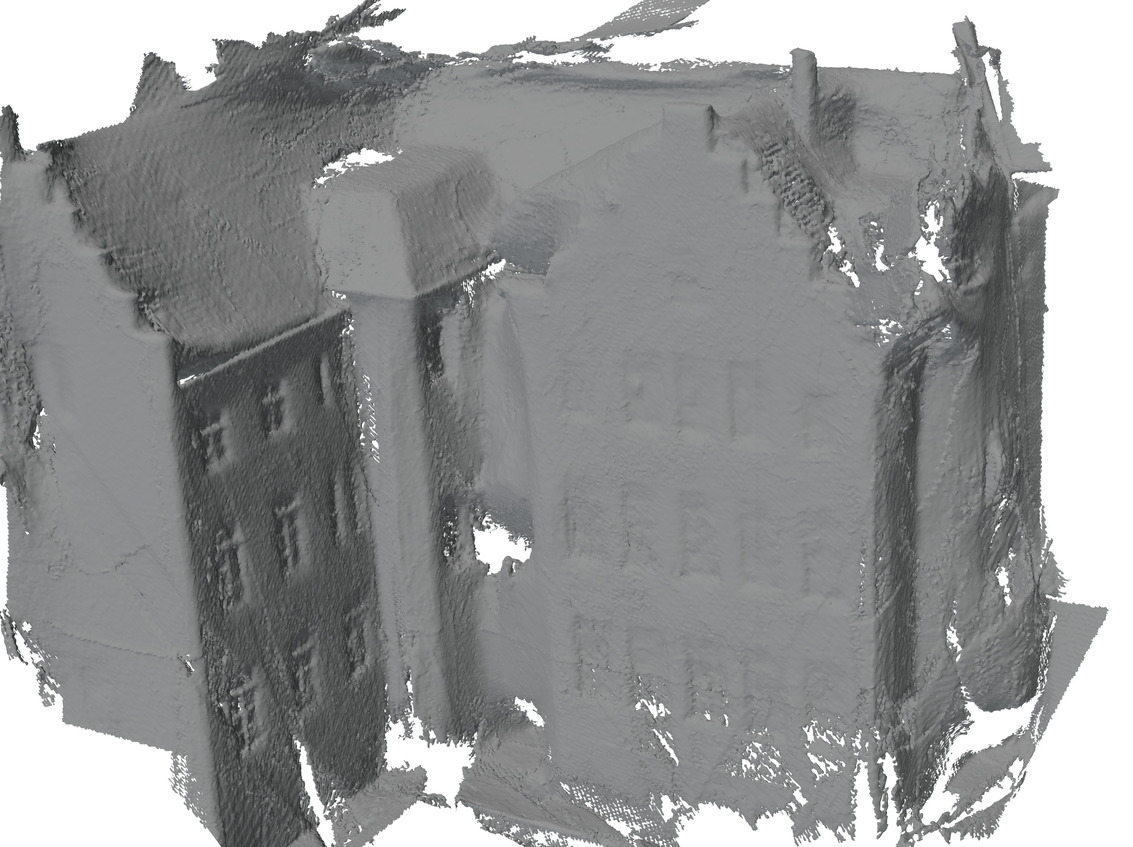} &
\includegraphics[width=\cellwt, trim={266 0 322 0}, clip]{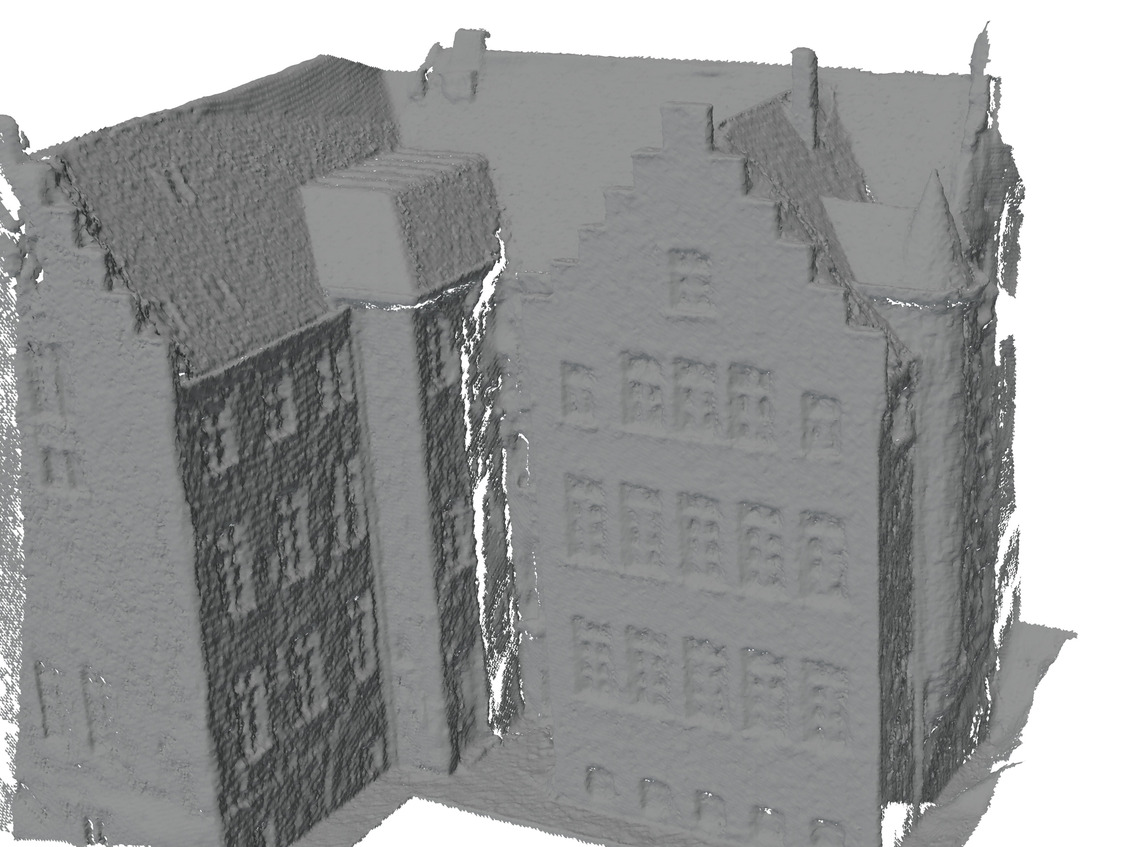} &
\includegraphics[width=\cellwt, trim={266 0 322 0}, clip]{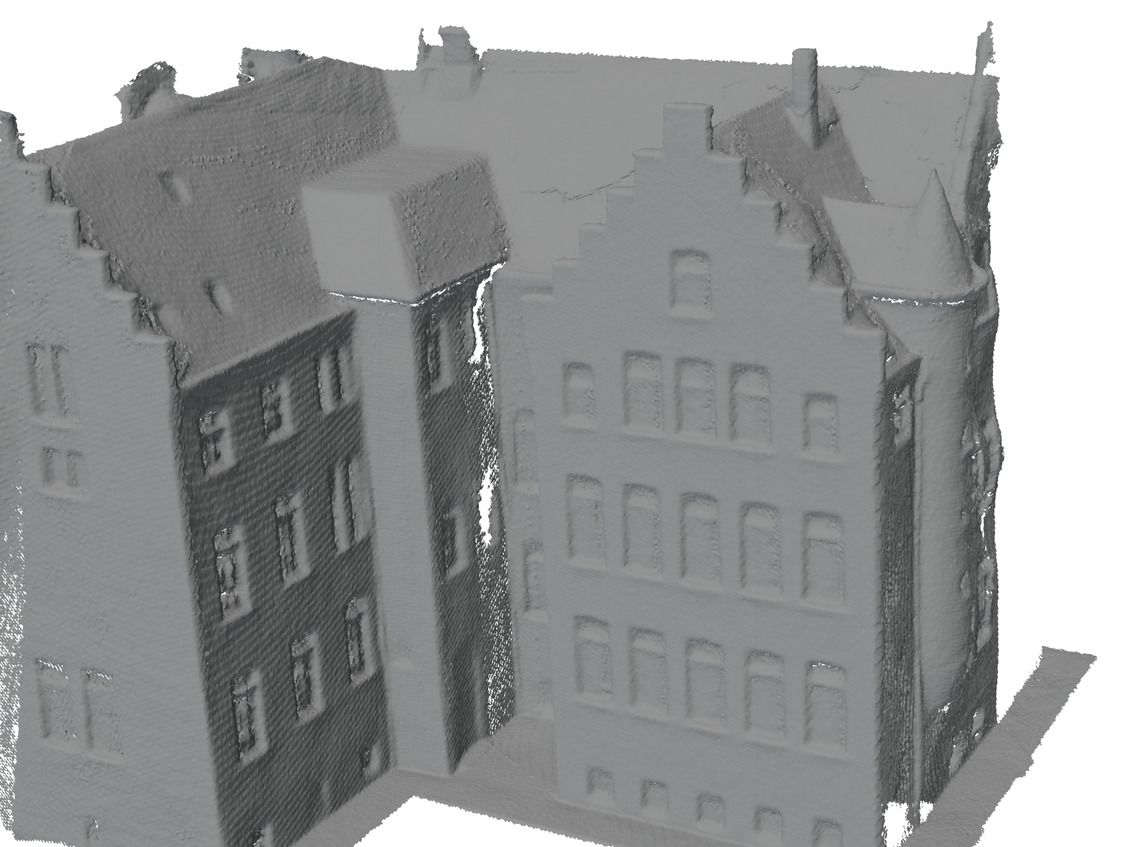} &
\includegraphics[width=\cellwt, trim={266 0 322 0}, clip]{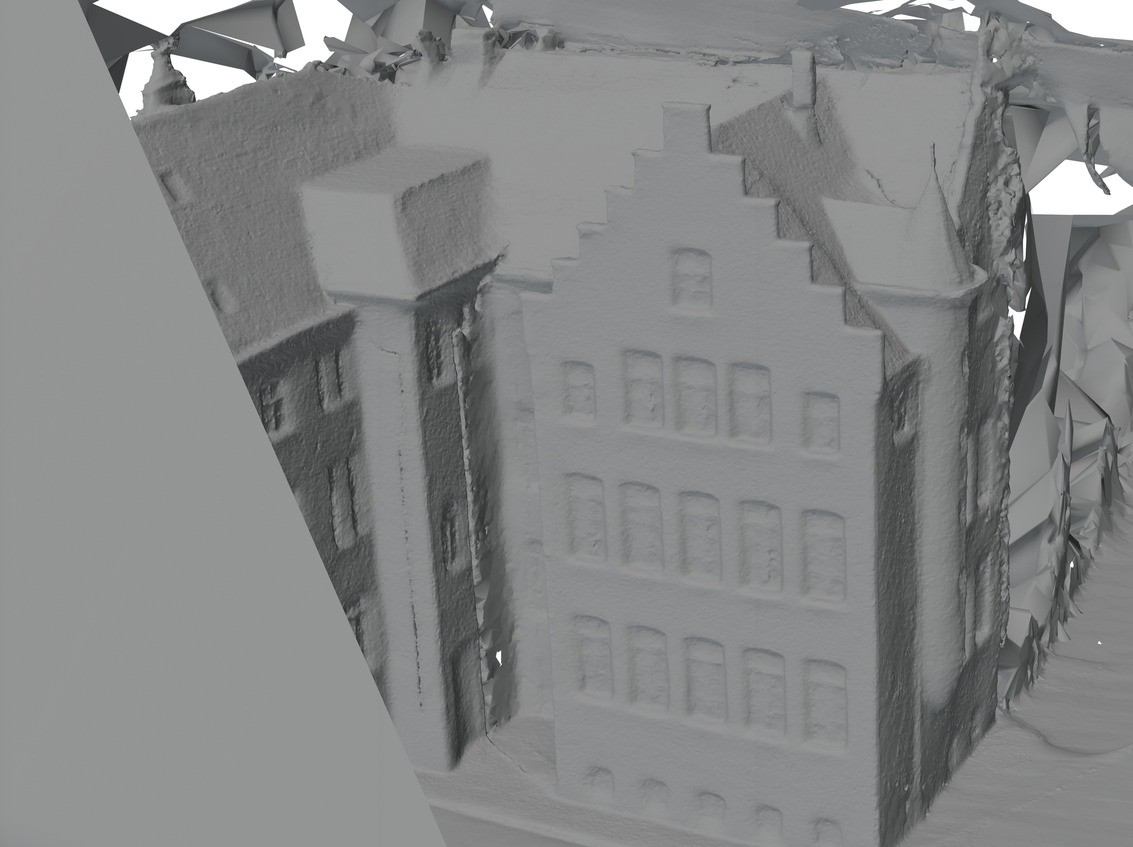} &
\includegraphics[width=\cellwt, trim={266 0 322 0}, clip]{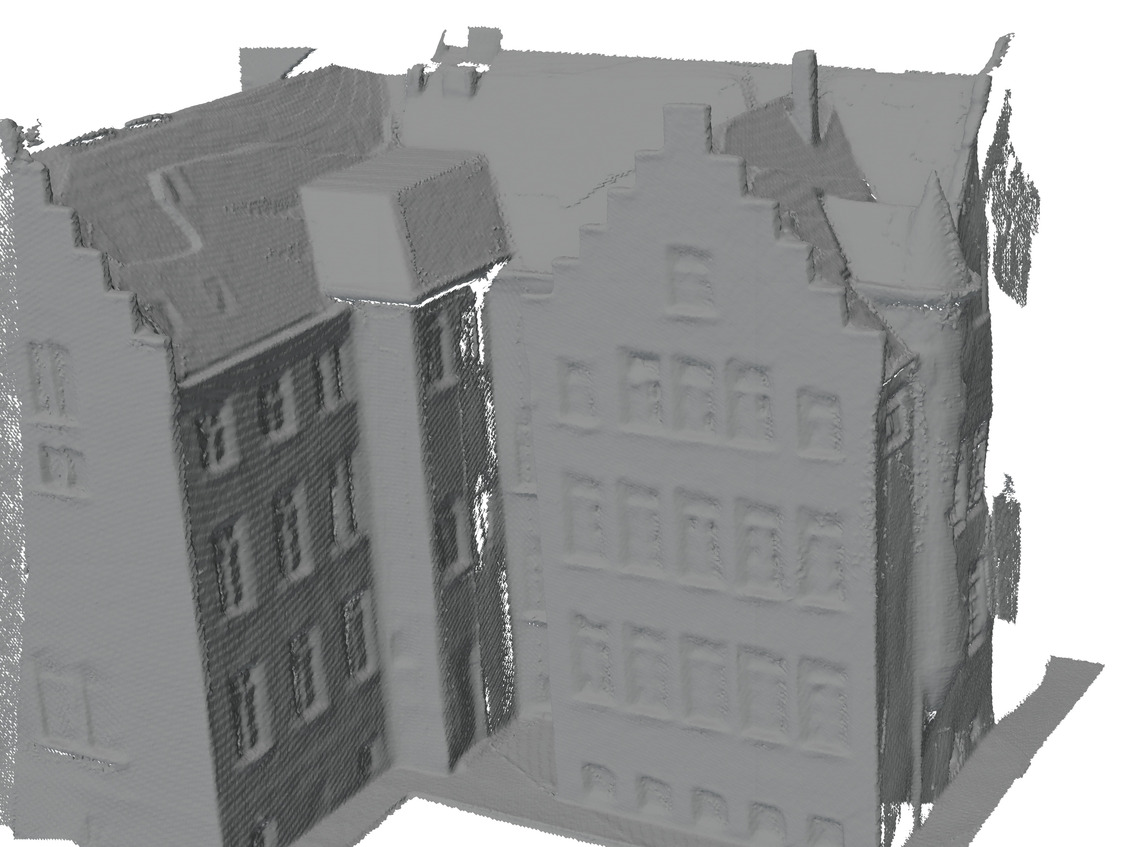} &
\includegraphics[width=\cellwt, trim={266 0 322 0}, clip]{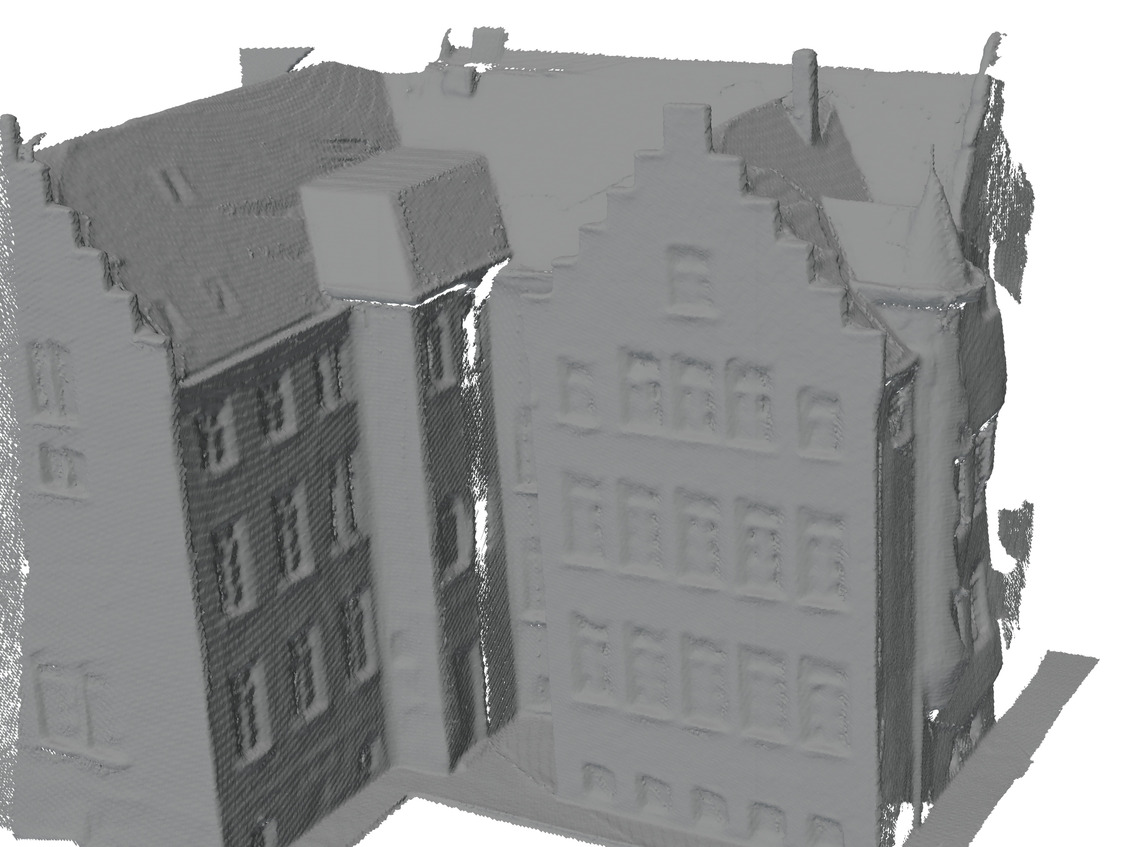} \\

\rotatebox{90}{\hspace{0.38cm} Scan65} &
\includegraphics[width=\cellwt, trim={282 0 306 0}, clip]{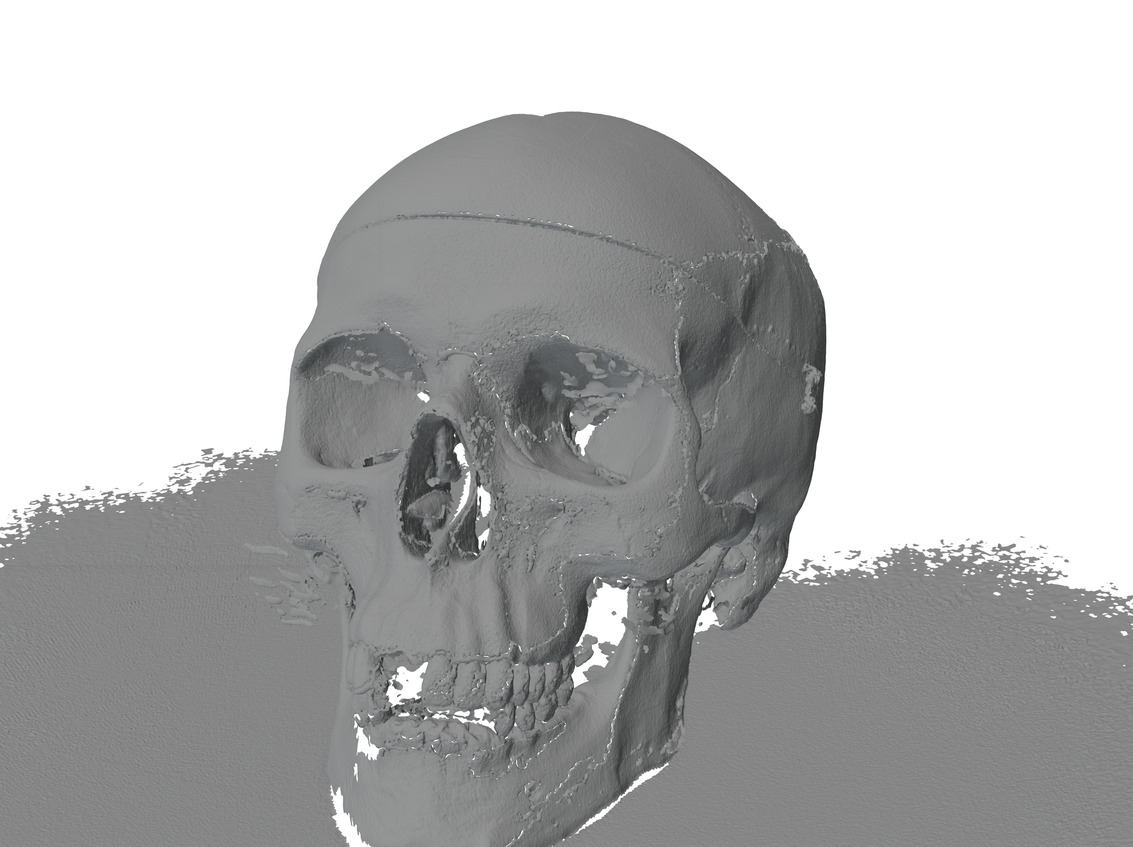} &
\includegraphics[width=\cellwt, trim={282 0 306 0}, clip]{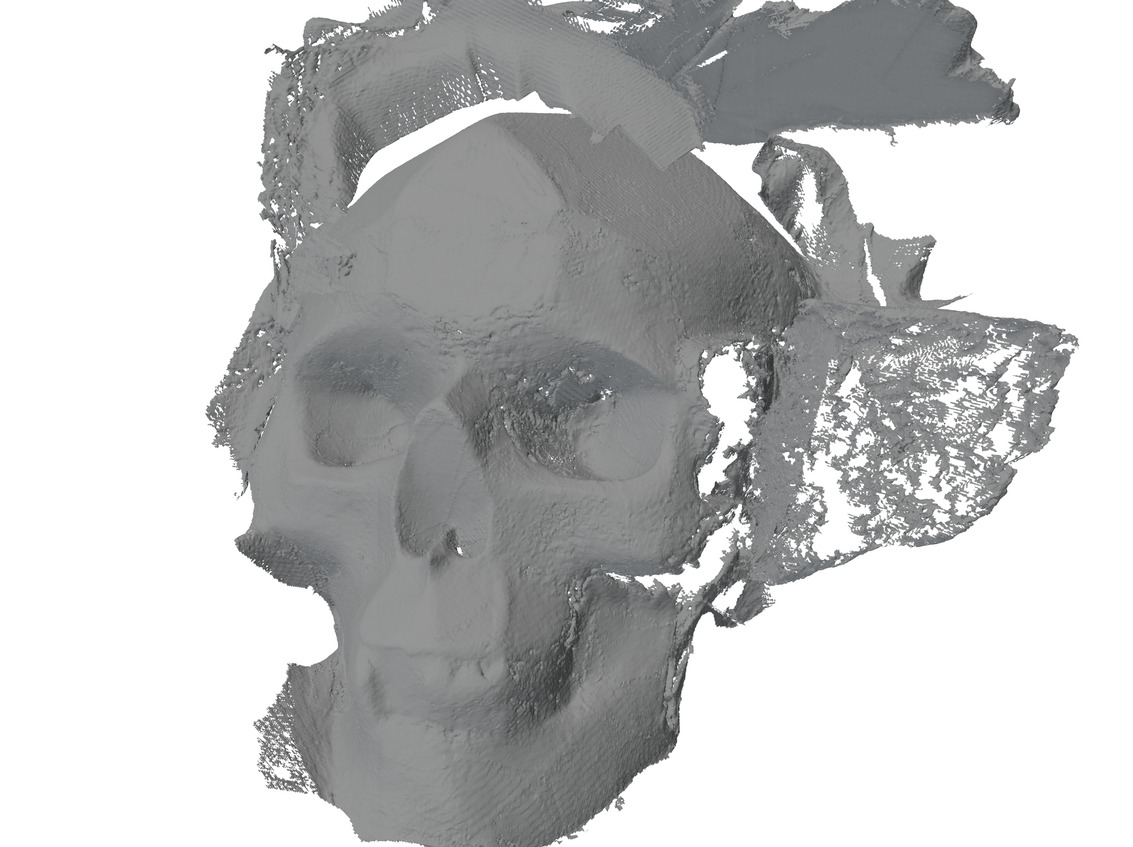} &
\includegraphics[width=\cellwt, trim={282 0 306 0}, clip]{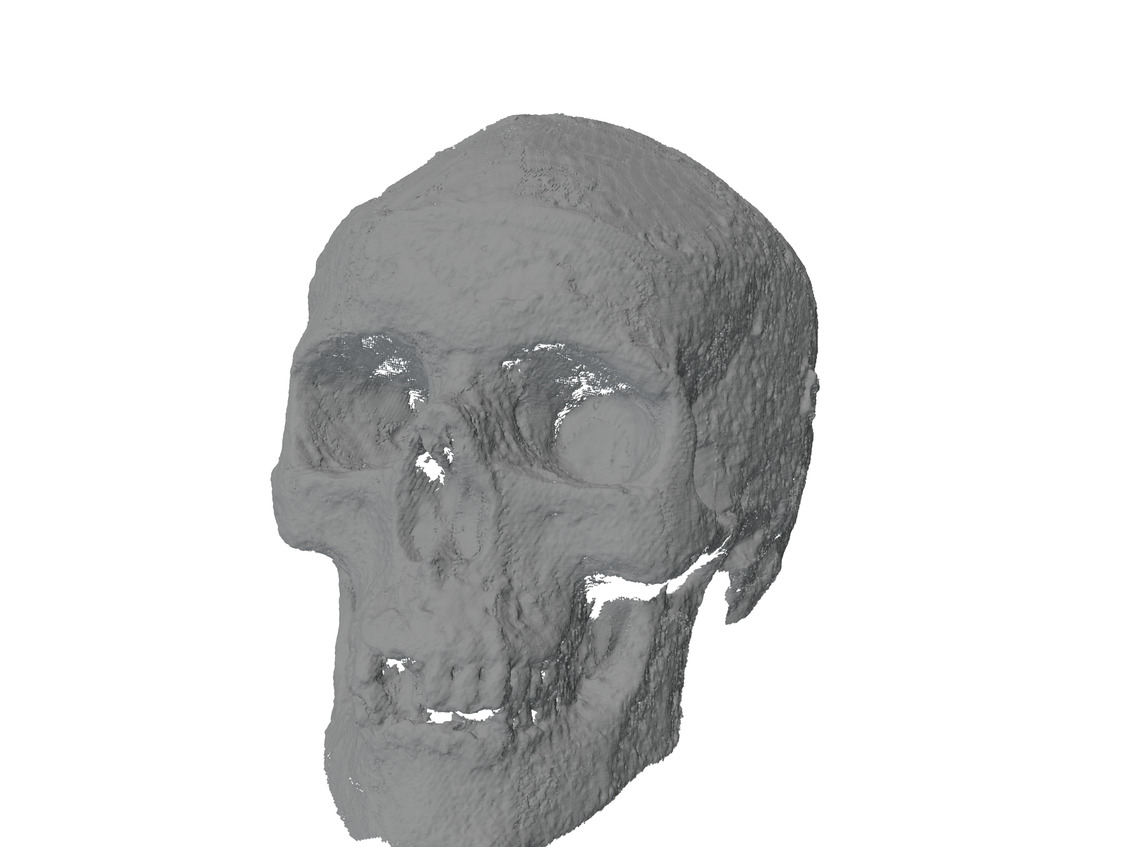} &
\includegraphics[width=\cellwt, trim={282 0 306 0}, clip]{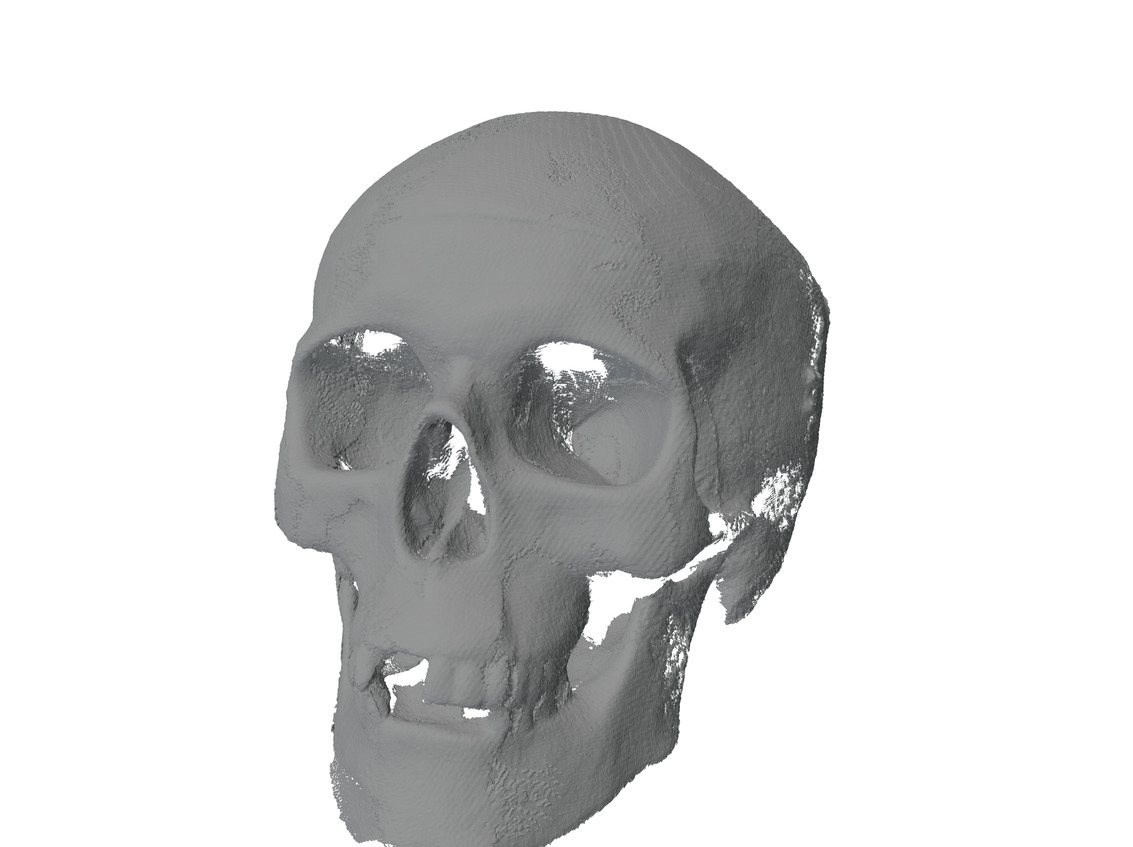} &
\includegraphics[width=\cellwt, trim={282 0 306 0}, clip]{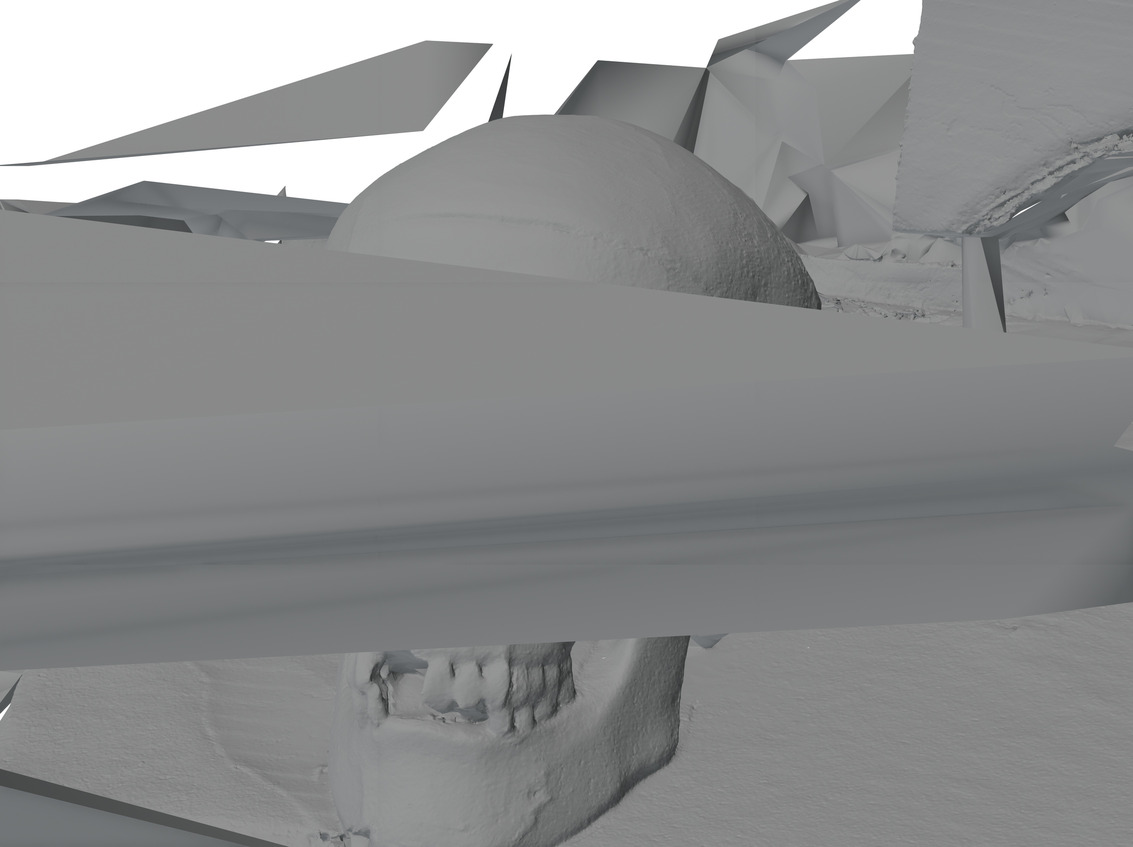} &
\includegraphics[width=\cellwt, trim={282 0 306 0}, clip]{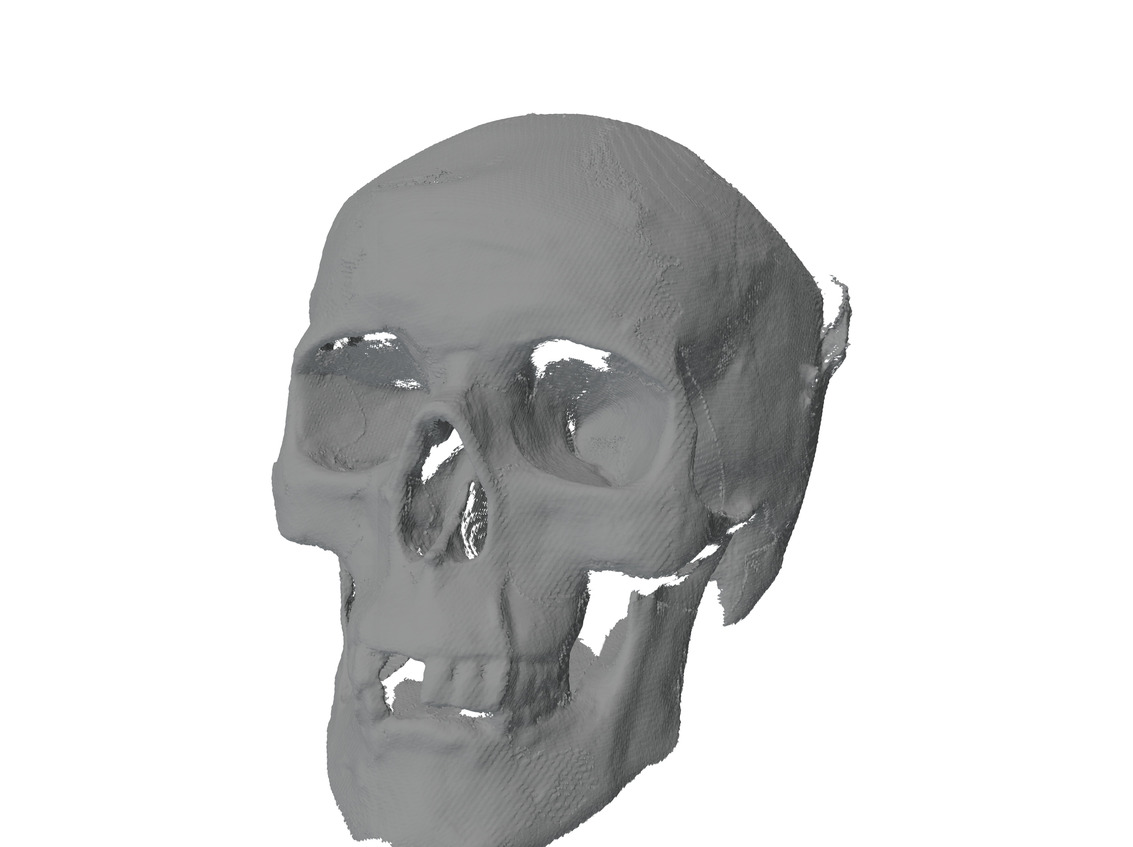} &
\includegraphics[width=\cellwt, trim={282 0 306 0}, clip]{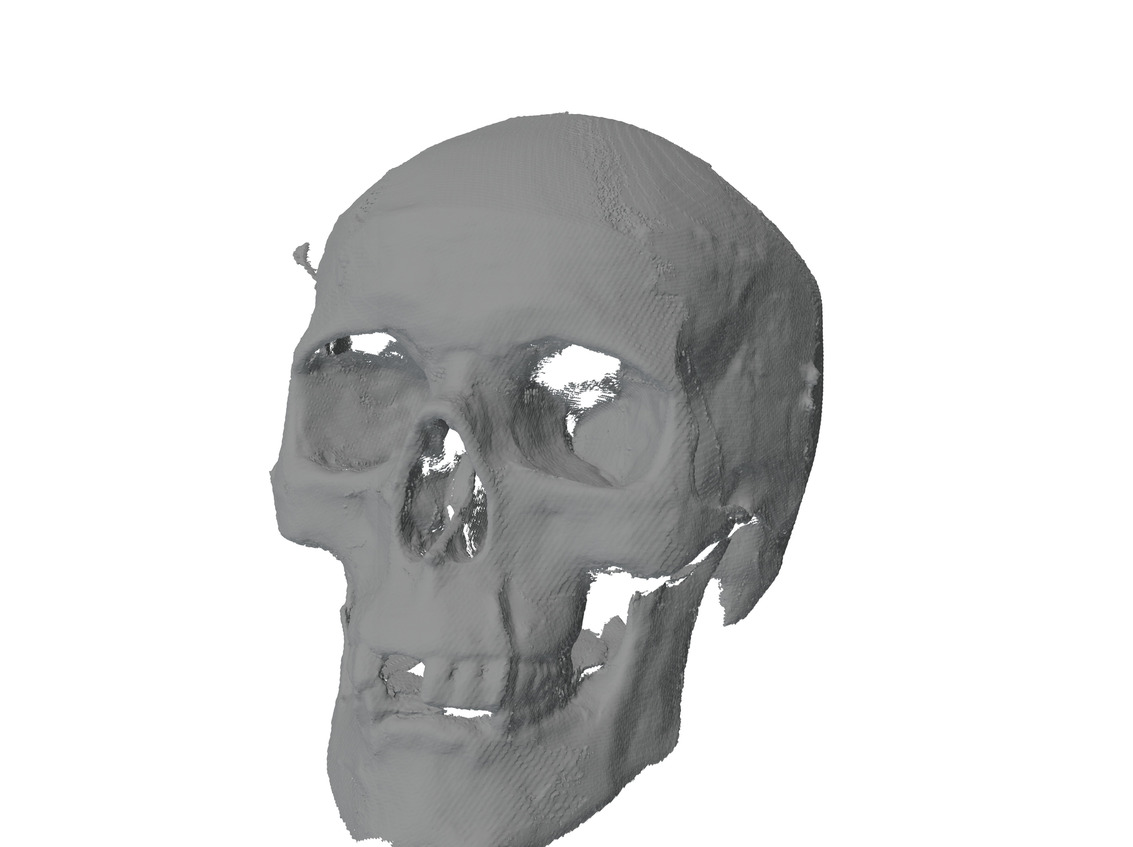} \\

\rotatebox{90}{\hspace{0.38cm} Scan83} &
\includegraphics[width=\cellwt, trim={200 0 388 0}, clip]{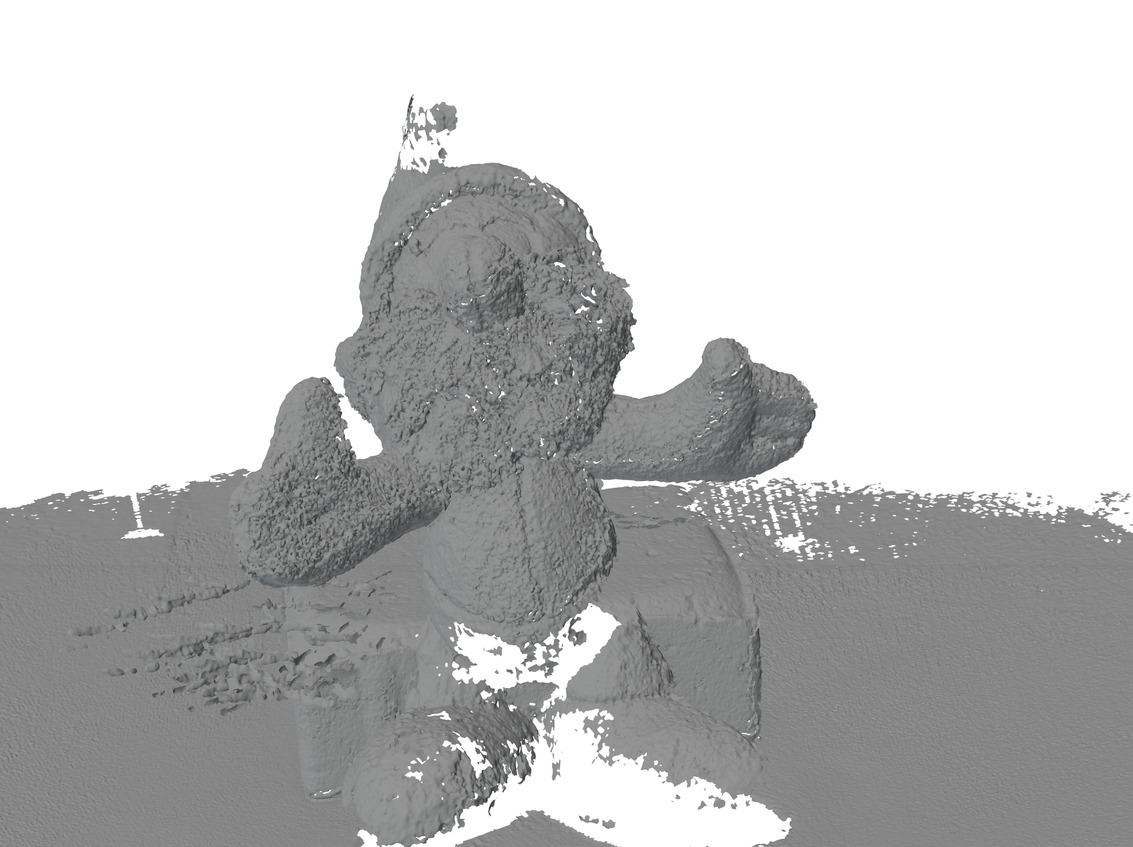} &
\includegraphics[width=\cellwt, trim={200 0 388 0}, clip]{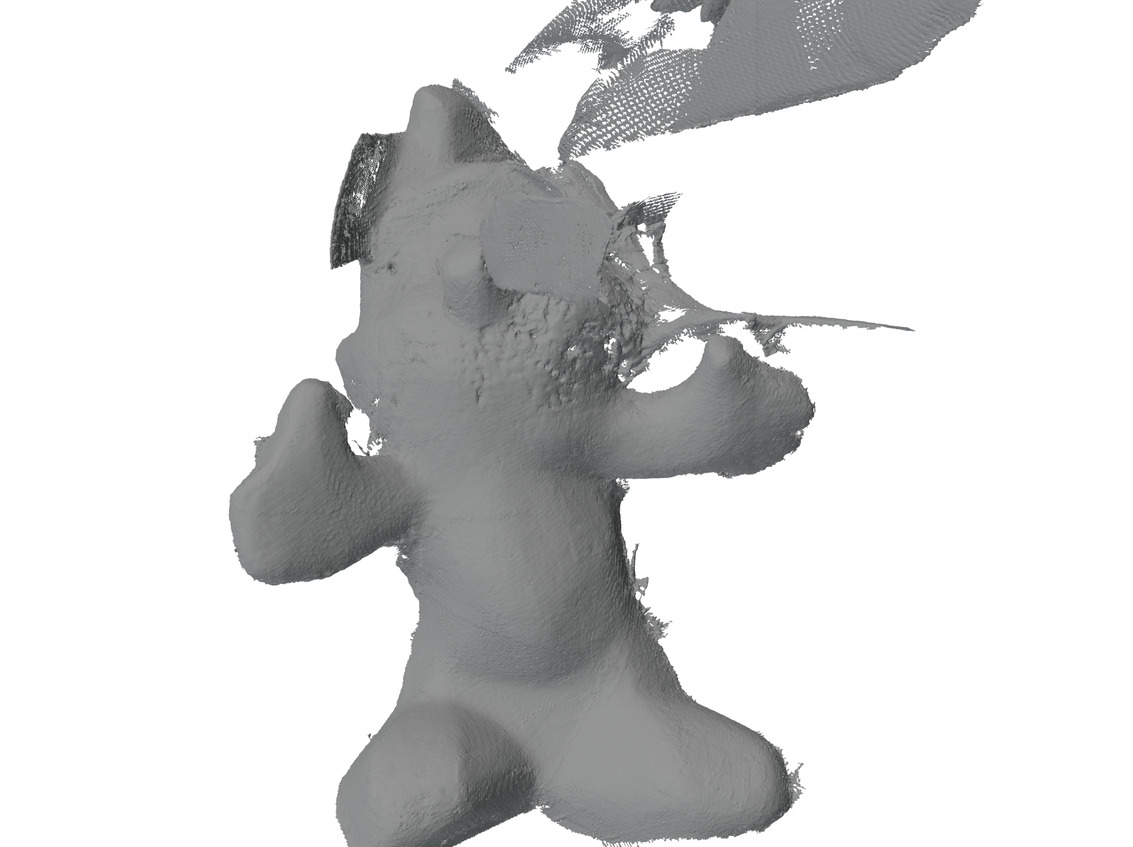} &
\includegraphics[width=\cellwt, trim={200 0 388 0}, clip]{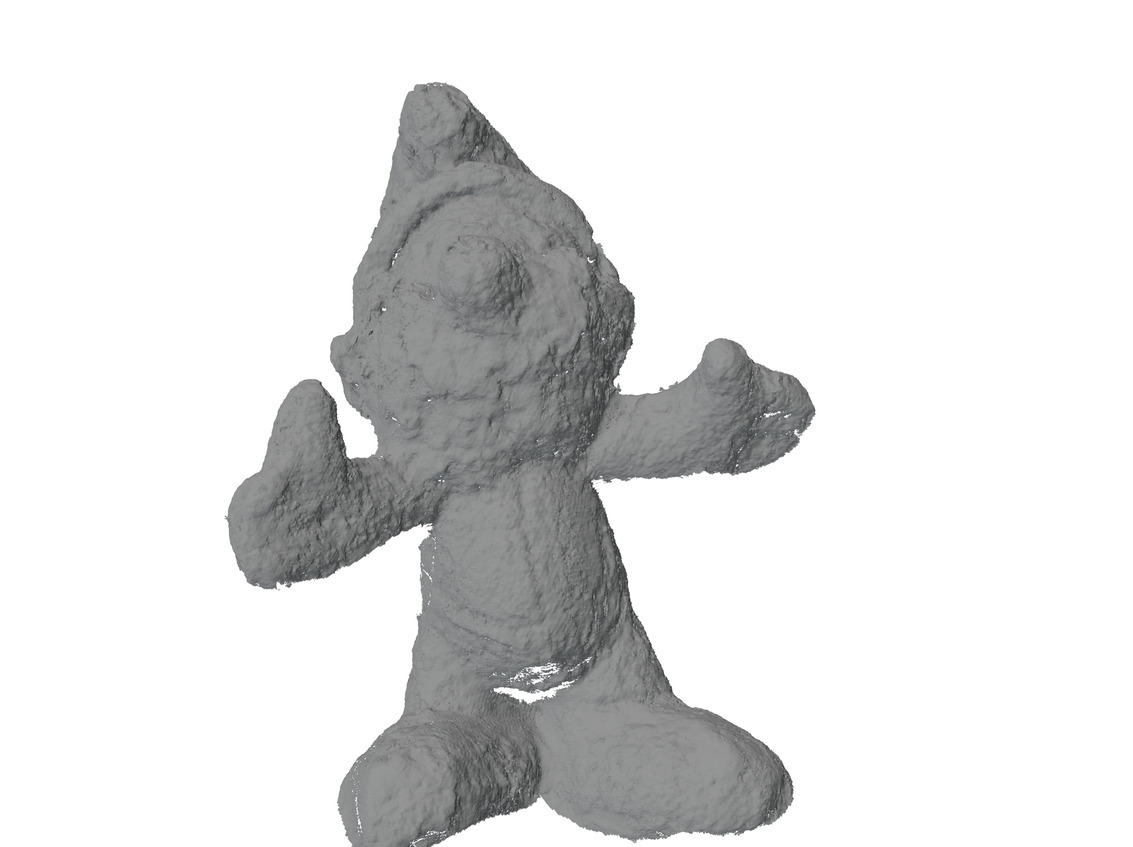} &
\includegraphics[width=\cellwt, trim={200 0 388 0}, clip]{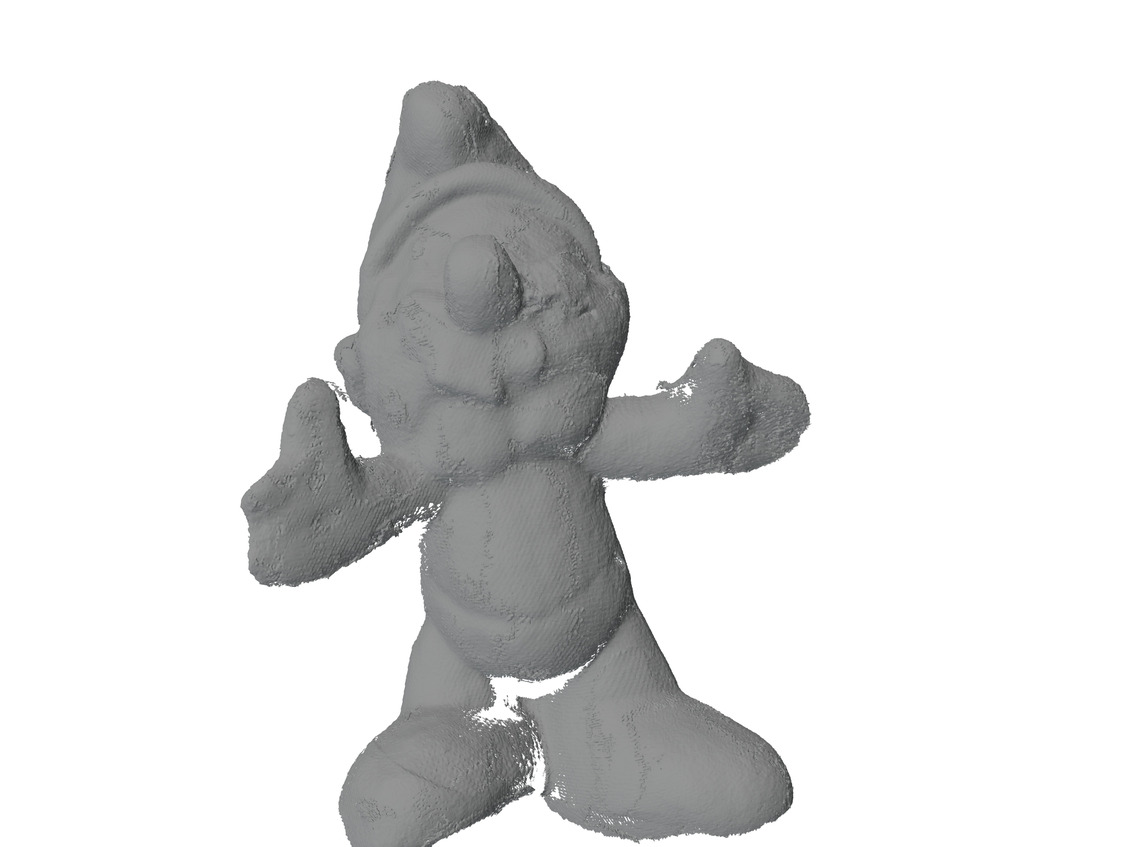} &
\includegraphics[width=\cellwt, trim={200 0 388 0}, clip]{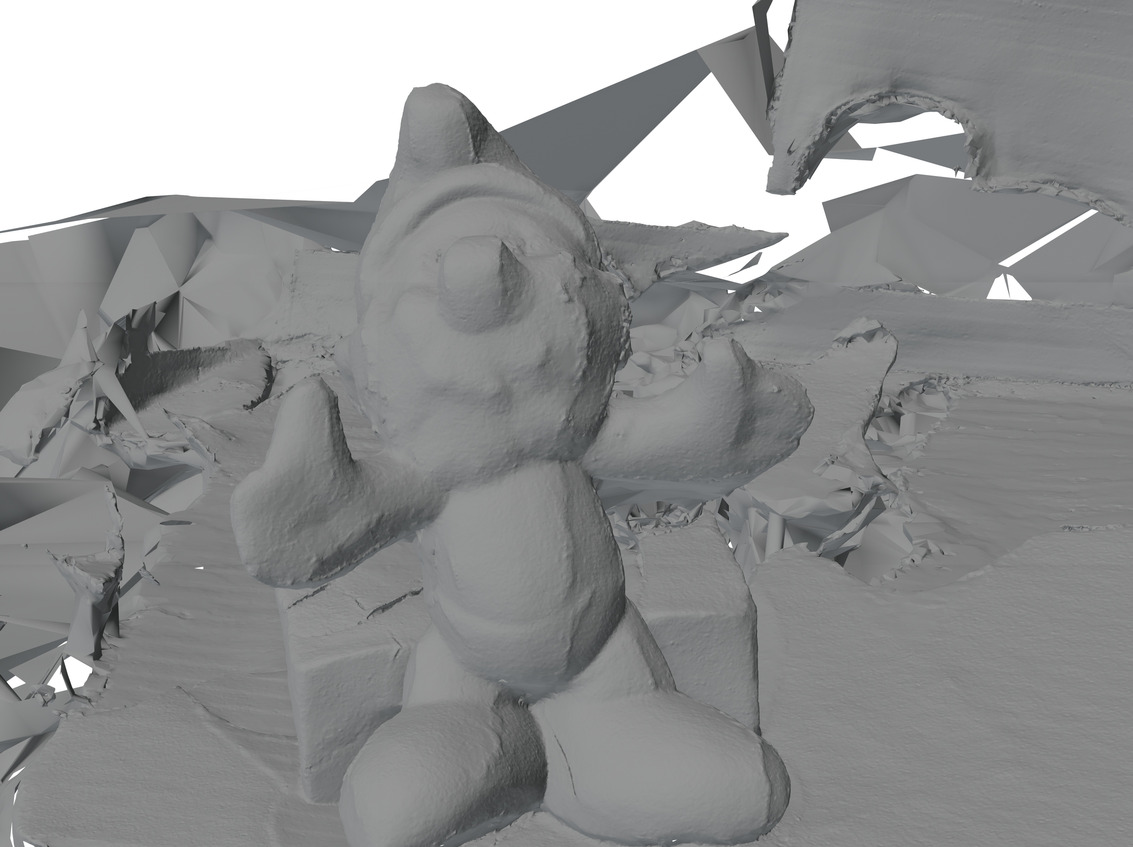} &
\includegraphics[width=\cellwt, trim={200 0 388 0}, clip]{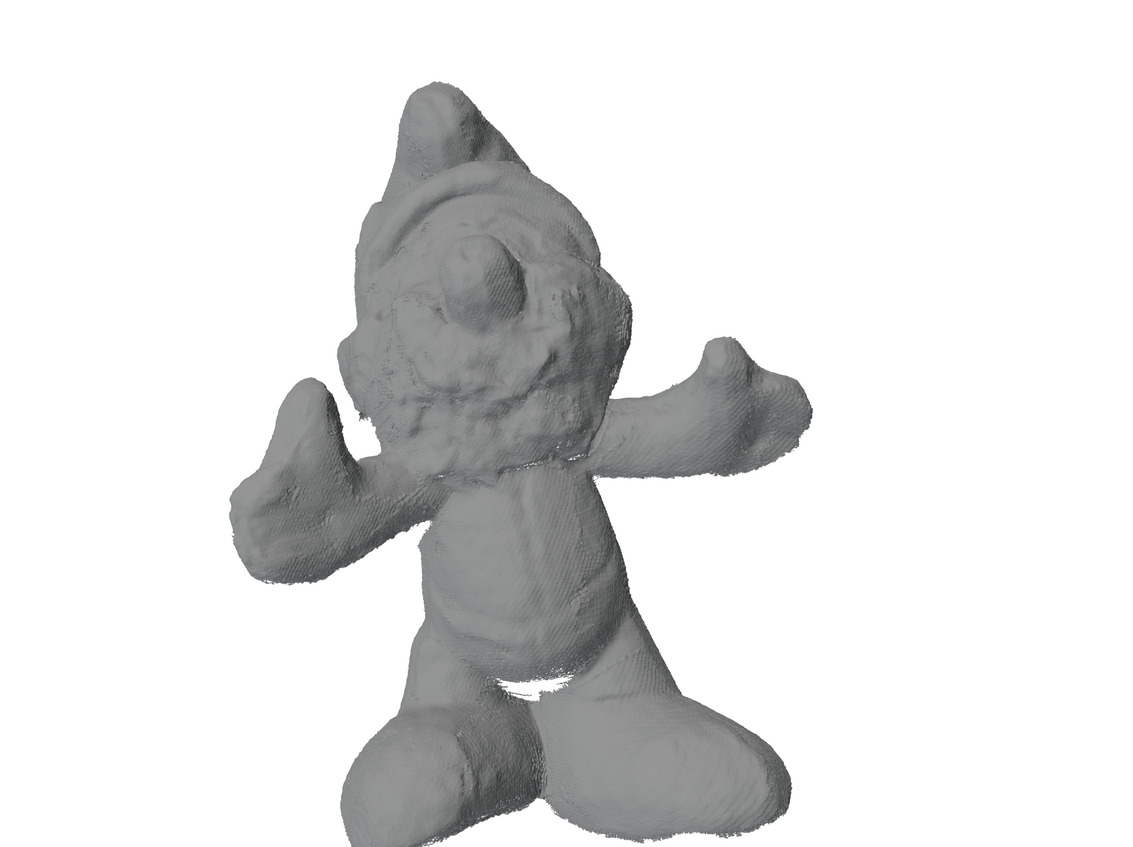} &
\includegraphics[width=\cellwt, trim={200 0 388 0}, clip]{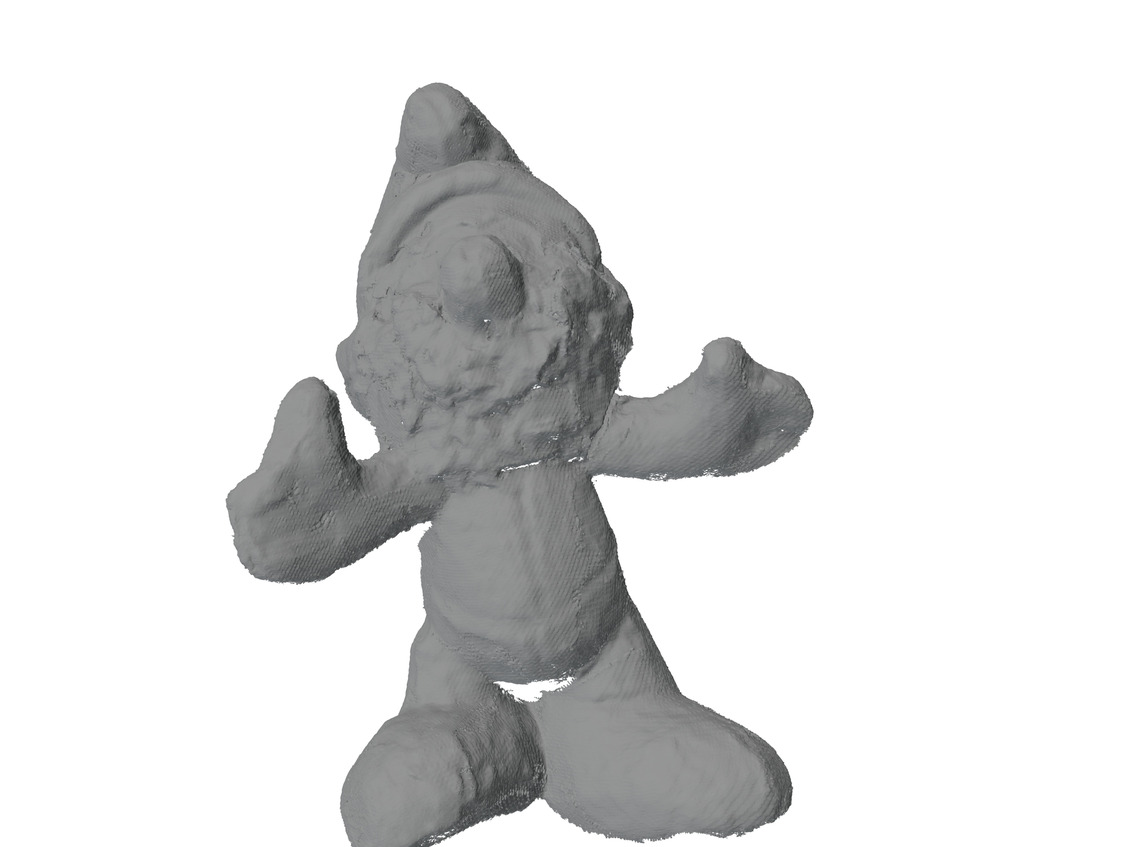} \\

\rotatebox{90}{\hspace{0.38cm} Scan106} &
\includegraphics[width=\cellwt, trim={136 0 452 0}, clip]{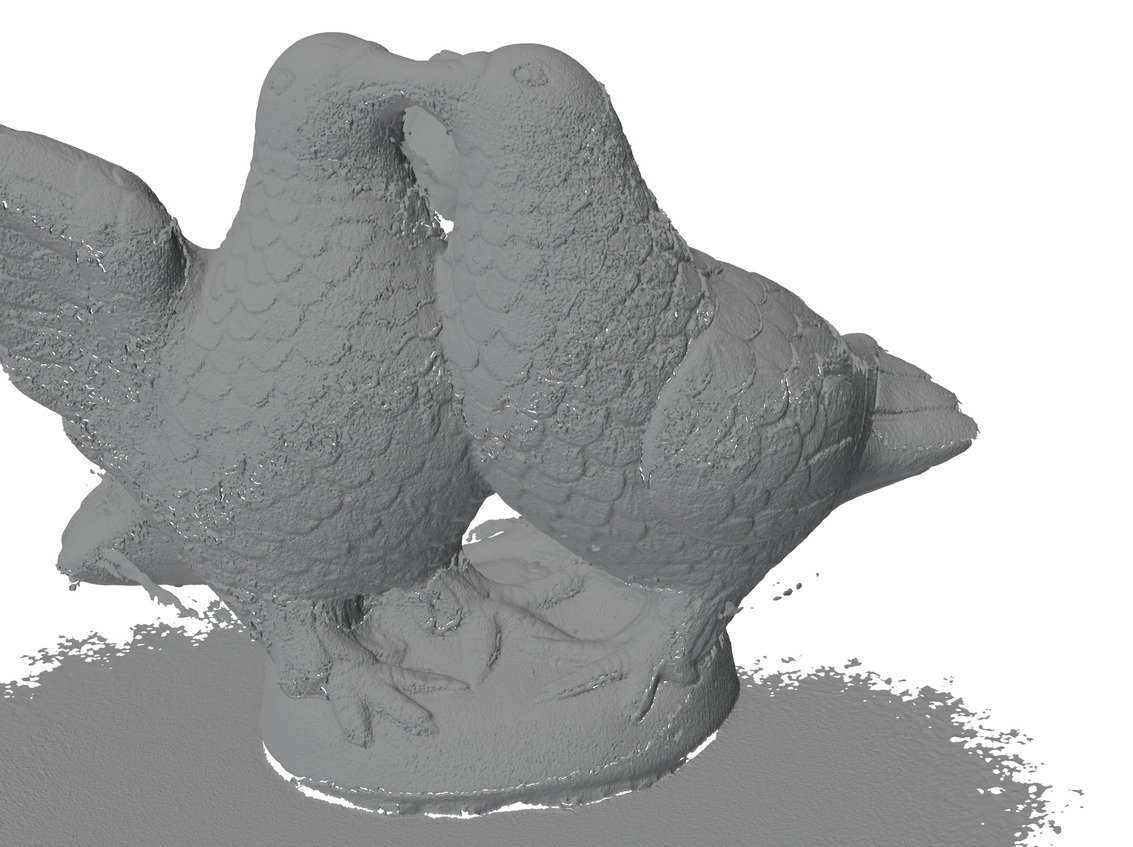} &
\includegraphics[width=\cellwt, trim={136 0 452 0}, clip]{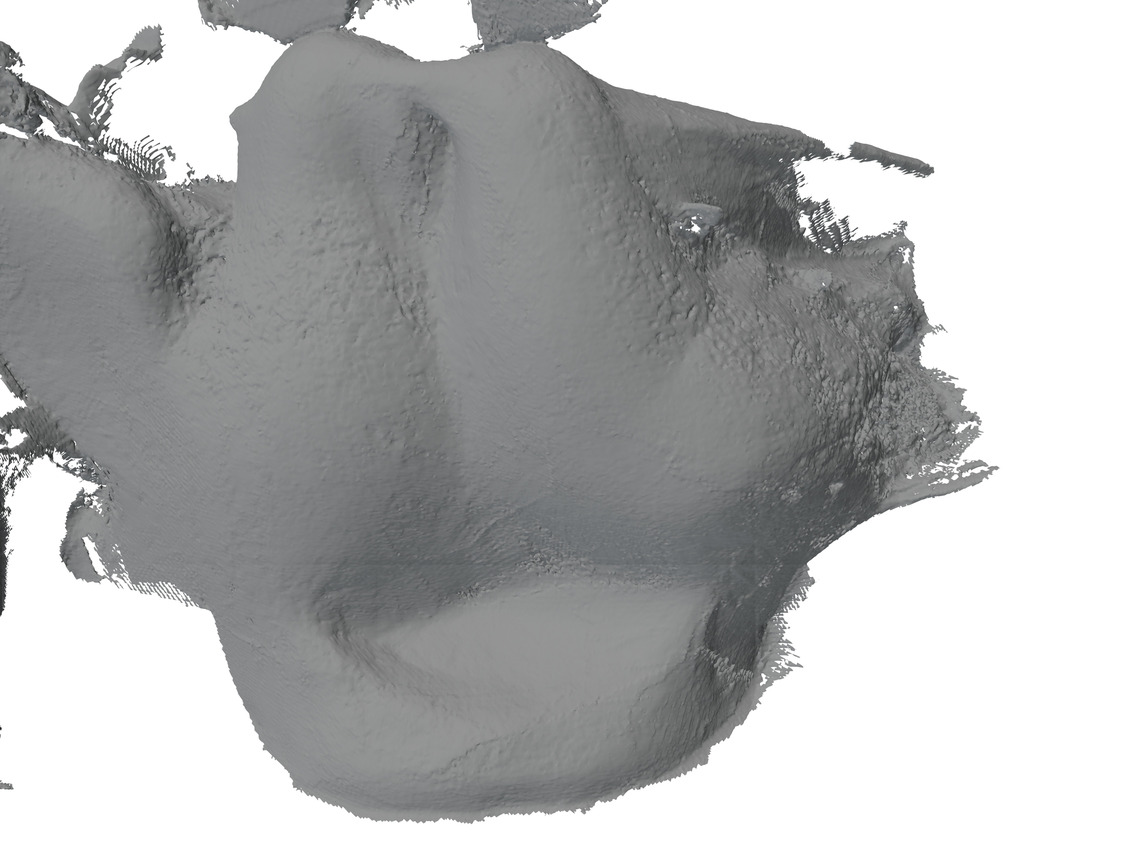} &
\includegraphics[width=\cellwt, trim={136 0 452 0}, clip]{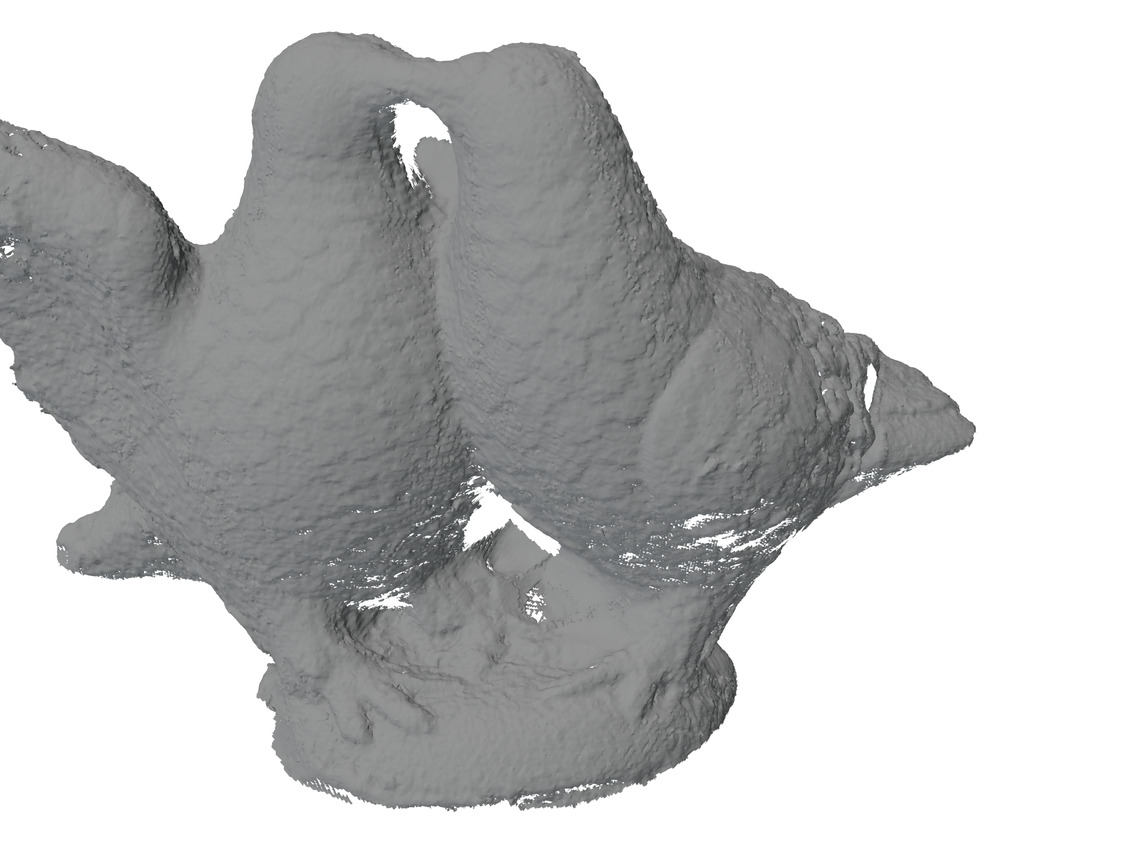} &
\includegraphics[width=\cellwt, trim={136 0 452 0}, clip]{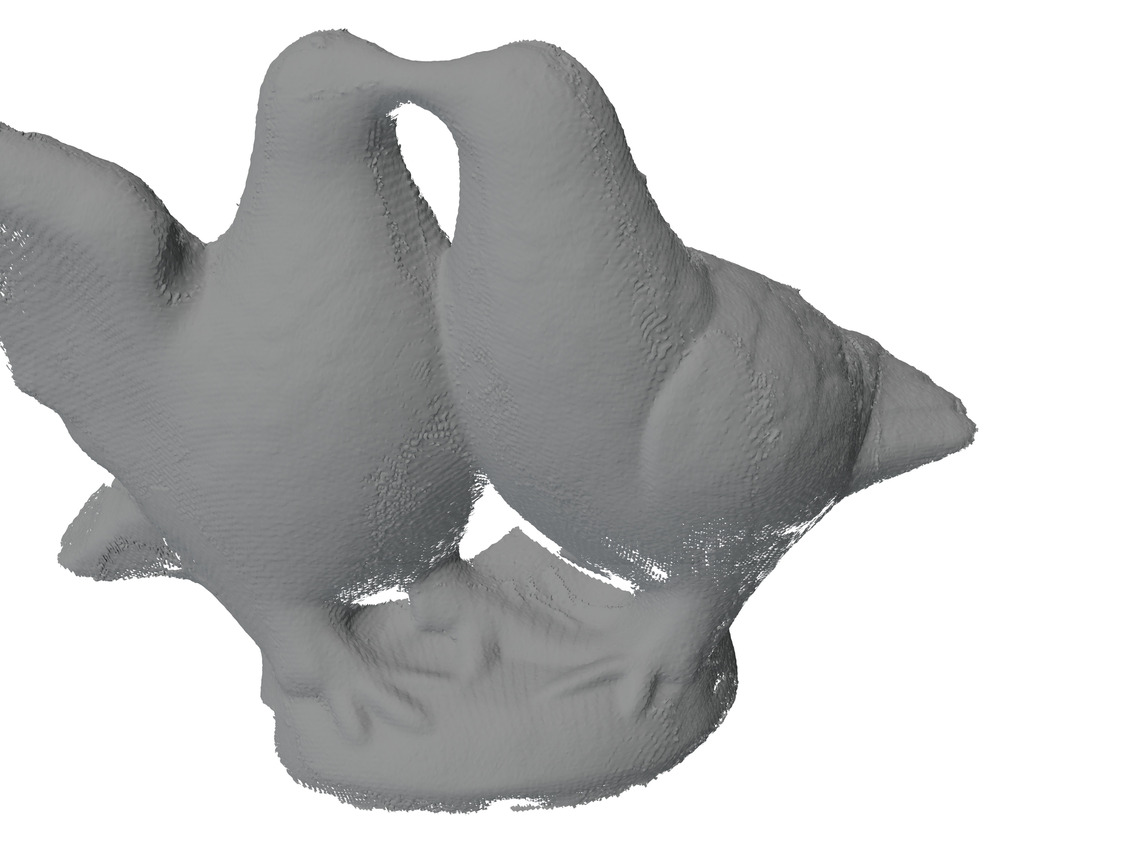} &
\includegraphics[width=\cellwt, trim={136 0 452 0}, clip]{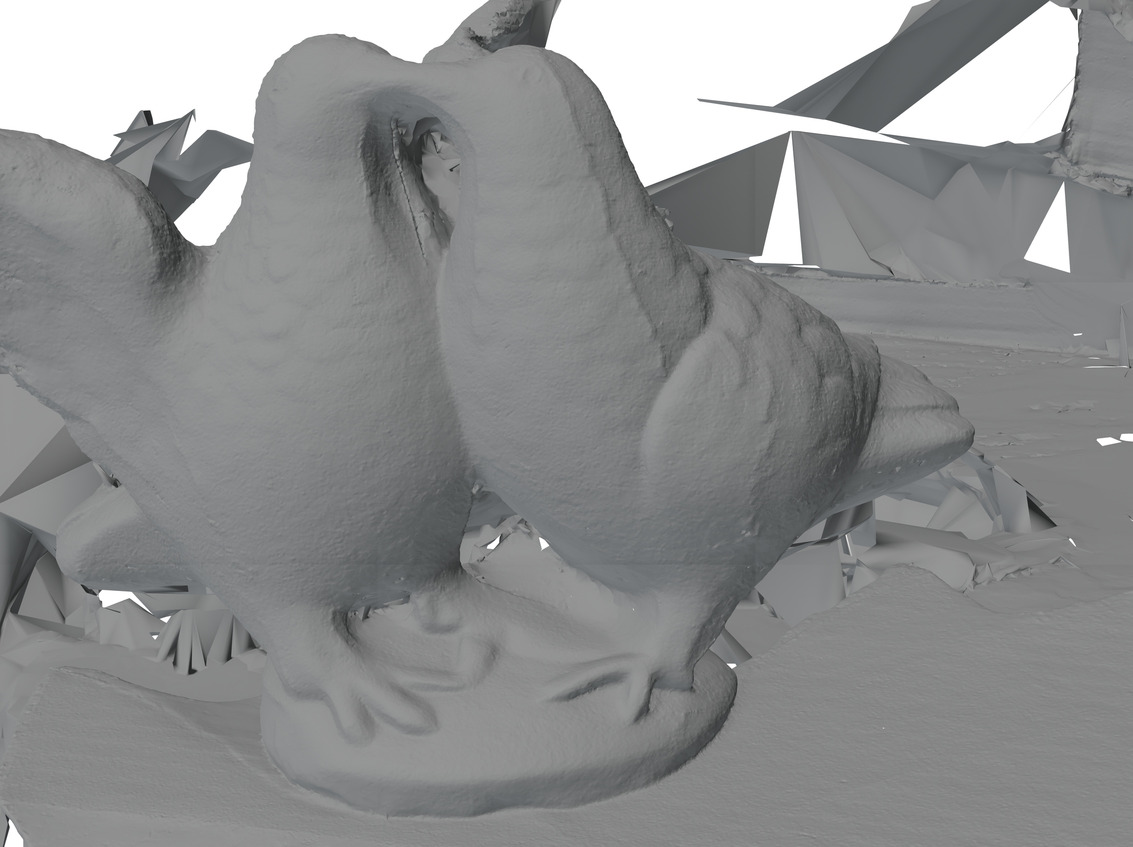} &
\includegraphics[width=\cellwt, trim={136 0 452 0}, clip]{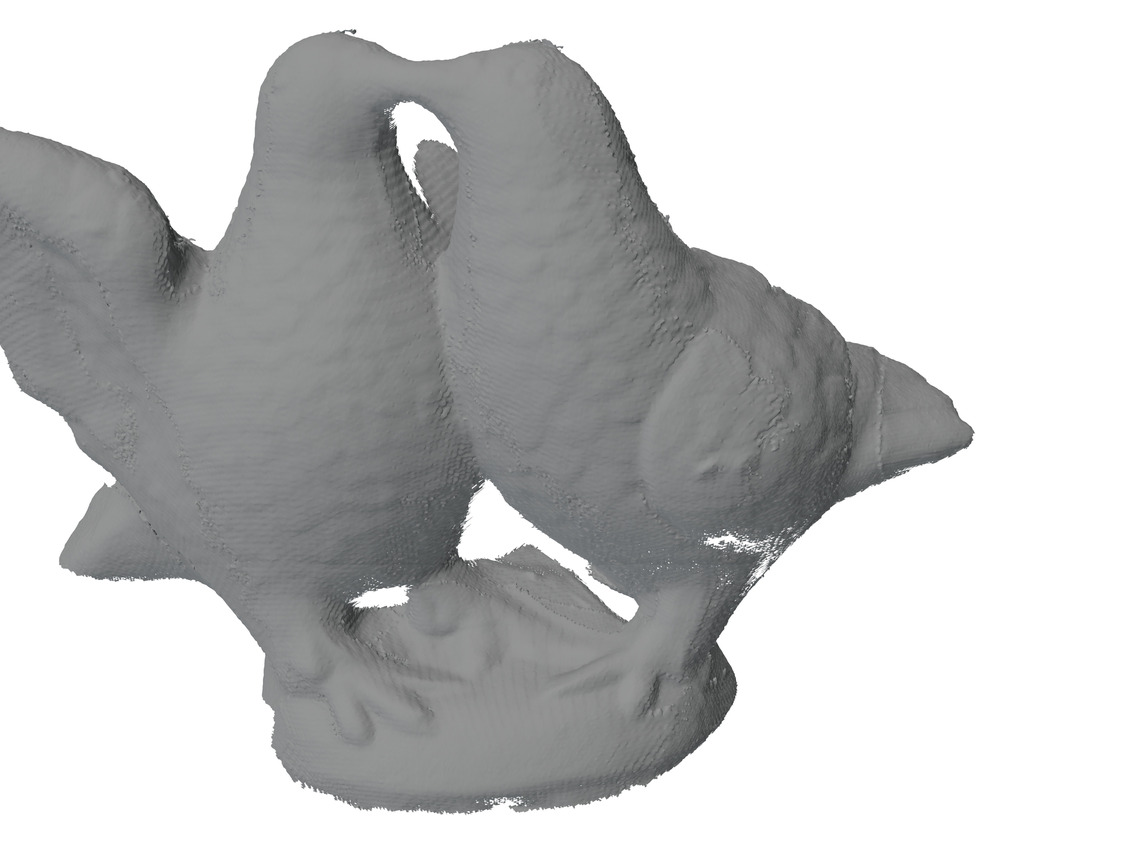} &
\includegraphics[width=\cellwt, trim={136 0 452 0}, clip]{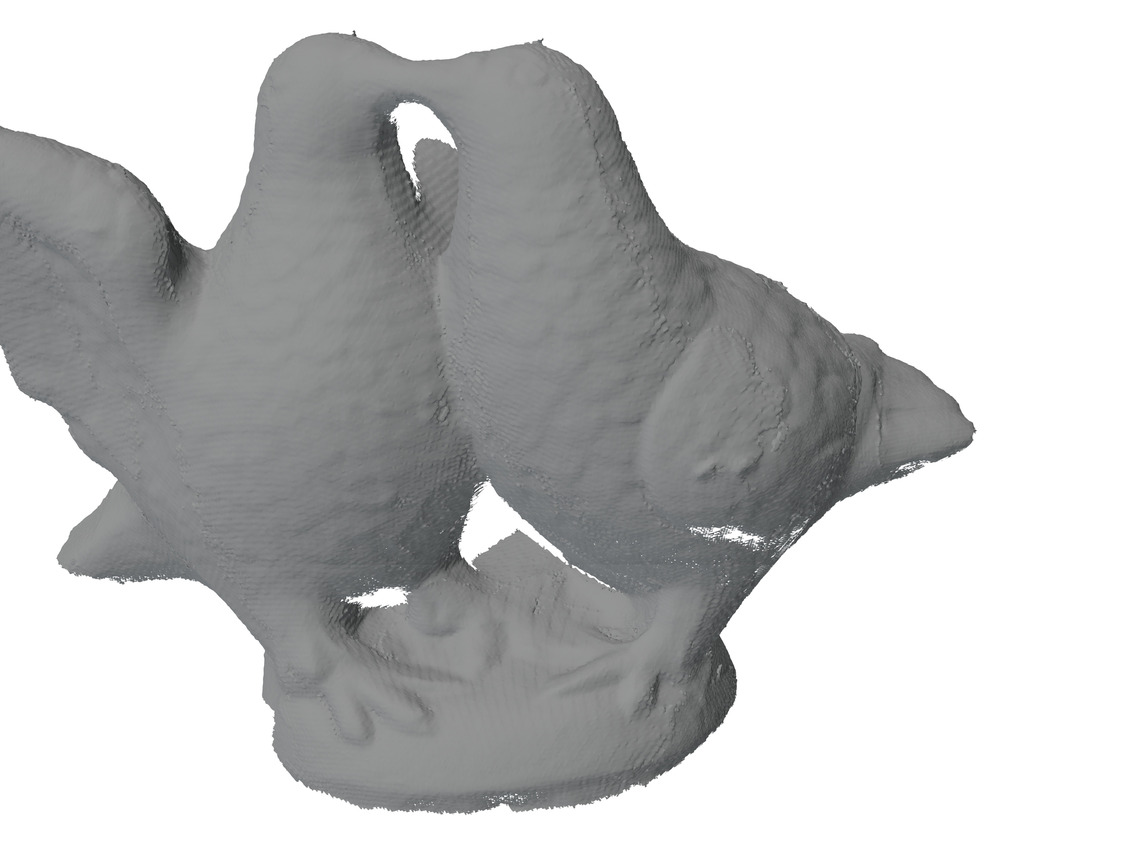} \\

\rotatebox{90}{\hspace{0.38cm} Scan114} &
\includegraphics[width=\cellwt, trim={122 0 466 0}, clip]{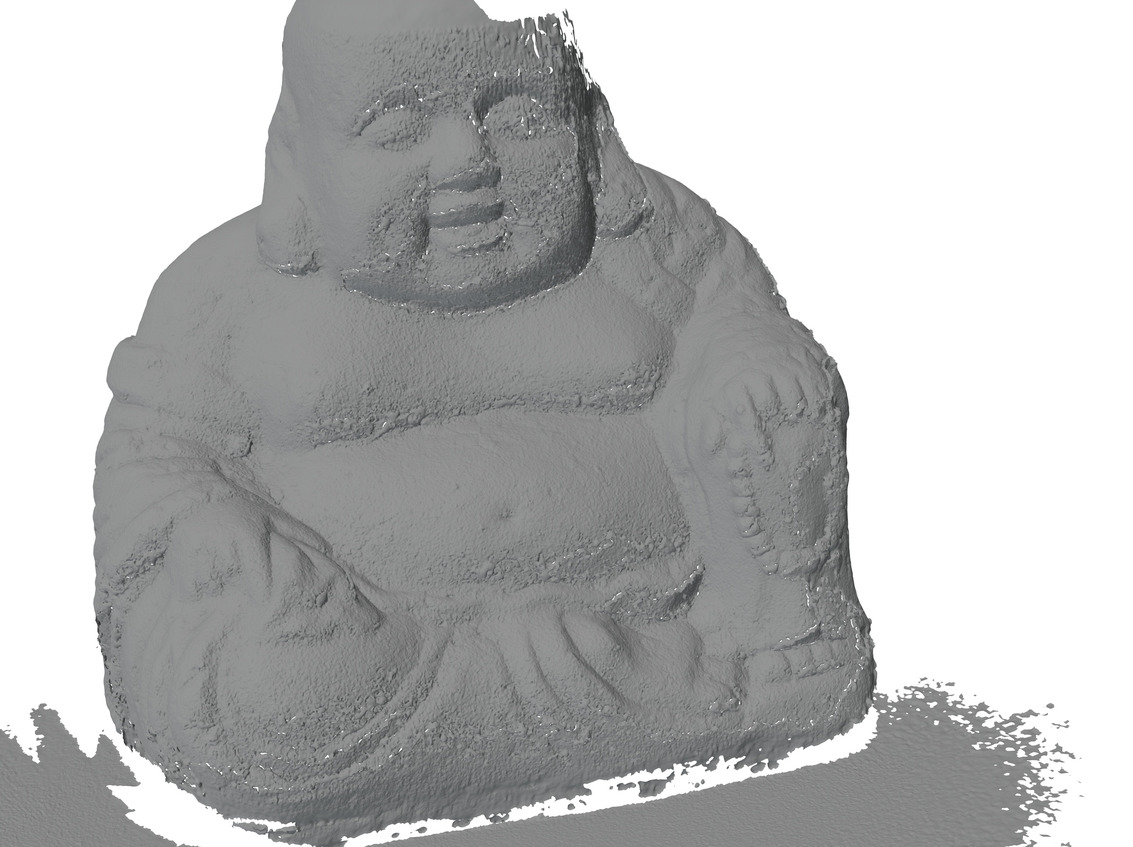} &
\includegraphics[width=\cellwt, trim={122 0 466 0}, clip]{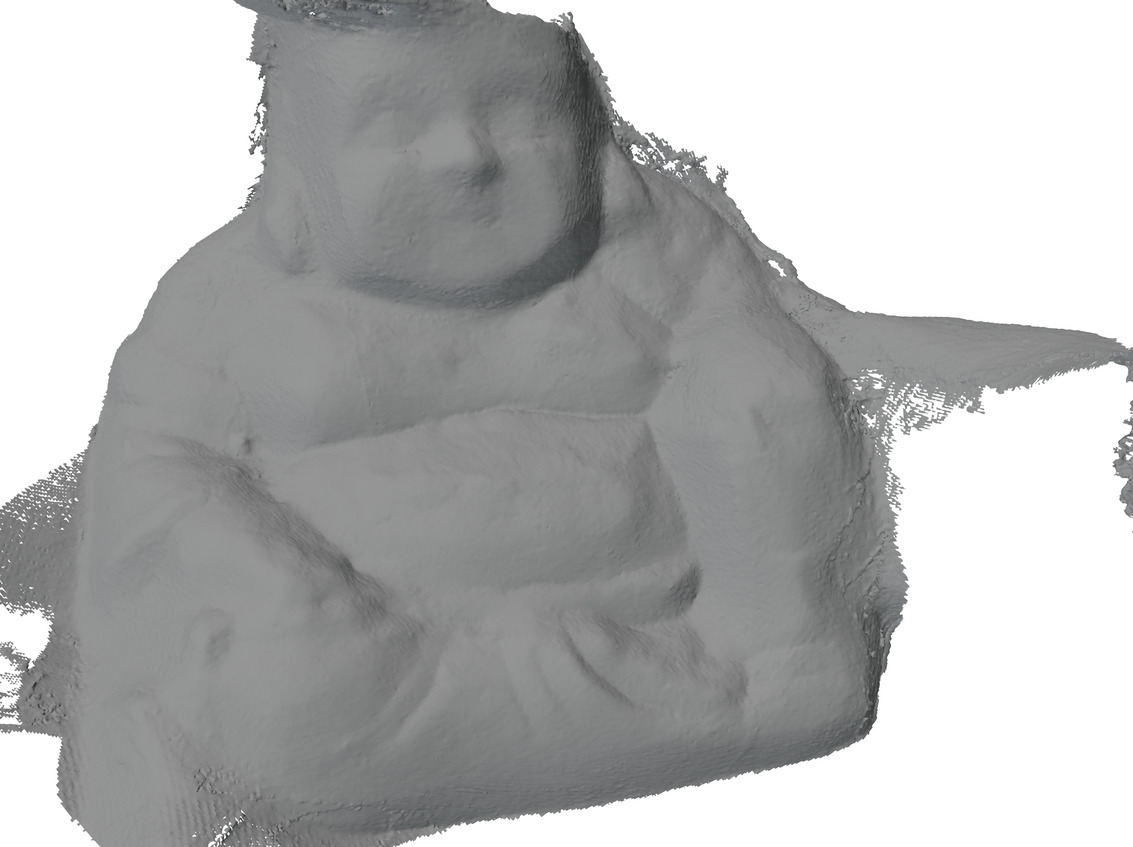} &
\includegraphics[width=\cellwt, trim={122 0 466 0}, clip]{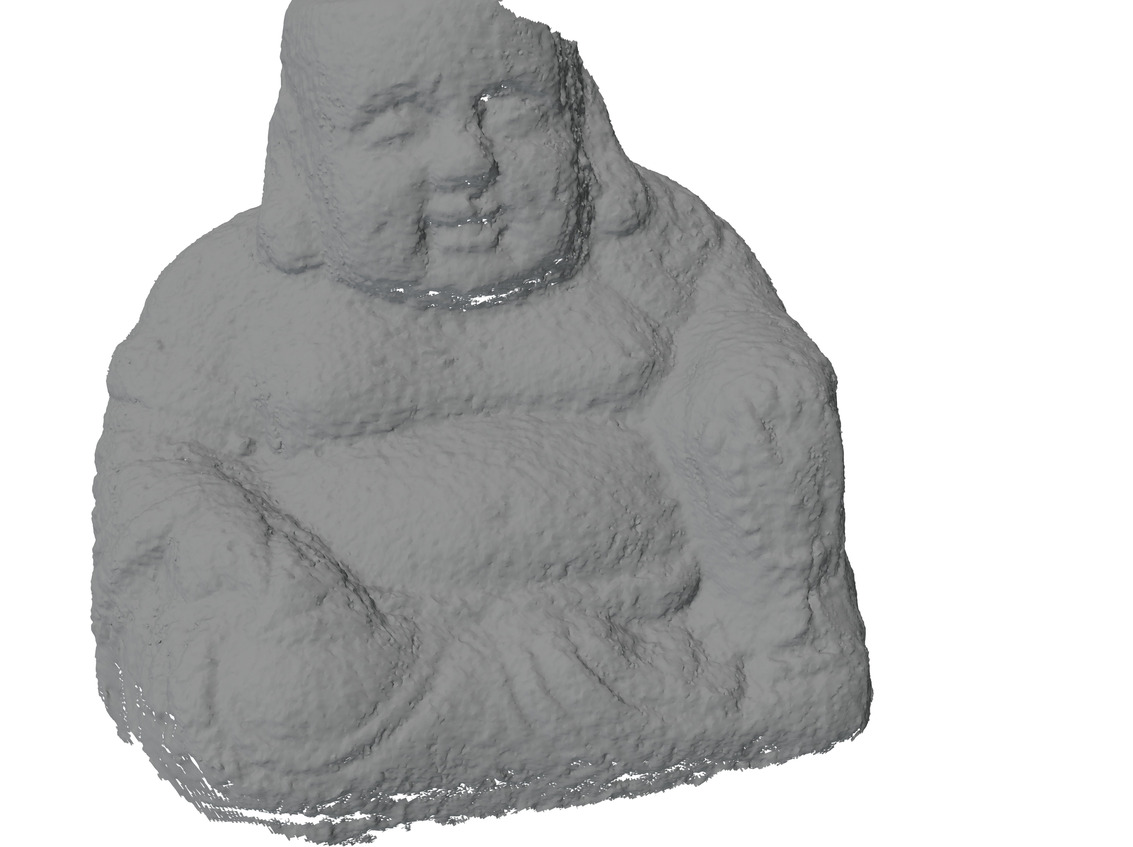} &
\includegraphics[width=\cellwt, trim={122 0 466 0}, clip]{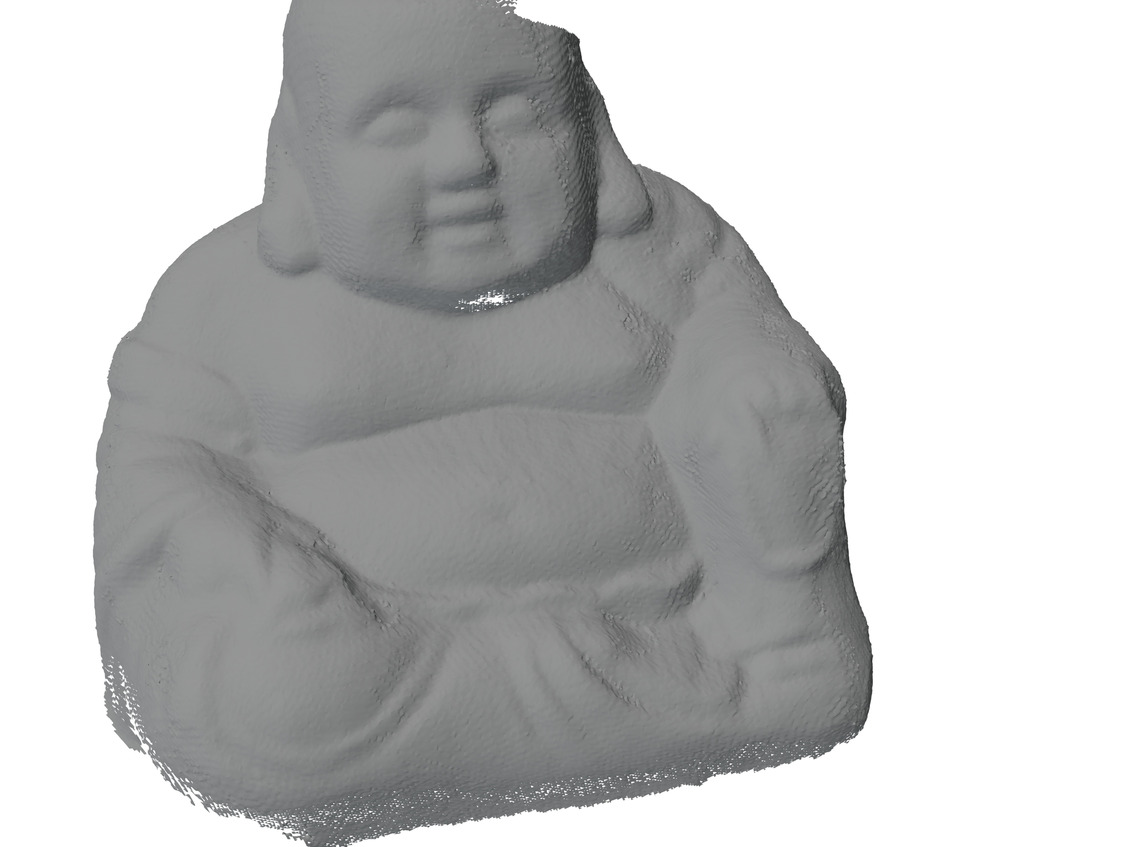} &
\includegraphics[width=\cellwt, trim={122 0 466 0}, clip]{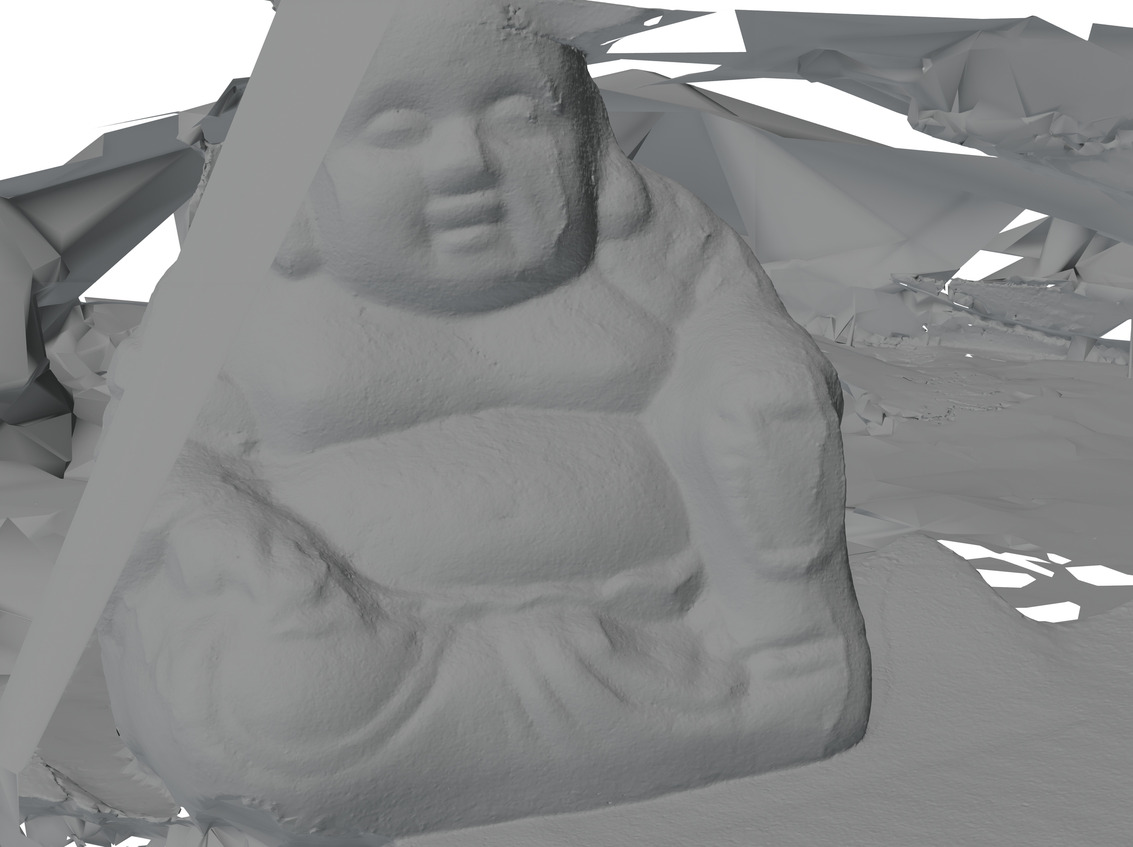} &
\includegraphics[width=\cellwt, trim={122 0 466 0}, clip]{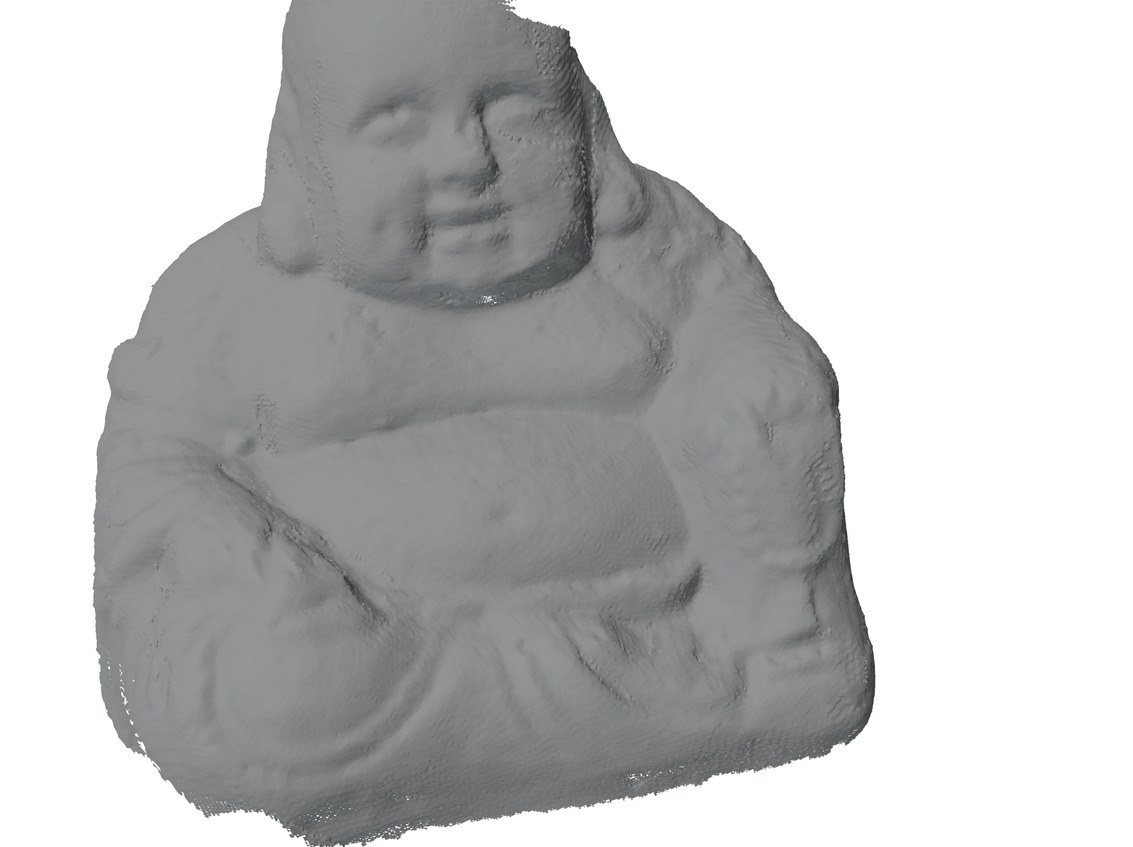} &
\includegraphics[width=\cellwt, trim={122 0 466 0}, clip]{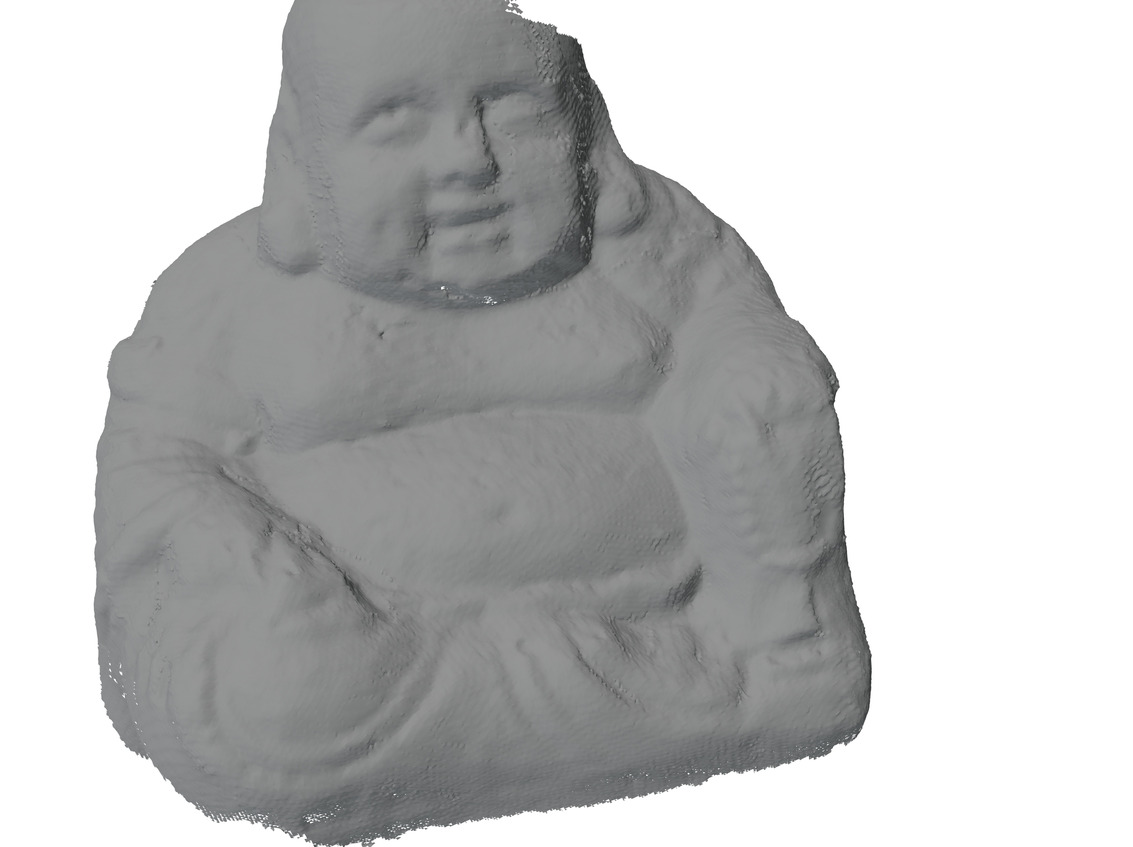} \\

\rotatebox{90}{\hspace{0.38cm} Scan118} &
\includegraphics[width=\cellwt, trim={50 0 538 0}, clip]{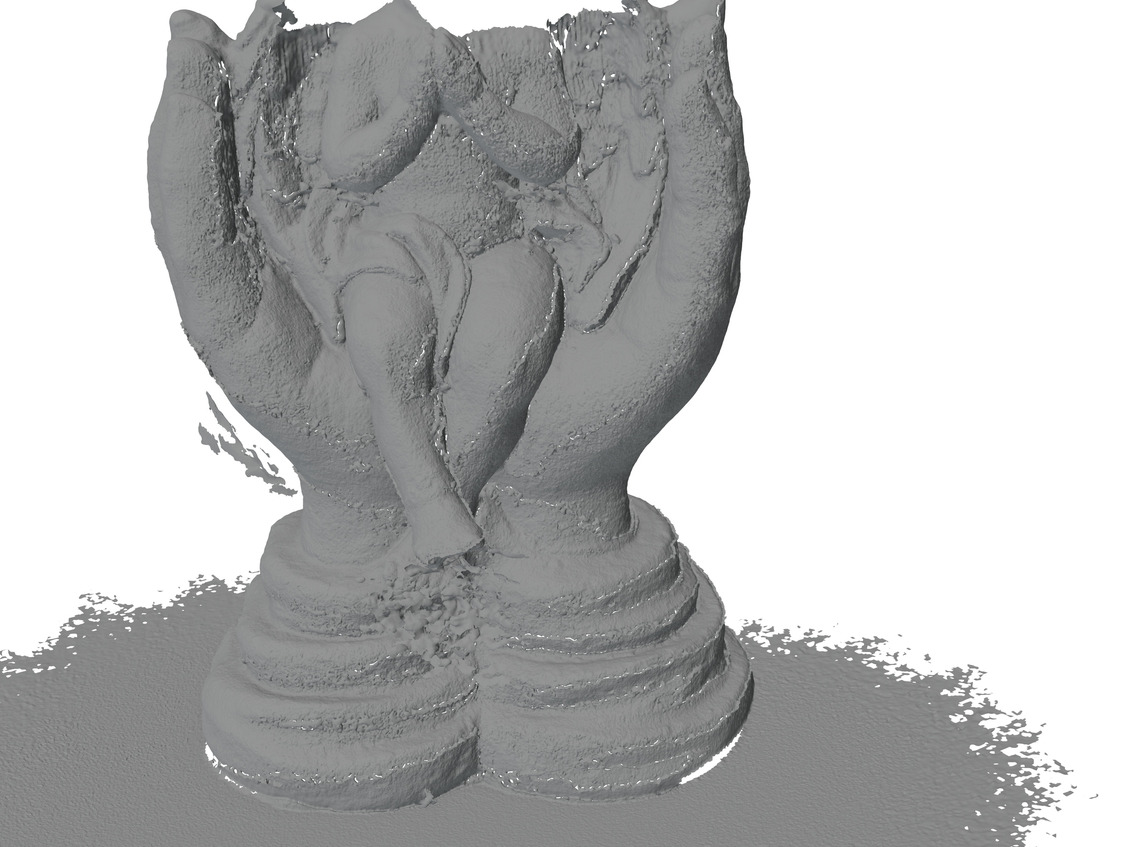} &
\includegraphics[width=\cellwt, trim={50 0 538 0}, clip]{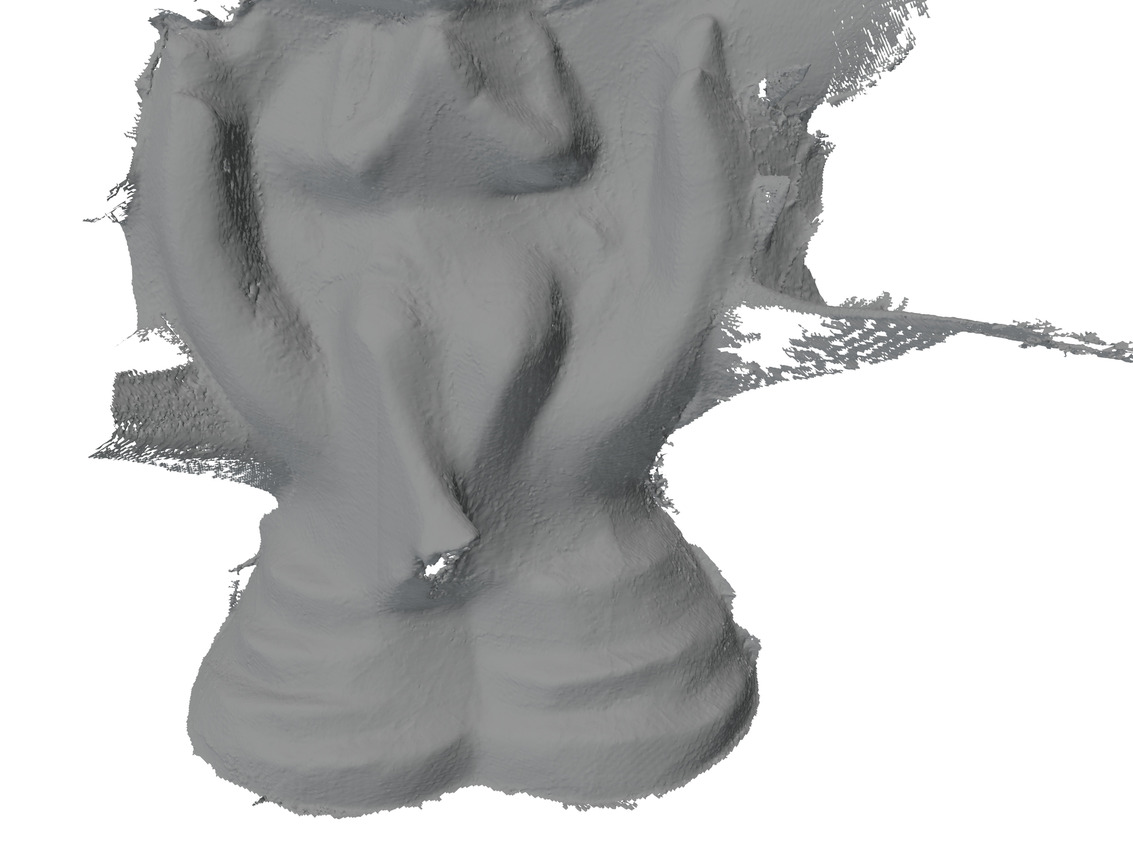} &
\includegraphics[width=\cellwt, trim={50 0 538 0}, clip]{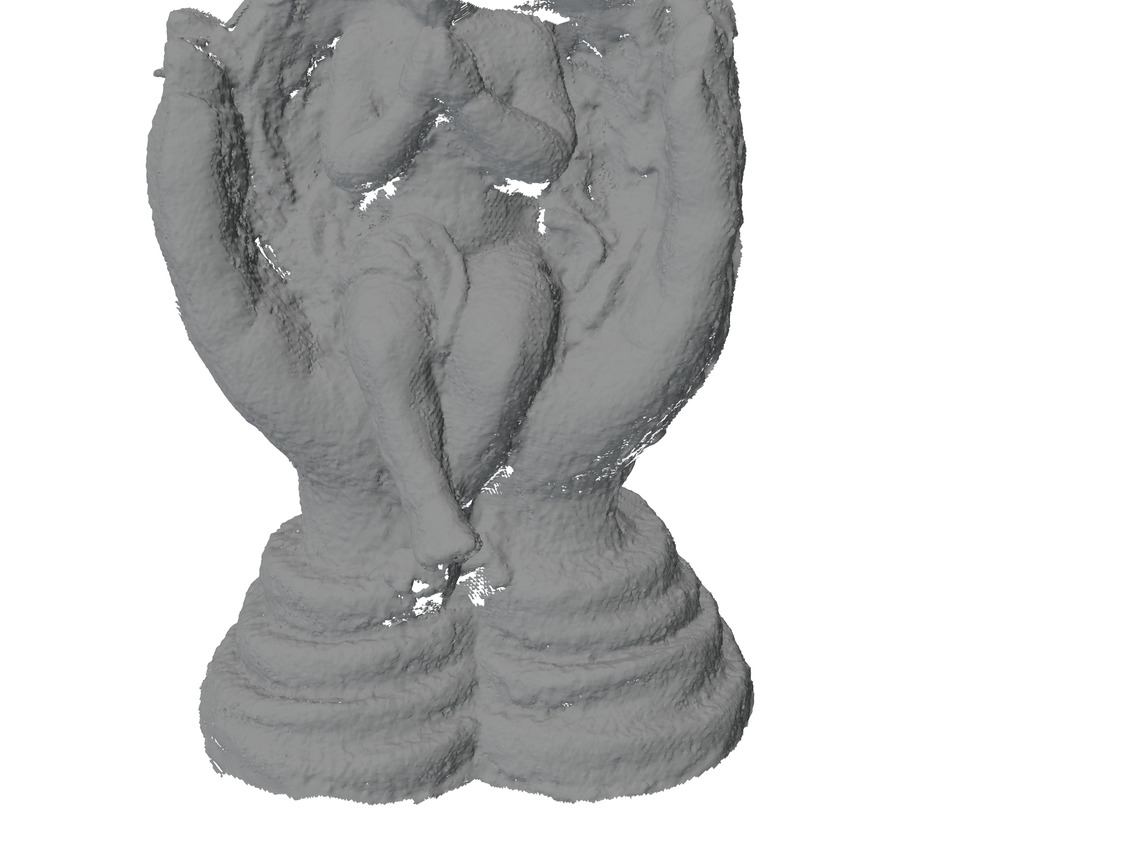} &
\includegraphics[width=\cellwt, trim={50 0 538 0}, clip]{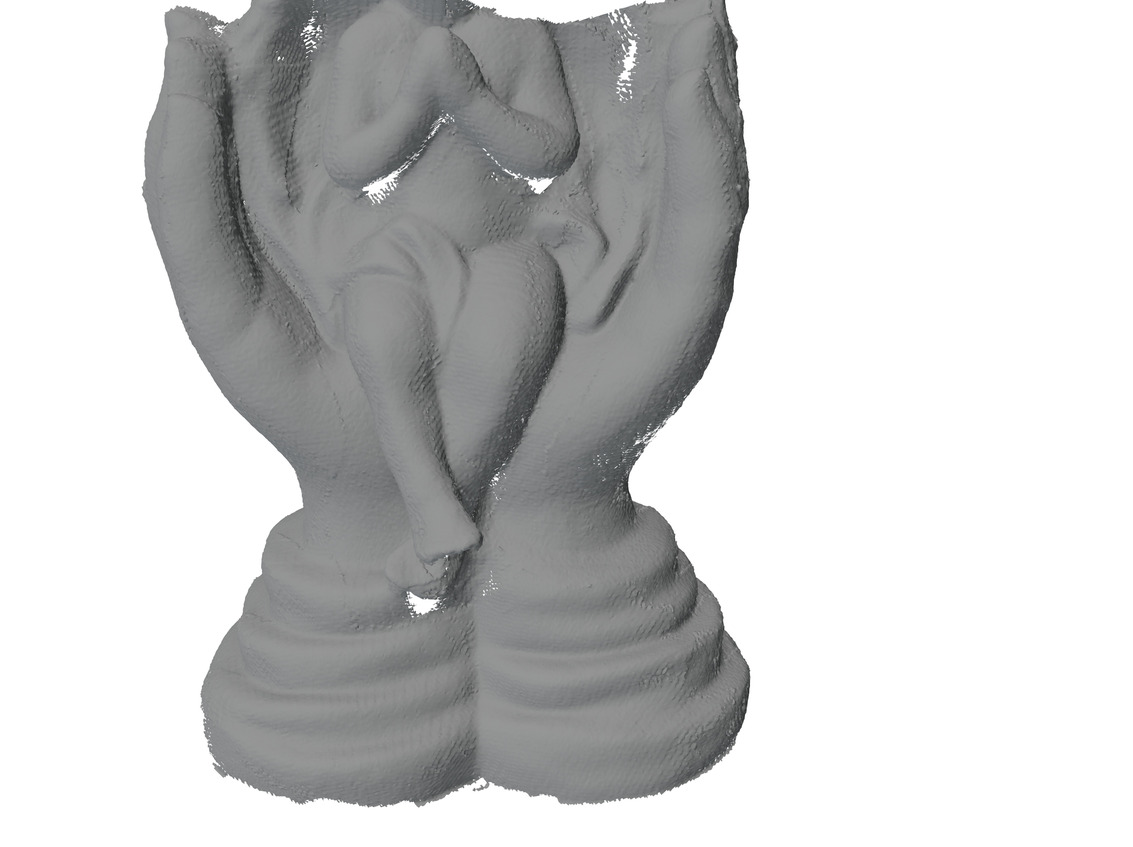} &
\includegraphics[width=\cellwt, trim={50 0 538 0}, clip]{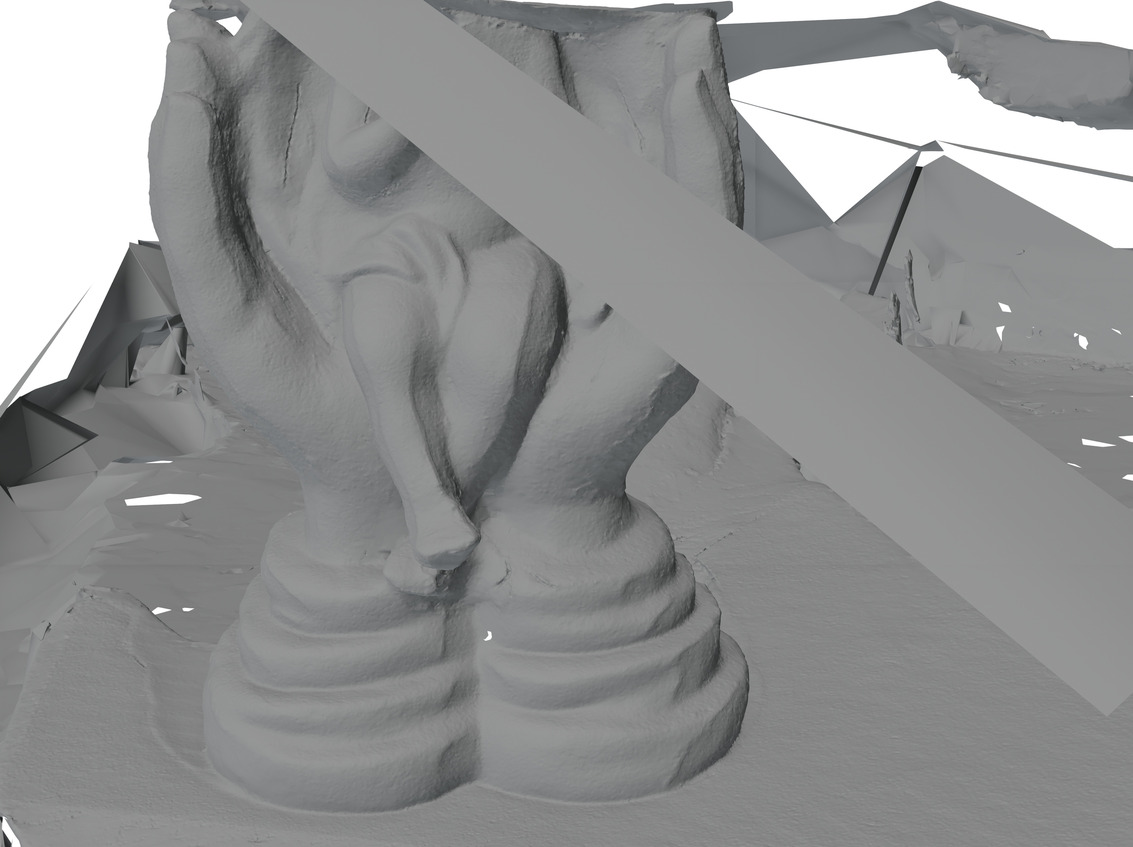} &
\includegraphics[width=\cellwt, trim={50 0 538 0}, clip]{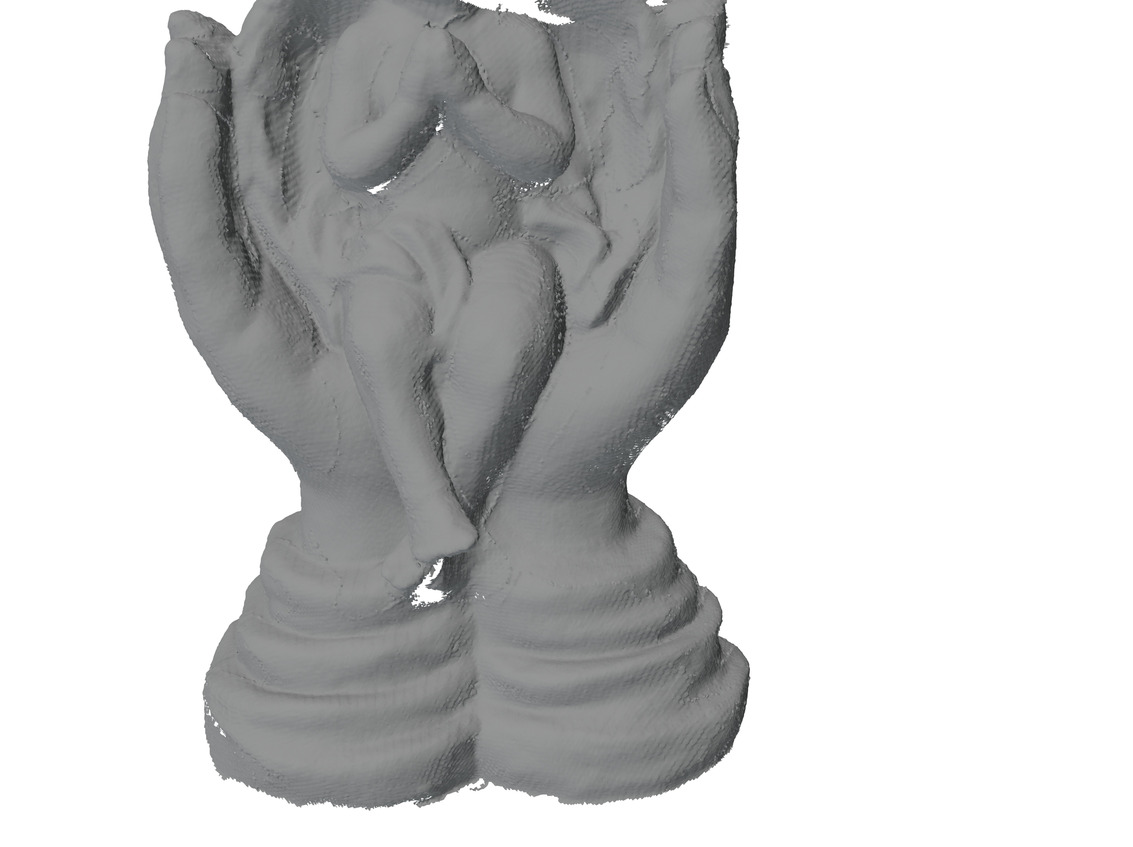} &
\includegraphics[width=\cellwt, trim={50 0 538 0}, clip]{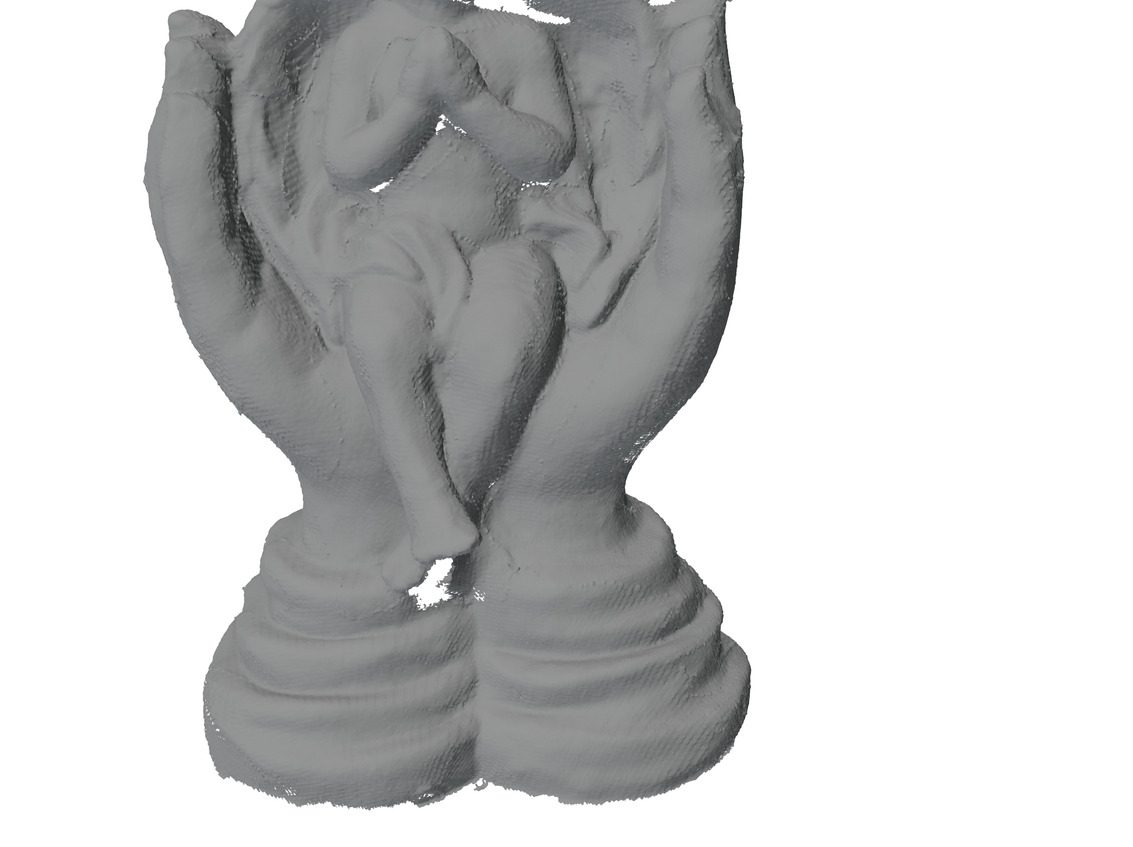} \\

\end{tabular}

\caption{Qualitative comparison of reconstructed surface between UDH and the  baselines on the DTU \textit{small overlap} setting using \textbf{only  3 training views}.}
\label{fig_supp:dtu_small_mesh_compare}
\end{figure*}